\documentclass{article}
\usepackage{iclr2027_conference,times}

\usepackage{amsmath,amsfonts,bm}

\def\eqref#1{equation~\ref{#1}}

\def\1{\bm{1}}

\DeclareMathAlphabet{\mathsfit}{\encodingdefault}{\sfdefault}{m}{sl}
\SetMathAlphabet{\mathsfit}{bold}{\encodingdefault}{\sfdefault}{bx}{n}

\DeclareMathOperator{\sign}{sign}

\usepackage{hyperref}
\usepackage{xurl}
\usepackage{graphicx}
\usepackage{macros}

\title{BLADE: Block-Level Adaptive Mask Discovery with Error Compensation}

\author{Mohammad Mozaffari \& Mahyar Najibi \\
ElastixAI\\
\texttt{\{mmozaffari,mahyar\}@elastix.ai}
}

\iclrfinalcopy\begin{document}

\maketitle
\lhead{Preprint}
\begin{abstract}

$N{:}M$ sparsity is the pattern hardware accelerates, but selecting
its masks well is either cheap or good, not both: one-shot pruners
leave a large quality gap to end-to-end learned masks, while the
learned reference, MaskLLM, needs over a thousand GPU-hours and
hundreds of gigabytes of GPU memory at 2:4, and runs out of memory
beyond it. We present \ours{} (Block-Level Adaptive mask Discovery
with Error compensation), which reaches learned-mask quality
at a small fraction of end-to-end cost by recasting whole-model $N{:}M$ compression as a
sequence of block-local solves: each block takes its inputs from the
already-compressed stream and trains against the dense model's
outputs, so upstream error is absorbed rather than compounded, and
each solve runs a differentiable Gumbel-softmax search over the
block's per-group keep-patterns followed by re-optimization of the
surviving weights under the frozen mask. Block-local mask learning
runs on a gradient signal that vanishes as the relaxation hardens; we
show that with a fair per-optimizer search, every optimizer still
converges where it is tuned, but only the sign-based Lion transfers,
carrying one mask-stage configuration per pattern, tuned once on a single block of the
smallest model, unchanged across blocks and models.
Under a unified evaluation harness spanning one-shot,
lightweight-learned, and end-to-end-learned baselines
on three non-reasoning models,
\oursfull{} matches MaskLLM's 2:4 downstream accuracy with about $26\times$ less
GPU memory and $49\times$ fewer GPU-hours on a single GPU, and
at 4:8, where no end-to-end learned masks exist, it attains the best
downstream accuracy on every model, 2.0\% to 3.5\% points above the
strongest baseline, its 4:8 models surpassing even MaskLLM's 2:4
accuracy.
On three reasoning models from 0.6B to 20B parameters, with
their multilayer perceptron (MLP) projections pruned at 4:8 and one-shot
methods as baselines, \oursfull{} retains 78\%, 85\%, and
92\% of dense thinking-mode accuracy, against 59\%, 81\%, and 88\% for
the strongest one-shot baseline. At the stricter 2:4 pattern, it
matches or exceeds that baseline's 4:8 accuracy on all three.

\end{abstract}

\section{Introduction}
\label{sec:intro}

Large language models (LLMs) are remarkably capable, but serving them is
expensive: inference cost is dominated by both the computation over
model weights and the memory footprint and bandwidth needed to store
and stream them.
The recent open-weight Kimi K3 comprises 2.8 trillion parameters
\citep{moonshot2026kimik3}, 1.5~TB even in the natively quantized
4-bit form of its public release.
At production scale, weight compression is
therefore a deployment necessity rather than an optimization.

Model compression rests on three main pillars that have matured unevenly:
sparsity \citep{han2015learning}, quantization \citep{frantar2023gptq},
and low-rank approximation \citep{wang2024svdllm}%
, a triad referred to as the \emph{Compression Trinity}
\citep{mozaffari2025trinity,mozaffari2026compression}.
Quantization now offers near-lossless 4-bit deployment as a matter of
routine \citep{frantar2023gptq,lin2024awq}, whereas sparsity at a
matched compression ratio still imposes a steep quality tax. Sparsity remains
a major open pillar, and closing its quality gap is the subject of this
paper.

The structure a sparsity pattern imposes determines both its
hardware efficiency and its achievable quality: unstructured sparsity
\citep{han2015learning,frantar2023sparsegpt}, where the nonzero
weights may sit anywhere in the matrix, preserves quality best
but its irregular memory access defeats practical acceleration, while
structured pruning of channels or heads \citep{ma2023llmpruner}
accelerates readily but degrades severely at LLM scale. Semi-structured
$N{:}M$ sparsity, which keeps $N$ nonzeros in every group of $M$
consecutive weights, occupies the acceleratable middle ground:
selection remains fine-grained while the pattern stays regular enough
for efficient kernels, and 2:4 executes directly on GPU sparse tensor
cores \citep{mishra2021accelerating,zhou2021srste}. Higher values of
$M$ offer more mask options (at a fixed 50\% ratio every 2:4 mask is a
valid 4:8 mask, not conversely), at no more weight memory than
the 2:4 format (Appendix~\ref{app:deployment}). Commercial GPUs
accelerate 2:4 today but not yet general 4:8. Research accelerators and
general $N{:}M$ GPU kernels target richer patterns
\citep{liu2022s2ta,jeong2023vegeta,lin2023nmsparse}, and $V{:}N{:}M$
kernels relax the pattern across blocks while keeping 2:4 inside each
\citep{zhao2024vnm}. The
practical question is therefore
how to select high-quality $N{:}M$ masks at a cost and at values of
$M$ that deployment actually demands.

Existing approaches to $N{:}M$ mask selection trade quality against
compression cost. At the cheap end, one-shot methods select masks with
closed-form criteria, ranging from weight magnitude
\citep{han2015learning} to calibration-aware saliency scores and
closed-form weight updates
\citep{frantar2023sparsegpt,sun2024wanda,ilin2025thanos,meng2024alps,boza2024fast,das2023gblm,dong2024prunerzero};
these prune a 7B model in minutes, while OPTIMA
\citep{mozaffari2025optima} trades hours of compute for an exact
per-layer reconstruction, and all leave a large quality gap to
the dense model.
Learned masks close this gap while climbing the cost
curve.
MaskLLM sets the quality reference by
learning per-group mask distributions end to end via Gumbel-softmax
sampling \citep{fang2024maskllm}, but at a steep price: $20\times64=1{,}280$
A100 GPU-hours for a 7B model by its authors' own account
\citep{fang2024maskllm}, and roughly 330~GB of GPU memory across eight
A100s and 520k training samples as measured in the MaskPro and
HyperPrune papers \citep{sun2025maskpro,sun2026hyperprune}.
Worse, because it enumerates candidate masks, its logit memory scales as
$\mathcal{O}\!\left(\binom{M}{N} \cdot d / M\right)$ for a layer with
$d$ weights, and the approach
could not be instantiated at 4:8 even on eight A100s, where
\citet{sun2025maskpro} measure out-of-memory beyond 640~GB.

\begin{figure}[t]
    \centering
    \includegraphics[width=0.776\linewidth]{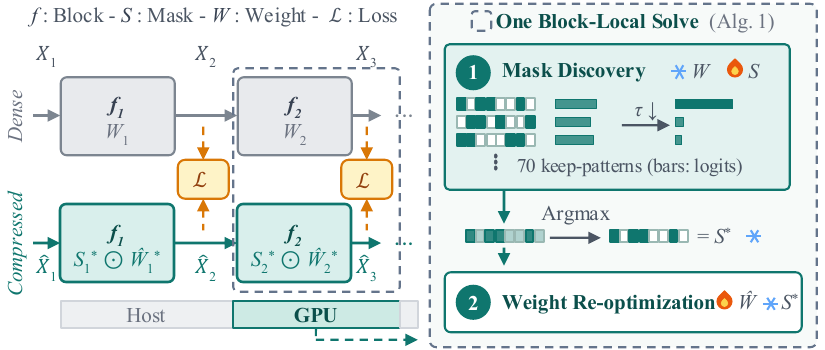}
    \caption{Overview of \ours. $N{:}M$ compression becomes a
    sequence of block-local solves; only the block being solved is
    GPU-resident (grey/teal band). Block $i$ takes inputs
    $\widehat{\bm{X}}_i$ from the compressed stream and trains against
    dense-stream targets $\bm{X}_{i+1}$ through the block loss $\mathcal{L}$,
    so upstream error is absorbed rather than compounded
    (equations~\ref{eq:blockloss} and~\ref{eq:streams}). Each solve
    runs two stages (inset; Algorithm~\ref{alg:blade}; snowflakes
    frozen, flames trainable): a Gumbel-softmax search over the
    $\binom{M}{N}$ keep-patterns of every $M$-group (70 at 4:8),
    annealed by $\tau$ and $\kappa$ and fixed by argmax as the hard mask
    $\bm{S}^\star$, then weight re-optimization under it.}
    \vspace{-14pt}
    \label{fig:overview}
\end{figure}

MaskLLM's expense has motivated cheaper successors, but the two
recent ones neither recover its quality nor move convincingly beyond
2:4.
MaskPro replaces backpropagation with forward-only policy
gradients over a linear-space categorical parameterization
\citep{sun2025maskpro}, and HyperPrune trains a small shared
context-aware hypernetwork that emits per-group masks layer by layer
\citep{sun2026hyperprune}. Both, however, keep weights frozen in their
headline configurations, and both leave a large quality gap to
MaskLLM: MaskPro concedes it in its own comparisons, while HyperPrune
did not report comparisons with MaskLLM.
Beyond 2:4, HyperPrune reports no learned results, and in our
reproduction MaskPro does not beat the best one-shot baseline on any
model at either pattern; under our unified
re-evaluation, the affordable learned methods cluster near one-shot
quality while MaskLLM-level quality stays out of reach
(Table~\ref{tab:main}).
No existing method delivers the four properties this setting demands:
MaskLLM-level quality, single-GPU cost far below end-to-end
training, mask and weight
co-optimization, and graceful scaling in
$M$.%
\footnote{Additional related work is discussed
in Appendix~\ref{app:related}.}

We close this gap with \textbf{\ours} (\textbf{B}lock-\textbf{L}evel
\textbf{A}daptive mask \textbf{D}iscovery with \textbf{E}rror
compensation), a framework that pursues end-to-end-learned mask quality
at block-local cost by pairing differentiable mask discovery with
gradient-based weight re-optimization (Figure~\ref{fig:overview}). \ours dissects end-to-end
compression into a sequence of block-local reconstruction problems
with GPTQ-style error propagation \citep{frantar2023gptq}: each block
takes its inputs from the \emph{compressed stream}, the
compressed model's own forward pass, and its targets from the
\emph{dense stream}, the dense model's forward pass; this pairing
keeps every block-local objective aligned with the end-to-end one. Each block is then solved in two stages:
(i) a differentiable $N{:}M$ mask search over per-group mask
distributions that minimizes block-output reconstruction error, and
(ii) gradient-based re-optimization of the block's remaining weights.
\textbf{The two stages run alone as \oursmask{} and \oursweight{}
or together as \oursfull{}} (Section~\ref{sec:method}): with the weights
fixed, the mask stage is what beats one-shot pruning, while its added
value over the weight stage alone is within noise at both patterns
(Table~\ref{tab:weight-nonreasoning}).
Existing methods reconstruct blocks under a fixed mask
\citep{shin2024rethinking,guo2024ebft}; \ours instead \textbf{learns
the $N{:}M$ mask itself inside a block objective that pairs
compressed-stream inputs with dense-stream targets}, which to our
knowledge no earlier method does.
The obvious
combination, MaskLLM-style mask learning applied block by block,
\textbf{suffers from vanishing mask gradients}: as the relaxed
distributions harden, the gradient reaching the mask logits shrinks by
orders of magnitude, which ties any magnitude-normalized optimizer to
the gradient scale it was tuned at (Section~\ref{sec:method-pathology}).
\ours therefore
\textbf{drives the mask search with a
magnitude-invariant, sign-based optimizer} (Lion,
\citealp{chen2023lion}), an observation GSQ shares in the
quantization pillar \citep{dadgarnia2026gsq}.
Decoupling the step from the gradient's
scale lets us tune every mask-stage hyperparameter, one configuration
per pattern, on one transformer block of
Qwen2.5-0.5B and transfer the result unchanged to models up to 20B, a
mixture-of-experts model included, whereas AdamW, MaskLLM's optimizer,
reverts to the one-shot prior mask on the first block of LLaMA-3.1-8B
after the same transfer (Section~\ref{sec:abl-mask-opt}).
The weight stage reuses one configuration on every model except
GPT-OSS-20B, which has its own recipe
(Section~\ref{sec:method-cost}).
The design maps onto the gap: block locality yields a single-block
memory footprint with no end-to-end backpropagation, hence a small
fraction of end-to-end cost, and the two-stage split with sign-based
search is what makes larger $M$ tractable, because the obstacle at 4:8
is per-candidate signal dilution rather than raw combinatorics.

Our experiments bear this design out. Because reported results in
this area rest on mismatched calibration and evaluation conventions,
\textbf{we contribute a unified evaluation harness} that reproduces
one-shot, lightweight-learned, and end-to-end-learned baselines under a
single pipeline (Section~\ref{sec:experiments}, Table~\ref{tab:main}).
Under this harness, \oursfull{} \textbf{matches MaskLLM's downstream
accuracy at 2:4 sparsity with about $26\times$ less GPU memory and
$49\times$ fewer GPU-hours}.
At 4:8, \ours{} \textbf{learns masks at scales where end-to-end
mask learning runs out of memory}: \oursfull{} has the best
eight-task accuracy of any method in Table~\ref{tab:main} on every model,
2.0\% to 3.5\% points above the
strongest baseline (Section~\ref{sec:results-nonreasoning}).
On reasoning models, where quality must survive generation rather
than log-likelihood scoring, \oursfull{} at 4:8 retains 78\%, 85\%, and
92\% of dense thinking-mode accuracy at 0.6B, 4B, and 20B, above the
strongest one-shot method on each (Section~\ref{sec:results-reasoning}).

\section{\texorpdfstring{Methodology}{Methodology}}
\label{sec:method}

Figure~\ref{fig:overview} summarizes the design. \ours converts
end-to-end mask learning into a sequence of block-local,
error-compensated solves: blocks are visited in order, each calibrated
on the compressed model's own activations against the dense model's
targets (Section~\ref{sec:method-block}), and only the block being
solved is ever resident on the GPU
(Section~\ref{sec:timing}).
Each solve is attacked in two stages of fundamentally different
character: a discrete search over per-group mask distributions
(Section~\ref{sec:method-mask}), whose gradients vanish as the
relaxation hardens and which is therefore driven by sign-based updates
(Section~\ref{sec:method-pathology}), followed by a smooth
re-optimization of the surviving weights under the fixed hard mask
(Section~\ref{sec:method-weight}), which also states how the
recipe adapts to mixture-of-experts blocks
(Appendix~\ref{sec:method-moe}).

\subsection{Block-Local Reconstruction with Sequential Error Compensation}
\label{sec:method-block}

Consider a pretrained transformer whose decoder consists of blocks
$f_1,\dots,f_B$; throughout, a block is one or more consecutive
transformer layers, and we use one layer per block unless stated
otherwise (block granularity is ablated in
Appendix~\ref{app:gran-study}). $N{:}M$
compression must select, for every linear weight matrix
$\bm{W}\in\mathbb{R}^{d_{\mathrm{out}}\times d_{\mathrm{in}}}$ in these
blocks, a binary mask $\bm{S}$ that keeps exactly $N$ of every $M$
consecutive entries along the input dimension, and may additionally
adjust the surviving weights. Each group of $M$ weights admits
$\binom{M}{N}$ valid keep-patterns, six at 2:4 and 70 at 4:8, and
we write $\mathcal{S}_{N:M}$ for the set of admissible masks of a
weight matrix. The ideal objective is end to end:
\begin{equation}
\label{eq:global}
\min_{\{\bm{S}^{(j)},\,\widehat{\bm{W}}^{(j)}\}}\;
\mathbb{E}_{x\sim\mathcal{D}}\!\left[\mathcal{L}_{\mathrm{LM}}\!\big(x;\,\{\bm{S}^{(j)}\odot\widehat{\bm{W}}^{(j)}\}\big)\right]
\qquad\text{s.t.}\quad \bm{S}^{(j)}\in\mathcal{S}_{N:M}\ \text{for every linear layer } j,
\end{equation}
where $\mathcal{L}_{\mathrm{LM}}$ is the language-modeling loss of the
compressed model on data $\mathcal{D}$.
MaskLLM optimizes a differentiable relaxation of exactly this
objective with the full model in the loop \citep{fang2024maskllm},
which makes its masks both the quality reference and prohibitively
expensive (Section~\ref{sec:intro}).

\ours instead minimizes, one block at a time and in order, the distance
between the compressed block's outputs and the dense model's outputs on
a small calibration set (Section~\ref{sec:setup}). Let $\bm{X}_i$ denote the
dense model's input activations to block $i$ on the calibration data:
$\bm{X}_1$ contains the embedded calibration tokens, and
$\bm{X}_{i+1}=f_i(\bm{X}_i;\bm{W}_i)$, where $\bm{W}_i$ collects the dense parameters of
block $i$. Block $i$ is solved by minimizing
\begin{equation}
\label{eq:blockloss}
\mathcal{L}\big(\bm{S}_i,\widehat{\bm{W}}_i\big)\;=\;
\frac{1}{|\Omega_i|}\,\Big\|\,f_i\big(\widehat{\bm{X}}_i;\,\bm{S}_i\odot\widehat{\bm{W}}_i\big)-\bm{X}_{i+1}\Big\|_F^2,
\end{equation}
where $\bm{S}_i$ and $\widehat{\bm{W}}_i$ collect the masks and parameters of all
linear layers in the block ($\bm{S}_i\odot\widehat{\bm{W}}_i$ masks only
the linear weights; biases and normalization parameters are never
masked), $\widehat{\bm{X}}_i$ is the compressed model's input to the block,
defined in \eqref{eq:streams} below, and $|\Omega_i|$ is the number
of entries of the target tensor. Each block solve proceeds in two
stages: a mask search with the block's weights frozen
(Section~\ref{sec:method-mask}), then a re-optimization of the
surviving weights with the mask fixed
(Section~\ref{sec:method-weight}).

This granularity is a deliberate middle ground between the
pruning literature's two classical extremes, end-to-end optimization
in the lineage of Optimal Brain Damage \citep{lecun1989obd} and
layer-wise optimization in the lineage of Optimal Brain Surgeon
\citep{hassibi1992obs} (rationale in
Appendix~\ref{app:method-details}), and it has independent theoretical
support: \citet{sun2026hyperprune} show that maximizing the mutual
information between a layer's dense and compressed outputs is
approximately equivalent to minimizing their mean squared distance
(their Theorem~1).

The design rests on the two activation streams in
\eqref{eq:blockloss}.
\textbf{Targets come from the dense model's forward pass, the
dense stream, but inputs come from the
compressed model's own forward pass, the compressed stream}: once block $i$ is solved, with
solution $(\bm{S}_i^\star,\widehat{\bm{W}}_i^\star)$, the compressed stream
advances through it,
\begin{equation}
\label{eq:streams}
\widehat{\bm{X}}_1=\bm{X}_1,\qquad
\widehat{\bm{X}}_{i+1}=f_i\big(\widehat{\bm{X}}_i;\,\bm{S}_i^\star\odot\widehat{\bm{W}}_i^\star\big),
\end{equation}
so block $i{+}1$ is calibrated on the activations it will actually
receive at inference time (the first equality holds because embeddings
stay dense), and each local objective absorbs
the accumulated upstream compression error instead of compounding it:
every block steers the compressed trajectory back toward the dense
one.
This sequential error compensation carries the within-layer
error propagation of GPTQ and SparseGPT
\citep{frantar2023gptq,frantar2023sparsegpt}, which GPTAQ names
asymmetric calibration \citep{li2025gptaq}, from weight columns to
whole blocks. Block-wise reconstruction under a fixed mask is related
\citep{shin2024rethinking,guo2024ebft}; the global propagation of
\citet{shin2024rethinking} pairs the same two streams, but under a mask
fixed in advance, where \ours{} learns the mask inside this objective.
The second stream matters: running our weight stage on the
SparseGPT mask with one stream, the target recomputed from the compressed input
as $f_i(\widehat{\bm{X}}_i;\bm{W}_i)$ in place of $\bm{X}_{i+1}$, lowers LLaMA-3.1-8B's
eight-task average at 2:4 from 52.7 to 47.6, barely above SparseGPT's
46.3 (Table~\ref{tab:stream-ablation}). GPT-OSS-20B is the one model we
run with this one-stream target, in both stages
(Section~\ref{sec:setup}).

\subsection{Stage One: Differentiable Mask Discovery over Per-Group Distributions}
\label{sec:method-mask}

Stage one searches for the masks $\bm{S}_i$ with the block's weights and
biases frozen; only the mask logits are trainable.
Every group of $M$ consecutive input-dimension weights carries its own
learnable categorical distribution over the valid keep-patterns of the
group, the parameterization of MaskLLM \citep{fang2024maskllm}. Let
$\mathcal{A}_{N:M}=\big\{\bm{c}\in\{0,1\}^{M}:\sum_{m=1}^{M}c_m=N\big\}$
denote this pattern set (a one marks a kept weight),
$K=|\mathcal{A}_{N:M}|=\binom{M}{N}$ its size, and
$\bm{C}=[\bm{c}_1,\dots,\bm{c}_K]^{\top}\in\{0,1\}^{K\times M}$ the candidate
matrix whose rows are the patterns in a fixed enumeration, chosen once
per $(N,M)$.
We then equip a weight matrix
$\bm{W}\in\mathbb{R}^{d_{\mathrm{out}}\times d_{\mathrm{in}}}$ with a logit
tensor $\bm{Z}\in\mathbb{R}^{d_{\mathrm{out}}\times G\times K}$, where
$G=d_{\mathrm{in}}/M$ is the number of groups per output row and
$\bm{z}_{r,g}\in\mathbb{R}^{K}$ denotes the slice for group $g$ of row $r$.
The parameterization is generic in $(N,M)$: nothing but $K$ changes
between 2:4 ($K{=}6$) and 4:8 ($K{=}70$), which
Sections~\ref{sec:results-nonreasoning}
and~\ref{sec:results-reasoning} exercise.

During mask learning the forward pass applies a Gumbel-softmax
relaxation \citep{jang2017gumbel,maddison2017concrete}. At training
step $t$ with temperature $\tau_t$, each group draws
\begin{equation}
\label{eq:gumbel}
\bm{p}_{r,g}=\operatorname{softmax}\!\left(\frac{\kappa_t\,\bm{z}_{r,g}+\bm{\gamma}_{r,g}}{\tau_t}\right),
\qquad
\gamma_{r,g,k}=-\log\!\big(-\log u_{r,g,k}\big),\quad u_{r,g,k}\sim\mathrm{Uniform}(0,1),
\end{equation}
where $\kappa_t>0$ is a scheduled logit scale, ramped from
$\kappa_{\mathrm{start}}$ to $\kappa_{\mathrm{end}}$ over the
mask-learning steps; its rise compounds the
temperature anneal's sharpening, and scheduling the scale is standard
practice in learned-mask and learned-quantization training
\citep{fang2024maskllm,hourri2025patch,mozaffari2026leap,dadgarnia2026gsq}%
. Each group then forms the soft mask
\begin{equation}
\label{eq:softmask}
\tilde{\bm{m}}_{r,g}=\bm{C}^{\top}\bm{p}_{r,g}\in[0,1]^{M}.
\end{equation}
Because $\tilde{\bm{m}}_{r,g}$ is a convex combination of rows of $\bm{C}$, each
of which keeps exactly $N$ of $M$ entries, \textbf{the block always executes an
exact-$N{:}M$ mixture}: the keep-mass of every group sums to $N$ at
every step, while gradients flow to the logits.
The forward pass uses $\bm{W}\odot\widetilde{\bm{M}}$, where
$\widetilde{\bm{M}}$ is the soft mask assembled from the groups'
$\tilde{\bm{m}}_{r,g}$ and $\bm{W}$ stays frozen, and the loss is
\eqref{eq:blockloss}.
The temperature anneals and the logit scale rises along mirrored
geometric schedules over the $T_{\mathrm{m}}$ mask-learning steps
(equations~\ref{eq:anneal} and~\ref{eq:kappa},
Appendix~\ref{app:hyperparams}), hardening the relaxation as training
progresses.
Prior learnable-sparsity methods, including
MaskLLM and PATCH \citep{fang2024maskllm,hourri2025patch}%
, use a weight-promoting regularization term, on
which LEAP relies to train well \citep{mozaffari2026leap},
while \textbf{\ours needs no such term}: the tuning search of
Appendix~\ref{app:hyperparams} offered one and never selected it. When mask learning ends, the
distribution is discretized: every group fixes the pattern of its
noise-free argmax, $k^\star_{r,g}=\arg\max_k z_{r,g,k}$, as its hard
mask.

The logits are initialized from a one-shot prior, the only
mechanism by which the prior enters training: we run the one-shot
solver on the block, set the logit of each group's matching candidate
to a strength $\rho>0$, and set all other logits to zero.
We have not trained from uniform logits, but the tuning search,
free to set $\rho$ anywhere from a near-uniform 0.5 to 8, picks 4.6
to 6.1 (Table~\ref{tab:hp-winners}), and the prior is also the mask
that the revert guard falls back to (Algorithm~\ref{alg:blade}). By default
the prior is SparseGPT \citep{frantar2023sparsegpt}, whose per-weight
saliencies also supply the per-pattern scores that drive the
restricted search of Section~\ref{sec:method-pathology}; the choice
is immaterial in quality terms (Section~\ref{sec:abl-prior}). There
is no supervised imitation stage and no persistent prior term in the
loss, in contrast to HyperPrune \citep{sun2026hyperprune}: the prior
only sets the starting point, and a block whose learned mask
ends worse than its prior in hard-mask block error reverts to it, so
stage one is never worse than its one-shot initialization
(Appendix~\ref{app:method-details}).
A learned mask also keeps converting calibration data into quality
where one-shot solvers plateau (Section~\ref{sec:abl-calib}).

\subsection{\texorpdfstring{Vanishing Mask Gradients and the Case for Sign-Based Updates}{Vanishing Mask Gradients and the Case for Sign-Based Updates}}
\label{sec:method-pathology}

Mask learning on a block-local objective runs on a vanishing signal:
block-reconstruction gradients are small to begin with, and the two
sharpening schedules that make the mask commit, the temperature anneal
and logit-scale ramp of Section~\ref{sec:method-mask},
drive them exponentially toward zero, a decay GSQ bounds explicitly
\citep{dadgarnia2026gsq} (bound restated in
Appendix~\ref{app:opt-study}). In practice, on the first block of
Qwen2.5-0.5B \textbf{the mask-logit gradient norm falls under every
optimizer we tested, by $4\times$ to $525\times$}, Lion's from
$8.5\times10^{-5}$ to $5.6\times10^{-7}$
(Figure~\ref{fig:mask-opt}). The vanishing signal does not prevent
convergence: given a fair per-optimizer search, every optimizer we
tested converges on the block it is tuned on
(Section~\ref{sec:abl-mask-opt}). What it decides is the price and
the portability of convergence: an optimizer that keys its step to
the gradient's magnitude must make up the vanishing signal with its
learning rate, and a rate chosen this way is tied to the gradient
scale it was tuned at, which is a property of the model and spans
orders of magnitude across models. Carried unchanged to LLaMA-3.1-8B,
the Adam and SGD configurations lose about half of their gain and
AdamW's loses all of it, reverting to the one-shot prior,
and carried across the blocks of the model they were tuned on
they keep less of their gain than Lion (Section~\ref{sec:abl-mask-opt}).

The remedy is to stop keying the step size to the gradient's magnitude.
Lion \citep{chen2023lion}, much less sensitive to these vanishing
gradients as GSQ also observes \citep{dadgarnia2026gsq}, updates
parameters with the sign of an interpolated momentum,
\begin{equation}
\label{eq:lion}
\bm{\theta}_{t+1}=\bm{\theta}_t-\eta\,\sign\!\big(\beta_1 \bm{m}_{t-1}+(1-\beta_1)\,\bm{g}_t\big),
\qquad
\bm{m}_t=\beta_2 \bm{m}_{t-1}+(1-\beta_2)\,\bm{g}_t,
\end{equation}
so every coordinate moves by exactly $\eta$ no matter how small $\bm{g}_t$
has become, and a learning rate tuned at one gradient scale means the
same thing at another.
With Lion as the mask optimizer, at a constant learning rate and
with no schedule beyond the temperature anneal and logit-scale ramp of
Section~\ref{sec:method-mask}, mask learning converges in every block
of Qwen2.5-0.5B, and \textbf{the configuration tuned on that model's
first block, one per pattern, is used for every block of every model in this paper}: a
learning-rate sweep on the first block of LLaMA-3.1-8B finds the
transferred value within $0.1\%$ of its optimum's held-out error
(Appendix~\ref{app:opt-study}), the property on which the
recipe of Section~\ref{sec:method-cost}, tuned once and frozen, rests. The transfer
holds well beyond the tuning model: the same mask-stage
configuration runs unchanged from 0.5B to 20B parameters and across
dense and mixture-of-experts blocks (Section~\ref{sec:setup}).
The same diagnosis explains why scaling $M$ has been hard: at 4:8
each group spreads the same learning signal over 70 candidates instead
of six, and sign-based search keeps the diluted per-candidate signal
usable (Appendix~\ref{app:opt-study}).

For large models, even one block's 4:8 logits can strain device
memory, so \ours supports a restricted search that cuts each group's
candidate set to the $K'{=}32$ patterns the one-shot prior ranks
highest, which recovers at least $94.7\%$ of full-search mask decisions
at matched held-out block error (Section~\ref{sec:abl-topk};
Appendix~\ref{app:setup-config} lists which runs use it). Enumeration
itself is practical through 4:8 but not at 8:16, where the per-weight
logit store grows from $8.75$ to roughly $800$ values; beyond that
boundary, linear-space parameterizations in the style of MaskPro
\citep{sun2025maskpro} compose with the two-stage design
(Appendix~\ref{app:method-details}).

\subsection{\texorpdfstring{Stage Two: Weight Re-Optimization and the Practical Recipe}{Stage Two: Weight Re-Optimization and the Practical Recipe}}
\label{sec:method-weight}
\label{sec:method-cost}

With the mask fixed, the character of the problem changes from
discrete search to smooth optimization, and \ours re-optimizes every
remaining parameter of the block, the surviving weights, the biases,
and the normalization gains, against the same error-compensated
objective: \eqref{eq:blockloss} is minimized over $\widehat{\bm{W}}_i$
with $\bm{S}_i$ fixed at $\bm{S}_i^\star$. This stage follows
BEAM \citep{mozaffari2025beam}{}
in re-optimizing the surviving weights block-wise by gradient descent
under a fixed mask, with a different optimizer and dense-stream
targets. Pruned
coordinates are pinned to exactly zero throughout: the forward pass
multiplies the weights by the hard mask, and a straight-through
estimator masks their gradients \citep{bengio2013ste}, so no pruned
weight drifts away from zero. Because the stage reads its mask off the
weights' zero pattern, \textbf{it composes with any pruner}; run on top of the
one-shot prior alone, with no learned mask, it yields a
mask-free \oursweight{} variant.

The weight stage is a continuous problem and benefits from
structure-aware optimization rather than magnitude invariance. \ours
runs Muon \citep{jordan2024muon} on matrix-shaped parameters,
with AdamW handling vectors such as biases and normalization gains,
under a cosine learning-rate schedule with linear warmup; the same
configuration is used for every dense model and sparsity pattern,
and on the mixture-of-experts GPT-OSS-20B the weight stage trains only
the expert projections, with AdamW (Appendix~\ref{sec:method-moe}).
The two stages thus want different things from their optimizers,
magnitude-blind steps for the mask search and preconditioning for the
weight solve, and the separation itself matters: \textbf{joint
optimization is unstable and yields a worse model even where it wins
the block objective} (Appendix~\ref{app:joint-study}).
Full hyperparameters appear in
Appendix~\ref{app:hyperparams}.

Stage two carries a revert guard that, combined with stage
one's revert-to-prior rule, enforces block by block that \textbf{the pipeline
never ends worse than its one-shot prior in calibration block error};
under a properly tuned recipe the guards essentially never fire
(Appendix~\ref{app:method-details}).

The practical recipe keeps tuning cost off the critical path. All
hyperparameters of both stages are tuned once, with \texttt{Optuna}
\citep{akiba2019optuna}, on the first block of the smallest model in
our suite, and the winning configuration is frozen for every later
block and reused unchanged across models: ten-trial re-searches on the
first block of LLaMA-3.1-8B reproduce the Qwen2.5-0.5B winners at both
2:4 and 4:8 (Appendix~\ref{app:hyperparams}), consistent with PATCH
\citep{hourri2025patch}, which tuned its hyperparameters on
Qwen2.5-0.5B and reused them on its other models. This transfer is a property of the
optimizer as much as of the architecture: under a magnitude-normalized
mask optimizer, the same recipe, tuned once and frozen, does not
survive the move to another model or to deeper blocks
(Section~\ref{sec:abl-mask-opt}). Algorithm~\ref{alg:blade}
(Appendix~\ref{app:hyperparams}) summarizes the per-block procedure.
The weight stage's recipe travels less far than the mask stage's:
on GPT-OSS-20B it needed a different recipe
(Appendix~\ref{app:gptoss-weight-stage}).

\ours runs on mixture-of-experts blocks with the same two stages.
Every expert's up, gate, and down projections carry $N{:}M$ masks, while
the router is never masked and stays dense. On GPT-OSS-20B both stages
train against the uncompressed block's output on the compressed input
in place of the dense stream (Section~\ref{sec:setup}), and the weight
stage updates the expert projections only, because an update to
attention or the router changes which experts some tokens reach
(Appendix~\ref{sec:method-moe}).

\section{Experiments}
\label{sec:experiments}

\label{sec:setup}
We evaluate six models in two groups, the non-reasoning
LLaMA-2-7B, LLaMA-3.1-8B, and Qwen2.5-0.5B and the reasoning models
Qwen3-0.6B, Qwen3-4B, and GPT-OSS-20B (mixture-of-experts), at 2:4 and
4:8. The baselines are the one-shot methods Wanda \citep{sun2024wanda},
SparseGPT \citep{frantar2023sparsegpt}, and ADMM \citep{boza2024fast},
the learned-mask methods MaskPro \citep{sun2025maskpro} and HyperPrune
\citep{sun2026hyperprune}, which we reproduce from their official code
and extend to 4:8, and MaskLLM \citep{fang2024maskllm} through its
released 2:4 masks. The one-shot baselines and \ours{} calibrate on the
same data: 4{,}096 sequences of 2{,}048 SlimPajama
\citep{soboleva2023slimpajama} tokens for the non-reasoning models, and
for each reasoning model its own thinking-mode answers to a shared pool
of seed questions \citep{liu2025quantization,lucas2026rac,xiang2025ssgr},
packed into 16{,}384-token windows (1{,}024 for the Qwen3 models, 4{,}096
for GPT-OSS-20B). We report perplexity and KL divergence to the dense
model on WikiText-2 and C4, the eight-task log-likelihood suite of PATCH
\citep{hourri2025patch} (MMLU, PIQA, ARC-Easy, ARC-Challenge, WinoGrande,
OpenBookQA, RACE, and HellaSwag), and on the reasoning models a
nine-task generative suite in thinking and no-thinking mode (MATH500,
AIME 2025, GPQA-Main, MMLU-Pro, MGSM, BBH, IFEval, TriviaQA, and
Global-MMLU-Lite; AIME in thinking mode only). \ours{} uses one
transformer layer per block and the \texttt{Optuna} configurations of
Appendix~\ref{app:hyperparams}, one mask-stage configuration per
pattern and one weight-stage configuration, frozen across blocks
and models except for the weight stage of GPT-OSS-20B, which has its
own recipe (Appendix~\ref{app:gptoss-weight-stage}). On the
reasoning models only the multilayer perceptron (MLP) projections are pruned (the experts on
GPT-OSS-20B), which hold 44\%, 67\%, and 91\% of the parameters of
Qwen3-0.6B, Qwen3-4B, and GPT-OSS-20B; GPT-OSS-20B uses the restricted
search at 4:8 and, for every method, four times the Qwen3 calibration
budget, because the weight stage of \ours{} overfits 1{,}024 windows
(Appendix~\ref{app:gptoss-weight-stage}). On GPT-OSS-20B, both stages
of \ours{} train each block against the uncompressed block applied to
the same compressed input, a layer-wise target, in place of the
dense-stream target of Section~\ref{sec:method-block}, so these runs
carry no sequential error compensation; the one-shot methods use the
same target there (Appendix~\ref{app:setup-config}).
The full setup
appears in Appendix~\ref{app:setup}.

Every table reports two \ours
variants alongside the baselines, \textbf{\oursmask} (stage one only:
the learned mask applied to untouched weights) and \textbf{\oursfull}
(both stages). The decomposition attributes every gain: \oursmask{}
isolates what mask learning buys, and its gap to \oursfull{} what
weight re-optimization adds. The attribution is approximate, because
\oursfull{} relearns its mask in a separate run instead of starting
from the mask of \oursmask{}.
A third variant, \textbf{\oursweight} (the weight stage alone on
the one-shot mask, no mask learning), appears in the stage ablations of
Appendix~\ref{app:pertask} and
Appendix~\ref{app:reasoning-details}.

\subsection{\texorpdfstring{{Quality Results on Non-Reasoning Models}}{Quality Results on Non-Reasoning Models}}
\label{sec:results-nonreasoning}

Table~\ref{tab:main} reports the aggregate quality metrics of
Section~\ref{sec:setup} for the three
non-reasoning models at 2:4 and 4:8, expanded per task and per
corpus in Appendix~\ref{app:pertask}.
The learned-mask baselines HyperPrune and MaskPro, reproduced
from their official code and extended to 4:8, do not separate from the
one-shot methods: on every model and pattern they land below the best
one-shot method on the eight-task average, and each model's stronger of
the two sits 1.5\% to 6.0\% points below \oursmask{} (reproduction
protocols and the anomalous Qwen2.5-0.5B 4:8 HyperPrune cell in
Appendices~\ref{app:maskpro-repro} and~\ref{app:hyperprune-repro}).

\textbf{At 2:4, \oursfull reaches MaskLLM's downstream accuracy at
a small fraction of its cost.} On all three models the two are within
the sampling error of the eight-task average, ahead on one model and
behind on two, so block-local learning on 4{,}096 sequences buys
downstream what end-to-end mask training on 520k samples buys, at
$49\times$ fewer GPU-hours (Section~\ref{sec:timing}). MaskLLM's remaining
edge is distributional: it keeps the lower perplexity and KL
divergence, the signature of training the whole model against its own
output distribution, yet the edge does not carry into accuracy.
Both stages contribute, and either one alone clears every one-shot
method. \oursmask, which trains no weights, beats the best one-shot
method by 2.2\% to 5.1\% points and matches MaskLLM on LLaMA-2-7B,
and the weight stage closes the remaining gap on the other two models.

At 4:8, where MaskLLM released no masks and cannot be instantiated
even on eight A100s \citep{sun2025maskpro}, \textbf{a \ours variant is the best
method in every cell}, and \oursfull has the best eight-task average on every model,
2.0\% to 3.5\% points above the strongest
baseline, with held-out KL divergence $1.3\times$
to $2.2\times$ lower. The extra mask freedom pays off: on all three
models, \textbf{\oursfull at 4:8 surpasses even MaskLLM's 2:4
accuracy}, so where hardware rewards the richer pattern
(Section~\ref{sec:intro}), \ours converts it into quality 2:4-bound
learned masks do not reach.

The two stages compose as designed: \oursfull improves on
\oursmask in every cell of the eight-task average and lowers held-out
KL divergence everywhere except LLaMA-2-7B at 4:8
(Appendix~\ref{app:pertask}). The weight stage alone on the SparseGPT
mask (\oursweight) comes close: \oursfull is above it on all three
models at 2:4, by 0.1\% to 0.6\% points, and within 0.4\% points of it
at 4:8, differences inside the sampling error of about 0.6\% points
(Table~\ref{tab:weight-nonreasoning}).

\begin{table}[t]
\caption{Model quality of every method at 2:4 and 4:8 on the non-reasoning models.
Eight-task zero-shot average accuracy (\%, $\uparrow$; \textbf{retention in
parentheses}, the mean over tasks of the compressed-to-dense accuracy
ratio), and perplexity ($\downarrow$) and KL divergence (KLD, nats/token,
top-512 lower bound, $\downarrow$) to the dense model, both averaged over
WikiText-2 and C4. Best compressed method per column in \textbf{bold},
the second best \underline{underlined}. \textbf{\oursfull{} has the best
accuracy on every model at 4:8 and matches MaskLLM within sampling error
at 2:4.}}
\label{tab:main}
\centering
\footnotesize
\setlength{\tabcolsep}{2.5pt}
\renewcommand{\arraystretch}{0.96}
\begin{tabular}{llccccccccc}
\toprule
& & \multicolumn{3}{c}{Qwen2.5-0.5B} & \multicolumn{3}{c}{LLaMA-2-7B} & \multicolumn{3}{c}{LLaMA-3.1-8B} \\
\cmidrule(lr){3-5}\cmidrule(lr){6-8}\cmidrule(lr){9-11}
& Method & \taskname{Acc.\ ($\uparrow$)} & \taskname{PPL ($\downarrow$)} & \taskname{KLD ($\downarrow$)} & \taskname{Acc.\ ($\uparrow$)} & \taskname{PPL ($\downarrow$)} & \taskname{KLD ($\downarrow$)} & \taskname{Acc.\ ($\uparrow$)} & \taskname{PPL ($\downarrow$)} & \taskname{KLD ($\downarrow$)} \\
\midrule
 & Dense & 46.1 & 32.9 & -- & 54.6 & 14.0 & -- & 60.6 & 12.8 & -- \\
\midrule
 & Wanda & 32.9 {\scriptsize(69\%)} & 287.0 & 1.805 & 43.5 {\scriptsize(78\%)} & 39.6 & 0.754 & 42.5 {\scriptsize(69\%)} & 66.5 & 1.315 \\
 & SparseGPT & 34.1 {\scriptsize(72\%)} & 90.7 & 0.856 & 45.1 {\scriptsize(81\%)} & 28.2 & 0.508 & 46.3 {\scriptsize(76\%)} & 33.7 & 0.804 \\
 & ADMM & 35.3 {\scriptsize(75\%)} & 81.0 & 0.796 & 46.0 {\scriptsize(83\%)} & 30.0 & 0.544 & 46.6 {\scriptsize(76\%)} & 34.3 & 0.801 \\
 & HyperPrune & 32.2 {\scriptsize(68\%)} & 233.9 & 1.808 & 44.8 {\scriptsize(80\%)} & 35.5 & 0.657 & 45.7 {\scriptsize(75\%)} & 38.1 & 0.900 \\
 & MaskPro & 32.7 {\scriptsize(68\%)} & 219.3 & 1.640 & 45.4 {\scriptsize(81\%)} & 30.3 & 0.536 & 43.9 {\scriptsize(71\%)} & 42.8 & 0.957 \\
 & MaskLLM & \textbf{39.1} {\scriptsize(84\%)} & \textbf{39.8} & \textbf{0.283} & 48.7 {\scriptsize(88\%)} & \textbf{19.8} & \textbf{0.273} & \textbf{53.0} {\scriptsize(87\%)} & \textbf{18.1} & \textbf{0.341} \\
\oursrow \cellcolor{white} & \oursmask & 37.5 {\scriptsize(81\%)} & 52.8 & 0.403 & \underline{48.8} {\scriptsize(88\%)} & 23.5 & 0.368 & 51.7 {\scriptsize(85\%)} & 23.9 & 0.517 \\
\ourssep
\oursrow \cellcolor{white}\multirow{-8}{*}{2:4} & \oursfull & \underline{39.0} {\scriptsize(84\%)} & \underline{47.9} & \underline{0.318} & \textbf{49.6} {\scriptsize(90\%)} & \underline{22.6} & \underline{0.296} & \underline{52.8} {\scriptsize(87\%)} & \underline{22.7} & \underline{0.461} \\
\midrule
 & Wanda & 35.1 {\scriptsize(74\%)} & 134.8 & 1.197 & 47.4 {\scriptsize(85\%)} & 25.0 & 0.419 & 47.9 {\scriptsize(78\%)} & 34.4 & 0.785 \\
 & SparseGPT & 36.0 {\scriptsize(77\%)} & 65.1 & 0.580 & 48.3 {\scriptsize(87\%)} & 22.6 & 0.345 & 50.9 {\scriptsize(84\%)} & 24.9 & 0.557 \\
 & ADMM & 37.0 {\scriptsize(79\%)} & 62.8 & 0.549 & 49.0 {\scriptsize(89\%)} & \underline{22.4} & 0.340 & 51.2 {\scriptsize(84\%)} & 25.3 & 0.549 \\
 & HyperPrune & 30.6 {\scriptsize(65\%)} & 490.8 & 2.214 & 48.5 {\scriptsize(88\%)} & 24.8 & 0.398 & 50.7 {\scriptsize(83\%)} & 27.5 & 0.632 \\
 & MaskPro & 35.0 {\scriptsize(74\%)} & 114.5 & 1.097 & 47.9 {\scriptsize(86\%)} & 23.9 & 0.362 & 49.6 {\scriptsize(82\%)} & 28.8 & 0.649 \\
\oursrow \cellcolor{white} & \oursmask & \underline{39.0} {\scriptsize(84\%)} & \underline{46.7} & \underline{0.305} & \underline{50.0} {\scriptsize(91\%)} & \textbf{21.0} & \textbf{0.259} & \underline{53.7} {\scriptsize(89\%)} & \underline{21.4} & \underline{0.416} \\
\ourssep
\oursrow \cellcolor{white}\multirow{-7}{*}{4:8} & \oursfull & \textbf{39.6} {\scriptsize(86\%)} & \textbf{44.8} & \textbf{0.252} & \textbf{51.1} {\scriptsize(93\%)} & 22.9 & \underline{0.271} & \textbf{54.7} {\scriptsize(90\%)} & \textbf{20.5} & \textbf{0.376} \\
\bottomrule
\end{tabular}
\end{table}

\subsection{\texorpdfstring{Quality Results on Reasoning Models}{Quality Results on Reasoning Models}}
\label{sec:results-reasoning}
Reasoning models are where compression is hardest to judge: their
quality has to survive thousands of tokens the model writes itself, so
a small loss per token can compound into a wrong answer or a thought
that never ends. We evaluate every model under one per-task thinking
budget anchored on the dense model, the longest dense generation that
ends on its own times 1.15, within the context window; on Qwen3-0.6B
every budget but MMLU-Pro's is instead a fixed cap that keeps a larger
model's per-task proportions within the smaller context window
(Table~\ref{tab:thinking-budgets}). A generation
that reaches the budget with its thinking still open is
\textbf{force-terminated}: its thinking is closed, it is given 2{,}048
tokens to answer, and that answer is scored like any other. The same
budgets apply to the dense and every compressed model, in thinking and
no-thinking mode (AIME in thinking mode only), on the nine tasks of
Section~\ref{sec:setup}; the budgets, the dense models' forced shares,
repeat counts, sampling, and grading are in
Appendix~\ref{app:reasoning-details}.

\textbf{Learned masks keep reasoning that one-shot pruning loses.}
\oursfull{} is the most accurate compressed model on all three
reasoning models at both patterns (Table~\ref{tab:reasoning-main}), and
its margin is widest where pruning hurts most, on the smallest model at
2:4, where ADMM keeps 48\% of Qwen3-0.6B's thinking-mode accuracy and
\oursfull{} 72\%. The lead does not come from extra data: \oursmask{},
calibrated on the same windows as the one-shot methods on every model, is ahead
of them everywhere except Qwen3-4B at 4:8, where it ties ADMM. On
GPT-OSS-20B every method calibrates on 4{,}096 windows instead of the
Qwen3 models' 1{,}024, because with 1{,}024 the weight stage of \ours{}
overfit many blocks and more data removed the gap
(Appendix~\ref{app:gptoss-weight-stage}).
\textbf{At the stricter 2:4 pattern,
\oursfull{} matches or exceeds the strongest one-shot method at 4:8 on
every model}, so mask learning buys the hardware-supported pattern at
no accuracy cost relative to one-shot pruning at the looser one;
on Qwen3-4B, where the two are closest, they are statistically
indistinguishable on every task but MATH500.

\textbf{Generation exposes losses that log-likelihood scoring hides, most
of all on small models.} At 4:8, the \oursmask{} checkpoints that keep 89\% to 96\% of
dense accuracy on the log-likelihood suite keep far less when they have
to reason, and the gap closes with scale: they keep 66\%, 81\%,
and 91\% of dense thinking-mode accuracy at 0.6B, 4B, and 20B
(Table~\ref{tab:reasoning-summary}).
The weight stage helps most
where the model is small: at 4:8, \oursfull{} is 12\% points of
thinking-mode retention above \oursmask{} at 0.6B and 4\% points at 4B
(stage ablation in Appendix~\ref{app:reasoning-details}).
The weight stage alone on a one-shot mask (\oursweight) comes close to
\oursfull{} on the smallest model: on Qwen3-0.6B at 2:4, the
weight stage on the SparseGPT or ADMM mask retains 68\% to 69\% of dense
thinking-mode accuracy against 72\% for \oursfull and 56\% for
\oursmask{}, and 77\% to 79\% against 78\% at 4:8
(Appendix~\ref{app:reasoning-results}).

\textbf{Fidelity on non-reasoning text does not rank reasoning models;
fidelity on their own reasoning does.} Perplexity and KL divergence on
WikiText-2 and C4 often favor the one-shot methods over \ours{} even
where \ours{} reasons better. Measured on each model's own
self-generated corpus, both \ours{} variants have lower KL divergence
than every one-shot method on every model and pattern, and the methods
fall in the order of their thinking-mode retention, up to two near
ties (Appendix~\ref{app:reasoning-details}).

The remaining losses are wrong answers, not broken generation. Our
failure analysis examines \oursmask{} at 4:8: on
GPT-OSS-20B it has no forced loops, one answer loop, and no
formatting failures in its 16{,}571 scored generations, wrong answers are
92\% or more of its lost repeats on every task but BBH (72\% or more on
Qwen3-4B), and a budget-sensitivity rerun shows larger budgets would
not recover the loss (Appendix~\ref{app:reasoning-details}).
Between methods on the Qwen3 models, much of the gap is budget use:
\oursfull{} generates 20\% to 25\% more tokens than dense in thinking
mode, against 48\% to 131\% for SparseGPT and ADMM, and is cut off by
the budget on at most 3.8\% of repeats, against 8.0\% to 32.0\%
(Table~\ref{tab:reason-length}). On GPT-OSS-20B, whose budgets almost
no answer reaches, budget use does not separate the methods
(Table~\ref{tab:reasoning-main}).

Factual recall is what sparsity removes first. For both \ours{} variants, TriviaQA
is the weakest task at 4B and 20B and among the weakest at 0.6B,
45\% to 65\% retained at 4:8, and the losses are confident wrong
entities, not refusals or formatting, consistent with the view that the
MLP projections we prune act as key-value memories for facts
\citep{geva2021kv,meng2022rome} (Appendix~\ref{app:reasoning-details}).
\par

\begin{table}[t]
\caption{Model quality on the reasoning models. Thinking-mode accuracy
over the nine-task generative suite (\%, $\uparrow$; \textbf{retention, \% of dense,
in parentheses}), mean and median tokens generated per answer in
thinking mode (k = thousand, $\downarrow$), and the share of answers
\textbf{force-terminated} by the thinking budget (\%, $\downarrow$), each
averaged over tasks. Best compressed accuracy per column and pattern in
\textbf{bold}, the second best \underline{underlined}. \textbf{\oursfull{}
has the highest thinking-mode accuracy on all three models at both
patterns and, on the Qwen3 models, the shortest mean generations and
fewest forced terminations of any compressed model.}}
\label{tab:reasoning-main}
\centering
\footnotesize
\setlength{\tabcolsep}{1.9pt}
\begin{tabular}{lcccccccccccc}
\toprule
& \multicolumn{4}{c}{Qwen3-0.6B} & \multicolumn{4}{c}{Qwen3-4B} & \multicolumn{4}{c}{GPT-OSS-20B} \\
\cmidrule(lr){2-5}\cmidrule(lr){6-9}\cmidrule(lr){10-13}
Method & \taskname{Acc.\ ($\uparrow$)} & \multicolumn{2}{c}{\taskname{Length ($\downarrow$)}} & \taskname{Forced}& \taskname{Acc.\ ($\uparrow$)} & \multicolumn{2}{c}{\taskname{Length ($\downarrow$)}} & \taskname{Forced}& \taskname{Acc.\ ($\uparrow$)} & \multicolumn{2}{c}{\taskname{Length ($\downarrow$)}} & \taskname{Forced} \\
\cmidrule(lr){3-4}\cmidrule(lr){7-8}\cmidrule(lr){11-12}
& & \taskname{Mean} & \taskname{Med.} & \taskname{($\downarrow$)}& & \taskname{Mean} & \taskname{Med.} & \taskname{($\downarrow$)}& & \taskname{Mean} & \taskname{Med.} & \taskname{($\downarrow$)} \\
\midrule
Dense & 41.9 & 3.6k & 2.7k & 1.2 & 71.8 & 4.1k & 3.2k & 1.1 & 76.8 & 2.6k & 1.5k & 0.0 \\
\midrule
\multicolumn{13}{l}{\textit{2:4}} \\
SparseGPT & 17.4 {\scriptsize(41\%)} & 8.1k & 6.6k & 32.0 & 49.7 {\scriptsize(66\%)} & 8.0k & 6.1k & 23.8 & 62.7 {\scriptsize(80\%)} & 3.8k & 2.0k & 0.6 \\
ADMM & 21.0 {\scriptsize(48\%)} & 6.9k & 4.4k & 24.6 & 54.2 {\scriptsize(72\%)} & 6.4k & 4.9k & 14.3 & 62.8 {\scriptsize(80\%)} & 3.4k & 1.8k & 0.6 \\
\oursrow \oursmask & \underline{25.1} {\scriptsize(56\%)} & 5.6k & 4.4k & 11.8 & \underline{56.3} {\scriptsize(75\%)} & 5.5k & 4.5k & 4.6 & \underline{68.1} {\scriptsize(87\%)} & 3.3k & 1.8k & 0.2 \\
\ourssep
\oursrow \oursfull & \textbf{31.9} {\scriptsize(72\%)} & 4.3k & 3.4k & 3.8 & \textbf{60.4} {\scriptsize(81\%)} & 4.9k & 4.0k & 2.9 & \textbf{70.4} {\scriptsize(91\%)} & 3.3k & 1.8k & 0.1 \\
\midrule
\multicolumn{13}{l}{\textit{4:8}} \\
SparseGPT & 23.7 {\scriptsize(54\%)} & 7.1k & 4.5k & 25.4 & 57.2 {\scriptsize(77\%)} & 5.9k & 4.0k & 12.1 & 68.1 {\scriptsize(88\%)} & 3.1k & 1.8k & 0.3 \\
ADMM & 26.5 {\scriptsize(59\%)} & 5.7k & 4.2k & 17.4 & \underline{60.0} {\scriptsize(81\%)} & 5.4k & 3.9k & 8.0 & 68.1 {\scriptsize(88\%)} & 3.2k & 1.5k & 0.2 \\
\oursrow \oursmask & \underline{29.0} {\scriptsize(66\%)} & 4.9k & 3.7k & 6.3 & \underline{60.0} {\scriptsize(81\%)} & 5.0k & 4.2k & 2.8 & \underline{70.4} {\scriptsize(91\%)} & 3.0k & 1.7k & 0.1 \\
\ourssep
\oursrow \oursfull & \textbf{34.5} {\scriptsize(78\%)} & 4.2k & 3.1k & 3.4 & \textbf{62.4} {\scriptsize(85\%)} & 4.7k & 3.9k & 2.8 & \textbf{71.4} {\scriptsize(92\%)} & 2.9k & 1.6k & 0.0 \\
\bottomrule
\end{tabular}
\end{table}

\subsection{Compression Cost: Wall-Clock and Peak Memory}
\label{sec:timing}

We measure the wall-clock and peak resource cost of both \ours
variants on a single NVIDIA RTX PRO 6000 workstation GPU (256\,GiB host
RAM) at the full 4{,}096-sequence calibration budget, one-time setup
excluded: per Table~\ref{tab:cost} (Appendix~\ref{app:cost-study}), \oursfull
compresses the 0.5B model in two hours and the 7B to 8B models in
16 to 24 hours. This cost
sits between the one-shot methods, minutes to a couple of hours, and
MaskLLM's reported $20\times64=1{,}280$ A100 GPU-hours for
LLaMA-2-7B \citep{fang2024maskllm}; \textbf{timed on the same
GPU type, \oursfull{} compresses LLaMA-2-7B in about 26 A100 GPU-hours,
roughly $\bm{49\times}$ fewer} (Appendix~\ref{app:cost-study}), and needs no multi-GPU node at any scale
evaluated.

The reasoning models also stay on one GPU each: on a single B200,
one-time setup included, \oursfull{} takes about 6 hours for
Qwen3-0.6B, 26 hours for Qwen3-4B, and 46 and 50 hours for GPT-OSS-20B
at 2:4 and 4:8 (Table~\ref{tab:cost} lists the same runs with setup
excluded).

Memory follows the same pattern, because exactly one block is
resident on the GPU at a time, so peak device memory is block-local and
independent of model depth: \textbf{\oursfull{} compresses LLaMA-2-7B
at 2:4 with about $26\times$ less GPU memory than MaskLLM's
end-to-end training} (about 330\,GB across eight A100s;
\citealp{sun2025maskpro,sun2026hyperprune}). Per-model peaks,
activation-store sizes, and the streaming mechanics are in
Appendix~\ref{app:cost-study}.

\subsection{Ablation Studies}
\label{sec:ablations}
\label{sec:abl-prior}
\label{sec:abl-topk}
\paragraph{Prior mask and restricted search.}
The one-shot prior (Section~\ref{sec:method-mask}) is
interchangeable: under SparseGPT, magnitude, Wanda, or ADMM priors,
Qwen2.5-0.5B's eight-task accuracy moves by under 1\% point at either
pattern with no consistent winner, so \textbf{the learned mask, not the
prior, determines quality} (Table~\ref{tab:prior-ablation},
Appendix~\ref{app:abl-tables}). The top-32 restriction of
Section~\ref{sec:method-pathology} loses nothing where the full search
still fits, because the full search lands in the prior's top 32 for at
least 94.7\% of groups on Qwen2.5-0.5B and LLaMA-3.1-8B at matched
held-out block error (Table~\ref{tab:prior-coverage},
Appendix~\ref{app:abl-tables}).

\paragraph{Mask-stage optimizer and gradient magnitude.}\label{sec:abl-mask-opt}
The case for a sign-based mask optimizer
(Section~\ref{sec:method-pathology}) is transfer, not convergence.
Given its own \texttt{Optuna} search on the first block of Qwen2.5-0.5B at 2:4,
each of AdamW, Adam, Muon, SGD, and Lion converges on that block, and
the mask-logit gradient vanishes under all of them, Lion included
(Figure~\ref{fig:mask-opt}). The optimizers separate only once each
winner is frozen and carried to other blocks and
models (LLaMA-3.1-8B and GPT-OSS-20B): on
LLaMA-3.1-8B, AdamW, the best on the tuning block, reverts to the
prior, and across all 24 blocks of Qwen2.5-0.5B Lion's \oursmask{}
model ends with a 38\% lower C4 KL divergence than AdamW's
(Table~\ref{tab:opt-transfer}, Appendix~\ref{app:opt-study}).
The frozen configuration also holds on the first block of
GPT-OSS-20B, a 20B mixture-of-experts model, where Lion cuts the
held-out block error by 86.56\% against 74.43\% for AdamW, which does
not revert there (Table~\ref{tab:opt-transfer}). A
first-block search therefore cannot pick the optimizer on its own;
\textbf{the recipe of Section~\ref{sec:method-cost}, tuned once
and frozen, works because Lion's configuration is the one that
survives being frozen}.

\label{sec:abl-joint}

\label{sec:abl-calib}
\paragraph{Calibration-set size and overfitting.}
Calibration data is a resource only \ours can take advantage of
as it scales: from 128 to 4{,}096 sequences on Qwen2.5-0.5B at 2:4, ADMM,
SparseGPT, and Wanda barely move, whereas \oursfull's held-out KL
divergence roughly halves, so \textbf{\ours keeps converting
calibration data into quality} (Figure~\ref{fig:calib-size},
Appendix~\ref{app:calib-study}); on all three non-reasoning models, 32
times more calibration data moves each one-shot eight-task average by
at most 1.4\% points (Table~\ref{tab:calib-accuracy}).
The other side of that capacity is that \ours needs the data: below a
few thousand 2{,}048-token sequences it memorizes its calibration set.
The reasoning models' 16{,}384-token windows are not comparable to
these sequences one for one, since the Qwen3 models' 1{,}024 windows
already hold 16.8M tokens, yet on GPT-OSS-20B the weight stage still
overfit that many, which is why
every GPT-OSS-20B run calibrates on 4{,}096 windows
(Section~\ref{sec:results-reasoning}).

\label{sec:abl-granularity}

Three further findings are in the appendix. \textbf{Joint
optimization wins the objective it is tuned on and loses the model}:
mask and weights trained together reach a lower first-block error than
\oursfull{} yet a worse held-out KL divergence
(Appendix~\ref{app:joint-study}). \textbf{Coarser optimization units
lower KL divergence slightly} without moving accuracy, so the default
stays at one layer per unit (Appendix~\ref{app:gran-study}). On held-out
sequences, both \ours{} variants have lower reconstruction error than
every baseline on all 88 blocks of the three non-reasoning models at
both patterns, 176 block-pattern pairs (Appendix~\ref{app:block-mse}).

\section{Conclusion and Limitations}
\label{sec:conclusion}
\label{sec:limitations}

\ours turns end-to-end $N{:}M$ mask learning into a sequence of
block-local two-stage solves, a differentiable mask search followed by
weight re-optimization, trained on compressed-stream inputs against
dense-stream targets so block errors are compensated rather than
compounded. Driving the search with a sign-based optimizer
makes the recipe practical: one mask-stage configuration per pattern, tuned on one block of
the smallest model, transfers unchanged across blocks and
models.
\oursfull{} matches MaskLLM's 2:4 downstream accuracy with about
$26\times$ less GPU memory and $49\times$ fewer GPU-hours, has the best
4:8 accuracy on every model, and on three reasoning models at 4:8
retains 78\%, 85\%, and 92\% of dense thinking-mode accuracy at 0.6B,
4B, and 20B, above the strongest one-shot method on each.

Three limits matter most. The block solves are sequential and
greedy, so no downstream signal can improve an earlier block's mask.
Masks and weights are calibrated on one data distribution, and on
reasoning models sparsity removes parametric factual recall first:
TriviaQA retains 45\% to 65\% at 4:8, lost as confident wrong answers
rather than refusals (Section~\ref{sec:results-reasoning}). Compression
takes a day at the 7B scale and about two days at 20B rather than
one-shot minutes, and no commercial GPU accelerates general 4:8 today
(Appendix~\ref{app:deployment}). Appendix~\ref{app:limitations}
discusses these and the remaining limits in full.

\clearpage
\subsection*{AI use statement}

In this work, we used generative AI tools to assist with drafting and
editing text, with literature search, and with implementing and
editing the codebase. All AI-assisted text was reviewed and edited by
the authors, all AI-assisted code was reviewed and verified by the
authors, and all citations and reported numbers were verified against
the original sources by the authors.
Separately, a generative model (Claude Fable 5) is a
data-generation component of the calibration pipeline, producing the
general-prompt seed questions for the self-generated calibration sets described in
Section~\ref{sec:setup}. Beyond that disclosed role, we
have not used
generative AI tools for research ideation, experimental design, or
analysis of results. We take responsibility for the final
content of this work, including text, claims, and artifacts produced
with the aid of generative AI.

\subsection*{Ethics statement}

This work develops methods for compressing existing, publicly released
language models; it involves no new data collection, no human subjects,
and no personally identifiable information, and all models and datasets
are used in accordance with their published licenses, as described below. Two sources of the
reasoning models' calibration questions (Appendix~\ref{app:setup-calib}),
NaturalReasoning \citep[CC BY-NC 4.0;][]{yuan2025naturalreasoning} and
SciQ \citep[CC BY-NC 3.0;][]{welbl2017sciq}, are licensed
for non-commercial use only. They were used solely for the research
experiments reported in this paper. The calibration data built from them
and the resulting compressed checkpoints are not distributed and are not
used in any commercial product. The societal effects of the
method largely track those of the models it compresses: compression
reduces the memory, energy, and monetary cost of serving, which
broadens access to capable models and reduces the environmental
footprint of inference, while the same economics apply to beneficial
and harmful uses alike. Compressed models are not behaviorally
identical to their dense sources: sparsification can shift capabilities
and error patterns unevenly across domains, so compressed checkpoints
should be re-evaluated against a deployment's quality and safety bar
rather than inheriting the dense model's assessments.
On the reasoning models, for example, sparsity removes factual
recall first, and the lost facts return as confident wrong answers
rather than refusals (Section~\ref{sec:results-reasoning}), which
raises the risk of fluent hallucination. Our evaluation
protocol is specified precisely (Appendix~\ref{app:setup-metrics}) to make such
re-evaluation reproducible.

\subsection*{Reproducibility statement}

All models are publicly available checkpoints, identified by name
in Section~\ref{sec:setup}; MaskLLM reference masks come from
their authors' public releases (the MaskLLM team for LLaMA-2-7B and
LLaMA-3.1-8B; PATCH for Qwen2.5-0.5B).
Calibration and evaluation data are
public, except the self-generated calibration sets
of the reasoning models, which are each model's own answers to seed
questions drawn from public datasets, plus general prompts generated
with Claude Fable 5; their sources and generation protocol are
specified in Appendix~\ref{app:setup-calib}, with the
exact source, sampling seed, sequence count, and sequence length given; the evaluation stack pins a specific
\texttt{lm-evaluation-harness} version, task set, and decoding
protocol, the reasoning suite fixes per-task
generation budgets and a forced-termination protocol
(Appendix~\ref{app:reasoning-details}), and per-item outputs
are logged for every configuration.
Appendix~\ref{app:hyperparams} contains the full search spaces and
winning configurations of \ours, which are produced by the first-block
search of Section~\ref{sec:method-cost} and frozen thereafter,
except for GPT-OSS-20B's experts-only weight stage, whose recipe is in
Appendix~\ref{app:gptoss-weight-stage};
Algorithm~\ref{alg:blade} specifies the per-block procedure.
Baseline methods
are run from their authors' official
implementations\footnote{Wanda:
\url{https://github.com/locuslab/wanda}; SparseGPT:
\url{https://github.com/IST-DASLab/sparsegpt}; ADMM:
\url{https://github.com/fmfi-compbio/admm-pruning}; MaskPro:
\url{https://github.com/woodenchild95/Maskpro}; HyperPrune:
\url{https://github.com/futuresun912/HyperPrune}.} with recommended
configurations.
Hardware and
software stack: single NVIDIA RTX PRO 6000 GPUs in \texttt{bfloat16}
\citep{kalamkar2019study} for the non-reasoning
models,
with \texttt{lm-evaluation-harness v0.4.10},
\texttt{torch v2.13.0+cu130}, and \texttt{transformers v5.15.1}
(Appendix~\ref{app:pertask}); for the reasoning
models, Qwen3-4B and GPT-OSS-20B store their calibration activations in
\texttt{fp8}, GPT-OSS-20B's weight stage keeps \texttt{fp32} master weights, cost is
measured on one NVIDIA B200, and generation is served with \texttt{vLLM v0.29.0}
for Qwen3 and \texttt{v0.31.0} for GPT-OSS-20B and for the rerun \oursweight{}
column of Qwen3-0.6B (Appendix~\ref{app:reasoning-details});
compression hardware and cost are
detailed in Section~\ref{sec:timing}.

\subsubsection*{Acknowledgments}
We are grateful to Farzad Abdolhosseini, Yanzi Jin, Hongji Gao,
Mahdyar Ravanbakhsh, and Sina Bagheri Nezhad for many productive
discussions throughout the development of this work. We also thank the
extended ElastixAI team for enabling and supporting this research
direction.

\clearpage
\bibliography{references}
\bibliographystyle{iclr2027_conference}

\clearpage
\appendix

{\LARGE\bfseries Appendix\par}
\vspace{0.8em}
{\large\bfseries Table of Contents\par}
\vspace{0.3em}
\hrule height 0.8pt
\vspace{0.5em}
\startcontents[appendix]
\printcontents[appendix]{}{1}{\setcounter{tocdepth}{2}}
\vspace{0.5em}
\hrule height 0.8pt
\vspace{1em}

\section{Related Work}
\label{app:related}

Model compression research divides across three pillars: sparsity,
quantization, and low-rank approximation%
, a triad referred to as the \emph{Compression Trinity}
\citep{mozaffari2025trinity,mozaffari2026compression}. The pillars are not siloed: techniques
proven in one repeatedly transfer to another, and three such transfers
underpin this paper: block-level reconstruction granularity
and asymmetric calibration between the compressed and dense streams
(both Section~\ref{app:rw-recon}), and sign-based optimization of
hardening categorical relaxations (Section~\ref{app:rw-opt}).
We first
survey the sparsity pillar in depth
(Sections~\ref{app:rw-oneshot} to~\ref{app:rw-moe}), then the
complementary pillars (Section~\ref{app:rw-pillars}), and close with the
optimization machinery underlying learnable masks
(Section~\ref{app:rw-opt}).

\subsection{Pruning for Large Language Models}
\label{app:rw-oneshot}

Pruning removes redundant parameters while preserving model quality, and
the classical literature already spans the two extremes that frame
modern work. At the local extreme, Optimal Brain Surgeon (OBS) uses
second-order information to select weights and compute compensating
updates for the survivors \citep{hassibi1992obs}, an idea made tractable
layer by layer at scale by Optimal Brain Compression
\citep{frantar2022obc}. At the global extreme, Optimal Brain Damage
scores saliency against the end-to-end loss through a diagonal Hessian
approximation \citep{lecun1989obd}, and WoodFisher extends this
direction with block-structured Fisher approximations
\citep{singh2020woodfisher}. LLM-scale one-shot methods descend mainly
from the local line: SparseGPT casts layer-wise pruning as sparse
regression with efficient column-block OBS-style updates and native
$N{:}M$ support \citep{frantar2023sparsegpt}; Wanda drops weight updates
entirely in favor of a magnitude-times-activation criterion
\citep{sun2024wanda}; Thanos improves the closed-form updates with
multi-column block approximations, where block denotes weight sub-blocks
within a layer rather than the transformer blocks of this paper
\citep{ilin2025thanos}; \citet{boza2024fast} computes the post-mask
layer-wise update with a single matrix inversion and a handful of ADMM
iterations, extended with gradual mask re-selection, and is the method
our experiments label ADMM; ALPS likewise brings ADMM-based
optimization guarantees to one-shot pruning \citep{meng2024alps}; and
gradient-informed or evolved saliency metrics
refine the scoring function \citep{das2023gblm,dong2024prunerzero}.
ELSA takes ADMM to the opposite design point from block-local
reconstruction: it optimizes the global cross-entropy objective
directly, without a surrogate, over 32{,}768 calibration sequences,
and reports 2:4 and 4:8 on LLaMA-2-7B \citep{lee2026elsa}.
OPTIMA casts the weight reconstruction that follows mask selection as
independent column-wise quadratic programs sharing a common layer Hessian,
yielding per-column optimal updates \citep{mozaffari2025optima}.
A complementary axis allocates how much to prune where, through
outlier-aware layer-wise ratios \citep{yin2024owl} and differentiable
per-block sparsity budgets \citep{xu2024besa}, without selecting the
$N{:}M$ masks themselves.
A further refinement re-selects the mask after the fact: DSnoT
iteratively prunes and grows weights with no training at all, choosing
each swap by its anticipated reduction in reconstruction error
\citep{zhang2024dsnot}, and LLM-Barber rebuilds the mask in one shot
across whole attention and MLP blocks using a weight-times-gradient
score \citep{su2025llmbarber}. Both remain score-driven re-selection
over frozen weights: neither learns a mask distribution nor
re-optimizes the survivors, the two ingredients \ours combines.
Wanda++ moves one step toward the present work
by injecting decoder-block-level regional gradients and light regional
optimization into one-shot scoring, though its masks remain
score-derived rather than learned \citep{yang2025wandapp}. Apart from OPTIMA, which spends about 40 hours on one H100 to solve the
layer-wise reconstruction of LLaMA-3.1-8B exactly, these methods prune a
7B model in minutes,
but at hardware-friendly semi-structured
patterns they leave a large quality gap, and their pruning
decisions remain local and largely heuristic.

\subsection{Learned N:M Masks}
\label{app:rw-learned}

A separate line learns the masks themselves. During pretraining, SR-STE
trains $N{:}M$-sparse networks from scratch with straight-through
estimation \citep{zhou2021srste}, \citet{zhang2022learning} learn the
best per-group combination directly, STEP stabilizes from-scratch mask
learning with preconditioning \citep{lu2023step}, and DominoSearch
searches mixed layer-wise $N{:}M$ schemes \citep{sun2021dominosearch}.
SLoPe pretrains $N{:}M$-sparse LLMs with a double-pruned backward pass
and adds lazy low-rank adapters in the final iterations of pretraining
\citep{mozaffari2025slope}.
For post-training compression of pretrained LLMs, MaskLLM
\citep{fang2024maskllm} sets the quality reference: it places a
categorical distribution over the full candidate set of each $M$-group
and trains it end to end through Gumbel-softmax sampling against the
language-modeling loss, producing transferable masks, at the enumeration
cost documented in the introduction (as measured in the MaskPro and
HyperPrune papers; \citealp{sun2025maskpro,sun2026hyperprune}).
Successors attack that cost from several directions. ProxSparse performs
regularized proximal mask selection over frozen weights at calibration
scale \citep{liu2025proxsparse}. MaskPro collapses the candidate
enumeration into a linear-space categorical parameterization trained
with forward-only policy gradients from a prior-mask initialization,
extending to 4:8 and 8:16 patterns \citep{sun2025maskpro}. HyperPrune
amortizes mask generation through a small shared, context-aware
hypernetwork applied layer-sequentially with continual-pruning and
feature-outlier regularizers, stabilized by a supervised stage that
imitates SparseGPT masks; its headline results keep weights frozen, with
closed-form SparseGPT-style compensation available as an optional
configuration \citep{sun2026hyperprune}.
Retraining-based approaches such as AST recover quality through
semi-structural adaptive sparse training at correspondingly higher cost
\citep{huang2025ast}. PATCH learns tile-level hybrid sparsity, selecting
per tile between dense and 2:4 execution to realize continuous sparsity
ratios between 0\% and 50\% \citep{hourri2025patch}.
LEAP extends learnable masking beyond fixed patterns, making end-to-end
unstructured mask learning tractable through a per-weight Bernoulli
relaxation via Gumbel-sigmoid \citep{mozaffari2026leap}.
PermLLM optimizes an axis the methods above leave fixed: which
channels share an $M$-group. It learns channel permutations through
differentiable Sinkhorn-relaxed permutation matrices so that $N{:}M$
groups retain more important weights \citep{zou2025permllm};
permutation is orthogonal to selecting the mask within a group and
composes with \ours.
Across this line, no existing method co-optimizes directly parameterized
per-group mask distributions with gradient-based weight updates at block
granularity under sequential error compensation; that combination is
\ours's contribution.

\subsection{Block-Level Reconstruction and Error Compensation}
\label{app:rw-recon}

Between purely local and fully end-to-end optimization lies a middle
ground that this paper deliberately occupies, and its two ingredients have
separate lineages. Error compensation descends from Optimal Brain
Surgeon \citep{hassibi1992obs}: GPTQ propagates quantization error
across columns within a layer \citep{frantar2023gptq}, and SparseGPT
does the same for pruning \citep{frantar2023sparsegpt}; conditioning
each unit on the actual compressed outputs of its predecessors is what
keeps local objectives aligned with the end-to-end one. GPTAQ makes the
asymmetry explicit in the quantization pillar, naming and analyzing the
scheme that calibrates compressed-stream computation against
dense-stream targets \citep{li2025gptaq}; \ours carries this asymmetric
calibration from within-layer weight columns to whole blocks.
Reconstruction
granularity was settled first in the quantization pillar: BRECQ showed
that block-level reconstruction dominates layer-wise reconstruction for
post-training quantization \citep{li2021brecq}, an insight \ours
transports to learnable sparsity.
LLM-scale post-training quantizers have since standardized on
that granularity: OmniQuant learns clipping and
equivalent-transformation parameters under block-wise error
minimization \citep{shao2024omniquant}, CBQ widens the reconstruction
window across several blocks to curb error accumulation
\citep{ding2023cbq}, and EfficientQAT trains all parameters of one
block at a time before a light end-to-end pass
\citep{chen2025efficientqat}. AutoRound is doubly relevant: it drives
block-wise rounding and clipping with signed gradient descent
\citep{cheng2024autoround}, prefiguring in quantization the
magnitude-discarding update family that
Section~\ref{app:rw-opt} argues for and \ours adopts for masks.
Gradient-based block-wise weight
re-optimization also has sparsity-side precedent:
EBFT fine-tunes a pruned model block by block against
reconstruction error on a small calibration set \citep{guo2024ebft},
a prior instance of \ours's mask-free \oursweight configuration.
BEAM
\citep{mozaffari2025beam}{}
re-optimizes the surviving weights block by block with Adam, under a
fixed mask, against the block-output mean squared error; \ours's second
stage follows it with a different optimizer and dense-stream targets.
\citet{shin2024rethinking} study the same block-wise
reconstruction under a fixed mask taken from SparseGPT, Wanda, or
magnitude pruning, at unstructured 50\% sparsity on LLaMA-7B and
OPT-125M. Without their global propagation, the same pruned-model
inputs feed the dense and the pruned block; with it, the pruned block
takes the pruned model's inputs and is trained toward the dense model's
own outputs (as in their released code), the same pairing of
compressed-stream inputs with dense-stream targets that \ours{} uses.
\ours{} differs in learning the $N{:}M$ mask inside this objective rather
than fixing it in advance; they curb the
overfitting of reconstruction with calibration text generated by the
dense model, which the self-generated reasoning
calibration of Section~\ref{sec:setup} also does. PERP is the
retrain-after-pruning line closest to \oursweight: under a fixed mask
it retrains only biases, normalization parameters, or LoRA-style
adapters with the language-modeling loss or a layer-wise reconstruction loss,
and reports 2:4 and 4:8 \citep{zimmer2023perp}. SparseLLM keeps a
global objective but splits it into per-layer subproblems through
auxiliary variables anchored to the dense model's activations,
re-solving the mask with SparseGPT inside the loop; it reports
unstructured, 3:4, and 2:4 sparsity but not 4:8
\citep{bai2024sparsellm}.
\ours combines these
ingredients with a differentiable mask search, pairing
block-local cost with error-propagated,
end-to-end-aligned objectives.

\subsection{\texorpdfstring{Compressing Mixture-of-Experts Models}{Compressing Mixture-of-Experts Models}}
\label{app:rw-moe}

Compression specific to mixture-of-experts (MoE) models has focused on
the expert level: REAP prunes
experts in one shot using router-weighted expert activations
\citep{lasby2026reap}, and related methods prune, skip, or merge experts
guided by router statistics \citep{lu2024expertpruning,li2024mcsmoe}.
Intra-expert weight sparsity is an orthogonal and largely unexplored
axis; in particular, the learnable $N{:}M$ line above
\citep{fang2024maskllm,sun2025maskpro,sun2026hyperprune} reports results
exclusively on dense models. Fine-grained routing also stresses
calibration: with many small experts, per-expert token coverage under a
fixed calibration budget thins rapidly, which any reconstruction-based
method must account for.

\subsection{Complementary Compression Pillars}
\label{app:rw-pillars}

Sparsity is one of three compression pillars alongside quantization and
low-rank approximation, and the pillars have matured unevenly.
Quantization is the most mature: GPTQ \citep{frantar2023gptq} and AWQ
\citep{lin2024awq} made near-lossless 4-bit weight compression routine,
and rotation-based outlier suppression extends it to harder regimes
\citep{ashkboos2024quarot,liu2024spinquant}. Low-rank approximation
compresses weight matrices directly, as in SVD-LLM \citep{wang2024svdllm}
and LQ-LoRA \citep{guo2024lqlora}.
The pillars also compose: SLiM performs one-shot joint
sparse-plus-quantized compression with a mathematically computed
low-rank correction and shows cross-pillar gains in a single pass
\citep{mozaffari2025slim}. SLICE treats sub-model selection for
Matryoshka-style models as a constrained optimization problem, carrying
the learnable mask-based selection machinery of the sparsity line to
per-layer configuration choices \citep{mozaffari2025slice}.
Knowledge distillation offers a further orthogonal route through
teacher-student transfer \citep{hinton2015distill}. \ours targets the
sparsity pillar, and its block-local formulation leaves the other
pillars' standard toolchains untouched, so it composes with them.

\subsection{Optimization Machinery for Discrete Mask Search}
\label{app:rw-opt}

Learning discrete masks relies on continuous relaxations,
straight-through estimation \citep{bengio2013ste} and the Gumbel-softmax
and Concrete distributions \citep{jang2017gumbel,maddison2017concrete},
whose gradients can become vanishingly small as the relaxed
distributions harden. Sign-based methods discard gradient magnitude:
signSGD established the family \citep{bernstein2018signsgd}, and Lion
was discovered by program search as a practical magnitude-invariant
optimizer \citep{chen2023lion}. This remedy has independent
support in the quantization pillar: GSQ observes the same rescue, with Lion keeping traction after its
Gumbel-softmax relaxation saturates \citep{dadgarnia2026gsq}, evidence
that sign-based updates
address a pathology of hardening categorical relaxations rather than an
artifact of any single compression task.
For the continuous weight stage, structure-aware optimizers apply:
MKOR accelerates second-order training through Kronecker-factored
approximations maintained with rank-1 updates \citep{mozaffari2023mkor},
and
Muon orthogonalizes momentum for hidden-layer weight matrices
\citep{jordan2024muon}. \ours connects this machinery to
semi-structured pruning: block-local mask learning under
magnitude-normalized optimizers converges only at learning rates that
fail to transfer across models and blocks, while sign-based updates
transfer unchanged (Appendix~\ref{app:opt-study}). This corroborates
in the sparsity pillar what GSQ observed in quantization.

\section{Experimental-Setup Details}
\label{app:setup}

This appendix carries the setup summarized in
Section~\ref{sec:setup}: the models and baselines
(Appendix~\ref{app:setup-models}), the calibration data
(Appendix~\ref{app:setup-calib}), the metrics and tasks
(Appendix~\ref{app:setup-metrics}), and the \ours configurations
(Appendix~\ref{app:setup-config}).

\subsection{\texorpdfstring{Models and Baselines}{Models and Baselines}}
\label{app:setup-models}

\paragraph{Models.}

We evaluate six models in two groups, named throughout by capability
rather than size. The non-reasoning models are LLaMA-2-7B
\citep{touvron2023llama2}, LLaMA-3.1-8B
\citep{grattafiori2024llama3}, and Qwen2.5-0.5B
\citep{qwen2024qwen25}, chosen for direct comparison with prior
work: MaskLLM reference masks exist for all three (released by the
MaskLLM authors for LLaMA-2-7B and LLaMA-3.1-8B
\citep{fang2024maskllm}, and by PATCH for Qwen2.5-0.5B
\citep{hourri2025patch}). The reasoning models are Qwen3-0.6B and
Qwen3-4B \citep{yang2025qwen3} (dense) and GPT-OSS-20B
\citep{openai2025gptoss} (mixture-of-experts), a thirtyfold
scale sweep over modern thinking-mode architectures.

\paragraph{One-shot baselines.}
One-shot baselines are Wanda
\citep{sun2024wanda}, SparseGPT \citep{frantar2023sparsegpt}, and ADMM
\citep{boza2024fast}.
Each one-shot baseline in Tables~\ref{tab:main}
and~\ref{tab:pertask-qwen} to~\ref{tab:pertask-llama31} calibrates on the
same 4{,}096 sequences of 2{,}048 tokens (8.4M tokens) as \ours, 32 times the
128 sequences of the methods' standard recipes. The extra data changes
the one-shot rows little. Across the three models and both patterns,
replacing the standard recipes by the matched calibration moves the
held-out KL divergence of a one-shot row of Table~\ref{tab:main} by at
most 9\%. The calibration-size study, which covers Qwen2.5-0.5B at 2:4
alone, moves it by at most 8\% on either held-out corpus from 128 to
4{,}096 sequences, while \oursfull's halves
(Appendix~\ref{app:calib-study}).

\paragraph{Learned-mask baselines.}
Learned-mask baselines are MaskPro
\citep{sun2025maskpro} and HyperPrune \citep{sun2026hyperprune},
reproduced from their authors' official implementations on our
calibration corpus and module scope at their own prescribed training
budgets; neither release supports 4:8, so we extended both to it, and
Appendices~\ref{app:maskpro-repro} and~\ref{app:hyperprune-repro}
document the reproductions. On the Qwen3 models the two methods enter
only the cost comparison of Appendix~\ref{app:cost-study}.
MaskLLM appears through its authors' released reference masks
on the three non-reasoning models
 \citep{fang2024maskllm}, its training cost ruling out
reproduction.

\subsection{\texorpdfstring{Calibration Data}{Calibration Data}}
\label{app:setup-calib}
The one-shot methods calibrate on the same data as \ours{} on
every model; HyperPrune and MaskPro draw from the same corpus
at their own prescribed budgets
(Appendices~\ref{app:hyperprune-repro} and~\ref{app:maskpro-repro}), and
MaskLLM enters through released
masks trained on their own original data, so it shares the evaluation
but not the calibration.

\paragraph{Non-reasoning models.}
Calibration for the non-reasoning models uses SlimPajama
\citep{soboleva2023slimpajama}, as in PATCH
\citep{hourri2025patch}.
SlimPajama sequences are drawn from the 6B-token subset
in streaming mode under a seeded shuffle, and each calibration
sequence is a random 2{,}048-token crop of a randomly selected
document, never a prefix of the corpus.

\paragraph{Reasoning models.}

For the reasoning models we instead generate calibration data
on-policy, following the self-generated-calibration recommendation of
\citet{lucas2026rac}{} and the related observations of
\citet{liu2025quantization} for quantization and
\citet{xiang2025ssgr} for pruning, which together find that a
compressed reasoning model keeps more of its quality when it is
calibrated on its own reasoning; \citet{lucas2026rac} report that compressed models calibrated on
open-source non-thinking data degrade in quality and produce reasoning
that fails to terminate. Each dense model answers questions drawn
from a shared seed pool in
a single pass with thinking enabled. Answers are sampled once per
question with each family's reference settings (temperature 0.6 and
top-$p$ 0.95 for Qwen3, temperature 1.0 and top-$p$ 1.0 at medium
reasoning effort for GPT-OSS-20B), up to 24{,}576 generated tokens.
Every model thus calibrates on its own generations
over seeds from the same pool, drawn separately per model: the
corpora hold 6{,}047 to 8{,}540 episodes each, and any two models share
3{,}020 to 3{,}894 seeds.

The drawn token budget is
split roughly 40\% STEM reasoning (math, code, and science questions),
35\% general non-reasoning and instruction-following prompts, 15\%
multiple-choice questions, and 10\% multilingual math, each
multilingual question followed by an instruction to think and answer in
its language (shares of
the drawn tokens; once each row is cropped to 16{,}384 tokens, STEM is
32\% to 34\% of the calibration tokens and general prompts about 41\%);
GPT-OSS-20B's draw is 40/36/15/9, and its multiple-choice share includes
519 questions that carry an explicit answer-format instruction.

The questions behind the self-generated corpora come from public
training sets: math from NuminaMath-1.5~\citep{li2024numinamath},
DeepScaleR~\citep{luo2025deepscaler},
OpenMathReasoning~\citep{moshkov2025openmathreasoning}, and
OpenThoughts3~\citep{guha2025openthoughts}; code from
TACO~\citep{li2023taco},
CodeContests~\citep{li2022alphacode},
OpenCodeReasoning~\citep{ahmad2025opencodereasoning},
Codeforces~\citep{penedo2025codeforces}, and OpenThoughts3; science from
WebInstruct-verified~\citep{ma2025generalreasoner},
NaturalReasoning~\citep{yuan2025naturalreasoning}, and OpenThoughts3; multiple
choice from ARC~\citep{clark2018arc}, SciQ~\citep{welbl2017sciq},
QASC~\citep{khot2020qasc}, the MMLU auxiliary
training set~\citep{hendrycks2021mmlu}, AQuA-RAT~\citep{ling2017aquarat},
MedMCQA~\citep{pal2022medmcqa},
CommonsenseQA~\citep{talmor2019commonsenseqa}, and WebInstruct-verified;
instruction following from RLVR-IFeval and Tulu-3
personas~\citep{lambert2024tulu3}; multilingual from
GSM8K-train~\citep{cobbe2021gsm8k} and DeepScaleR questions
translated into 24 languages by Qwen3-32B~\citep{yang2025qwen3}; and
general prompts from the ten non-reasoning topics of the seed set
generated by Claude Fable 5~\citep{anthropic2026fable}.

Episodes
whose thinking ends in a repetition loop are dropped; an
episode counts as looping when the last 4{,}000 characters of its
thinking compress below a zlib ratio of 0.2. The Qwen3-0.6B
corpus also leaves out episodes that hit the generation cap, while the
Qwen3-4B and GPT-OSS-20B corpora keep their 78 and 120 capped,
non-looping episodes, each used at most once; the episodes are shuffled
and packed greedily into 1{,}024 windows of 16{,}384 tokens, 16.8M
tokens per model; these are the calibration sets of the Qwen3
models, and GPT-OSS-20B's larger packing follows below. Each of
the 1{,}024 packed rows is used once, without replacement, and cropped
to its first 16{,}384 tokens, taken over the saved token stream
verbatim, with no re-tokenization.

Every GPT-OSS-20B checkpoint, both \ours{} variants and the one-shot
baselines, calibrates on 4{,}096 windows drawn at random (seeded,
without replacement) from a
separate packing of all of GPT-OSS-20B's generated episodes, 4{,}352
windows and 96.6M tokens, which adds 10{,}235 episodes over the
remaining pool seeds and follows their domain mix rather than the
quotas above (43\% of its episodes are STEM). On a probe
block, the experts-only weight stage keeps lowering held-out block
error up to 4{,}096 windows (Appendix~\ref{app:gptoss-weight-stage}).

\paragraph{Decontamination.}

Before selection, every candidate question drawn from the public
datasets was lowercased, its runs of non-alphanumeric
characters replaced by spaces (for multiple choice, with its options
appended), and dropped if it shared any 13-word sequence with, or
equaled, the question text of any of 18 evaluation sets that include
every downstream task reported in this paper; 833 of 54{,}992 candidates were
removed. The Claude-generated general prompts, the translated
multilingual text, and the answer-format variants were covered only by
the audit below.
An audit of all 27{,}809 seeds that adds whole-question containment,
8-gram overlap with the math sets, and answer-option matching finds no
evaluation question in any seed. The one borderline case is an ARC-Easy
training question that nearly duplicates one ARC-Easy test question
(same four options); it does not touch the reasoning tasks.
\par

\subsection{\texorpdfstring{Metrics and Tasks}{Metrics and Tasks}}
\label{app:setup-metrics}

\paragraph{Perplexity and KL divergence.}
On every model we report WikiText-2
\citep{merity2017pointer} and C4
\citep{raffel2020t5} perplexity and, as a
distributional measure against the dense model, KL divergence on
WikiText-2, C4, and the calibration set itself; the calibration set is
deliberately not held out, so drift on it exposes calibration
overfitting (Section~\ref{sec:abl-calib}).
Perplexity, however, is the weakest of these signals: models with
the same pre-training loss can differ markedly downstream
\citep{liu2023same}, so we treat KL divergence and downstream accuracy
as the primary measures of compression quality and perplexity as a
secondary one.

\paragraph{Downstream accuracy.}
On the non-reasoning models we
report the eight-task downstream
suite of PATCH \citep{hourri2025patch} exactly:
MMLU \citep{hendrycks2021mmlu} (the 57-subtask aggregate), PIQA
\citep{bisk2020piqa}, ARC-Easy and ARC-Challenge
\citep{clark2018arc}, WinoGrande
\citep{sakaguchi2020winogrande}, OpenBookQA
\citep{mihaylov2018obqa}, RACE \citep{lai2017race}, and
HellaSwag \citep{zellers2019hellaswag}.

On the reasoning models we additionally report a nine-task generative
suite: MATH500 \citep{hendrycks2021math,lightman2024verify}, AIME
2025 \citep{maa2025aime}, GPQA-Main \citep{rein2023gpqa},
MMLU-Pro \citep{wang2024mmlupro}, MGSM \citep{shi2023mgsm}, BBH
\citep{suzgun2023bbh}, IFEval \citep{zhou2023ifeval},
TriviaQA \citep{joshi2017triviaqa}, and Global-MMLU-Lite
\citep{singh2025globalmmlu}.
Every task runs in thinking
and no-thinking mode (AIME in thinking mode only).
GPT-OSS-20B, whose reasoning effort is graded rather
than binary, runs at medium effort, with no-thinking imposed through a
prompt prefill. We record thinking-token counts and forced and
self-terminated percentages for every generative run
(Section~\ref{sec:results-reasoning};
protocol in Appendix~\ref{app:reasoning-details}).

Result tables aggregate these measures: accuracy as the mean over
the task suite, and perplexity and KL divergence as the mean over the
two held-out corpora (the calibration set is excluded from the
average, since it favors the methods calibrated on it); the evaluation
software and protocol, per-task and per-corpus results, and the
agreement of our harness with PATCH's published numbers all appear in
Appendix~\ref{app:pertask}.

\subsection{\texorpdfstring{\ours Configurations}{BLADE Configurations}}
\label{app:setup-config}
A block is one transformer layer throughout (granularity ablated in
Appendix~\ref{app:gran-study}). Both stages use the
Appendix~\ref{app:hyperparams} configurations: mask discovery at
$16\times4{,}800$ (batch size $\times$ steps) under Lion, weight re-optimization at
$64\times1{,}280$ under Muon at learning rate $5\times10^{-3}$ with AdamW on vector parameters, per-pattern
winners frozen across all blocks and models. The calibration budget is
4{,}096 sequences of 2{,}048 tokens.
The full candidate set is searched at 2:4, and at 4:8 everywhere
except GPT-OSS-20B, which uses the restricted search of
Section~\ref{sec:method-pathology} with $K'=32$.

The reasoning-model
runs cover both patterns and differ from the recipe above in scope and
data, not in method: only the MLP projections are pruned (on GPT-OSS,
the expert projections; attention, router, embeddings, and head stay
dense, for every method alike), calibration uses windows of
16{,}384 tokens from the
self-generated corpora of Appendix~\ref{app:setup-calib} (1{,}024 windows on the
Qwen3 models, 4{,}096 on GPT-OSS-20B), the mask stage reuses the transferred
per-pattern learning rates unchanged, and the weight stage runs Muon at
$64\times1{,}280$ (batch size $\times$ steps).

GPT-OSS-20B is the exception for
\oursfull{}: there the weight stage trains only the expert
projections, because updating attention or the router changes expert
routing (Appendix~\ref{sec:method-moe}) and raises held-out block error
(Appendix~\ref{app:gptoss-weight-stage}). It runs AdamW at learning
rate $10^{-4}$ on \texttt{fp32} master weights, a full-precision copy of the weights
that receives the updates, on the 4{,}096-window corpus of
Appendix~\ref{app:setup-calib}. At 4:8, the mask stage of both \ours{}
variants restricts its search to the top $K'=32$ candidates per group, as
above. The two 4:8 runs differ in one detail of that search, the
\emph{restricted-mask reset}, which starts each group's logits exactly
at the prior's choice among the $K'$ candidates. The 4:8 \oursmask{}
run includes it; the 4:8 \oursfull{} run does not and can start a
group at another candidate, so the difference between the two 4:8 rows
also carries this detail.
The methods also differ in how calibration tokens reach the
experts: the one-shot methods route every calibration token through all
32 experts of a block when they collect their statistics, while \ours{}
routes each token through the experts the router selects for it, as at
inference.

At 4B and 20B the calibration activations
are stored in per-token-scaled \texttt{fp8} and decoded to \texttt{bfloat16} for compute,
and GPT-OSS trains each block against the uncompressed block applied
to the same compressed input, the standard layer-wise target, rather
than against the dense model's own outputs, which drops the sequential
error compensation of Section~\ref{sec:method-block}; the one-shot
methods on GPT-OSS-20B use the same target.
\par

\subsection{\texorpdfstring{Adaptation to Mixture-of-Experts Blocks}{Adaptation to Mixture-of-Experts Blocks}}
\label{sec:method-moe}

\ours treats a mixture-of-experts block like any other; the only
architectural difference is that the block's MLP is a routed bank of
experts rather than a single dense path. Every expert is pruned: the
expert up, gate, and down projections carry per-group $N{:}M$ masks
exactly as dense MLP projections do. \textbf{The router is never masked; it
remains dense throughout} and, like every other unmasked parameter of
the block, is re-optimized in stage two by default. Routing makes
that default fragile: a small update to attention or the router
changes which experts some tokens reach. In the GPT-OSS-20B runs, \textbf{the
weight stage therefore updates the expert projections alone} and leaves
routing exactly as the mask stage left it
(Appendix~\ref{app:gptoss-weight-stage}).
The two activation streams of
\eqref{eq:streams} do the remaining work: targets are produced by the
dense model under its own routing, while the compressed forward pass
routes with its own router, so routing drift induced by compression is
absorbed into the block objective rather than hidden from it (the
GPT-OSS-20B runs of Section~\ref{sec:results-reasoning} instead train
against the uncompressed block on the same compressed input,
Appendix~\ref{app:setup-config}). No router-aware calibration sampling is
used; the block objective already weights each expert by its routed
token mass, so calibration emphasis matches deployment-time usage.

\section{Method Details}
\label{app:method-details}

This appendix follows one block through the pipeline of
Section~\ref{sec:method}: why the block is the unit of optimization,
where its mask search starts, how large the search space can grow,
what keeps each stage from leaving the block worse, and how the
computation is arranged on the device.

The block-local objective of Section~\ref{sec:method-block} sits
between the pruning literature's two classical extremes, end-to-end
optimization in the lineage of Optimal Brain Damage
\citep{lecun1989obd} and layer-wise optimization in the lineage of
Optimal Brain Surgeon \citep{hassibi1992obs}, and improves on each in
one direction: block outputs are the sole channel through which
compression error reaches the loss, so keeping them small, with the
sequential compensation of Section~\ref{sec:method-block}, keeps the
end-to-end error controlled, and unlike a layer-wise solver the block
objective accounts for the interactions among the block's linear
layers when choosing masks and updates.

Within a block, the mask search starts from SparseGPT's
initialization: SparseGPT's per-pattern scoring run on Hessian
statistics accumulated over both activation streams of
Section~\ref{sec:method-block}. Because those statistics include the
compressed stream, the resulting mask differs slightly from the
SparseGPT baseline's, but we refer to it as SparseGPT's initialization
throughout. It only sets the starting point: there is no
supervised imitation stage and no persistent prior term in the loss,
in contrast to HyperPrune's 12{,}000-step supervised stage imitating
SparseGPT masks plus prior logit biases \citep{sun2026hyperprune}.

From that starting point, the learned distribution ranges over
every N:M pattern of each group, and the cost of that range sets how
far enumeration reaches. Per weight, the logit store costs
$\binom{M}{N}/M$ values: $1.5$ at 2:4 and $8.75$ at 4:8, but roughly
$800$ at 8:16, so even a single block's logits would occupy hundreds
of gigabytes for a 7B model. Block locality removes the depth factor
from MaskLLM's memory wall; it does not repeal the combinatorial one.
\ours's enumeration is therefore practical exactly through the
patterns deployment currently rewards, 2:4 and 4:8, and beyond that
boundary linear-space parameterizations in the style of MaskPro
\citep{sun2025maskpro} compose naturally with the two-stage
block-local design; we leave that composition to future work.

Even within that horizon, a large model's 4:8 logits can strain
device memory, so \ours supports a restricted search that cuts each
group's candidate set from all $\binom{M}{N}$ patterns to the $K'$
patterns ranked highest by SparseGPT's initialization. A
pattern's score is the sum of the initialization's per-weight
saliencies over the weights the pattern keeps: each group's weights
are sorted by saliency, and patterns are ranked by that sum in the
sorted coordinates, which places the initialization's own pick
first, so the restriction always contains the starting mask. At 4:8 we
use $K'=32$ of $70$, which recovers $99.5\%$ and $94.7\%$ of
full-search mask decisions on Qwen2.5-0.5B and LLaMA-3.1-8B
respectively, at matched held-out block error;
Section~\ref{sec:abl-topk} reports the full analysis, and
Appendix~\ref{app:setup-config} lists which runs use the
restriction. The restriction trades candidate coverage for memory, and
we validate that trade only at 4:8.

Because neither stage is anchored to the initialization, two
guards make sure that learning never costs quality. In stage one, a
block whose learned mask ends with a higher hard-mask block error than
SparseGPT's initialization reverts to it, so mask
learning is never worse than its one-shot starting point. In stage
two, the block is scored on a fixed, seeded subset of 512 calibration
sequences before and after training, and the stage-one weights are
restored if the error rose, so weight re-optimization never leaves a
block worse than stage one left it. Combined, the guards enforce,
block by block, that the pipeline never ends worse than its one-shot
initialization in calibration block error. Under a properly
tuned recipe they essentially never fire; they are stability insurance
against out-of-tune hyperparameters or an ill-suited optimizer
(Section~\ref{sec:abl-mask-opt}), not components the method relies on.

The remaining choices arrange this computation on one device
without changing what it computes. Batches are accumulated exactly in
micro-batches (8, and 16 on GPT-OSS-20B) without changing the batch
sizes of either stage, and each block's Gumbel noise and weight-stage
batches are seeded by the block index. In the
GPT-OSS-20B runs, where attention stays dense and only expert weights
are trained, both stages train only the block's MLP half on cached
post-attention activations, which is the same objective at a fraction
of the cost, and the layer-wise reference output is computed on the
fly by a frozen copy of the dense block rather than stored. At 4:8 on
GPT-OSS-20B the Gumbel sample is recomputed in the backward pass
instead of stored, which is exact and saves device memory. The
weight stage updates the block in \texttt{bfloat16} in every run
except the GPT-OSS-20B \oursfull{} runs, which update an \texttt{fp32} master
copy of the block and cast it back after training. On GPT-OSS-20B,
\texttt{fp32} master weights gave slightly better results than
\texttt{bfloat16} updates (Appendix~\ref{app:gptoss-weight-stage}); the
other models use \texttt{bfloat16} updates.\par

\section{Hyperparameter Settings}
\label{app:hyperparams}

\ours chooses the hyperparameters of both stages once: searches on the
first block of Qwen2.5-0.5B select them, with one mask-stage
configuration per pattern, and the winners are frozen
for every later block and reused across models
(Section~\ref{sec:method-cost}). This appendix describes what the
search covers, how it runs, and which configurations win.
Appendix~\ref{app:opt-study} then explains why a frozen mask-stage
configuration transfers across blocks and models, and Appendix~\ref{app:abl-tables} collects
the tables behind the prior-mask and restricted-search checks of
Section~\ref{sec:abl-prior}.

Four of the searched mask-stage hyperparameters set the
endpoints of the two sharpening schedules of
Section~\ref{sec:method-mask}.
The mask stage's temperature follows a geometric anneal over the
$T_{\mathrm{m}}$ mask-learning steps,
\begin{equation}
\label{eq:anneal}
\tau_t=\tau_{\max}\big(\tau_{\min}/\tau_{\max}\big)^{\,t/(T_{\mathrm{m}}-1)},
\end{equation}
and the logit scale rises along the mirrored geometric law over the
same steps,
\begin{equation}
\label{eq:kappa}
\kappa_t=\kappa_{\mathrm{start}}\big(\kappa_{\mathrm{end}}/\kappa_{\mathrm{start}}\big)^{\,t/(T_{\mathrm{m}}-1)}.
\end{equation}
The search samples $\tau_{\max}$, the ratio
$\tau_{\min}/\tau_{\max}$, $\kappa_{\mathrm{start}}$, and the ratio
$\kappa_{\mathrm{end}}/\kappa_{\mathrm{start}}$, so the temperature
always cools and the logit scale never falls; Table~\ref{tab:hp-space} lists these
spaces with the remaining hyperparameters of both stages.

\begin{table}[!hb]
\caption{Search space of every mask-stage and weight-stage hyperparameter. Float ranges marked ``log'' are
sampled log-uniformly. Batch size and steps are tied: the token budget
is fixed and steps are rescaled so that batch${}\times{}$steps is
constant, so every trial costs about the same.}
\label{tab:hp-space}
\centering
\small
\setlength{\tabcolsep}{4pt}
\resizebox{\linewidth}{!}{%
\begin{tabular}{llll}
\toprule
Stage & Hyperparameter & Space & Notes \\
\midrule
\multirow{11}{*}{Mask}
 & learning rate & float, log, $10^{-3} \to 0.3$ & \\
 & reg\_weight & \{0.0, $10^{-7}$, $10^{-6}$, $10^{-5}$, $10^{-4}$\} & magnitude regularizer \\
 & temp\_start & float, $1.0 \to 8.0$ & $\tau_{\max}$ of \eqref{eq:anneal} \\
 & temp\_end & float, log, temp\_start${}\times(0.002 \to 0.5)$ & fraction, so the schedule always cools \\
 & prior\_strength & float, $0.5 \to 8.0$ & $\rho$ \\
 & logit\_scale\_start & float, log, $0.3 \to 20.0$ & $\kappa_{\mathrm{start}}$ \\
 & logit\_scale\_ramp & float, log, $1.0 \to 10.0$ & end/start ratio; $1.0$ = constant; $\kappa_{\mathrm{end}}$ derived \\
 & batch size & \{16, 32, 64, 128, 256\} & token budget fixed; steps rescaled \\
 & optimizer & \{lion, adamw\} & \\
 & weight decay & \{0.0, $10^{-5}$, $10^{-4}$, $10^{-3}$\} & \\
 & hard & \{False, True\} & straight-through \\
\midrule
\multirow{9}{*}{Weight}
 & learning rate & float, log, $5\times10^{-4} \to 5\times10^{-2}$ & \\
 & batch size & \{16, 32, 64, 128, 256\} & token budget fixed; steps rescaled \\
 & scheduler & \{none, cosine, linear, step\} & \\
 & warmup ratio & $0.0 \to 0.3$ & \\
 & min-LR ratio & $0.0 \to 0.5$ & \\
 & step\_frac & $0.05 \to 0.5$ & step scheduler only \\
 & scheduler\_gamma & $0.1 \to 0.9$ & step scheduler only \\
 & weight decay & \{0.0, $10^{-5}$, $10^{-4}$, $10^{-3}$\} & \\
 & muon\_momentum & $0.80 \to 0.99$ & \\
\bottomrule
\end{tabular}}
\end{table}

\begin{algorithm}[t]
\caption{One block-local solve of \ours (block $i$)}
\label{alg:blade}
\begin{algorithmic}[1]
\everymath{\color{AlgVarColor}}
\Require dense inputs $\bm{X}_i$ and targets $\bm{X}_{i+1}$; compressed inputs $\widehat{\bm{X}}_i$; block parameters $\bm{W}_i$; pattern $(N,M)$
\Ensure fixed masks $\bm{S}_i^\star$; re-optimized parameters $\widehat{\bm{W}}_i^\star$; next-block inputs $\widehat{\bm{X}}_{i+1}$
\State compute the one-shot prior (SparseGPT by default) on the block and set the matching logits to $\rho$ \Comment{Section~\ref{sec:method-mask}}
\For{$t=0,\dots,T_{\mathrm{m}}-1$} \Comment{stage one: mask discovery, weights frozen}
    \State sample soft masks by equations~\ref{eq:gumbel} and~\ref{eq:softmask} at $\tau_t$ from \eqref{eq:anneal}
    \State update logits $\bm{Z}$ with a Lion step on $\mathcal{L}$ \Comment{\eqref{eq:lion}}
\EndFor
\State fix $\bm{S}_i^\star$ by per-group argmax; revert to the prior mask if the hard-mask error worsened
\For{$t=1,\dots,T_{\mathrm{w}}$} \Comment{stage two: weight re-optimization, mask fixed}
    \State update $\widehat{\bm{W}}_i$ with a Muon/AdamW step on $\mathcal{L}$
\EndFor
\State revert to the stage-one weights if the block error rose \Comment{revert guard}
\State $\widehat{\bm{X}}_{i+1}\gets f_i\big(\widehat{\bm{X}}_i;\,\bm{S}_i^\star\odot\widehat{\bm{W}}_i^\star\big)$ \Comment{error compensation, \eqref{eq:streams}}
\end{algorithmic}
\end{algorithm}

Both stages search these spaces with the tree-structured Parzen
estimator (TPE) sampler of \texttt{Optuna} \citep{akiba2019optuna}.
Mask-stage trials each run the full step budget, with no early
stopping, and are ranked on held-out hard-mask block error;
weight-stage trials run under an asynchronous successive-halving
schedule and may terminate early on a validation subsample.
Batch size and step count are tied at a fixed token budget, so
every trial costs about the same and the search compares
configurations, not budgets.

Table~\ref{tab:hp-winners} lists the studies and their winning
configurations. The three mask-stage studies, one per pattern and
candidate set, agree on the qualitative choices: each selects Lion
over AdamW, the soft forward mask over the straight-through variant,
and a zero regularizer, although the search offered both the
straight-through forward variant and a magnitude-regularizer weight as
searched hyperparameters; prior learnable-sparsity methods, including
MaskLLM and PATCH \citep{fang2024maskllm,hourri2025patch},
use such a weight-promoting regularization term%
, and LEAP's ablation shows that it relies on one \citep{mozaffari2026leap},
while \ours needs no such term.
All values are selected on the first block
and frozen for every later block, and the mask-stage winners carry
across models: ten-trial re-searches on the first block of
LLaMA-3.1-8B reproduce them at both 2:4 and 4:8. The
weight stage is the exception on GPT-OSS-20B, where it needs its own
recipe (Appendix~\ref{app:gptoss-weight-stage}).
Algorithm~\ref{alg:blade} summarizes the per-block procedure that
these configurations drive. Whether one frozen mask-stage
configuration per pattern can serve every block and model depends on the mask
optimizer, the question Appendix~\ref{app:opt-study} examines.

\begin{table}[h]
\caption{Trial counts, held-out block-0 error, and winning configuration of each
mask-stage and weight-stage tuning study.
All studies ran on
block 0 of Qwen2.5-0.5B; each pattern's winning configuration is frozen
across all blocks and all models, except the GPT-OSS-20B weight stage (Appendix~\ref{app:setup-config}). Ten-trial re-searches on the first
block of LLaMA-3.1-8B reproduced the winning configuration at both 2:4
and 4:8. Lion uses its default momentum coefficients,
$\beta_1=0.9$ and $\beta_2=0.99$. The weight-stage study ran on
2:4 with the mask frozen, Muon only, and confirmed the configuration
below: no trial improved on its held-out block error by more than 0.19\%. \textbf{Every
mask-stage study selects Lion, the soft mask, and a zero regularizer.}}
\label{tab:hp-winners}
\centering
\small
\setlength{\tabcolsep}{4pt}
\begin{tabular}{lccc}
\toprule
& \multicolumn{3}{c}{Mask-stage studies} \\
\cmidrule(lr){2-4}
 & 2:4 all-6 & 4:8 all-70 & 4:8 top-32 \\
\midrule
trials & 343 & 236 & 204 \\
winner trial & 257 & 221 & 173 \\
held-out block-0 MSE & $1.4192\times10^{-3}$ & $1.1202\times10^{-3}$ & $1.1159\times10^{-3}$ \\
\midrule
learning rate & $7.6298\times10^{-3}$ & $3.7113\times10^{-3}$ & $1.1498\times10^{-2}$ \\
temperature $\tau_{\max} \to \tau_{\min}$ & $4.336 \to 0.3178$ & $5.346 \to 0.3336$ & $3.098 \to 0.4061$ \\
logit scale $\kappa_{\mathrm{start}} \to \kappa_{\mathrm{end}}$ & $1.418 \to 1.557$ & $2.744 \to 5.836$ & $0.399 \to 1.402$ \\
prior strength $\rho$ & 6.101 & 4.683 & 4.574 \\
batch${}\times{}$steps & $16\times4{,}800$ & $16\times4{,}800$ & $16\times4{,}800$ \\
optimizer & lion & lion & lion \\
weight decay & 0.0 & $10^{-3}$ & $10^{-5}$ \\
reg\_weight & 0.0 & 0.0 & 0.0 \\
hard & False & False & False \\
\bottomrule
\end{tabular}

\vspace{0.75em}

\begin{tabular}{lc}
\toprule
& Weight-stage study (2:4, mask frozen, Muon only) \\
\midrule
trials & 163 \\
learning rate & $5\times10^{-3}$ \\
batch${}\times{}$steps & $64\times1{,}280$ \\
scheduler & cosine (warmup ratio 0.1, min-LR ratio 0.1) \\
weight decay & 0.0 \\
Muon momentum & 0.95 \\
\bottomrule
\end{tabular}
\end{table}

\subsection{\texorpdfstring{Mask-Stage Optimizer Study}{Mask-Stage Optimizer Study}}
\label{app:opt-study}

The recipe of Section~\ref{sec:method-cost} needs a
mask-stage configuration that keeps working after it is tuned
once and frozen, and
this study asks which optimizer provides one. It expands the ablation
of Section~\ref{sec:abl-mask-opt} in two parts. The first gives every
candidate optimizer its own hyperparameter search on one block and
finds that all of them converge there. The second carries each winner,
unchanged, to other models and to deeper blocks, and finds that
\textbf{only Lion keeps performing well wherever it is carried}.

\paragraph{Hyperparameter search.}

The search has to overcome the weak signal that motivates a sign-based
optimizer in the first place. GSQ makes the vanishing precise
\citep{dadgarnia2026gsq}: for logits $\bm{z}\in\mathbb{R}^{K}$ with
gap $\Delta$ between the two largest entries, temperature $\tau$, and a
loss whose gradient with respect to the relaxed output has $\ell_1$
norm at most $G$, their Lemma~B.1 gives
\begin{equation}
\label{eq:gsq-bound}
\big\|\nabla_{\bm{z}}\,\ell\big\|_\infty\;\le\;\frac{G}{\tau}\,\big(1-y_{i^\star}\big)\;\le\;\frac{(K-1)\,G}{\tau}\,e^{-\Delta/\tau},
\end{equation}
where $i^\star=\arg\max_i z_i$ and $y_{i^\star}$ is the probability of
the leading candidate; the logit-scale ramp raises $\Delta$ while the
temperature anneal lowers $\tau$, so the exponent grows on both
counts. Other learned-mask methods work around the same weak signal:
HyperPrune needs a supervised imitation stage plus prior biases to
train stably \citep{sun2026hyperprune}, and MaskPro
\citep{sun2025maskpro} needs learning rates far above those of
ordinary training (Appendix~\ref{app:maskpro-repro}).

The same diagnosis explains why scaling $M$ has been hard: at 4:8
each group spreads the same learning signal over 70 candidates
instead of six, so the per-candidate gradient is diluted roughly
tenfold before saturation and underflow act at all, and the binding
constraint at block scale is signal dilution, not memory. \ours holds
logits only for the block currently being solved and frees them when it
is finished, whereas MaskLLM, which learns the logits of the whole
model at once, runs out of memory at 4:8 on a 7B model even with all
640\,GB of GPU memory on eight A100s \citep{sun2025maskpro}; sign-based search keeps the diluted
per-candidate signal usable, as the 4:8 \oursmask{} rows of
Tables~\ref{tab:main} and~\ref{tab:reasoning-main} show.

To compare update rules rather than tuning effort, each of AdamW, Adam,
Muon, and SGD receives its own \texttt{Optuna} search on the first
block of Qwen2.5-0.5B at 2:4, over the shared mask-stage
hyperparameters (temperature and logit-scale schedules, prior
strength, regularizer weight, and weight decay) jointly with its own
(learning rate and betas or momentum), under a three-hour cap.
Learning-rate windows are set per optimizer, because a shared window
would decide the outcome in advance: SGD's optimum lies about ten
orders of magnitude from Lion's. Everything else is fixed (2:4, all linear layers, 4{,}096 calibration sequences
of 2{,}048 tokens, SparseGPT's initialization, the soft mask,
$16\times4{,}800$ (batch size $\times$ steps), seed 0), and every search selects by
block-0 error on a 10\% held-out split. Lion is not re-searched: its
configuration is the 2:4 winner of Table~\ref{tab:hp-winners}, whose
343-trial study covered the same block and every shared
hyperparameter. Adam's and AdamW's $\epsilon$ stays at the default
$10^{-8}$, since freeing it in a separate AdamW search left the error
flat. Tables~\ref{tab:opt-space} and~\ref{tab:opt-winners} list the
search spaces and the winners.

\begin{table}[h]
\caption{Shared and per-optimizer search spaces of the mask-stage optimizer study. The shared hyperparameters are
searched identically for every optimizer, so none inherits a sharpness
schedule tuned for another update rule; learning-rate windows are
per-optimizer and log-uniform. Lion is not searched: it uses the 2:4
column of Table~\ref{tab:hp-winners} with $(\beta_1,\beta_2)=(0.9,0.99)$.}
\label{tab:opt-space}
\centering
\small
\setlength{\tabcolsep}{4pt}
\begin{tabular}{lll}
\toprule
& Hyperparameter & Space \\
\midrule
\multirow{7}{*}{Shared}
 & temp\_start & float, $1.0 \to 8.0$ \\
 & temp\_end & float, log, temp\_start${}\times(0.002 \to 0.5)$ \\
 & logit\_scale\_start & float, log, $0.3 \to 20.0$ \\
 & logit\_scale\_ramp & float, log, $1.0 \to 10.0$ \\
 & prior\_strength $\rho$ & float, $0.5 \to 8.0$ \\
 & reg\_weight & \{0.0, $10^{-7}$, $10^{-6}$, $10^{-5}$, $10^{-4}$\} \\
 & weight decay & \{0.0, $10^{-5}$, $10^{-4}$, $10^{-3}$\} \\
\midrule
\multirow{3}{*}{AdamW, Adam}
 & learning rate & float, log, $10^{-4}\to10$ \\
 & $\beta_1$ & float, $0.5\to0.99$ \\
 & $\beta_2$ & float, $0.9\to0.9999$ \\
\midrule
\multirow{2}{*}{Muon}
 & learning rate & float, log, $10^{-4}\to1$ \\
 & momentum & float, $0\to0.995$ \\
\midrule
\multirow{2}{*}{SGD}
 & learning rate & float, log, $10^{-2}\to10^{8}$ \\
 & momentum & float, $0\to0.995$ \\
\bottomrule
\end{tabular}
\end{table}

\begin{table}[h]
\caption{Winning configurations of the optimizer study on block 0 of
Qwen2.5-0.5B at 2:4, with held-out block error and search budget.
AdamW's search stopped early on reaching Lion's error, so its value is
an upper bound on its attainable error; SGD's learning rate was still
rising against the window ceiling of $10^{8}$.
Held-out MSE is measured on this study's validation split (the
last 10\% of the calibration set); Table~\ref{tab:hp-winners} reports
the same Lion configuration on the original search's smaller split
(the last 6.25\%), hence the slightly different value. Every optimizer selected
reg\_weight${}=0$. The last row is $(\beta_1,\beta_2)$ for the Adam
family and Lion and the momentum coefficient for Muon and SGD. \textbf{Every optimizer reaches a similar held-out error, but only through learning rates that span ten orders of magnitude.}}
\label{tab:opt-winners}
\centering
\small
\setlength{\tabcolsep}{3pt}
\begin{tabular}{l|c|c|c|c|c}
\toprule
& Lion & AdamW & Adam & Muon & SGD \\
\midrule
Trials & 343 & 80 & 129 & 118 & 130 \\
Search time & -- & 116 min & 184 min & 184 min & 181 min \\
Held-out MSE ($10^{-3}$, $\downarrow$) & 1.3751 & 1.3571 & 1.4119 & 1.3797 & 1.4615 \\
Learning rate & $7.63\times10^{-3}$ & $0.758$ & $5.72$ & $3.20\times10^{-2}$ & $7.18\times10^{7}$ \\
Weight decay & 0 & $10^{-3}$ & 0 & $10^{-4}$ & 0 \\
$\tau_{\max}\to\tau_{\min}$ & $4.34\to0.318$ & $6.12\to0.460$ & $7.13\to0.0529$ & $1.58\to0.136$ & $5.08\to0.0260$ \\
$\kappa_{\mathrm{start}}\to\kappa_{\mathrm{end}}$ & $1.42\to1.56$ & $0.481\to2.93$ & $0.598\to1.14$ & $1.92\to2.22$ & $0.532\to1.05$ \\
$\rho$ & 6.10 & 7.81 & 4.91 & 0.764 & 4.77 \\
Betas / mom. & $(0.9, 0.99)$ & $(0.71, 0.9927)$ & $(0.88, 0.9446)$ & 0.505 & 0.643 \\
\bottomrule
\end{tabular}
\end{table}

\textbf{Given its own search, every optimizer converges on the block
it is tuned on}: all five cut the first block's held-out error by
about 70\% relative to SparseGPT's initialization, within a few
\% points of one another (Table~\ref{tab:opt-transfer}), and
AdamW even lands marginally ahead of Lion. Vanishing gradients
therefore do not prevent convergence; they set its price. The
magnitude-based optimizers reach it only through learning rates
orders of magnitude above Lion's, each sized to offset the gradient
scale of this one block, a pattern GSQ also reports for AdamW in
quantization \citep{dadgarnia2026gsq}. A learning rate tied to one
gradient scale is the weak point, so the test that matters is a
change of scale.

\paragraph{Choice of optimizer and generalization.}

\textbf{Lion is the only optimizer that performs well on every block
and model it is carried to.} Frozen and moved to the first block of
LLaMA-3.1-8B, whose gradients are two orders of magnitude smaller than
Qwen's, Lion keeps the largest error reduction, Muon, Adam, and SGD
keep less, and AdamW, the best optimizer on the tuning block, learns
nothing: its mask ends worse than the initialization and the revert
guard of Section~\ref{sec:method-mask} fires. On
GPT-OSS-20B, whose experts are pruned under a variant of the
self-generated calibration of Appendix~\ref{app:setup-calib}, Lion
leads again by about 10\% points. The spread across optimizers,
a few \% points on the tuning block, grows roughly tenfold on
the transfer targets, and Lion is the only optimizer within 0.5\% points
of the best on every model (Table~\ref{tab:opt-transfer}).

\begin{table}[t]
\caption{Mask-stage optimizer study at 2:4: block-error reduction and KL divergence of
each optimizer on its tuning block and after transfer. Each optimizer is tuned on the
first block of Qwen2.5-0.5B and then frozen. Block-0 columns: reduction
in held-out block-reconstruction error relative to SparseGPT's
initialization
(\%, $\uparrow$; 0.00 marks a block reverted to the initialization by the
guard). All-blocks columns: mean per-block reduction over the 24 blocks
of Qwen2.5-0.5B, number of reverted blocks (Rev.), and exact KL divergence of
the resulting \oursmask{} model to the dense model on C4 and WikiText-2
($\downarrow$; estimator of Appendix~\ref{app:calib-study}).
Best value per column in bold. \textbf{Every optimizer
converges on the tuning block, but only Lion keeps its gain once its
configuration is frozen and transferred.}}
\label{tab:opt-transfer}
\centering
\small
\setlength{\tabcolsep}{3.5pt}
\begin{tabular}{lcccccccc}
\toprule
& & \multicolumn{3}{c}{Block 0 (\%, $\uparrow$)} & \multicolumn{4}{c}{All blocks, Qwen2.5-0.5B} \\
\cmidrule(lr){3-5}\cmidrule(lr){6-9}
Optimizer & lr & Qwen2.5 & LLaMA-3.1 & GPT-OSS & Mean (\%, $\uparrow$) & Rev. & C4 ($\downarrow$) & Wiki.\ ($\downarrow$) \\
\midrule
Lion  & $7.6\times10^{-3}$ & 70.85 & \textbf{63.63} & \textbf{86.56} & \textbf{26.82} & 0 & \textbf{0.377} & \textbf{0.452} \\
AdamW & $7.6\times10^{-1}$ & \textbf{71.17} & 0.00 & 74.43 & 21.32 & 0 & 0.604 & 0.703 \\
Adam  & $5.7$              & 70.18 & 37.86 & 76.21 & 17.46 & 0 & 0.659 & 0.798 \\
Muon  & $3.2\times10^{-2}$ & 69.37 & 57.48 & 75.27 & 23.65 & 0 & 0.464 & 0.559 \\
SGD   & $7.2\times10^{7}$  & 67.49 & 32.18 & 54.96 & 9.52  & 7 & 0.614 & 0.733 \\
\bottomrule
\end{tabular}
\end{table}

The other blocks of the same model tell the same story. Across all 24
blocks of Qwen2.5-0.5B, Lion has the highest mean error reduction and
SGD falls back to the initialization on seven blocks. End to end,
\textbf{Lion's \oursmask{} model reaches a KL divergence 38\% below
AdamW's on C4}, although AdamW had beaten Lion on the first block, so
a first-block search alone does not identify the optimizer that
produces the best model.

\begin{figure}[t]
        \centering
    \includegraphics[width=0.49\linewidth]{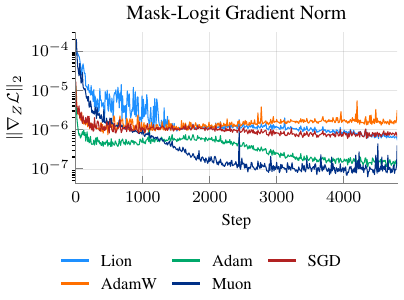}\hfill
    \includegraphics[width=0.49\linewidth]{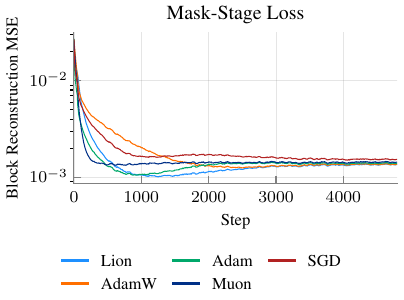}
    \caption{Mask stage on the first block of Qwen2.5-0.5B at 2:4,
    each optimizer at its own tuned configuration. Left: $\ell_2$ norm
    of the mask-logit gradient, sampled every ten steps; \textbf{it falls under
    every optimizer}, by $90\times$ to $525\times$ for Lion,
    Adam, and Muon (Table~\ref{tab:opt-gradnorm}), and the configuration
    with the smallest median gradient (Muon) converges as well as the rest.
    Right: training micro-batch loss of the soft-masked block (50-step
    rolling mean). \textbf{The dip and subsequent rise are not overfitting but
    the relaxation gap}: at intermediate temperature the soft mask
    spreads keep-mass over more than $N$ weights per group and
    reconstructs the block better than any hard $N{:}M$ mask can, and
    as the anneal hardens it the loss climbs back to the hard-mask
    value (held-out hard-mask errors in Table~\ref{tab:opt-winners}).}
    \label{fig:mask-opt}
\end{figure}

The split comes from how each optimizer turns a gradient into a step,
not from the size of the gradient. The mask-logit gradient vanishes
under every optimizer, Lion included (Figure~\ref{fig:mask-opt}), and
Table~\ref{tab:opt-gradnorm} shows that its scale is a property of the
model, differing by orders of magnitude between models at the same
step of the same schedule. Since \eqref{eq:gsq-bound} bounds the
gradient identically for every optimizer, the difference lies in the
response to that scale. \textbf{An optimizer whose step follows the
gradient's magnitude ties its tuned learning rate to the scale it was
tuned at, whereas Lion's sign step moves every coordinate by the same
amount at any scale.} AdamW on LLaMA-3.1-8B shows the failure: it is
the only optimizer whose gradient norm grows over training, a
sign of a mask drifting away from a good solution.

\begin{table}[h]
\caption{Mask-logit gradient $\ell_2$ norm on block 0 per optimizer and model.
Norm at the first step, the median, and the last step, and the first-to-last decay
factor, each optimizer at its Qwen-tuned configuration. $^{\star}$Tuning model: every
optimizer's configuration was searched on its first block.
\textbf{Gradient scale is set by the model rather than the optimizer};
AdamW's is the only gradient that grows on LLaMA-3.1-8B, where its
decay factor falls below $1\times$.}
\label{tab:opt-gradnorm}
\centering
\small
\setlength{\tabcolsep}{6pt}
\begin{tabular}{lcccc}
\toprule
Optimizer & First & Median & Last & Decay \\
\midrule
\multicolumn{5}{l}{\textit{Qwen2.5-0.5B$^{\star}$}} \\
Lion & $8.5\!\times\!10^{-5}$ & $1.1\!\times\!10^{-6}$ & $5.6\!\times\!10^{-7}$ & $152\times$ \\
AdamW & $1.3\!\times\!10^{-5}$ & $1.5\!\times\!10^{-6}$ & $3.0\!\times\!10^{-6}$ & $4.3\times$ \\
Adam & $1.3\!\times\!10^{-5}$ & $4.0\!\times\!10^{-7}$ & $1.4\!\times\!10^{-7}$ & $90\times$ \\
Muon & $2.0\!\times\!10^{-4}$ & $1.4\!\times\!10^{-7}$ & $3.8\!\times\!10^{-7}$ & $525\times$ \\
SGD & $1.7\!\times\!10^{-5}$ & $9.3\!\times\!10^{-7}$ & $6.7\!\times\!10^{-7}$ & $25\times$ \\
\midrule
\multicolumn{5}{l}{\textit{LLaMA-3.1-8B}} \\
Lion & $5.1\!\times\!10^{-7}$ & $3.6\!\times\!10^{-9}$ & $2.8\!\times\!10^{-9}$ & $180\times$ \\
AdamW & $8.1\!\times\!10^{-8}$ & $5.0\!\times\!10^{-8}$ & $1.7\!\times\!10^{-7}$ & $0.5\times$ \\
Adam & $8.5\!\times\!10^{-8}$ & $1.6\!\times\!10^{-8}$ & $2.9\!\times\!10^{-8}$ & $3.0\times$ \\
Muon & $1.2\!\times\!10^{-6}$ & $1.7\!\times\!10^{-8}$ & $2.4\!\times\!10^{-8}$ & $49\times$ \\
SGD & $1.1\!\times\!10^{-7}$ & $4.8\!\times\!10^{-8}$ & $9.9\!\times\!10^{-8}$ & $1.1\times$ \\
\midrule
\multicolumn{5}{l}{\textit{GPT-OSS-20B}} \\
 Lion & $7.4\!\times\!10^{-4}$ & $6.9\!\times\!10^{-6}$ & $2.6\!\times\!10^{-6}$ & $288\times$ \\
 AdamW & $1.8\!\times\!10^{-4}$ & $1.3\!\times\!10^{-5}$ & $1.3\!\times\!10^{-5}$ & $14\times$ \\
 Adam & $1.9\!\times\!10^{-4}$ & $1.6\!\times\!10^{-6}$ & $1.2\!\times\!10^{-6}$ & $160\times$ \\
 Muon & $2.7\!\times\!10^{-3}$ & $1.3\!\times\!10^{-6}$ & $7.7\!\times\!10^{-7}$ & $3482\times$ \\
 SGD & $2.4\!\times\!10^{-4}$ & $8.4\!\times\!10^{-6}$ & $9.1\!\times\!10^{-6}$ & $26\times$ \\
\bottomrule
\end{tabular}
\end{table}

Lion's learning rate itself needs no retuning on a new model.
Scaling the Qwen-tuned value by $\{0.25, 0.5, 1, 2, 4\}$ on the first
block of LLaMA-3.1-8B, with everything else at the transferred
configuration, finds that the transferred value already ties the
optimum, and the whole sixteenfold band stays within 10\% in held-out
block error (Table~\ref{tab:lion-lrgrid}, the sweep cited in
Section~\ref{sec:method-pathology}).

\begin{table}[h]
\caption{Lion learning-rate sweep on block 0 of LLaMA-3.1-8B at 2:4,
around the learning rate transferred from Qwen2.5-0.5B
($7.63\times10^{-3}$). Held-out block-reconstruction MSE
($\downarrow$).
Errors are on a $10^{-5}$ scale because LLaMA-3.1-8B's first-block
reconstruction errors sit two orders of magnitude below
Qwen2.5-0.5B's (Table~\ref{tab:hp-winners}), consistent with its two
orders of magnitude smaller first-block gradients
(Appendix~\ref{app:opt-study}). \textbf{The optimum is interior and ties the
transferred value.}}
\label{tab:lion-lrgrid}
\centering
\small
\setlength{\tabcolsep}{4pt}
\begin{tabular}{lccccc}
\toprule
lr multiple & $0.25\times$ & $0.5\times$ & $1\times$ (transferred) & $2\times$ & $4\times$ \\
\midrule
Held-out MSE ($\times10^{-5}$) & 1.2880 & 1.2407 & 1.2414 & 1.2751 & 1.3543 \\
\bottomrule
\end{tabular}
\end{table}

\textbf{The mask optimizer is therefore chosen for transfer, not
convergence}: every optimizer converges on the block it is tuned on,
but only Lion's frozen configuration keeps its gain on other models and
on deeper blocks, the property the recipe of
Section~\ref{sec:method-cost}, tuned once and frozen, requires. Appendix~\ref{app:abl-tables}
turns to the two other choices that shape stage one's search, its
initialization and its candidate set.

\subsection{Prior-Mask and Restricted-Search Tables}
\label{app:abl-tables}

Stage one takes two shortcuts: it initializes the mask logits from a
one-shot prior, SparseGPT's initialization by default, and on large
models it restricts each 4:8 group to the 32 candidates the prior
ranks highest. Both shortcuts shape where the search starts and what
it can reach, so Section~\ref{sec:abl-prior} checks that neither
changes where it converges. Table~\ref{tab:prior-ablation} compresses every block of Qwen2.5-0.5B
with the tuned configuration under four priors and finds no consistent
winner, so the learned mask, not the prior, determines quality.
Table~\ref{tab:prior-coverage} measures how often the learned
full-search 4:8 pattern of a group lies among a prior's top 32
candidates. Under every prior the share is at least 94.7\%, so the
restriction removes candidates the full search almost never selects.

\begin{table}[h]
\caption{Prior-mask ablation on Qwen2.5-0.5B: average accuracy and KL divergence of
\oursmask{} under each prior at 2:4 and 4:8. Every block is compressed
with the tuned configuration under each prior. Eight-task zero-shot
average ($\uparrow$) and KL divergence to the dense model on
WikiText-2 ($\downarrow$). Every row is a \oursmask{} run
of this study, separate from the runs of Table~\ref{tab:main}, and
its KL divergence is estimated on the first 100 rows of the WikiText-2
test split rather than the full split, so the SparseGPT row need not match the
\oursmask{} entries there. Per-task results: Appendix~\ref{app:pertask}. \textbf{No prior wins
consistently: the average accuracy moves by under 1\% point at either
pattern.} Retention, the share of dense accuracy kept, in parentheses: the mean over tasks of the ratio to the dense Qwen2.5-0.5B accuracy of Table~\ref{tab:pertask-qwen}.}
\label{tab:prior-ablation}
\centering
\small
\begin{tabular}{lcccc}
\toprule
& \multicolumn{2}{c}{2:4} & \multicolumn{2}{c}{4:8} \\
\cmidrule(lr){2-3}\cmidrule(lr){4-5}
Prior & Avg.\ acc.\ ($\uparrow$) & KLD ($\downarrow$) & Avg.\ acc.\ ($\uparrow$) & KLD ($\downarrow$) \\
\midrule
SparseGPT (default) & 37.80 {\scriptsize(81\%)} & 0.404 & 39.31 {\scriptsize(85\%)} & 0.304 \\
Magnitude           & 37.95 {\scriptsize(81\%)} & 0.400 & 39.60 {\scriptsize(85\%)} & 0.303 \\
Wanda               & 38.04 {\scriptsize(81\%)} & 0.408 & 38.79 {\scriptsize(84\%)} & 0.310 \\
ADMM                & 37.97 {\scriptsize(81\%)} & 0.397 & 39.25 {\scriptsize(85\%)} & 0.304 \\
\bottomrule
\end{tabular}
\end{table}

\begin{table}[h]
\caption{Top-32 coverage of the learned 4:8 patterns under each prior on Qwen2.5-0.5B
and LLaMA-3.1-8B. Share of groups (\%, $\uparrow$) whose learned full-search
4:8 pattern lies within each prior's top-32 saliency-ranked
candidates. Headline numbers quote the SparseGPT column, the default
prior. \textbf{Under every prior, the full search almost always
selects one of the prior's top 32 candidates.}}
\label{tab:prior-coverage}
\centering
\small
\begin{tabular}{lccc}
\toprule
Model & Wanda & SparseGPT & ADMM \\
\midrule
Qwen2.5-0.5B & 99.50 & 99.48 & 99.44 \\
LLaMA-3.1-8B & 95.03 & 94.65 & 95.00 \\
\bottomrule
\end{tabular}
\end{table}

\section{\texorpdfstring{Calibration-Set Size Study}{Calibration-Set Size Study}}
\label{app:calib-study}

This section asks how much calibration data \ours needs and what
happens when it gets less. The question matters because \ours, unlike
a one-shot pruner, trains on its calibration set, so the size of the
set bounds both what it can learn and how far it can overfit.
\textbf{Unlike the one-shot methods, \ours keeps converting calibration
data into a better model, and below a few thousand sequences it
memorizes its calibration set.} We first give the setup and the
measurement, then what more data buys and the memorization behind it,
and then how the step budget of each stage should follow the set; the
section closes with what these findings mean for the default of 4{,}096
sequences. \textbf{The whole study uses one model, Qwen2.5-0.5B}, so
the size at which \ours stops gaining from more data, about 4{,}096
sequences here, is a property of that model; larger models fit more
parameters per block from the same data and should need more samples
before they saturate, as the weight stage of GPT-OSS-20B
does (Appendix~\ref{app:gptoss-weight-stage}).

\begin{figure}[t]
        \centering
    \includegraphics[width=\linewidth]{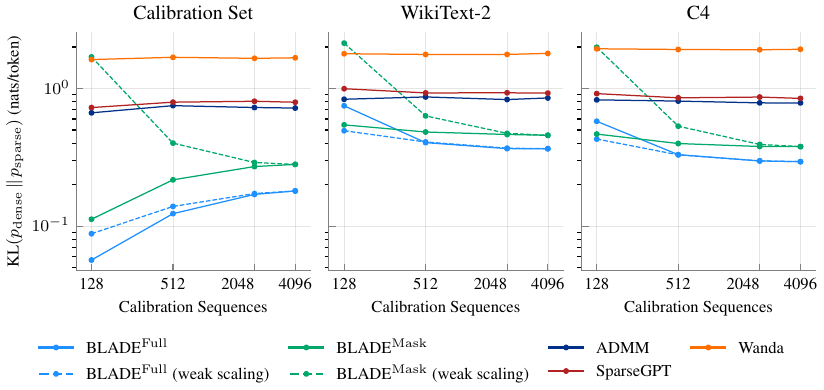}
    \caption{\textbf{\ours improves with calibration data on the
    held-out corpora while its fit to the calibration windows loosens,
    a sign of memorization at small sizes; one-shot methods are
    flat on every panel.} KL divergence to the dense model
    ($\downarrow$) versus calibration-set
    size on Qwen2.5-0.5B at 2:4, evaluated on each model's own
    calibration windows (left) and on two held-out corpora (center,
    right). Solid \ours lines hold the step budget
    fixed as the set shrinks (strong scaling); dashed lines hold epochs
    fixed instead (weak scaling); the two coincide at 4{,}096.}
    \label{fig:calib-size}
\end{figure}

\paragraph{Setup and measurement.}

All runs compress Qwen2.5-0.5B to 2:4 on all linear layers and differ
only in the calibration set and, for \ours, in how the step budget
follows it. The sets hold 128, 512, 2{,}048, and 4{,}096 SlimPajama
sequences of 2{,}048 tokens, drawn deterministically per size (seed 0).
Every method at a given size sees byte-identical windows, and the four
sizes are independent draws, not nested subsets. \ours runs as
\oursmask and \oursfull with the tuned 2:4 configuration of
Table~\ref{tab:hp-winners}, under two scaling policies. \emph{Strong
scaling} pins the step budget at its 4{,}096-sequence value, so a smaller
set is revisited for more epochs; \emph{weak scaling} pins the epoch
count instead, so the step budget falls with the data
(Table~\ref{tab:calib-scaling} lists both budgets). The temperature
and logit-scale schedules are defined on the fraction of steps
completed, so a weak-scaling run traverses the full schedule in its
smaller budget rather than truncating it. The two policies coincide at
4{,}096 sequences. The one-shot pruners Wanda, SparseGPT, and ADMM have
no iteration budget, so the distinction does not apply to them, and
they run once per size.

Every model is scored by the exact full-vocabulary KL divergence
$\mathrm{KL}(p_{\mathrm{dense}}\,\|\,p_{\mathrm{sparse}})$ in nats per
token on two held-out corpora and on its own calibration windows,
scored from the dumped token ids, and \textbf{the gap between the
held-out and the calibration scores is what reveals memorization}. The
held-out corpora are the full WikiText-2 test split and the first
20{,}000 documents of the C4 validation split. The C4 estimate is
converged at that size, and every checkpoint is scored on the
identical subset, so between-run differences carry no subsampling
error. Two independent runs of the identical 4{,}096-sequence
configuration set the noise floor at 0.54\% on C4 and 0.85\% on
WikiText-2; nothing below it is called a result.

\paragraph{Gain and memorization.}

More calibration data improves \ours and leaves the one-shot methods
almost where they were. \textbf{From 128 to 4{,}096 sequences,
\oursfull's C4 KL falls by 49\%, while no one-shot method moves by
more than 8\%} (Table~\ref{tab:calib-kld}, the values plotted in
Figure~\ref{fig:calib-size}). \oursmask improves in the same direction
by a smaller margin, and at 4{,}096 sequences \oursfull ends well below
ADMM, the best one-shot method. The two held-out corpora rank the
methods the same way at every size, apart from one pair of \oursfull
runs that differ by less than the noise floor, so the conclusion does
not depend on the corpus. The main results say the same about
downstream accuracy (Table~\ref{tab:calib-accuracy}): moving Wanda, SparseGPT, and ADMM from their
standard 128 sequences to the 4{,}096 of Section~\ref{sec:setup} changed
all 18 eight-task averages on the three non-reasoning models by at most
1.39\% points, and only SparseGPT on LLaMA-3.1-8B, by 1.39\% points at
both patterns, moved beyond two standard errors; on
GPT-OSS-20B, moving SparseGPT and ADMM from 1{,}024 to 4{,}096 windows
changed their thinking-mode retention by at most 1.2\% points, within
two standard errors.

\begin{table}[h]
\caption{KL divergence versus calibration-set size on Qwen2.5-0.5B at 2:4.
KL divergence to the dense model ($\downarrow$, nats/token) on
Qwen2.5-0.5B at 2:4, for every method and calibration-set size, on the
three evaluation sets of Figure~\ref{fig:calib-size}. Weak-scaling
\ours entries coincide with the strong-scaling runs at 4{,}096 sequences. \textbf{\ours's held-out KL divergence falls with calibration data
while the one-shot methods barely move.}}
\label{tab:calib-kld}
\centering
\scriptsize
\setlength{\tabcolsep}{3pt}
\begin{tabular}{lcccc|cccc|cccc}
\toprule
& \multicolumn{4}{c|}{Calibration set} & \multicolumn{4}{c|}{WikiText-2} & \multicolumn{4}{c}{C4} \\
Method & 128 & 512 & 2048 & 4096 & 128 & 512 & 2048 & 4096 & 128 & 512 & 2048 & 4096 \\
\midrule
\oursfull                 & 0.0568 & 0.1233 & 0.1701 & 0.1802 & 0.7480 & 0.4041 & 0.3657 & 0.3653 & 0.5776 & 0.3305 & 0.2976 & 0.2940 \\
\oursfull, weak scaling   & 0.0882 & 0.1391 & 0.1726 & 0.1802 & 0.4935 & 0.4087 & 0.3684 & 0.3653 & 0.4292 & 0.3296 & 0.2979 & 0.2940 \\
\oursmask                 & 0.1123 & 0.2170 & 0.2710 & 0.2809 & 0.5440 & 0.4827 & 0.4632 & 0.4569 & 0.4664 & 0.3982 & 0.3789 & 0.3783 \\
\oursmask, weak scaling   & 1.6925 & 0.4010 & 0.2898 & 0.2809 & 2.1334 & 0.6319 & 0.4720 & 0.4569 & 1.9922 & 0.5321 & 0.3922 & 0.3783 \\
\midrule
ADMM      & 0.6652 & 0.7498 & 0.7270 & 0.7203 & 0.8346 & 0.8675 & 0.8304 & 0.8529 & 0.8262 & 0.8093 & 0.7856 & 0.7852 \\
SparseGPT & 0.7264 & 0.7948 & 0.8070 & 0.7942 & 0.9956 & 0.9279 & 0.9294 & 0.9251 & 0.9170 & 0.8548 & 0.8658 & 0.8466 \\
Wanda     & 1.6203 & 1.6825 & 1.6543 & 1.6684 & 1.7859 & 1.7652 & 1.7662 & 1.7958 & 1.9403 & 1.9182 & 1.9084 & 1.9243 \\
\bottomrule
\end{tabular}
\end{table}

\begin{table}[h]
\caption{Downstream accuracy versus calibration-set size.
(a)~Eight-task zero-shot average accuracy (\%,
$\uparrow$; \textbf{retention in parentheses}, the mean over tasks of the
compressed-to-dense accuracy ratio) of the one-shot methods on the
non-reasoning models at their standard 128 calibration sequences and at
the 4{,}096 sequences of Section~\ref{sec:setup}, at 2:4 and 4:8; the two
sets are independent draws, not nested subsets.
(b)~Per-task thinking-mode accuracy (\%) and mean retention
(\%, the mean of the nine per-task ratios to dense, to one decimal) on
GPT-OSS-20B at 1{,}024 and 4{,}096 calibration windows; the 4{,}096-window
rows are those of Tables~\ref{tab:reason-gptoss}
and~\ref{tab:reason-gptoss-24}. \oursmask's 4{,}096-window runs also
use a micro-batch of 16 and, at 4:8, the restricted-mask reset of
Appendix~\ref{app:setup-config}, so its pairs
are not pure calibration-size comparisons; Wanda has no generative
suite on this model.
\textbf{No eight-task average moves by more than 1.39\% points,
and no GPT-OSS-20B mean retention by more than 1.4\% points.}}
\label{tab:calib-accuracy}
\centering
\scriptsize
\setlength{\tabcolsep}{3pt}
\begin{tabular}{llcc|cc|cc}
\toprule
& & \multicolumn{2}{c|}{Qwen2.5-0.5B} & \multicolumn{2}{c|}{LLaMA-2-7B} & \multicolumn{2}{c}{LLaMA-3.1-8B} \\
& Method & 128 & 4096 & 128 & 4096 & 128 & 4096 \\
\midrule
 & Wanda & 32.72 {\scriptsize(68\%)} & 32.90 {\scriptsize(69\%)} & 43.47 {\scriptsize(78\%)} & 43.48 {\scriptsize(78\%)} & 42.34 {\scriptsize(69\%)} & 42.52 {\scriptsize(69\%)} \\
 & SparseGPT & 33.48 {\scriptsize(70\%)} & 34.09 {\scriptsize(72\%)} & 44.55 {\scriptsize(80\%)} & 45.14 {\scriptsize(81\%)} & 44.88 {\scriptsize(73\%)} & 46.27 {\scriptsize(76\%)} \\
\multirow{-3}{*}{2:4} & ADMM & 35.01 {\scriptsize(75\%)} & 35.29 {\scriptsize(75\%)} & 45.61 {\scriptsize(82\%)} & 46.02 {\scriptsize(83\%)} & 45.71 {\scriptsize(75\%)} & 46.65 {\scriptsize(76\%)} \\
\midrule
 & Wanda & 35.13 {\scriptsize(74\%)} & 35.08 {\scriptsize(74\%)} & 47.02 {\scriptsize(84\%)} & 47.37 {\scriptsize(85\%)} & 47.79 {\scriptsize(78\%)} & 47.87 {\scriptsize(78\%)} \\
 & SparseGPT & 35.79 {\scriptsize(76\%)} & 36.02 {\scriptsize(77\%)} & 47.76 {\scriptsize(86\%)} & 48.32 {\scriptsize(87\%)} & 49.51 {\scriptsize(81\%)} & 50.90 {\scriptsize(84\%)} \\
\multirow{-3}{*}{4:8} & ADMM & 36.85 {\scriptsize(79\%)} & 37.03 {\scriptsize(79\%)} & 48.70 {\scriptsize(88\%)} & 49.03 {\scriptsize(89\%)} & 50.66 {\scriptsize(83\%)} & 51.21 {\scriptsize(84\%)} \\
\bottomrule
\end{tabular}

\vspace{6pt}
\setlength{\tabcolsep}{2pt}
\begin{tabular}{llccccccccccc}
\toprule
& Method & Windows & MATH500 & \shortstack{AIME\\2025} & \shortstack{GPQA-\\Main} & \shortstack{MMLU-\\Pro} & MGSM & BBH & IFEval & TriviaQA & \shortstack{Global-\\MMLU-Lite} & \shortstack{Mean\\ret.} \\
\midrule
\multicolumn{2}{l}{Dense} & & 89.7 & 73.8 & 61.9 & 73.0 & 89.8 & 85.7 & 79.5 & 61.8 & 75.8 & 100.0\% \\
\midrule
 & SparseGPT & 1{,}024 & 82.4 & 39.2 & 45.8 & 58.3 & 82.1 & 80.5 & 77.4 & 32.3 & 64.0 & 79.8\% \\
 & SparseGPT & 4{,}096 & 83.3 & 45.8 & 46.5 & 59.3 & 82.3 & 79.3 & 76.7 & 28.3 & 62.6 & 80.0\% \\
 & ADMM & 1{,}024 & 83.1 & 45.8 & 46.7 & 60.1 & 82.0 & 79.0 & 80.0 & 32.1 & 64.2 & 81.5\% \\
 & ADMM & 4{,}096 & 82.8 & 43.3 & 45.5 & 59.6 & 82.5 & 78.9 & 77.4 & 31.7 & 63.3 & 80.3\% \\
\oursrow \cellcolor{white} & \oursmask & 1{,}024 & 86.7 & 71.3 & 50.5 & 64.8 & 87.0 & 81.1 & 80.6 & 35.0 & 65.4 & 88.8\% \\
\ourssep
\oursrow \cellcolor{white}\multirow{-6}{*}{2:4} & \oursmask & 4{,}096 & 87.1 & 60.0 & 52.7 & 64.8 & 86.7 & 81.2 & 80.4 & 34.1 & 66.0 & 87.5\% \\
\midrule
 & SparseGPT & 1{,}024 & 86.4 & 56.7 & 49.2 & 62.8 & 85.7 & 81.3 & 78.7 & 36.6 & 69.1 & 86.5\% \\
 & SparseGPT & 4{,}096 & 86.9 & 58.3 & 53.4 & 63.1 & 85.6 & 81.0 & 79.7 & 36.9 & 67.7 & 87.5\% \\
 & ADMM & 1{,}024 & 87.1 & 55.4 & 52.9 & 63.0 & 86.2 & 80.6 & 80.4 & 39.2 & 68.0 & 87.6\% \\
 & ADMM & 4{,}096 & 86.2 & 57.1 & 52.7 & 63.2 & 85.5 & 81.3 & 80.4 & 37.8 & 68.3 & 87.5\% \\
\oursrow \cellcolor{white} & \oursmask & 1{,}024 & 87.3 & 67.9 & 52.6 & 67.2 & 88.7 & 82.7 & 79.1 & 37.0 & 68.8 & 90.2\% \\
\ourssep
\oursrow \cellcolor{white}\multirow{-6}{*}{4:8} & \oursmask & 4{,}096 & 88.7 & 62.5 & 55.6 & 67.6 & 88.5 & 82.1 & 79.9 & 39.8 & 69.3 & 90.7\% \\
\bottomrule
\end{tabular}
\end{table}

The gain with data is the other face of memorization: the fewer
sequences \ours has, the better it fits them and the worse it
generalizes. The calibration-set column of Table~\ref{tab:calib-kld}
therefore runs opposite to the held-out columns for every trained run
except weak-scaling \oursmask, whose step budget shrinks with the set,
so that its calibration and held-out KL fall together.
Table~\ref{tab:calib-memo} condenses this into the \emph{memorization
ratio}, C4 KL over calibration-set KL, which is one for a model that
treats its calibration data like any other text. The one-shot methods
stay near one at every size, since they use the data only for
activation statistics, whereas \textbf{\oursfull's ratio reaches
$10.2\times$ at 128 sequences}. Model, pattern, evaluation sets, and
calibration windows are identical across rows, so the spread isolates
memorization as the mechanism.

The low ratio of weak-scaling \oursmask at 128 sequences, $1.18\times$,
signals not robustness but a run that learned nothing. \textbf{All 24
of its blocks reverted to SparseGPT's initialization}, a mask applied
to the unmodified weights, so like a one-shot method it has fitted
nothing to its calibration windows. Without SparseGPT's weight update,
its C4 KL lies far above the SparseGPT baseline's at the same size
(Table~\ref{tab:calib-kld}).

\begin{table}[h]
\caption{Memorization ratio per method and calibration-set size on Qwen2.5-0.5B at
2:4. The ratio is C4 KL divided by calibration-set KL. A ratio near one means the model fits
its calibration windows no better than unseen text. \textbf{\ours memorizes small calibration sets; the one-shot
methods do not.}}
\label{tab:calib-memo}
\centering
\small
\begin{tabular}{lcccc}
\toprule
Method & 128 & 512 & 2048 & 4096 \\
\midrule
\oursfull                & $10.17\times$ & $2.68\times$ & $1.75\times$ & $1.63\times$ \\
\oursfull, weak scaling  & $4.87\times$  & $2.37\times$ & $1.73\times$ & $1.63\times$ \\
\oursmask                & $4.15\times$  & $1.83\times$ & $1.40\times$ & $1.35\times$ \\
\oursmask, weak scaling  & $1.18\times$  & $1.33\times$ & $1.35\times$ & $1.35\times$ \\
\midrule
ADMM      & $1.24\times$ & $1.08\times$ & $1.08\times$ & $1.09\times$ \\
SparseGPT & $1.26\times$ & $1.08\times$ & $1.07\times$ & $1.07\times$ \\
Wanda     & $1.20\times$ & $1.14\times$ & $1.15\times$ & $1.15\times$ \\
\bottomrule
\end{tabular}
\end{table}

Memorization also turns block reconstruction error into an inverted
proxy along the data axis. Under strong scaling, held-out KL and mean
per-block reconstruction error rank the four runs of each \ours
variant in exactly opposite orders with no ties: as the set shrinks from 4{,}096 to 128
sequences, the mean block-error reduction over SparseGPT's
initialization grows for both variants (caption of
Table~\ref{tab:calib-scaling}), while held-out KL worsens throughout.
The 128-sequence \oursfull run has the best reconstruction of all
eight and the worst model. Along the compute axis of mask learning, by
contrast, the two agree: the weak-scaling \oursmask runs have both
worse reconstruction and worse KL than their strong-scaling
counterparts. \textbf{Less data at fixed compute buys a better fit and
a worse model, whereas fewer mask steps at fixed data make both
worse.} The optimizer study of Appendix~\ref{app:opt-study} reached
the same warning about block error as a selection criterion from a
different direction.

\paragraph{Step budget per stage.}

The two stages call for opposite scaling policies, because
\textbf{mask learning is bound by iterations and weight
re-optimization by overfitting} (Table~\ref{tab:calib-scaling}). The
three weak-scaling \oursmask runs below 4{,}096 sequences all train for
the same number of epochs, yet their C4 KL spreads fivefold with the
step count alone. At 128 sequences the budget is too short for the
learned mask to beat its initialization, and the stage-one guard
rejects it in all 24 blocks, so the checkpoint is SparseGPT's
initialization. The cliff lies between the step budgets of the two
smallest sets and is bracketed, not resolved.

\begin{table}[h]
\caption{Strong versus weak scaling of the \ours budget with the
number of calibration sequences on Qwen2.5-0.5B at 2:4. Steps and implied epochs of each stage, held-out C4 KL
($\downarrow$), and the number of blocks in which the stage's
guard fired: for \oursmask, blocks whose learned mask reverted to
SparseGPT's initialization; for \oursfull, blocks whose re-optimized
weights were restored. Each \oursfull run uses the mask-stage budget of
the \oursmask run in its row, so the weak-scaling \oursfull run at 128 sequences starts
from a mask stage that reverted in all 24 blocks. Under strong scaling
from 128 to 4{,}096 sequences, the mean per-block error reduction over
SparseGPT's initialization is 40.4\%, 31.0\%, 28.1\%, and 27.3\% for
\oursmask and 46.1\%, 34.8\%, 30.9\%, and 30.3\% for \oursfull.
\textbf{Mask learning needs steps, while weight
re-optimization overfits with them.}}
\label{tab:calib-scaling}
\centering
\small
\setlength{\tabcolsep}{4pt}
\begin{tabular}{llcccccc}
\toprule
& & \multicolumn{3}{c}{\oursmask} & \multicolumn{3}{c}{\oursfull} \\
\cmidrule(lr){3-5}\cmidrule(lr){6-8}
Sequences & Scaling & Steps (epochs) & KL C4 & Reverted & Weight steps (epochs) & KL C4 & Reverted \\
\midrule
128  & strong & 4800 (600)   & 0.4664 & 0/24  & 1280 (640) & 0.5776 & 0/24 \\
128  & weak   & 150 (18.75)  & 1.9922 & 24/24 & 40 (20)    & 0.4292 & 0/24 \\
512  & strong & 4800 (150)   & 0.3982 & 0/24  & 1280 (160) & 0.3305 & 0/24 \\
512  & weak   & 600 (18.75)  & 0.5321 & 0/24  & 160 (20)   & 0.3296 & 0/24 \\
2048 & strong & 4800 (37.5)  & 0.3789 & 0/24  & 1280 (40)  & 0.2976 & 0/24 \\
2048 & weak   & 2400 (18.75) & 0.3922 & 0/24  & 640 (20)   & 0.2979 & 0/24 \\
4096 & both   & 4800 (18.75) & 0.3783 & 0/24  & 1280 (20)  & 0.2940 & 0/24 \\
\bottomrule
\end{tabular}
\end{table}

Weight re-optimization is the exact inverse: it needs few iterations
and overfits with many. At 128 sequences, the weak-scaling \oursfull
run trains its weights for only 40 steps on top of a mask stage that
reverted in every block, yet it is 25.7\% better on C4 than the
strong-scaling run, which trains them for far more steps on a learned
mask. Fewer weight steps win despite the worse mask, so the
strong-scaling collapse of \oursfull at that size comes from hundreds
of epochs of weight fitting, not from a property of the weight stage
on small data. \textbf{At 128 sequences the best policy therefore
learns no mask at all}: SparseGPT's initialization plus a few weight
steps beats both mask learning alone and the full-budget two-stage
recipe. On a small calibration set, compute spent on weights pays more
than compute spent on masks.

\textbf{These findings place the default of 4{,}096 sequences just past
the point where more data stops paying.} Halving the set to 2{,}048 costs
\oursmask $+0.16\%$ on C4, inside the noise floor, and \oursfull
$+1.22\%$, while halving activation memory and setup time; every
further reduction along either axis costs more. At 4{,}096 sequences the
recipe's mask budget sits well above the cliff of mask learning, and
its weight budget is half the epochs that still cost nothing at 2{,}048
sequences. The same overfitting of the weight stage sets
the calibration budget of GPT-OSS-20B: on probe blocks its held-out
gain keeps rising with training rows up to 4{,}096, so every
GPT-OSS-20B checkpoint calibrates on 4{,}096 windows rather than the
1{,}024 of the Qwen3 models
(Appendix~\ref{app:gptoss-weight-stage}). All thresholds here
come from one model, Qwen2.5-0.5B, at one sparsity pattern and one seed
per cell, so the 4{,}096-sequence saturation point is that model's; we
expect larger models to saturate later, as GPT-OSS-20B's
weight stage does above.

\section{\texorpdfstring{Joint Versus Two-Stage Optimization}{Joint Versus Two-Stage Optimization}}
\label{app:joint-study}

This section asks whether training the mask and the weights together
would beat \ours's two stages, which train the weights only after the
mask is fixed. A joint loop is the natural alternative, since it lets
the weights compensate the mask while the mask forms.
\textbf{Joint optimization wins the objective it is tuned on and loses
the model.} With its own search on the first block of Qwen2.5-0.5B at
2:4, it reaches a slightly lower first-block error than \oursfull, then
wins no other block and ends 23\% worse in held-out KL divergence (Table~\ref{tab:joint}),
within a few percent of \oursmask, which trains no weights at all. The
likely mechanism is that the weights are fit to a mask that is both
moving and softened, so the compensation they learn holds for the soft
mixture and is lost when the mask is fixed. We first describe the
implementation and the search, then the results on a common
measurement basis, block by block and end to end.

\begin{table}[t]
\caption{Block reconstruction error and held-out KL divergence of
joint and two-stage optimization on Qwen2.5-0.5B at 2:4.
The joint configuration is tuned on block 0 with a 168-trial search; all rows use
4{,}096 calibration sequences. Block-0 error is the hard-mask
reconstruction MSE ($\downarrow$); blocks won counts the blocks on
which each row attains the lower error; mean drop is the
mean per-block reduction in block error relative to SparseGPT's
initialization over the 24 blocks; KL divergence to the dense
model is exact ($\downarrow$); the last column is the ratio of C4 KL to
KL on its own calibration windows. \textbf{Joint optimization wins block 0 and loses the model:
\oursfull has the lower error on 23 of 24 blocks and the lower held-out
KL divergence.}}
\label{tab:joint}
\centering
\small
\setlength{\tabcolsep}{5pt}
\begin{tabular}{lccccccc}
\toprule
& Block-0 MSE & Blocks won & Mean drop (\%, $\uparrow$) & KL C4 & KL Wiki. & C4 / calib. \\
\midrule
\oursrow \oursmask & $1.397\times10^{-3}$ & --   & 27.3 & 0.378 & 0.454 & $1.34\times$ \\
Joint     & $\mathbf{9.270\times10^{-4}}$ & 1/24 & 32.5 & 0.362 & 0.459 & $1.63\times$ \\
\oursrow \oursfull & $9.299\times10^{-4}$ & \textbf{23/24} & \textbf{35.5} & \textbf{0.293} & \textbf{0.372} & $1.63\times$ \\
\bottomrule
\end{tabular}
\end{table}

\paragraph{Implementation and search.}
Joint mode trains the mask logits and the block's weights in one loop
against the block-reconstruction loss of \eqref{eq:blockloss}, in two
parameter groups: the logits under Lion at the mask learning rate, the
weights under a separately searched optimizer and learning rate. The
soft mask of \eqref{eq:softmask} multiplies the weights in the forward
pass exactly as in stage one, so the weights see the relaxed mask
throughout training and the hard mask only once it is fixed.
Three details make the comparison fair. First, joint mode
unfreezes every weight that the two-stage path freezes for stage one,
including the weights inside the masked linear layers, and it aborts
if no such weight is left to train, so it cannot silently train only
the normalization layers.
Second, trials mutate weights in place, so every search trial restores
a pristine snapshot of the block before training and the winning
trial's weights are captured together with its mask. Third, the
stage-one guard of Section~\ref{sec:method-mask} rolls the
weights back alongside the mask, since a reverted mask over
jointly-fitted weights is worse than SparseGPT's initialization,
to which it falls back.

\textbf{The joint configuration gets its own search instead of
inheriting the two-stage optimum.} It receives a four-hour
\texttt{Optuna} search on the first block of Qwen2.5-0.5B at 2:4,
which completed 168 trials, each ranked by block-0 error on a
6.25\% held-out split so that a configuration that merely
memorizes its training windows cannot win. Table~\ref{tab:joint-space}
lists the space. Six of the eleven mask-stage hyperparameters of
Table~\ref{tab:hp-space} are re-searched rather
than frozen at the two-stage optimum, because a moving weight tensor
changes what the mask should do and freezing them would handicap the
joint search; the joint-only hyperparameters are the weight learning
rate, weight decay, gradient clipping, and weight optimizer. Everything
else is held at the two-stage recipe of Table~\ref{tab:hp-winners}
(step budget, batch size, Lion for the logits with no weight
decay, the soft rather than straight-through mask, SparseGPT's
initialization, calibration set, and final logit scale
$\kappa_{\mathrm{end}}{}=1.557$), so only the joint flag and the tuned
hyperparameters differ from the controls.

\begin{table}[h]
\caption{Search space, winning configuration, and range over usable
trials of each hyperparameter in the joint search on block 0 of
Qwen2.5-0.5B at 2:4. Usable trials are those that at least match
plain mask-only. The
held-out block-0 error ($\downarrow$) of the trials is
$8.789\times10^{-4}$ for the best, $1.005\times10^{-3}$ at the first
quartile, $1.202\times10^{-3}$ at the median, and $2.333\times10^{-2}$
for the worst. The logit-scale ramp is not searched:
$\kappa_{\mathrm{end}}$ stays at the two-stage value of 1.557
(Table~\ref{tab:hp-winners}), so the ramp follows from the sampled
$\kappa_{\mathrm{start}}$. The winner's logit scale therefore
falls from 2.368 to 1.557, whereas the two-stage search samples only
constant or rising schedules (Table~\ref{tab:hp-space}). \textbf{Only 111 of the 168 joint trials at least match
plain mask-only.}}
\label{tab:joint-space}

\centering
\scriptsize
\setlength{\tabcolsep}{3pt}
\begin{tabular}{llccc}
\toprule
& Hyperparameter & Space & Winner & Range over usable trials \\
\midrule
\multirow{6}{*}{Mask}
 & learning rate & float, log, $10^{-3}\to0.3$ & $8.271\times10^{-3}$ & $1.53\times10^{-3}\to0.2$ \\
 & reg\_weight & \{0, $10^{-7}$, $10^{-6}$, $10^{-5}$, $10^{-4}$\} & $10^{-7}$ & $0\to10^{-4}$ \\
 & temp\_start & float, $1.0\to8.0$ & 7.263 & $1.99\to8$ \\
 & temp\_end & float, log, temp\_start${}\times(0.002\to0.5)$ & $\times0.0667$ & $\times(0.00212\to0.451)$ \\
 & prior\_strength $\rho$ & float, $0.5\to8.0$ & 7.612 & $0.729\to7.99$ \\
 & logit\_scale\_start & float, log, $0.3\to20.0$ & 2.368 & $0.319\to15.8$ \\
\midrule
\multirow{4}{*}{Weights}
 & learning rate & float, log, $10^{-7}\to10^{-3}$ & $1.291\times10^{-4}$ & $1.1\times10^{-5}\to6.78\times10^{-4}$ \\
 & weight decay & \{0, $10^{-5}$, $10^{-4}$, $10^{-3}$\} & $10^{-3}$ & $0\to10^{-3}$ \\
 & gradient clip & \{off, 0.1, 1.0, 10.0\} & 1.0 & off $\to10$ \\
 & optimizer & \{AdamW, Adam, SGD\} & SGD & all three \\
\bottomrule
\end{tabular}
\end{table}

The search itself shows that joint training is hard to tune:
\textbf{a third of its trials end worse than plain mask-only, and
searching barely helps}. A few trials end worse even than SparseGPT's
initialization (the quantiles are in the caption of
Table~\ref{tab:joint-space}). The tree-structured Parzen sampler found
little: its first trial, a random draw, led for almost the whole
search, and the eventual winner improved on it only marginally. No
single hyperparameter separates success from failure. The failed
trials span the whole weight learning-rate window and overlap the
narrower usable band completely, so the interaction of the
hyperparameters is what makes joint training hard to tune.

\textbf{Neither gradient clipping nor the choice of weight optimizer
explains the failures.} A clip of 1.0 gives the best single trial, yet
it has the lowest share of usable trials (59\%) and unclipped training
the highest (78\%), and the median error of the four clip settings
differs by under 5\%, so the failure mode is not an occasional
gradient explosion. The winning weight optimizer, SGD, is the
least-sampled option and the least reliable one, with the lowest share
of usable trials of the three, so its single winning trial supports a
higher ceiling for SGD, not a safer floor.

\paragraph{Results.}

The comparison must be made on a common measurement basis, and the
search's own numbers are not on one. The search trains on 3{,}840
sequences and reports block error on the 256 held-out ones, whereas
the two-stage controls train and report on all 4{,}096. Even SparseGPT's
initialization reads lower on the held-out split, so comparing across
that difference would inflate the joint run's block-0 win from 0.31\%
to 5.48\%. We therefore report a separate joint run, the
\textbf{final joint run}, that reproduces the controls' conditions exactly,
full 4{,}096 sequences and no held-out split, changing only the joint flag
and the tuned hyperparameters.

The two controls, \oursmask and \oursfull, are fresh runs, and
\textbf{every comparison below uses them rather than the calibration
study's runs}. They reproduce that study's block-0 errors inside the
0.04\% run-to-run noise floor of block-0 error, measured by re-running
one configuration. End to end, their C4 KL divergence stays inside that
study's noise floor (at most 0.27\% from its 4{,}096-sequence runs,
against a floor of 0.54\%), while on WikiText-2 \oursfull{} differs by
1.7\%, twice the 0.85\% floor.

On that common basis, the joint run sits between the two stages block
by block: \textbf{training the weights jointly helps, but less than
training them afterwards} (Table~\ref{tab:joint}). Its block-0 win over
\oursfull, 0.31\%, is about eight times the noise floor, but
\oursfull has the lower error on every other block, and the joint run
in turn beats \oursmask on all 24. No block reverted under the tuned
configuration; its failure is steady mild under-performance, not the
divergence the worst search trials reach.

End to end, the joint model loses most of what \oursfull gains over
\oursmask, and it loses it by under-fitting rather than memorization
(Table~\ref{tab:joint-kld}). \textbf{It is about 23\% worse than
\oursfull on both held-out corpora}, and against \oursmask the result
is mixed, slightly better on C4 and slightly worse on WikiText-2. Its
memorization ratio is identical to \oursfull's, so the deficit does not
come from overfitting the calibration windows.

The joint result is sensitive to its exact training data. The search
run's own checkpoint, trained under the same configuration without the
held-out windows, differs from the final joint run by 7.1\% in C4 KL,
against a two-stage run-to-run floor of 0.54\%, and both remain well
behind \oursfull.

\begin{table}[h]
\caption{Exact KL divergence to the dense model of the joint run
and the two-stage controls on Qwen2.5-0.5B at 2:4. KL divergence
($\downarrow$, nats/token) is measured on two held-out corpora and each model's own
calibration windows, with the memorization ratio (C4 over calibration).
The final joint run is trained under the
controls' conditions; the search-run variant differs from it only in training
on 3{,}840 rather than 4{,}096 windows. \textbf{The joint model is about 23\% worse than \oursfull on
both held-out corpora at the same memorization ratio.}}
\label{tab:joint-kld}
\centering
\small
\begin{tabular}{lcccc}
\toprule
Model & C4 & WikiText-2 & Calibration set & C4 / calib. \\
\midrule
\oursmask                 & 0.3783 & 0.4540 & 0.2818 & $1.34\times$ \\
Joint (final run)         & 0.3616 & 0.4590 & 0.2217 & $1.63\times$ \\
Joint (search-run variant) & 0.3375 & 0.4216 & 0.2076 & $1.63\times$ \\
\oursfull                 & \textbf{0.2932} & \textbf{0.3716} & 0.1800 & $1.63\times$ \\
\bottomrule
\end{tabular}
\end{table}

\textbf{Joint training therefore gives no reason to merge the two
stages.} It
lands between \oursmask and \oursfull block by block and near
\oursmask end to end, at the price of a search in which a third of the
trials fail. Training the weights after the mask is fixed, as
\oursfull does, lets them compensate the hard mask that is actually
deployed.

\section{\texorpdfstring{Compression-Cost Details}{Compression-Cost Details}}
\label{app:cost-study}

This section explains what \ours's compression cost consists of and
what sets it, as the measurement behind Section~\ref{sec:timing}.
\textbf{The cost is predictable}: total time is the number of blocks
times the steps per stage times the step time, the weight stage costs
the same at either pattern, and each resource in Table~\ref{tab:cost}
has one owner. We first describe how \ours holds a model in memory and
how the table was measured, then read wall-clock time and memory out
of it for all six models, the three non-reasoning models
on an RTX PRO 6000 and the three reasoning models on a B200.

At every moment of training \ours keeps exactly one block on
the GPU, together with its
calibration activations, which are staged on the device when they fit
in spare memory and streamed from the host otherwise; the rest of the
model is parked in host memory, and the calibration activations live
in a host-side store that can be backed by files on local NVMe for
calibration sets that outgrow RAM.
\begin{table}[t]
\caption{Compression cost per model and sparsity pattern.
Wall-clock hours ($\downarrow$, one-time setup excluded) for \oursmask
(stage one) and \oursfull (both stages), peak allocated GPU memory,
peak host resident set size (RSS), and the on-disk activation store, on a single RTX PRO
6000 (one NVIDIA B200, 180\,GB, for the reasoning
models). The non-reasoning rows are timed on our implementation by
timing the first blocks of each run and scaling by the block count; their
host RSS and disk come from full runs. Reserved GPU memory runs 2\% to 4\% above allocated on
Qwen2.5-0.5B and 12\% to 17\% above on the LLaMA models. GPT-OSS-20B is
measured end to end on its 4{,}096-window runs; Qwen3 is
measured by timing the first blocks of each model and scaling by the
block count, with the 2:4 hours taking the weight stage's per-block
time from the 4:8 runs. Qwen3 keeps its activation store in host memory (96\,GiB at 0.6B
and 120\,GiB at 4B, counted in its host RSS), so it uses no disk. \textbf{Every model compresses on a single
GPU.}}
\label{tab:cost}
\centering
\small
\setlength{\tabcolsep}{4pt}
\begin{tabular}{llccccc}
\toprule
Model & Pattern & \oursmask (h) & \oursfull (h) & GPU (GiB) & Host RSS (GiB) & Disk (GiB) \\
\midrule
\multirow{2}{*}{Qwen2.5-0.5B} & 2:4 & 1.2 & 2.0 & 29.5 & 75.3 & 122.8 \\
                              & 4:8 & 1.5 & 2.3 & 31.1 & 75.4 & 138.6 \\
\midrule
\multirow{2}{*}{LLaMA-2-7B}   & 2:4 & 9.3 & 16.2 & 10.2 & 239.2 & 320.5 \\
                              & 4:8 & 15.7 & 23.7 & 32.4 & 211.2 & 256.5 \\
\midrule
\multirow{2}{*}{LLaMA-3.1-8B} & 2:4 & 11.1 & 19.0 & 11.2 & 239.1 & 386.9 \\
                              & 4:8 & 15.9 & 23.3 & 40.3 & 239.1 & 322.9 \\
\midrule
 \multirow{2}{*}{Qwen3-0.6B} & 2:4 & 1.4 & 6.0 & 77.4 & 105.6 & 0 \\
                              & 4:8 & 1.5 & 6.2 & 78.1 & 103.9 & 0 \\
\midrule
 \multirow{2}{*}{Qwen3-4B} & 2:4 & 10.2 & 25.4 & 116.4 & 144.5 & 0 \\
                              & 4:8 & 10.4 & 25.9 & 49.2 & 136.8 & 0 \\
\midrule
 \multirow{2}{*}{GPT-OSS-20B} & 2:4 & 25.5 & 44.6 & 105.5 & 54.6 & 540.0 \\
                              & 4:8 & 29.2 & 48.4 & 106.8 & 55.2 & 540.0 \\
\bottomrule
\end{tabular}
\end{table}

The hours in Table~\ref{tab:cost} time compression and nothing else.
They come from per-block rates taken between consecutive per-block
metric timestamps, which excludes model load, calibration capture, and
evaluation by construction, and the timing runs disable checkpoint
upload and held-out evaluation. One-time setup is reported separately
rather than folded into the hours; it adds about 0.1\% to a \oursfull{}
run on the LLaMA models and at most 2.4\% on the
reasoning models.

\textbf{On MaskLLM's hardware the gap is $49\times$.} MaskLLM
reports its cost in A100 GPU-hours, so we timed \oursfull{} on LLaMA-2-7B
at 2:4 on one A100-SXM4-80GB and on one RTX PRO 6000 with the same code
and recipe, using the per-block rates of Table~\ref{tab:cost} over the
first four blocks. A block takes 2{,}912\,s on the A100 and 1{,}783\,s on
the RTX PRO 6000, a ratio of 1.63 that is larger in the mask stage
(1.78) than in the weight stage (1.46). Extrapolated to all 32 blocks,
\oursfull{} needs about 25.9 A100 GPU-hours, $49\times$ fewer than
MaskLLM's 1{,}280. On the RTX PRO 6000 the same four blocks extrapolate
to 15.9 hours, in line with the 16.2 hours of Table~\ref{tab:cost}.

\begin{figure}[t]
\centering
\includegraphics[width=\linewidth]{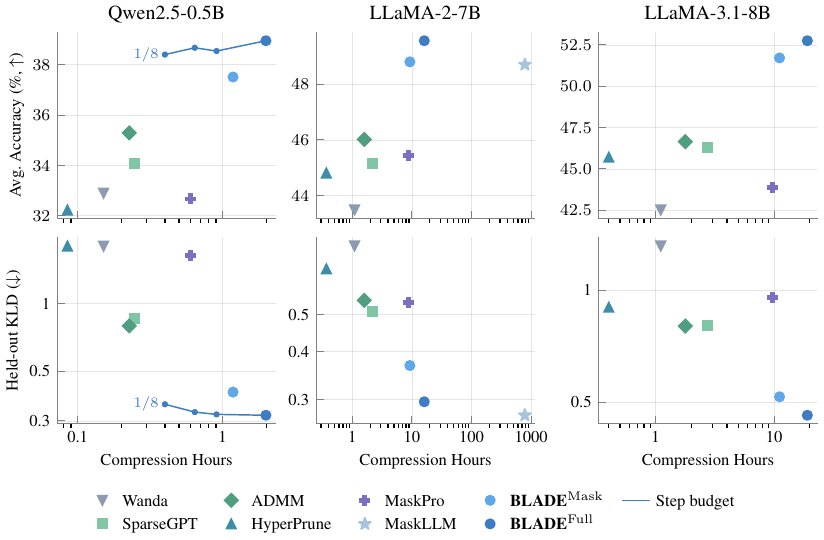}
\caption{\textbf{At 2:4, every \ours{} variant is more accurate
and closer to the dense model than the one-shot methods, MaskPro, and
HyperPrune on all three models, and \oursfull{} needs $49\times$ fewer
hours than MaskLLM.} Eight-task average accuracy (top, $\uparrow$) and
held-out KLD (bottom, the mean over WikiText-2 and C4 of
Table~\ref{tab:main}, $\downarrow$) against compression hours on one
RTX PRO 6000, one-time setup excluded; the hour axes and the KLD axis
are logarithmic. MaskLLM (LLaMA-2-7B) sits at its
1{,}280 A100 GPU-hours divided by 1.63, the A100-to-RTX PRO 6000 ratio
measured above. On Qwen2.5-0.5B, the line joins \oursfull{} at 1/8, 1/4,
1/2, and the full step budget.}
\label{fig:cost-curve-24}
\end{figure}

\begin{figure}[t]
\centering
\includegraphics[width=\linewidth]{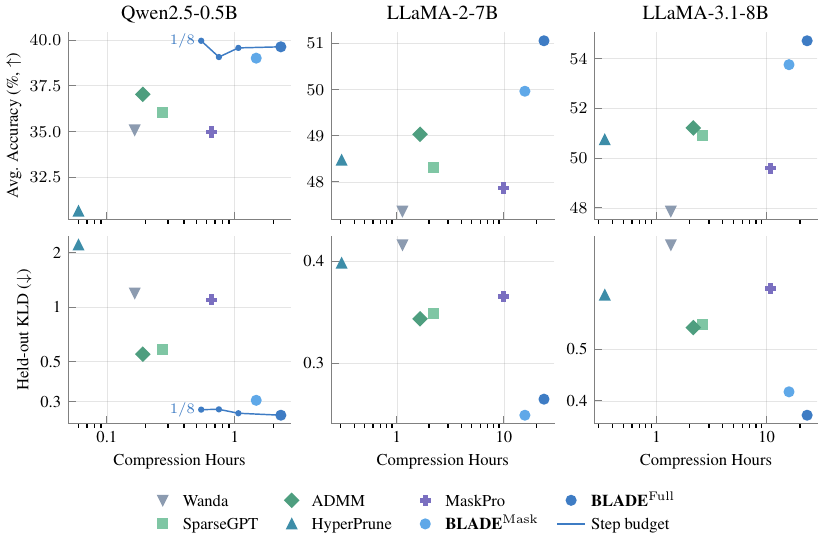}
\caption{\textbf{At 4:8, every \ours{} variant is again more
accurate and closer to the dense model than every baseline on all three
models.} Eight-task average accuracy (top, $\uparrow$) and
held-out KLD (bottom, the mean over WikiText-2 and C4 of
Table~\ref{tab:main}, $\downarrow$) against compression hours on one
RTX PRO 6000, one-time setup excluded; the hour axes and the KLD axis
are logarithmic. MaskLLM has no 4:8 masks. On Qwen2.5-0.5B, the
line joins \oursfull{} at 1/8, 1/4, 1/2, and the full step budget.}
\label{fig:cost-curve-48}
\end{figure}

\textbf{\ours{} spends more hours than the cheap baselines and
gets better models for them.} \oursfull{} takes 2.0 to 23.7 hours across
the three models (Figures~\ref{fig:cost-curve-24} and~\ref{fig:cost-curve-48}), against 0.15 to 2.8 hours
for the one-shot methods, 0.6 to 10.8 hours for MaskPro, and under half
an hour for HyperPrune, and every \ours{} variant has higher accuracy and
lower held-out KLD than all of them on every model and pattern. MaskLLM's
point, LLaMA-2-7B at 2:4, converts its 1{,}280 A100 GPU-hours to 785
hours with the measured ratio of 1.63, $49\times$ the 16.2 hours of
\oursfull{}, for a lower KLD (0.273 against 0.296) and a lower accuracy
(48.7 against 49.6). MaskPro's hours count its mask training only, not
the SparseGPT prior it starts from or its learning-rate search. On
Qwen2.5-0.5B, cutting \oursfull{}'s step budget to 1/8 shortens
compression from 2.0 to 0.40 hours at 2:4 and from 2.3 to 0.55 hours at
4:8 with accuracy flat within sampling error, while held-out KLD falls
by 11\% at 2:4 and 7\% at 4:8 from the 1/8 to the full budget, so a
smaller budget trades fidelity to the dense model for time.

\begin{figure}[t]
\centering
\includegraphics[width=\linewidth]{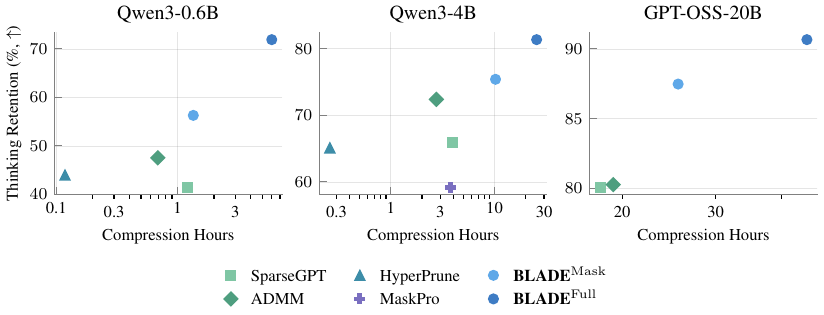}
\caption{\textbf{On the reasoning models at 2:4, \oursfull{}
retains the most dense thinking-mode accuracy on all three models.} Mean
thinking retention ($\uparrow$) against compression hours on one B200
on logarithmic hour axes. All hours exclude one-time setup
except MaskPro's and HyperPrune's, which are the wall clock of their
compression job, model loading included; MaskPro's exclude its SparseGPT
prior. MaskPro and HyperPrune were not run on GPT-OSS-20B, and the
MaskPro point for Qwen3-0.6B at 2:4 is not reported.}
\label{fig:cost-curve-reason-24}
\end{figure}

\begin{figure}[t]
\centering
\includegraphics[width=\linewidth]{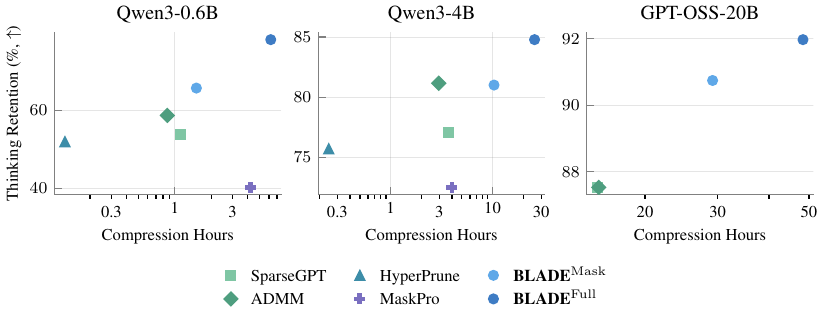}
\caption{\textbf{On the reasoning models at 4:8, \oursfull{}
again retains the most.} Axes and timing as in
Figure~\ref{fig:cost-curve-reason-24}. On GPT-OSS-20B the SparseGPT and
ADMM points overlap (87.5\% retention at 15.3 and 15.4 hours).}
\label{fig:cost-curve-reason-48}
\end{figure}

\textbf{The reasoning models show the same trade.} On one B200,
\oursfull{} takes 6.0 to 48.4 hours across Qwen3-0.6B, Qwen3-4B, and
GPT-OSS-20B (Figures~\ref{fig:cost-curve-reason-24}
and~\ref{fig:cost-curve-reason-48}), against 0.7 to 19.2 hours for the
one-shot methods, about 4 hours for MaskPro, and under 16 minutes for
HyperPrune (job wall clock, model loading included), and it retains the most dense thinking-mode accuracy on every
model and pattern. \oursmask{} is ahead of every baseline except on
Qwen3-4B at 4:8, where it is level with ADMM (81.0\% against 81.2\%).

The memory columns record the peaks that decide whether a run fits.
Peak GPU memory is the allocator watermark
(\texttt{torch.cuda.max\_memory\_allocated}) rather than a sampled
system metric, since \textbf{sampling misses the short-lived spikes}. Reserved memory, what the card must
actually hold, runs 2\% to 4\% above allocated on Qwen2.5-0.5B and
12\% to 17\% above on the LLaMA models, slightly more at 4:8 than at
2:4 on each model.
Host RSS is the peak resident set of the compression process, and disk
is the size of the file-backed activation store described at the top
of this section. The reasoning rows follow the same
protocol on one NVIDIA B200; the caption of Table~\ref{tab:cost} says
how each was obtained.

Wall-clock time follows from known quantities, because the step
counts and batch sizes, not the corpus size, fix the gradient work:
total time is blocks times steps per stage times step time. Within
that product, \textbf{the extra cost of 4:8 over 2:4 sits in the mask
stage}. The weight stage never sees the candidate set, so its step
does the same work at either pattern; on the reasoning models
its per-block rate differs between patterns by at most 1.9\%. The mask
stage pays for $K{=}70$ candidates against six: in
Table~\ref{tab:cost}, the \oursmask{} hours at 4:8 are $1.69\times$
those at 2:4 on LLaMA-2-7B and $1.43\times$ on LLaMA-3.1-8B,
and the ratio is smaller on the reasoning models, for
the reason the next paragraph gives.

How much the candidates add depends on their cost relative to the
block's own matrix multiplies. The extra logits are a fixed cost per
masked weight, so \textbf{masked parameters per block, not total
parameter count, predict where a model lands}. LLaMA-2-7B and
LLaMA-3.1-8B cost nearly the same per block despite the parameter gap,
because LLaMA-3.1's larger MLP is offset by grouped-query attention,
which shrinks its attention parameters: masked parameters per block
differ by 7.8\%. The first-block
timings of Table~\ref{tab:cost}, each pattern on a separate GPU, vary by
up to about 15\% from run to run, too much to resolve these
differences. Window length works the same way from the other
side: with 16{,}384-token windows the block's matrix multiplies grow
relative to the fixed per-weight cost of the candidates, which is why
4:8 costs the reasoning models less extra time; GPT-OSS-20B also runs
the restricted search at 4:8.

\textbf{Peak GPU memory is owned by the block, and at 4:8 on the LLaMA
models by the mask logits rather than the activations.} It is
block-local (Section~\ref{sec:timing}), and LLaMA-3.1-8B rises from
11.2 to 40.3\,GiB between patterns on identical weights, which is why
the restricted search of Section~\ref{sec:method-pathology} exists at
all. The reasoning models do not follow this pattern:
Qwen3-4B peaks higher at 2:4 than at 4:8, flat across blocks
(Table~\ref{tab:cost}), for a reason we have not isolated, so the
claim that 4:8 memory is dominated by the mask logits holds for the
LLaMA models only.

In numbers, peak device memory is block-local and independent of
model depth, from 10.2\,GiB (LLaMA-2-7B at 2:4) to 40.3\,GiB
(LLaMA-3.1-8B at 4:8) on the same workstation GPU, with on-disk activation
stores of 123 to 387\,GiB (Table~\ref{tab:cost}); the reasoning
models, with eight times longer windows, peak at 49.2 to 116.4\,GiB on
the B200. For contrast, MaskLLM's end-to-end
training was measured at roughly 330\,GB of GPU memory across eight
A100s at 2:4, and out of memory beyond 640\,GB at 4:8
\citep{sun2025maskpro,sun2026hyperprune}.
The reasoning models stay on one GPU per model even though their
calibration is heavier, with 16{,}384-token windows and a $2\times$
larger token budget ($8\times$ on GPT-OSS-20B).
The split between the stages shifts
with scale: the weight stage dominates on the Qwen3 models, while
on GPT-OSS-20B the mask stage takes about 60\% of the time.

\textbf{Host memory and disk are owned by the calibration
activations.} On the 7B to 8B models the activations no longer fit on
the device and stay in host memory, driving RSS to about 239\,GiB
against the node's 256, the binding resource at that scale, whereas
Qwen2.5-0.5B stages them on-device, which is why its GPU figure
exceeds those of both LLaMA models at 2:4. The disk store can be read
from files on local NVMe, so it never has to fit in
RAM. On GPT-OSS-20B, the 4{,}096 windows of 16{,}384
tokens no longer fit in RAM at all, and the \texttt{fp8} activation
store moves to disk as three files, for the block inputs, the block
outputs, and the post-attention inputs the experts-only weight stage
trains on. Qwen3 holds the same three tensors in host memory
instead, 96\,GiB at 0.6B (\texttt{bfloat16}) and 120\,GiB at 4B
(\texttt{fp8}), which is most of its host RSS.

Compression cost is therefore set by the block count, the masked
parameters per block, and the step budget, and every model in
Table~\ref{tab:cost} compresses on a single GPU, the 7B to 8B models
in under a day and GPT-OSS-20B in about two.

\section{\texorpdfstring{Deploying 4:8 Sparsity}{Deploying 4:8 Sparsity}}
\label{app:deployment}

Every method compared at a given pattern produces a checkpoint
in the same storage format, so the comparisons of
Section~\ref{sec:results-nonreasoning} and
Section~\ref{sec:results-reasoning} are iso-latency and
iso-memory by construction. A 2:4 checkpoint from \ours, SparseGPT, or
MaskLLM is the same object to a kernel, two kept values and their
positions per group of four, and the kernel does not depend on how
those two were chosen; the same holds for every 4:8 checkpoint. Quality
at a pattern and speed at a pattern are therefore separate facts: the
first is what this paper measures, the second is set by the format
\citep{hourri2025patch}. This section gives the memory arithmetic of
the two formats, the state of hardware support for 4:8, and the
published 2:4 speedups that every 2:4 checkpoint in this paper
inherits.

A 4:8 checkpoint needs no more memory than NVIDIA's shipped 2:4
format. Per group of $M$ weights, an $N{:}M$ checkpoint stores $N$
values and an index of the kept positions, which needs
$\lceil\log_2\binom{M}{N}\rceil$ bits: 3 bits at 2:4 and 7 bits at 4:8,
where the group has 70 patterns. NVIDIA's 2:4 format instead spends a
2-bit index per kept value, 4 bits per group
\citep{mishra2021accelerating}. Table~\ref{tab:deploy-memory} lists
the resulting weight memory relative to dense at three value widths.
At 16-bit values, 4:8 stores $4\times16+7=71$ bits per 8 weights
against 128 dense, 0.555 of dense, while the 2:4 format stores
$2\times16+4=36$ bits per 4 weights, 0.5625 of dense; the ordering
holds at 8 and 4 bits, and even a plain 8-bit bitmask per group of 8
(72 bits, 0.5625 of dense) ties the 2:4 format. A memory-bound decode
step moves no more bytes at 4:8 than at 2:4, so what separates the two
patterns in practice is kernel and hardware support, not storage.

\begin{table}[h]
\caption{Weight memory of the 4:8 and 2:4 storage formats relative to
dense weights, in bits per group of 8 weights, at three value widths.
4:8 stores 4 values and a 7-bit pattern index
($\lceil\log_2 70\rceil$); NVIDIA's 2:4 format stores 2 values per
group of 4 and a 2-bit index per kept value
\citep{mishra2021accelerating}. \textbf{A 4:8 checkpoint is never
larger than a 2:4 checkpoint in the shipped format.}}
\label{tab:deploy-memory}
\centering
\small
\begin{tabular}{lccccc}
\toprule
& & \multicolumn{2}{c}{4:8} & \multicolumn{2}{c}{2:4 (NVIDIA format)} \\
\cmidrule(lr){3-4}\cmidrule(lr){5-6}
Value width & Dense (bits) & Bits & Of dense & Bits & Of dense \\
\midrule
16-bit & 128 & 71 & 0.555 & 72 & 0.5625 \\
8-bit  & 64  & 39 & 0.609 & 40 & 0.625 \\
4-bit  & 32  & 23 & 0.719 & 24 & 0.750 \\
\bottomrule
\end{tabular}
\end{table}

Balanced fine-grained sparsity, the pattern family now called
$N{:}M$, was studied before any GPU supported it. It appeared as
accelerator-aware, balanced, and bank-balanced sparsity
\citep{kang2020acceleratoraware,yao2019balanced,cao2019bankbalanced},
\citet{zhu2019sparsetensorcore} proposed vector-wise sparse tensor
cores months before 2:4 support shipped, and NVIDIA's 2:4 paper cites
this line of work as motivation \citep{mishra2021accelerating}.
Research hardware and kernels now target richer patterns: S2TA
accelerates 4-of-8 weight blocks \citep{liu2022s2ta}, VEGETA supports
flexible $N{:}4$ \citep{jeong2023vegeta}, and general $N{:}M$ GPU
kernels exist \citep{lin2023nmsparse}. No NVIDIA or AMD GPU or
accelerator runs general 4:8 natively today: NVIDIA's sparse tensor
cores from Ampere through Blackwell and AMD's MI300 accelerate 2:4, and
$V{:}N{:}M$ kernels keep 2:4 inside each block \citep{zhao2024vnm}.
Reporting 4:8 quality is nonetheless standard in the pruning
literature
\citep{frantar2023sparsegpt,sun2024wanda,das2023gblm,dong2024prunerzero,zhang2024dsnot,meng2024alps,zimmer2023perp,lee2026elsa},
because the quality a pattern reaches informs whether hardware support for it is worthwhile.

Every 2:4 checkpoint in this paper inherits the published 2:4
speedups unchanged, because the format, not the mask selection, sets
them \citep{hourri2025patch}. SparseGPT measures $1.54\times$ to
$1.79\times$ per layer for 2:4 \texttt{CUTLASS} kernels over dense \texttt{cuBLAS} at
OPT-175B layer shapes \citep{frantar2023sparsegpt}; Wanda measures
about $1.6\times$ on the linear layers of LLaMA-65B and $1.24\times$ end to end on
LLaMA-7B, both on an A6000 \citep{sun2024wanda}; PATCH measures $1.40\times$
to $1.47\times$ end-to-end throughput for full 2:4 on LLaMA-2-7B and
$1.30\times$ to $1.35\times$ on LLaMA-3.1-8B, also on an A6000
\citep{hourri2025patch}. The accuracy \ours gains over the one-shot
methods at 2:4 therefore costs nothing in speed or memory, and its 4:8
checkpoints, which surpass even MaskLLM's 2:4 accuracy
(Section~\ref{sec:results-nonreasoning}), set the quality a 4:8 kernel
would serve at no more memory than 2:4.

\section{\texorpdfstring{{Block-Granularity Study}}{Block-Granularity Study}}
\label{app:gran-study}

This section asks whether \ours learns better masks when its unit of
optimization spans several consecutive transformer layers instead of
one. The question matters because granularity interpolates between
block-local \ours and MaskLLM: in the limit of a single unit spanning
every layer, the mask stage reduces, in principle, to MaskLLM's
end-to-end mask learning at MaskLLM's cost. Compressing Qwen2.5-0.5B
at 2:4 with the mask stage at one (the default), two, and four layers
per unit, \textbf{coarser units lower KL divergence slightly, a little
more with each larger unit, without moving accuracy}: four-layer units cut held-out
KL divergence by 7.2\% and 8.5\% on the two corpora and perplexity
falls in step, while the eight-task average moves by about the
sampling noise (Table~\ref{tab:granularity}). We describe the protocol
and the searched configurations, then the per-unit comparison, the
end-to-end evaluation, and the limits that keep the default at one
layer per unit.

\begin{table}[t]
\caption{Accuracy, perplexity, and KL divergence by block
granularity on Qwen2.5-0.5B at 2:4, mask stage only. Accuracy, perplexity, and held-out KL divergence aggregate
as in Table~\ref{tab:main}; the per-unit reconstruction errors are in
Figure~\ref{fig:granularity}. \textbf{Coarser units lower KL divergence and perplexity while
accuracy barely moves.} Retention, the share of dense accuracy kept, in parentheses: the mean over tasks of the ratio to the dense Qwen2.5-0.5B accuracy of Table~\ref{tab:pertask-qwen}.}
\label{tab:granularity}
\centering
\small
\begin{tabular}{lccc}
\toprule
Layers per unit & Acc.\ (\%, $\uparrow$) & PPL ($\downarrow$) & KLD ($\downarrow$) \\
\midrule
1 (default) & 37.51 {\scriptsize(81\%)} & 52.8 & 0.403 \\
2 & 37.95 {\scriptsize(82\%)} & 51.5 & 0.383 \\
4 & \textbf{37.96} {\scriptsize(82\%)} & \textbf{50.6} & \textbf{0.371} \\
\bottomrule
\end{tabular}
\end{table}

At a coarser granularity, \ours compresses several consecutive
transformer layers as one unit: the span's mask logits are trained
jointly against the span's dense output, with the mask stage of
Section~\ref{sec:method-mask} and the error-compensated schedule of
Section~\ref{sec:method-block} otherwise unchanged, so
reconstruction error made early in a span can be absorbed by its later
layers, and granularity one is byte-identical to the default path. The
study compresses Qwen2.5-0.5B (24 blocks) at 2:4 with the mask stage
only, from SparseGPT's initialization at the standard $4{,}096\times2{,}048$
calibration budget. Granularity
barely moves peak GPU memory at this scale, from 30.5\,GiB at one layer
per unit to 33.4 at four.

Every granularity runs hyperparameters tuned for it. For two and four
layers per unit we search ten mask-stage hyperparameters with
\texttt{Optuna}'s multivariate TPE sampler for 100 trials each,
selecting on held-out reconstruction MSE over 256 of the 4{,}096
calibration sequences; the search runs on the first unit only and its
winner is frozen for every later unit, and the token budget is held at
$16\times4{,}800$ per unit, with steps rescaled when a trial changes the
batch size. The optimizer is pinned to Lion, because a first-unit
search can prefer AdamW, whose configuration does not survive being
frozen and carried to other blocks (Section~\ref{sec:abl-mask-opt}). An earlier, shorter search that
also chose the optimizer did pick AdamW at both granularities, yet its
four-layer winner ended at a higher held-out error than the
Lion-pinned search ($1.98\times10^{-2}$ against $1.29\times10^{-2}$),
the same pattern as the optimizer study of Appendix~\ref{app:opt-study}.
The one-layer control is not re-searched: it uses the default 2:4
recipe of Appendix~\ref{app:hyperparams}, itself the winner of a
343-trial search, so the search budgets are not matched.

The two searches repeat most of the default recipe's choices and differ from
each other most in the learning rate (Table~\ref{tab:gran-hp}). Both
choose soft Gumbel sampling and the smallest batch, as the default
recipe does, but a starting temperature near the top of the range, well above
the default's (Table~\ref{tab:hp-winners}). The learning rate falls
by an order of magnitude from two to four layers per unit and brackets
the default's.

\begin{table}[h]
\caption{Winning mask-stage hyperparameters, held-out first-unit
error, and search cost for two and four layers per unit on Qwen2.5-0.5B
at 2:4. Each search runs 100 \texttt{Optuna} TPE trials with
Lion pinned and selects on held-out reconstruction MSE of the first unit. The one-layer control
uses the default recipe of Appendix~\ref{app:hyperparams}. \textbf{The searched granularities differ most in the learning
rate.}}
\label{tab:gran-hp}
\centering
\small
\begin{tabular}{lcc}
\toprule
& 2 layers/unit & 4 layers/unit \\
\midrule
learning rate & $1.282\times10^{-2}$ & $1.098\times10^{-3}$ \\
temperature start & 7.541 & 7.804 \\
temperature end fraction & $6.575\times10^{-3}$ & $5.329\times10^{-2}$ \\
logit scale start & 0.596 & 2.332 \\
logit scale ramp & 3.986 & 3.450 \\
prior strength & 5.103 & 2.859 \\
batch size & 16 & 16 \\
weight decay & $10^{-4}$ & $10^{-3}$ \\
regularization weight & 0 & 0 \\
hard (straight-through) sampling & False & False \\
\midrule
held-out first-unit MSE & $3.1183\times10^{-3}$ & $1.2917\times10^{-2}$ \\
minutes per trial & 2.54 & 5.04 \\
search wall-clock (h) & 4.2 & 8.4 \\
\bottomrule
\end{tabular}
\end{table}

\begin{figure}[h]
\centering
\includegraphics[width=0.62\linewidth]{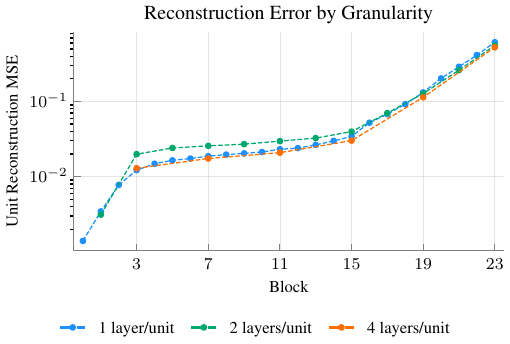}
\caption{\textbf{Four-layer units fit better than one-layer units at
five of the six shared blocks.} Per-unit reconstruction MSE by granularity on Qwen2.5-0.5B
at 2:4, mask stage only ($\downarrow$, log scale). Each point is one
unit, plotted at the last block it spans, where its error is measured:
every block at one layer per unit, every other at two, every fourth at
four. Series are comparable only at blocks where they coincide.}
\label{fig:granularity}
\end{figure}

\textbf{Compared like for like, four-layer units fit better than
one-layer units and two-layer units fit worse}, although mask learning
improves every unit at every granularity (24, 12, and 6 units). A unit's error
is measured at the output of the last block it spans, so the three
series align only there, and a per-series mean is not a valid
comparison: it averages different blocks, the finest granularity
samples shallow low-error blocks the coarse ones never measure, and
the means point the wrong way. The comparison therefore stands only at
the six blocks where all three series have a point
(Figure~\ref{fig:granularity}). There, two-layer units fit worse than
the control at the four shallower shared blocks and cross below it
only at the two deepest, blocks 19 and 23, a geometric-mean error
ratio of 1.194, while
four-layer units fit better everywhere except block 3, a geometric
mean of 0.912. The first unit is an outlier by construction: at four
layers learning removes nearly all of the span error of SparseGPT's
initialization, because the initialization selects masks layer by
layer and its errors compound uncorrected across the span, and the
first unit is also the only tuned one.

\textbf{End to end, the distributional metrics improve monotonically
with span length while accuracy stays flat} (Table~\ref{tab:gran-eval}; the
evaluation protocol and KL estimator of Appendix~\ref{app:pertask},
with the one-layer row being exactly the \oursmask row of
Table~\ref{tab:main}). KL divergence to the dense model falls on every
corpus and perplexity falls in step, while the eight-task average
moves by at most 0.45\% points, about the 0.4\% point standard error of an
eight-task average computed from the per-task standard errors of
Appendix~\ref{app:pertask}.

\textbf{Part of the gain is a tighter fit to the calibration data.} KL
on the calibration stream drops by 20.4\%, more than twice the
held-out drops quoted at the top of this section, so the ratio of C4
to calibration-stream KL, the memorization ratio of
Appendix~\ref{app:calib-study} computed here with the top-512
estimator rather than the exact one, rises from $1.35\times$ at one
layer per unit to $1.56\times$ at four. Longer spans thus convert part
of their extra freedom into fitting the calibration distribution.

\begin{table}[h]
\caption{Zero-shot accuracy and per-corpus perplexity and KL
divergence by block granularity on Qwen2.5-0.5B at 2:4, mask stage only.
Columns give the eight-task zero-shot average (\%, $\uparrow$),
perplexity, and KL divergence to the dense model ($\downarrow$;
nats/token, top-512 lower bound; protocol of
Appendix~\ref{app:pertask}). The one-layer row is the \oursmask entry of
Table~\ref{tab:main}. \textbf{KL divergence and perplexity fall monotonically with
span length, most on the calibration stream.} Retention, the share of dense accuracy kept, in parentheses: the mean over tasks of the per-task compressed-to-dense ratio.}
\label{tab:gran-eval}
\centering
\small
\begin{tabular}{lcccccc}
\toprule
& & \multicolumn{2}{c}{PPL ($\downarrow$)} & \multicolumn{3}{c}{KLD ($\downarrow$)} \\
\cmidrule(lr){3-4}\cmidrule(lr){5-7}
Layers/unit & Acc.\ ($\uparrow$) & WikiText-2 & C4 & WikiText-2 & C4 & Calib. \\
\midrule
Dense & 46.06 & 19.65 & 46.15 & -- & -- & -- \\
\midrule
1 (default) & 37.51 {\scriptsize(81\%)} & 30.99 & 74.53 & 0.4400 & 0.3654 & 0.2702 \\
2 & 37.95 {\scriptsize(82\%)} & 30.34 & 72.56 & 0.4201 & 0.3449 & 0.2360 \\
4 & \textbf{37.96} {\scriptsize(82\%)} & \textbf{29.97} & \textbf{71.28} & \textbf{0.4085} & \textbf{0.3344} & \textbf{0.2150} \\
\bottomrule
\end{tabular}
\end{table}

\textbf{The paper's default therefore stays at one layer per unit}:
the gain does not reach accuracy, and four limits keep it from
generalizing.
The study is mask-stage only, and the weight stage may exploit a
span-level target differently. It covers one model and one pattern,
Qwen2.5-0.5B at 2:4, whose activations fit on-device and whose
four-layer spans are still a small problem; at 7B and beyond the
memory and optimization pictures may both change. The search budgets
are unmatched, 343 trials behind the default recipe against 100 per
searched granularity. And the downstream signal is flat: Qwen2.5-0.5B is the
least capable model in our suite, its compressed accuracy sits close
to chance, and at this scale the task suite is too noisy to confirm or
deny an 8\% KL movement, which is why the gain shows in KL divergence
and perplexity instead; larger models may respond differently. The
finer direction, solving the attention projections and the MLP as
separate units, was not run and remains open. On the one model tested,
coarser spans lower KL divergence slightly at nearly equal memory.

\section{\texorpdfstring{Per-Block Reconstruction Error}{Per-Block Reconstruction Error}}
\label{app:block-mse}

\begin{figure}[t]
\centering
\includegraphics[width=\linewidth]{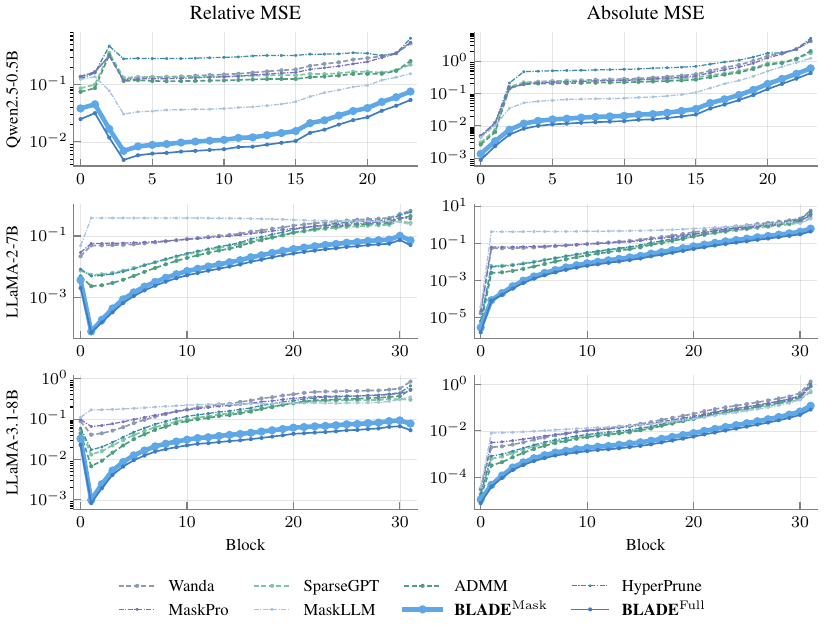}
\caption{Per-block reconstruction error at 2:4 on the non-reasoning
models, scored on the shared calibration set ($\downarrow$, log scale).
One row per model; relative MSE on the left, absolute MSE on the
right, block index on the x axis. Markers are measured blocks; lines
only connect them. Each marker scores one checkpoint of
Table~\ref{tab:main} on the same 4{,}096 SlimPajama sequences, the
calibration set of the \ours{} and one-shot runs, so the comparison is in-sample for
\ours{} and the one-shot methods. Dashed lines are the one-shot methods (Wanda,
SparseGPT, ADMM), thin dash-dotted
lines the learned-mask baselines (HyperPrune, MaskPro, MaskLLM), and
solid lines \oursmask{} and \oursfull{}.
\textbf{\oursfull{} is lowest on every block of all three models,
and \oursmask{} second.}}
\label{fig:block-mse-24}
\end{figure}

\begin{figure}[t]
\centering
\includegraphics[width=\linewidth]{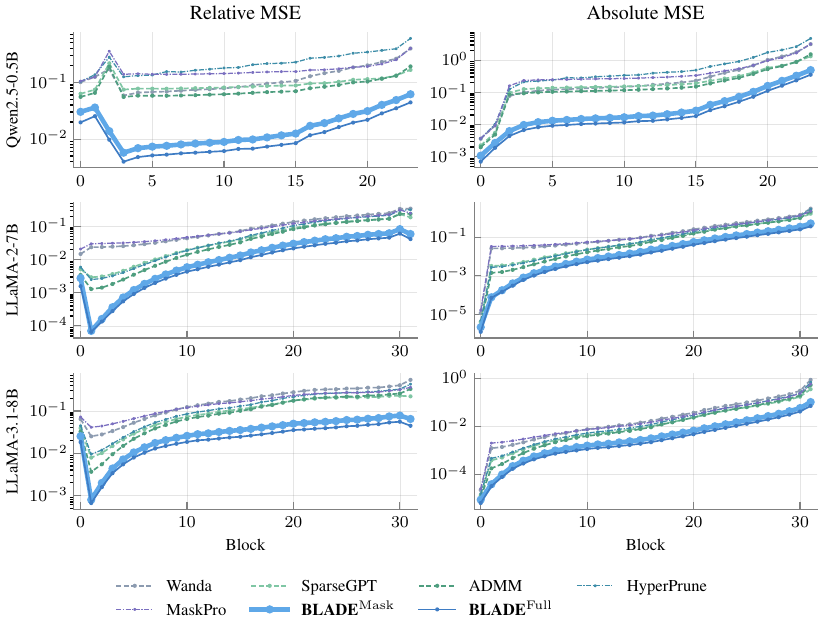}
\caption{Per-block reconstruction error at 4:8 on the non-reasoning
models, scored on the shared calibration set ($\downarrow$, log scale).
Layout, estimator, and line styles as in Figure~\ref{fig:block-mse-24}:
one row per model, relative MSE left and absolute MSE right against
block index, every checkpoint scored on the same 4{,}096
SlimPajama sequences, in-sample for \ours{} and the one-shot methods. MaskLLM has no
4:8 masks. \textbf{\oursfull{} is lowest on every block of all
three models.}}
\label{fig:block-mse-48}
\end{figure}

\begin{figure}[t]
\centering
\includegraphics[width=\linewidth]{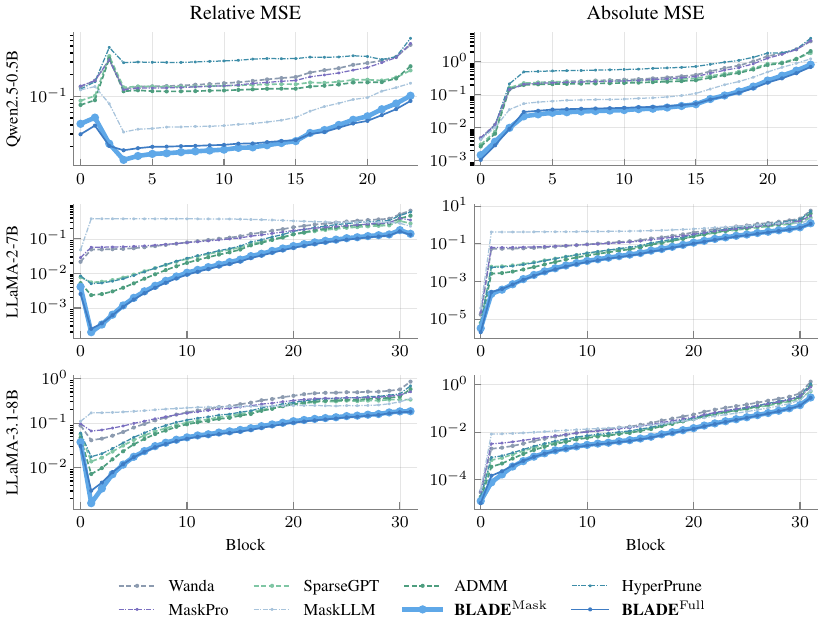}
\caption{Per-block reconstruction error at 2:4 on the
non-reasoning models, scored on held-out sequences
($\downarrow$, log scale). Layout and line styles as in
Figure~\ref{fig:block-mse-24}, with every checkpoint scored on 4{,}096
held-out SlimPajama sequences that no method calibrated on. Against the
shared calibration set, every baseline's curve is nearly unchanged and both
\ours{} curves rise, \oursfull{} more. \textbf{Both \ours{} variants stay
below every baseline on every block, while \oursmask{} and \oursfull{}
nearly coincide.}}
\label{fig:block-mse-heldout-24}
\end{figure}

\begin{figure}[t]
\centering
\includegraphics[width=\linewidth]{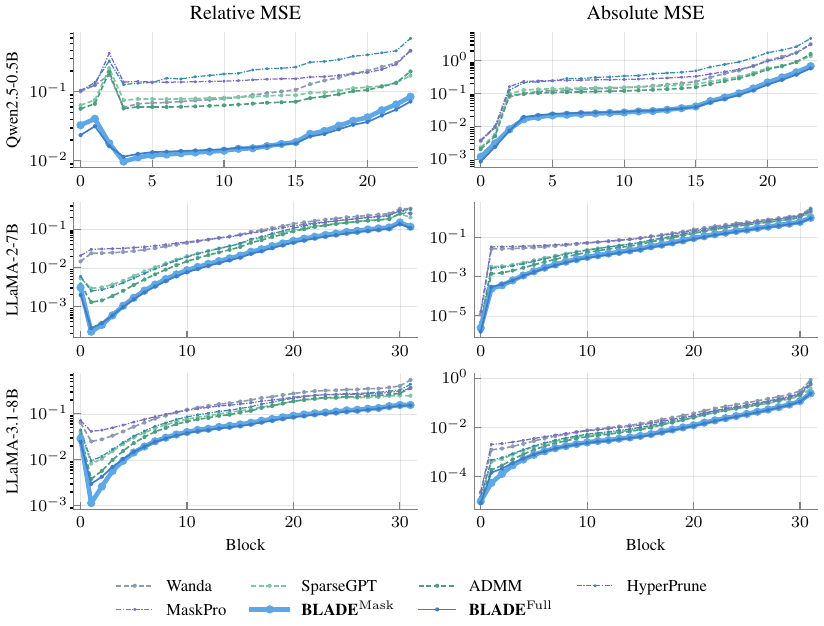}
\caption{Per-block reconstruction error at 4:8 on the
non-reasoning models, scored on held-out sequences
($\downarrow$, log scale). Layout, sample set, and line styles as in
Figure~\ref{fig:block-mse-heldout-24}; MaskLLM has no 4:8 masks.
\textbf{Both \ours{} variants stay below every baseline on every
block.}}
\label{fig:block-mse-heldout-48}
\end{figure}

\begin{figure}[t]
\centering
\includegraphics[width=\linewidth]{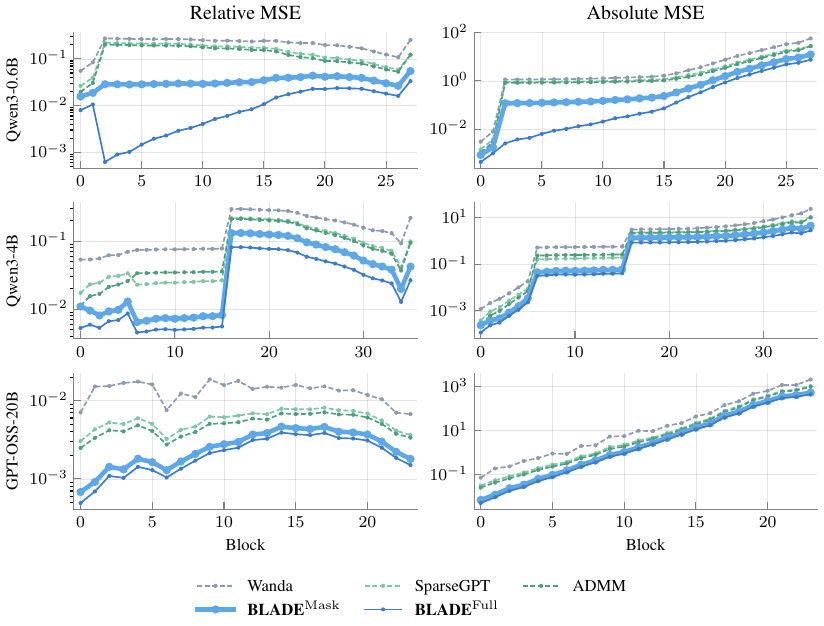}
\caption{Per-block reconstruction error at 2:4 on the reasoning
models ($\downarrow$, log scale). Layout and line styles as in
Figure~\ref{fig:block-mse-24}, with one row per model (Qwen3-0.6B,
Qwen3-4B, GPT-OSS-20B); the scoring sets are those of
Figure~\ref{fig:block-mse-reasoning}. \textbf{\oursfull{} is lowest on every block of
every model.}}
\label{fig:block-mse-reasoning-24}
\end{figure}

\begin{figure}[t]
\centering
\includegraphics[width=\linewidth]{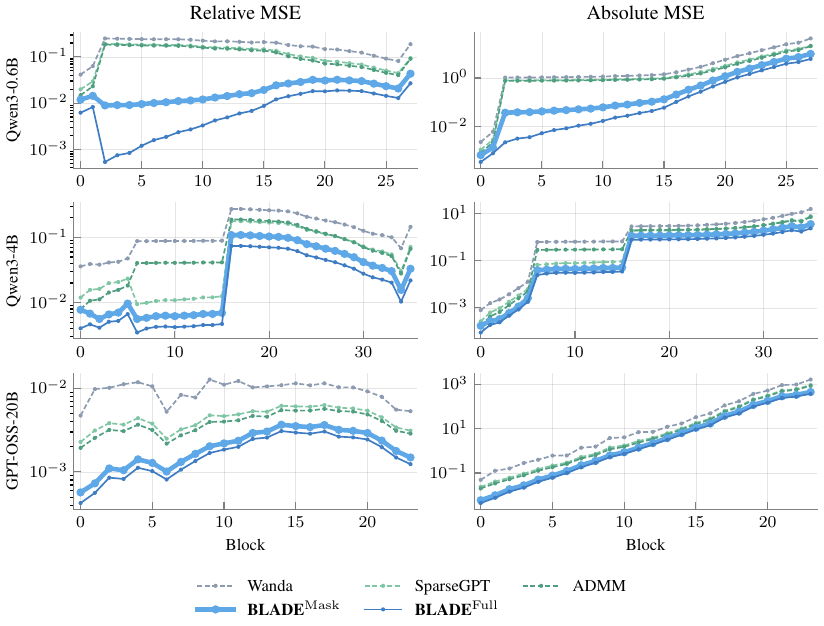}
\caption{Per-block reconstruction error at 4:8 on the reasoning
models ($\downarrow$, log scale). Layout and line styles as in
Figure~\ref{fig:block-mse-24}: one row per model (Qwen3-0.6B, Qwen3-4B,
GPT-OSS-20B), relative MSE left and absolute MSE right against block
index. The Qwen3 rows score every checkpoint on the first 128 windows
of the model's own calibration corpus, in-sample for every method. The
GPT-OSS-20B row comes from the per-block check of each compression run;
its runs use the layer-wise target, so its errors are each block's own rather than drift
from the dense model. \textbf{\oursfull{} is lowest on every block of
every model.}}
\label{fig:block-mse-reasoning}
\end{figure}

\ours{} optimizes a block-local reconstruction objective
(Section~\ref{sec:method-block}), so the error of each compressed
block is the quantity both of its stages are built to lower. Measured
block by block, it shows where each method's error enters, how it
compounds with depth, and whether each stage lowers the objective it
optimizes, none of which the aggregate quality metrics of
Table~\ref{tab:main} can show. On every model,
\textbf{\oursfull{} has the lowest error of every method on every
block of the sample set its stages were fitted on}
(Figures~\ref{fig:block-mse-24} and~\ref{fig:block-mse-48},
\ref{fig:block-mse-reasoning-24}, and~\ref{fig:block-mse-reasoning}).
On held-out sequences that no method calibrated on, both \ours{}
variants still sit below every baseline on every block, by about half
the in-sample margin, and the weight stage's gain largely disappears
(Figures~\ref{fig:block-mse-heldout-24}
and~\ref{fig:block-mse-heldout-48}). The section first fixes the
estimator and the sample sets behind the curves, then reports
the ordering on the shared calibration set, the held-out
comparison, the reasoning models, and the
series the figures lack, and closes on why per-block error is the
objective rather than the outcome.

Every curve on the non-reasoning and Qwen3 models
comes from one evaluation that scores each compressed checkpoint on
the same sample set: the compressed block's output against the
dense model's output at that block, over all tokens and hidden
dimensions, reduced in \texttt{fp32}. The relative error is the
mean squared error (MSE) divided by the mean square of that reference
output. The inputs are each method's own compressed stream, so
block $i$ carries the error inherited from blocks $0$ to $i-1$ of that
method, while the reference runs on the dense stream, the target
\ours{} trains on. \ours's own in-loop mask loss is a different
estimator, 512 samples in \texttt{bfloat16}, and is not what the
figures plot.

The \textbf{shared calibration set} is in-sample for \ours{} and the one-shot methods: it
holds the 4{,}096 SlimPajama sequences of 2{,}048 tokens that the
\ours{} and one-shot runs calibrated on, while MaskPro and HyperPrune
calibrated on their own budgets, and MaskLLM's
released masks on their authors' original data
(Appendix~\ref{app:setup-calib}). The \textbf{held-out set} removes that
advantage: 4{,}096 held-out SlimPajama sequences that no method
calibrated on, drawn and cropped the same way.
On Qwen3-0.6B and Qwen3-4B every method calibrated on the
model's own corpus of 1{,}024 windows of 16{,}384 tokens, and the
curves score the first 128 of those windows, so that set is in-sample
for every method alike.

Each method contributes one value per block from a single run,
taken at the point in its pipeline that the method's name denotes.
The one-shot methods contribute the block as saved, pruned and,
for SparseGPT and ADMM, weight-updated; MaskPro, HyperPrune, and
MaskLLM contribute their checkpoints of Table~\ref{tab:main}.
\oursmask{} contributes its own checkpoint, dense weights under the
learned mask, on every model but GPT-OSS-20B.
\oursfull{} contributes the block after the weight stage.

On the shared calibration set, \oursfull{} reaches the lowest
error of all eight methods on every one of the 176 blocks, in relative
and in absolute MSE (Figures~\ref{fig:block-mse-24}
and~\ref{fig:block-mse-48}), and \oursmask{} is second on every block.
The weight stage removes 26\% to 31\% of the mask stage's error in
every cell, and the best baseline's geometric-mean error is
$4.0\times$ to $7.4\times$ \oursfull's. That baseline is ADMM in five of
the six cells; MaskLLM is the exception on Qwen2.5-0.5B at 2:4.

\textbf{No learned-mask baseline reaches \oursmask{} on any block},
and their position among the one-shot methods depends on the model.
HyperPrune is the closest of the three on both LLaMA models,
between SparseGPT and Wanda, but the highest of all methods on Qwen2.5-0.5B. MaskPro sits
between SparseGPT and Wanda on the LLaMA models, level with Wanda on
LLaMA-2-7B at 4:8. MaskLLM's released
masks span the widest range: the best baseline on Qwen2.5-0.5B, the
worst method on LLaMA-2-7B at $38\times$ \oursfull's error. Because
\ours{} was fitted to the scored sequences, part of every
gap in this paragraph and the last may be fit to those sequences, which
the held-out set tests.

\textbf{On held-out sequences the gap to every baseline about
halves but holds on every block}: both \ours{} variants sit below all
baselines on all 176 blocks (Figures~\ref{fig:block-mse-heldout-24}
and~\ref{fig:block-mse-heldout-48}). The baselines' geometric-mean
relative MSE moves by at most 6.6\% between the two sets, the one-shot
methods included, though they calibrated on the shared set, whereas \oursfull's
error rises $2.0\times$ to $2.3\times$ and
\oursmask's $1.5\times$ to $1.7\times$, so the best baseline's error
falls from $4.0\times$ to $7.4\times$ \oursfull's in-sample to
$1.9\times$ to $3.8\times$ held out. The in-sample comparison
therefore overstates \ours's advantage by about a factor of two, and
the held-out one is the fair measure.

The weight stage's gain is mostly fit to the calibration
sequences. Held out, \oursmask's geometric-mean error is $0.98\times$
to $1.11\times$ \oursfull's, against $1.36\times$ to $1.45\times$
in-sample, and \oursfull{} is the lower of the two on 139 of the 176
blocks; on Qwen2.5-0.5B at 2:4 and LLaMA-3.1-8B at 4:8 \oursmask{} is
lower in geometric mean, with \oursfull{} 2.1\% and 0.4\% above it. This matches the
memorization the calibration-size study measures in held-out KL
divergence (Appendix~\ref{app:calib-study}).

In absolute terms the error of every method grows with depth,
as expected when each block inherits the compounded error of its own
compressed stream, while the relative error grows more slowly, since
the dense block's output scale grows with depth as well
(Figures~\ref{fig:block-mse-24} and~\ref{fig:block-mse-48}, right
against left columns; the held-out figures agree).

\textbf{The Qwen3 models repeat the non-reasoning ordering}:
scored on their own calibration corpus, \oursfull{} has the lowest
error on every one of the 128 blocks at both patterns, and \oursmask{}
sits below every one-shot method on every block
(Figures~\ref{fig:block-mse-reasoning-24}
and~\ref{fig:block-mse-reasoning}). The best one-shot method's
geometric-mean error is $15.9\times$ to $16.5\times$ \oursfull's on
Qwen3-0.6B and $2.7\times$ to $3.5\times$ on Qwen3-4B, and the weight stage
removes 66\% to 77\% of the mask stage's error on Qwen3-0.6B and 32\%
to 36\% on Qwen3-4B. Every method calibrated on these windows, so this
comparison is in-sample for all of them alike.

On GPT-OSS-20B, the per-block check of each compression run places
both \ours{} variants below SparseGPT and ADMM on every block at both
patterns (Figures~\ref{fig:block-mse-reasoning-24}
and~\ref{fig:block-mse-reasoning}, bottom rows), and Wanda above every
other method on every block. The experts-only weight stage of
Appendix~\ref{app:gptoss-weight-stage} lowers \oursmask's error on
every block, by 18\% in geometric mean at both patterns, a
comparison within one \oursfull{} run, whose \oursmask{} curve is that
run's own mask stage. The check scores the \ours{} runs on a
seeded random 512 of their 4{,}096 calibration windows and the
one-shot runs on the first 32 of their 4{,}096, and every GPT-OSS-20B
run scores each block against the uncompressed block on the same
compressed input, so these are each block's own errors rather than
drift from the dense model. The one-shot runs route calibration
tokens through all experts, and the \ours{} runs through the router's
choice.

Some series are absent. MaskLLM has released masks at 2:4 only,
so the 4:8 figures lack it. The reasoning-model figures show no
learned-mask baseline: MaskPro and HyperPrune were run on the Qwen3
models for the cost comparison of Appendix~\ref{app:cost-study} only,
and we did not measure their per-block error.

\textbf{Per-block reconstruction error is the optimization
objective, not the downstream outcome.} MaskLLM, whose masks are
trained end to end rather than block by block, has the best 2:4 KL
divergence on all three models in Table~\ref{tab:main}, yet the highest
per-block error of any method on LLaMA-2-7B, $19.5\times$ \oursfull's
on the held-out set. The joint-optimization study
(Appendix~\ref{app:joint-study}) and the calibration-size study
(Appendix~\ref{app:calib-study}) both show lower reconstruction error
coexisting with a worse model, so the ordering in these figures does
not by itself order the models. On Qwen3-4B at
4:8, \oursmask's block error is $2.5\times$ below ADMM's, yet both reach
60.0\% thinking-mode accuracy
(Table~\ref{tab:reasoning-main}).
In short, \oursfull{} has the lowest per-block reconstruction
error on every block of the set it was fitted on, on every
reasoning model, and both \ours{} variants stay below every
baseline on held-out sequences, by about half the in-sample margin,
where the weight stage adds little.

\section{\texorpdfstring{{MaskPro Reproduction}}{MaskPro Reproduction}}
\label{app:maskpro-repro}

The MaskPro rows of Table~\ref{tab:main} are our own reproduction of
\citet{sun2025maskpro}. MaskPro lands close to the SparseGPT baseline,
and the reproduction's main lesson concerns cost rather than quality:
\textbf{MaskPro's learning rate does not transfer across models, so
every new model needs its own search at full training cost}. We
describe what we ran, where we departed from the release, the
learning-rate search, its cost, and the results, in the same order as
the HyperPrune reproduction of Appendix~\ref{app:hyperprune-repro}.

We run the authors' official implementation under \ours's conditions:
on the three non-reasoning models at 2:4 and 4:8,
calibrated on the same corpus as every method we train with the same
sampling policy (Appendix~\ref{app:setup-calib}), with the masked layer set
verified to match our compression recipes module for module, and the
resulting checkpoints evaluated through the identical pipeline.
Following the paper's own prescription, each run learns mask logits
over frozen dense weights, initialized from the mask of a SparseGPT
run at its standard 128-sequence recipe, as the official release
recommends (it extracts the mask as the nonzero weights of a SparseGPT
or Wanda checkpoint), and then trains on the paper's headline budget of
320{,}000 sequences of 128 tokens (batch 32, 10{,}000 steps) with
logit magnitude $C=10$ and smoothing $\alpha=0.99$; the repository's
512-sequence default is one point of the paper's ablation, not its
headline configuration.

We depart from the release only where running this suite
requires it, and check each departure against the released
arithmetic. The released code is hard-wired to LLaMA-2-7B at 2:4.
Its policy-gradient step implements the closed form
of the $N{=}2$ case only, so no 4:8 masks can be produced from it; we
implemented the paper's general-$N$ estimator as a subset dynamic
program and verified it against brute-force enumeration over orderings
to $4\times10^{-15}$ relative error, and against the released closed
form at 2:4 to $1.2\times10^{-16}$, so the 2:4 runs compute what
the release computes to machine precision. The model, data-type, and layer-targeting
generalizations carry their own checks, and every run starts by
confirming that the freshly installed SparseGPT mask reproduces its
recorded baseline loss exactly. Two divergence guards abort an
already-destroyed run without altering the update. The one departure
that changes a hyperparameter is the learning rate, for the reason
the next paragraph gives.

MaskPro's learning rate is where the reproduction becomes expensive,
because the configuration of one model does not carry to the next.
For LLaMA-2-7B we use the exact configuration available in the
authors' code base, and it trains as intended. For LLaMA-3.1-8B we
began from the configuration the authors provide for LLaMA-3-8B to
test whether it transfers, and it does not: over a full run its
learning rate leaves the mask essentially unchanged, doubling it
trains at both patterns, and doubling it again destroys the run. On
Qwen2.5-0.5B the published grid fails at the other end, since its
smallest rate already diverges and only a much smaller rate trains
well at both patterns. The usable learning rate therefore spans 3 to
100 across three models, and \textbf{on each model at most a factor of
ten separates a run that learns nothing from one that is destroyed}.

Each point of that search is expensive, because MaskPro trains
the whole model at once. One training run costs nine to eleven hours at the 7B to 8B
scale (0.6 hours on the 0.5B), so bracketing even the single
learning-rate axis costs days per model; the logit magnitude $C$ and
smoothing $\alpha$ therefore keep the paper's values.

Memory is global for the same reason: MaskPro holds one
\texttt{fp32} logit per masked weight for the whole model at once.
\textbf{Its measured peak allocated GPU memory on LLaMA-2-7B is
55.5\,GiB, against 10.2\,GiB for \ours's block-local peak at 2:4}
(Table~\ref{tab:cost}), and it grows with the model:
GPT-OSS-20B requires roughly 128\,GiB of logits, masks, and weights,
which exceeds the 96\,GiB device of the other runs and needs either a
larger accelerator or sharding across devices.

With the searched learning rates, MaskPro lands near or below the SparseGPT
baseline: \textbf{its eight-task average is within 1\% point of
SparseGPT's on LLaMA-2-7B at both patterns, 1.1\% to 2.4\% points below
it on the other two models, and below
\oursmask's in every cell} (Tables~\ref{tab:pertask-qwen}
to~\ref{tab:pertask-llama31}). A wider per-model search might improve
MaskPro's rows and is untested here.

That per-model search is the cost the optimizer study of
Section~\ref{sec:abl-mask-opt} addresses: \textbf{a mask-learning
recipe whose hyperparameters do not transfer across models must be
re-searched at full training cost on every new model, whereas \ours
tunes once per pattern on a single block of the smallest model and
transfers the winners to the other models unchanged}.

\section{\texorpdfstring{{HyperPrune Reproduction}}{HyperPrune Reproduction}}
\label{app:hyperprune-repro}

The HyperPrune rows of Table~\ref{tab:main} are our own reproduction of
\citet{sun2026hyperprune}. In contrast to MaskPro
(Appendix~\ref{app:maskpro-repro}), \textbf{HyperPrune ships identical
hyperparameters for the models it supports and trains in minutes}, so neither
transfer nor cost limits it; its quality matches the SparseGPT
baseline within noise on the two LLaMA models and stays below \oursmask{}
everywhere. We describe what we ran, where we departed from the
release, hyperparameter transfer, cost, and the results, in the same
order as the MaskPro reproduction.

We run the authors' official implementation under the same
conditions as every other method, with the resulting checkpoints
evaluated through the identical pipeline. As shipped, the method refines a SparseGPT prior in three
stages: the one-shot masks are computed and propagated layer by layer
with Optimal Brain Surgeon weight compensation, a small shared hypernetwork (135{,}686
parameters) is pretrained to imitate the prior's per-group choices,
and the hypernetwork is then fine-tuned layer by layer against
cascaded per-projection reconstruction error. All three stages run
with the shipped recipe at its own 128-sequence calibration budget.

We depart from the shipped method in two places and otherwise
only extend the code without changing its arithmetic. The
calibration corpus is ours, the
same one every other method uses, and every decoder layer is pruned,
since the shipped default keeps the first two layers dense and lands
at 46.9\% sparsity rather than a true 50\%, which would not be
comparable to the other rows.
The release supports 2:4 only and hard-codes the four-wide group and its
$\binom{4}{2}=6$-pattern space throughout, in the mask views, the
prior-bias one-hot, and the supervised cross-entropy; we generalized
these to $N{:}M$, where 4:8 raises the pattern space to
$\binom{8}{4}=70$ classes. Running beyond the LLaMA family
needed two further fixes, a bias data-type cast in the reconstruction
path that fires on any model whose linear layers carry biases, and
explicit architecture adapters; neither changes the shipped method's
arithmetic.

Hyperparameter transfer is trivial for this method, by construction.
For LLaMA-2-7B we run the exact configuration available in the
authors' code base; for LLaMA-3.1-8B we started from their LLaMA-3-8B
configuration to test whether its hyperparameters transfer, and found
the question vacuous: the two shipped configurations are byte
identical in every hypernetwork and training hyperparameter, so there is
nothing model-specific to transfer, and the same shared recipe (with
the two deviations above) also produced the Qwen2.5-0.5B checkpoint.

Each run is also cheap, because the method trains only a small
hypernetwork on a small calibration budget: one run takes 4 to 25
minutes per model on one GPU within 2.6 to 10.9\,GB of peak allocated
memory.

HyperPrune's learned masks match the one-shot baseline on the two LLaMA models but not on
Qwen2.5-0.5B: \textbf{on LLaMA-2-7B and LLaMA-3.1-8B its eight-task average
is within noise of SparseGPT's, 0.6\% points below to 0.2\% points above},
on Qwen2.5-0.5B it falls below that baseline, and it stays below
\oursmask{} in every cell (Tables~\ref{tab:pertask-qwen}
to~\ref{tab:pertask-llama31}).

One cell is anomalous and reported as measured: the Qwen2.5-0.5B 4:8
model scores below its own 2:4 counterpart (eight-task average 30.64\%
against 32.23\%, with WikiText-2 perplexity also worse,
Table~\ref{tab:corpus-qwen}), although 4:8 is the weaker constraint
and every other method improves from 2:4 to 4:8. The checkpoint
verifies as a valid 4:8 pattern, which points at that training run
rather than at the evaluation.

HyperPrune therefore avoids MaskPro's per-model search, because its
recipe is shared across models, but \textbf{the shared recipe stays
below \oursmask{} on every model and pattern}.

\section{\texorpdfstring{{Per-Task and Per-Corpus Results}}{Per-Task and Per-Corpus Results}}
\label{app:pertask}

This appendix backs every aggregated column of
Table~\ref{tab:main} with the values it averages, so that each average
can be traced to its tasks and corpora. It first states the
evaluation protocol and three points that need care, then gives
per-task zero-shot accuracies (Tables~\ref{tab:pertask-qwen}
to~\ref{tab:pertask-llama31}), per-corpus perplexity and KL divergence
including the calibration stream (Tables~\ref{tab:corpus-qwen}
to~\ref{tab:corpus-llama31}), the agreement of our harness with
PATCH's published numbers (Table~\ref{tab:patch-agreement}), and the
per-task table of the prior-mask ablation
(Table~\ref{tab:pertask-prior}). It closes with the average accuracy
retention that condenses the per-task tables
(Table~\ref{tab:retention-nonreasoning}).

Every number comes from one evaluation job per checkpoint on a single
NVIDIA RTX PRO 6000 GPU in \texttt{bfloat16} \citep{kalamkar2019study},
with \texttt{lm-evaluation-harness v0.4.10} on
\texttt{torch v2.13.0+cu130} and \texttt{transformers v5.15.1}.
The eight downstream tasks are MMLU \citep{hendrycks2021mmlu}, PIQA
\citep{bisk2020piqa}, ARC-Easy and ARC-Challenge \citep{clark2018arc},
WinoGrande \citep{sakaguchi2020winogrande}, OpenBookQA
\citep{mihaylov2018obqa}, RACE \citep{lai2017race}, and HellaSwag
\citep{zellers2019hellaswag}. They run zero-shot
with each task's \texttt{lm-evaluation-harness} defaults, full task sets, and no chat
template; scoring is deterministic log-likelihood, so the standard
errors the per-task tables report alongside each accuracy
(0.35\% to 2.1\% points per task)
are sampling error over task examples rather than seed variance. Perplexity is word perplexity over
2{,}048-token windows for every model regardless of its native context
length, on the full WikiText-2 test split and the first 2{,}000 documents
of the C4 English validation split; KL divergence, below, scores
the first 4{,}096 documents of the same split.

KL divergence is measured as KL(dense $\|$ compressed) in nats per
token against a per-family capture of the dense model's top-512
next-token log-probabilities plus one tail bucket for the remaining
mass; coarsening is monotone under KL, so every reported value is a
lower bound. The captured mass tracks vocabulary size, from roughly
0.96 on Qwen2.5 (152k vocabulary) to 0.99 on LLaMA-2 (32k), with the
per-corpus values in each table's caption; where coverage falls below
0.99, sub-percent gaps between adjacent methods lie within the bound's
error budget, while the ordering of methods within a family is
unaffected, since they all score the same capture. The ablation studies of
Appendices~\ref{app:calib-study} and~\ref{app:joint-study} use the
exact full-vocabulary estimator instead; the two agree closely but are
not interchangeable.

KL divergence is scored on three corpora, and only the two held-out
ones enter Table~\ref{tab:main}. The corpora are the
full WikiText-2 test split, the first 4{,}096 documents of the C4
English validation split, and the exact SlimPajama calibration stream of the
compression runs (4{,}096 sequences of 2{,}048 tokens, seed 0).
\textbf{The calibration stream favors the \ours{} models by
construction}, since it is the distribution they calibrate on while
MaskLLM's released masks were trained on other data, which is why
Table~\ref{tab:main} averages only the two held-out corpora.

Three points need care when reading the tables. MaskLLM rows exist only at 2:4, because no
original 4:8 masks were released. HyperPrune 4:8 rows come from our $N{:}M$ extension of the
2:4-only release, and the Qwen2.5-0.5B 4:8 cell is anomalous: it
scores below its own 2:4 row although 4:8 is the weaker constraint;
the checkpoint verifies as a valid 4:8 pattern and the row is reported as
measured (Appendix~\ref{app:hyperprune-repro}). Finally,
\textbf{LLaMA-2-7B at 4:8 is the one cell where \oursfull{} does not
dominate \oursmask{} on every metric}: perplexity on both held-out
corpora and WikiText-2 KL divergence regress, while C4 and calibration
KL divergence and the eight-task average improve
(Tables~\ref{tab:pertask-llama2} and~\ref{tab:corpus-llama2}).

\begin{table}[h]
\caption{Per-task zero-shot accuracy of each method on Qwen2.5-0.5B at 2:4
and 4:8. Each entry is accuracy (\%, $\uparrow$)
with the evaluation harness's sampling standard error. Retention, the share of dense accuracy kept, in parentheses; for Avg.\ it is the mean over tasks of the per-task ratio. Per task and pattern, the best compressed method is in bold and the second best underlined. \textbf{On Qwen2.5-0.5B \oursfull{} has the highest eight-task
average at 4:8, and at 2:4 MaskLLM's released mask leads it by
0.18\% points.}}
\label{tab:pertask-qwen}
\centering
\footnotesize
\setlength{\tabcolsep}{4.5pt}
\begin{tabular}{llcccc}
\toprule
& Method & \taskname{ARC-C} & \taskname{ARC-E} & \taskname{HellaSwag} & \taskname{MMLU} \\
\midrule
 & Dense & 29.35\,{\scriptsize$\pm$1.33} & 64.69\,{\scriptsize$\pm$0.98} & 40.59\,{\scriptsize$\pm$0.49} & 47.23\,{\scriptsize$\pm$0.41} \\
\midrule
 & Wanda & 18.26\,{\scriptsize$\pm$1.13} {\tiny(62\%)} & 42.59\,{\scriptsize$\pm$1.01} {\tiny(66\%)} & 29.01\,{\scriptsize$\pm$0.45} {\tiny(71\%)} & 23.00\,{\scriptsize$\pm$0.35} {\tiny(49\%)} \\
 & SparseGPT & 18.34\,{\scriptsize$\pm$1.13} {\tiny(63\%)} & 44.61\,{\scriptsize$\pm$1.02} {\tiny(69\%)} & 30.59\,{\scriptsize$\pm$0.46} {\tiny(75\%)} & 22.93\,{\scriptsize$\pm$0.35} {\tiny(49\%)} \\
 & ADMM & 20.99\,{\scriptsize$\pm$1.19} {\tiny(72\%)} & 47.85\,{\scriptsize$\pm$1.03} {\tiny(74\%)} & 31.49\,{\scriptsize$\pm$0.46} {\tiny(78\%)} & 22.90\,{\scriptsize$\pm$0.35} {\tiny(48\%)} \\
 & HyperPrune & 17.92\,{\scriptsize$\pm$1.12} {\tiny(61\%)} & 39.69\,{\scriptsize$\pm$1.00} {\tiny(61\%)} & 28.72\,{\scriptsize$\pm$0.45} {\tiny(71\%)} & 22.90\,{\scriptsize$\pm$0.35} {\tiny(48\%)} \\
 & MaskPro & 18.60\,{\scriptsize$\pm$1.14} {\tiny(63\%)} & 41.08\,{\scriptsize$\pm$1.01} {\tiny(64\%)} & 29.04\,{\scriptsize$\pm$0.45} {\tiny(72\%)} & 23.06\,{\scriptsize$\pm$0.36} {\tiny(49\%)} \\
 & MaskLLM & \underline{24.06}\,{\scriptsize$\pm$1.25} {\tiny(82\%)} & \textbf{56.44}\,{\scriptsize$\pm$1.02} {\tiny(87\%)} & \textbf{35.41}\,{\scriptsize$\pm$0.48} {\tiny(87\%)} & \textbf{24.98}\,{\scriptsize$\pm$0.36} {\tiny(53\%)} \\
\oursrow \cellcolor{white} & \oursmask & 21.93\,{\scriptsize$\pm$1.21} {\tiny(75\%)} & 53.20\,{\scriptsize$\pm$1.02} {\tiny(82\%)} & 33.26\,{\scriptsize$\pm$0.47} {\tiny(82\%)} & 22.94\,{\scriptsize$\pm$0.35} {\tiny(49\%)} \\
\ourssep
\oursrow \cellcolor{white}\multirow{-8}{*}{2:4} & \oursfull & \textbf{24.23}\,{\scriptsize$\pm$1.25} {\tiny(83\%)} & \underline{55.93}\,{\scriptsize$\pm$1.02} {\tiny(86\%)} & \underline{34.44}\,{\scriptsize$\pm$0.47} {\tiny(85\%)} & \underline{23.16}\,{\scriptsize$\pm$0.36} {\tiny(49\%)} \\
\midrule
 & Wanda & 20.90\,{\scriptsize$\pm$1.19} {\tiny(71\%)} & 47.90\,{\scriptsize$\pm$1.03} {\tiny(74\%)} & 31.10\,{\scriptsize$\pm$0.46} {\tiny(77\%)} & \underline{25.16}\,{\scriptsize$\pm$0.37} {\tiny(53\%)} \\
 & SparseGPT & 20.39\,{\scriptsize$\pm$1.18} {\tiny(69\%)} & 50.84\,{\scriptsize$\pm$1.03} {\tiny(79\%)} & 32.40\,{\scriptsize$\pm$0.47} {\tiny(80\%)} & 23.71\,{\scriptsize$\pm$0.36} {\tiny(50\%)} \\
 & ADMM & 22.61\,{\scriptsize$\pm$1.22} {\tiny(77\%)} & 52.27\,{\scriptsize$\pm$1.02} {\tiny(81\%)} & 33.00\,{\scriptsize$\pm$0.47} {\tiny(81\%)} & 24.16\,{\scriptsize$\pm$0.36} {\tiny(51\%)} \\
 & HyperPrune & 18.34\,{\scriptsize$\pm$1.13} {\tiny(62\%)} & 32.53\,{\scriptsize$\pm$0.96} {\tiny(50\%)} & 27.38\,{\scriptsize$\pm$0.45} {\tiny(67\%)} & 22.93\,{\scriptsize$\pm$0.35} {\tiny(49\%)} \\
 & MaskPro & 20.31\,{\scriptsize$\pm$1.18} {\tiny(69\%)} & 46.34\,{\scriptsize$\pm$1.02} {\tiny(72\%)} & 30.92\,{\scriptsize$\pm$0.46} {\tiny(76\%)} & \textbf{25.62}\,{\scriptsize$\pm$0.37} {\tiny(54\%)} \\
\oursrow \cellcolor{white} & \oursmask & \underline{23.63}\,{\scriptsize$\pm$1.24} {\tiny(81\%)} & \underline{56.44}\,{\scriptsize$\pm$1.02} {\tiny(87\%)} & \underline{34.58}\,{\scriptsize$\pm$0.47} {\tiny(85\%)} & 23.96\,{\scriptsize$\pm$0.36} {\tiny(51\%)} \\
\ourssep
\oursrow \cellcolor{white}\multirow{-7}{*}{4:8} & \oursfull & \textbf{25.77}\,{\scriptsize$\pm$1.28} {\tiny(88\%)} & \textbf{58.12}\,{\scriptsize$\pm$1.01} {\tiny(90\%)} & \textbf{35.83}\,{\scriptsize$\pm$0.48} {\tiny(88\%)} & 23.14\,{\scriptsize$\pm$0.36} {\tiny(49\%)} \\
\bottomrule
\end{tabular}

\medskip
\begin{tabular}{llccccc}
\toprule
& Method & \taskname{OBQA} & \taskname{PIQA} & \taskname{RACE} & \taskname{WinoGrande} & \avgname{Avg.} \\
\midrule
 & Dense & 24.40\,{\scriptsize$\pm$1.92} & 70.29\,{\scriptsize$\pm$1.07} & 35.22\,{\scriptsize$\pm$1.48} & 56.75\,{\scriptsize$\pm$1.39} & 46.06 \\
\midrule
 & Wanda & 12.40\,{\scriptsize$\pm$1.48} {\tiny(51\%)} & 58.98\,{\scriptsize$\pm$1.15} {\tiny(84\%)} & 26.79\,{\scriptsize$\pm$1.37} {\tiny(76\%)} & 52.17\,{\scriptsize$\pm$1.40} {\tiny(92\%)} & 32.90 {\tiny(69\%)} \\
 & SparseGPT & 15.00\,{\scriptsize$\pm$1.60} {\tiny(61\%)} & 58.65\,{\scriptsize$\pm$1.15} {\tiny(83\%)} & 29.09\,{\scriptsize$\pm$1.41} {\tiny(83\%)} & \underline{53.51}\,{\scriptsize$\pm$1.40} {\tiny(94\%)} & 34.09 {\tiny(72\%)} \\
 & ADMM & 15.40\,{\scriptsize$\pm$1.62} {\tiny(63\%)} & 60.12\,{\scriptsize$\pm$1.14} {\tiny(86\%)} & 31.00\,{\scriptsize$\pm$1.43} {\tiny(88\%)} & 52.57\,{\scriptsize$\pm$1.40} {\tiny(93\%)} & 35.29 {\tiny(75\%)} \\
 & HyperPrune & 13.00\,{\scriptsize$\pm$1.51} {\tiny(53\%)} & 58.38\,{\scriptsize$\pm$1.15} {\tiny(83\%)} & 26.79\,{\scriptsize$\pm$1.37} {\tiny(76\%)} & 50.43\,{\scriptsize$\pm$1.41} {\tiny(89\%)} & 32.23 {\tiny(68\%)} \\
 & MaskPro & 12.40\,{\scriptsize$\pm$1.48} {\tiny(51\%)} & 58.27\,{\scriptsize$\pm$1.15} {\tiny(83\%)} & 25.55\,{\scriptsize$\pm$1.35} {\tiny(73\%)} & 53.35\,{\scriptsize$\pm$1.40} {\tiny(94\%)} & 32.67 {\tiny(68\%)} \\
 & MaskLLM & \underline{20.20}\,{\scriptsize$\pm$1.80} {\tiny(83\%)} & \textbf{66.59}\,{\scriptsize$\pm$1.10} {\tiny(95\%)} & 32.92\,{\scriptsize$\pm$1.45} {\tiny(93\%)} & 52.41\,{\scriptsize$\pm$1.40} {\tiny(92\%)} & \textbf{39.13} {\tiny(84\%)} \\
\oursrow \cellcolor{white} & \oursmask & 19.60\,{\scriptsize$\pm$1.78} {\tiny(80\%)} & 64.15\,{\scriptsize$\pm$1.12} {\tiny(91\%)} & \underline{33.01}\,{\scriptsize$\pm$1.46} {\tiny(94\%)} & 52.01\,{\scriptsize$\pm$1.40} {\tiny(92\%)} & 37.51 {\tiny(81\%)} \\
\ourssep
\oursrow \cellcolor{white}\multirow{-8}{*}{2:4} & \oursfull & \textbf{21.40}\,{\scriptsize$\pm$1.84} {\tiny(88\%)} & \underline{64.69}\,{\scriptsize$\pm$1.12} {\tiny(92\%)} & \textbf{33.40}\,{\scriptsize$\pm$1.46} {\tiny(95\%)} & \textbf{54.38}\,{\scriptsize$\pm$1.40} {\tiny(96\%)} & \underline{38.95} {\tiny(84\%)} \\
\midrule
 & Wanda & 14.40\,{\scriptsize$\pm$1.57} {\tiny(59\%)} & 60.88\,{\scriptsize$\pm$1.14} {\tiny(87\%)} & 27.37\,{\scriptsize$\pm$1.38} {\tiny(78\%)} & 52.96\,{\scriptsize$\pm$1.40} {\tiny(93\%)} & 35.08 {\tiny(74\%)} \\
 & SparseGPT & 17.40\,{\scriptsize$\pm$1.70} {\tiny(71\%)} & 61.04\,{\scriptsize$\pm$1.14} {\tiny(87\%)} & 30.24\,{\scriptsize$\pm$1.42} {\tiny(86\%)} & 52.09\,{\scriptsize$\pm$1.40} {\tiny(92\%)} & 36.02 {\tiny(77\%)} \\
 & ADMM & \underline{17.60}\,{\scriptsize$\pm$1.70} {\tiny(72\%)} & 61.48\,{\scriptsize$\pm$1.14} {\tiny(87\%)} & 32.15\,{\scriptsize$\pm$1.45} {\tiny(91\%)} & 52.96\,{\scriptsize$\pm$1.40} {\tiny(93\%)} & 37.03 {\tiny(79\%)} \\
 & HyperPrune & 12.40\,{\scriptsize$\pm$1.48} {\tiny(51\%)} & 56.26\,{\scriptsize$\pm$1.16} {\tiny(80\%)} & 24.88\,{\scriptsize$\pm$1.34} {\tiny(71\%)} & 50.36\,{\scriptsize$\pm$1.41} {\tiny(89\%)} & 30.64 {\tiny(65\%)} \\
 & MaskPro & 15.60\,{\scriptsize$\pm$1.62} {\tiny(64\%)} & 60.99\,{\scriptsize$\pm$1.14} {\tiny(87\%)} & 27.66\,{\scriptsize$\pm$1.38} {\tiny(79\%)} & 52.33\,{\scriptsize$\pm$1.40} {\tiny(92\%)} & 34.97 {\tiny(74\%)} \\
\oursrow \cellcolor{white} & \oursmask & \textbf{20.60}\,{\scriptsize$\pm$1.81} {\tiny(84\%)} & \underline{64.42}\,{\scriptsize$\pm$1.12} {\tiny(92\%)} & \underline{33.01}\,{\scriptsize$\pm$1.46} {\tiny(94\%)} & \textbf{55.41}\,{\scriptsize$\pm$1.40} {\tiny(98\%)} & \underline{39.01} {\tiny(84\%)} \\
\ourssep
\oursrow \cellcolor{white}\multirow{-7}{*}{4:8} & \oursfull & \textbf{20.60}\,{\scriptsize$\pm$1.81} {\tiny(84\%)} & \textbf{65.45}\,{\scriptsize$\pm$1.11} {\tiny(93\%)} & \textbf{34.26}\,{\scriptsize$\pm$1.47} {\tiny(97\%)} & \underline{53.83}\,{\scriptsize$\pm$1.40} {\tiny(95\%)} & \textbf{39.63} {\tiny(86\%)} \\
\bottomrule
\end{tabular}
\end{table}

\begin{table}[h]
\caption{Per-task zero-shot accuracy of each method on LLaMA-2-7B at 2:4
and 4:8. Each entry is accuracy (\%, $\uparrow$)
with the evaluation harness's sampling standard error. Retention, the share of dense accuracy kept, in parentheses; for Avg.\ it is the mean over tasks of the per-task ratio. Per task and pattern, the best compressed method is in bold and the second best underlined. \textbf{On LLaMA-2-7B \oursfull{} has the highest eight-task
average at both patterns.}}
\label{tab:pertask-llama2}
\centering
\footnotesize
\setlength{\tabcolsep}{4.5pt}
\begin{tabular}{llcccc}
\toprule
& Method & \taskname{ARC-C} & \taskname{ARC-E} & \taskname{HellaSwag} & \taskname{MMLU} \\
\midrule
 & Dense & 42.75\,{\scriptsize$\pm$1.45} & 75.55\,{\scriptsize$\pm$0.88} & 57.07\,{\scriptsize$\pm$0.49} & 40.98\,{\scriptsize$\pm$0.41} \\
\midrule
 & Wanda & 29.10\,{\scriptsize$\pm$1.33} {\tiny(68\%)} & 61.15\,{\scriptsize$\pm$1.00} {\tiny(81\%)} & 41.27\,{\scriptsize$\pm$0.49} {\tiny(72\%)} & 25.37\,{\scriptsize$\pm$0.37} {\tiny(62\%)} \\
 & SparseGPT & 30.29\,{\scriptsize$\pm$1.34} {\tiny(71\%)} & 64.94\,{\scriptsize$\pm$0.98} {\tiny(86\%)} & 43.97\,{\scriptsize$\pm$0.50} {\tiny(77\%)} & 25.74\,{\scriptsize$\pm$0.37} {\tiny(63\%)} \\
 & ADMM & 32.08\,{\scriptsize$\pm$1.36} {\tiny(75\%)} & 65.99\,{\scriptsize$\pm$0.97} {\tiny(87\%)} & 43.79\,{\scriptsize$\pm$0.50} {\tiny(77\%)} & 28.02\,{\scriptsize$\pm$0.38} {\tiny(68\%)} \\
 & HyperPrune & 28.75\,{\scriptsize$\pm$1.32} {\tiny(67\%)} & 63.89\,{\scriptsize$\pm$0.99} {\tiny(85\%)} & 41.98\,{\scriptsize$\pm$0.49} {\tiny(74\%)} & 26.57\,{\scriptsize$\pm$0.37} {\tiny(65\%)} \\
 & MaskPro & 31.40\,{\scriptsize$\pm$1.36} {\tiny(73\%)} & 63.51\,{\scriptsize$\pm$0.99} {\tiny(84\%)} & 44.89\,{\scriptsize$\pm$0.50} {\tiny(79\%)} & 24.89\,{\scriptsize$\pm$0.36} {\tiny(61\%)} \\
 & MaskLLM & \underline{35.32}\,{\scriptsize$\pm$1.40} {\tiny(83\%)} & 69.02\,{\scriptsize$\pm$0.95} {\tiny(91\%)} & \textbf{51.25}\,{\scriptsize$\pm$0.50} {\tiny(90\%)} & 27.81\,{\scriptsize$\pm$0.38} {\tiny(68\%)} \\
\oursrow \cellcolor{white} & \oursmask & 34.56\,{\scriptsize$\pm$1.39} {\tiny(81\%)} & \textbf{69.95}\,{\scriptsize$\pm$0.94} {\tiny(93\%)} & 49.43\,{\scriptsize$\pm$0.50} {\tiny(87\%)} & \underline{29.77}\,{\scriptsize$\pm$0.38} {\tiny(73\%)} \\
\ourssep
\oursrow \cellcolor{white}\multirow{-8}{*}{2:4} & \oursfull & \textbf{36.52}\,{\scriptsize$\pm$1.41} {\tiny(85\%)} & \underline{69.61}\,{\scriptsize$\pm$0.94} {\tiny(92\%)} & \underline{50.63}\,{\scriptsize$\pm$0.50} {\tiny(89\%)} & \textbf{30.81}\,{\scriptsize$\pm$0.39} {\tiny(75\%)} \\
\midrule
 & Wanda & 34.73\,{\scriptsize$\pm$1.39} {\tiny(81\%)} & 66.58\,{\scriptsize$\pm$0.97} {\tiny(88\%)} & 47.19\,{\scriptsize$\pm$0.50} {\tiny(83\%)} & 25.25\,{\scriptsize$\pm$0.37} {\tiny(62\%)} \\
 & SparseGPT & 35.41\,{\scriptsize$\pm$1.40} {\tiny(83\%)} & 68.18\,{\scriptsize$\pm$0.96} {\tiny(90\%)} & 47.75\,{\scriptsize$\pm$0.50} {\tiny(84\%)} & 27.76\,{\scriptsize$\pm$0.38} {\tiny(68\%)} \\
 & ADMM & 36.01\,{\scriptsize$\pm$1.40} {\tiny(84\%)} & 69.61\,{\scriptsize$\pm$0.94} {\tiny(92\%)} & 48.46\,{\scriptsize$\pm$0.50} {\tiny(85\%)} & 28.98\,{\scriptsize$\pm$0.38} {\tiny(71\%)} \\
 & HyperPrune & 35.92\,{\scriptsize$\pm$1.40} {\tiny(84\%)} & 67.85\,{\scriptsize$\pm$0.96} {\tiny(90\%)} & 47.45\,{\scriptsize$\pm$0.50} {\tiny(83\%)} & 27.11\,{\scriptsize$\pm$0.37} {\tiny(66\%)} \\
 & MaskPro & 33.79\,{\scriptsize$\pm$1.38} {\tiny(79\%)} & 66.12\,{\scriptsize$\pm$0.97} {\tiny(88\%)} & 49.41\,{\scriptsize$\pm$0.50} {\tiny(87\%)} & 27.36\,{\scriptsize$\pm$0.38} {\tiny(67\%)} \\
\oursrow \cellcolor{white} & \oursmask & \underline{36.77}\,{\scriptsize$\pm$1.41} {\tiny(86\%)} & \underline{71.04}\,{\scriptsize$\pm$0.93} {\tiny(94\%)} & \underline{51.33}\,{\scriptsize$\pm$0.50} {\tiny(90\%)} & \underline{29.98}\,{\scriptsize$\pm$0.38} {\tiny(73\%)} \\
\ourssep
\oursrow \cellcolor{white}\multirow{-7}{*}{4:8} & \oursfull & \textbf{37.71}\,{\scriptsize$\pm$1.42} {\tiny(88\%)} & \textbf{71.51}\,{\scriptsize$\pm$0.93} {\tiny(95\%)} & \textbf{52.12}\,{\scriptsize$\pm$0.50} {\tiny(91\%)} & \textbf{33.90}\,{\scriptsize$\pm$0.40} {\tiny(83\%)} \\
\bottomrule
\end{tabular}

\medskip
\begin{tabular}{llccccc}
\toprule
& Method & \taskname{OBQA} & \taskname{PIQA} & \taskname{RACE} & \taskname{WinoGrande} & \avgname{Avg.} \\
\midrule
 & Dense & 33.40\,{\scriptsize$\pm$2.11} & 77.91\,{\scriptsize$\pm$0.97} & 39.52\,{\scriptsize$\pm$1.51} & 69.46\,{\scriptsize$\pm$1.29} & 54.58 \\
\midrule
 & Wanda & 22.40\,{\scriptsize$\pm$1.87} {\tiny(67\%)} & 70.24\,{\scriptsize$\pm$1.07} {\tiny(90\%)} & 36.27\,{\scriptsize$\pm$1.49} {\tiny(92\%)} & 62.04\,{\scriptsize$\pm$1.36} {\tiny(89\%)} & 43.48 {\tiny(78\%)} \\
 & SparseGPT & 24.60\,{\scriptsize$\pm$1.93} {\tiny(74\%)} & 70.95\,{\scriptsize$\pm$1.06} {\tiny(91\%)} & 36.84\,{\scriptsize$\pm$1.49} {\tiny(93\%)} & 63.77\,{\scriptsize$\pm$1.35} {\tiny(92\%)} & 45.14 {\tiny(81\%)} \\
 & ADMM & 24.20\,{\scriptsize$\pm$1.92} {\tiny(72\%)} & 70.35\,{\scriptsize$\pm$1.07} {\tiny(90\%)} & 37.42\,{\scriptsize$\pm$1.50} {\tiny(95\%)} & \underline{66.30}\,{\scriptsize$\pm$1.33} {\tiny(95\%)} & 46.02 {\tiny(83\%)} \\
 & HyperPrune & 24.20\,{\scriptsize$\pm$1.92} {\tiny(72\%)} & 70.02\,{\scriptsize$\pm$1.07} {\tiny(90\%)} & 37.51\,{\scriptsize$\pm$1.50} {\tiny(95\%)} & 65.59\,{\scriptsize$\pm$1.34} {\tiny(94\%)} & 44.81 {\tiny(80\%)} \\
 & MaskPro & 23.80\,{\scriptsize$\pm$1.91} {\tiny(71\%)} & 72.74\,{\scriptsize$\pm$1.04} {\tiny(93\%)} & 37.70\,{\scriptsize$\pm$1.50} {\tiny(95\%)} & 64.64\,{\scriptsize$\pm$1.34} {\tiny(93\%)} & 45.45 {\tiny(81\%)} \\
 & MaskLLM & 28.20\,{\scriptsize$\pm$2.01} {\tiny(84\%)} & \textbf{75.08}\,{\scriptsize$\pm$1.01} {\tiny(96\%)} & 38.47\,{\scriptsize$\pm$1.51} {\tiny(97\%)} & 64.48\,{\scriptsize$\pm$1.35} {\tiny(93\%)} & 48.71 {\tiny(88\%)} \\
\oursrow \cellcolor{white} & \oursmask & \underline{28.60}\,{\scriptsize$\pm$2.02} {\tiny(86\%)} & 73.39\,{\scriptsize$\pm$1.03} {\tiny(94\%)} & \textbf{39.43}\,{\scriptsize$\pm$1.51} {\tiny(100\%)} & 65.35\,{\scriptsize$\pm$1.34} {\tiny(94\%)} & \underline{48.81} {\tiny(88\%)} \\
\ourssep
\oursrow \cellcolor{white}\multirow{-8}{*}{2:4} & \oursfull & \textbf{29.20}\,{\scriptsize$\pm$2.04} {\tiny(87\%)} & \underline{73.72}\,{\scriptsize$\pm$1.03} {\tiny(95\%)} & \underline{39.14}\,{\scriptsize$\pm$1.51} {\tiny(99\%)} & \textbf{66.93}\,{\scriptsize$\pm$1.32} {\tiny(96\%)} & \textbf{49.57} {\tiny(90\%)} \\
\midrule
 & Wanda & 26.60\,{\scriptsize$\pm$1.98} {\tiny(80\%)} & 73.29\,{\scriptsize$\pm$1.03} {\tiny(94\%)} & 38.66\,{\scriptsize$\pm$1.51} {\tiny(98\%)} & 66.69\,{\scriptsize$\pm$1.32} {\tiny(96\%)} & 47.37 {\tiny(85\%)} \\
 & SparseGPT & 28.60\,{\scriptsize$\pm$2.02} {\tiny(86\%)} & 73.56\,{\scriptsize$\pm$1.03} {\tiny(94\%)} & \underline{39.81}\,{\scriptsize$\pm$1.51} {\tiny(101\%)} & 65.51\,{\scriptsize$\pm$1.34} {\tiny(94\%)} & 48.32 {\tiny(87\%)} \\
 & ADMM & \underline{30.40}\,{\scriptsize$\pm$2.06} {\tiny(91\%)} & 73.12\,{\scriptsize$\pm$1.03} {\tiny(94\%)} & \underline{39.81}\,{\scriptsize$\pm$1.51} {\tiny(101\%)} & 65.82\,{\scriptsize$\pm$1.33} {\tiny(95\%)} & 49.03 {\tiny(89\%)} \\
 & HyperPrune & 30.20\,{\scriptsize$\pm$2.06} {\tiny(90\%)} & 73.45\,{\scriptsize$\pm$1.03} {\tiny(94\%)} & 39.04\,{\scriptsize$\pm$1.51} {\tiny(99\%)} & \underline{66.77}\,{\scriptsize$\pm$1.32} {\tiny(96\%)} & 48.47 {\tiny(88\%)} \\
 & MaskPro & 27.80\,{\scriptsize$\pm$2.01} {\tiny(83\%)} & 74.27\,{\scriptsize$\pm$1.02} {\tiny(95\%)} & \underline{39.81}\,{\scriptsize$\pm$1.51} {\tiny(101\%)} & 64.40\,{\scriptsize$\pm$1.35} {\tiny(93\%)} & 47.87 {\tiny(86\%)} \\
\oursrow \cellcolor{white} & \oursmask & 30.20\,{\scriptsize$\pm$2.06} {\tiny(90\%)} & \underline{75.03}\,{\scriptsize$\pm$1.01} {\tiny(96\%)} & 39.71\,{\scriptsize$\pm$1.51} {\tiny(100\%)} & 65.59\,{\scriptsize$\pm$1.34} {\tiny(94\%)} & \underline{49.96} {\tiny(91\%)} \\
\ourssep
\oursrow \cellcolor{white}\multirow{-7}{*}{4:8} & \oursfull & \textbf{30.80}\,{\scriptsize$\pm$2.07} {\tiny(92\%)} & \textbf{75.24}\,{\scriptsize$\pm$1.01} {\tiny(97\%)} & \textbf{40.19}\,{\scriptsize$\pm$1.52} {\tiny(102\%)} & \textbf{66.93}\,{\scriptsize$\pm$1.32} {\tiny(96\%)} & \textbf{51.05} {\tiny(93\%)} \\
\bottomrule
\end{tabular}
\end{table}

\begin{table}[h]
\caption{Per-task zero-shot accuracy of each method on LLaMA-3.1-8B at 2:4
and 4:8. Each entry is accuracy (\%, $\uparrow$)
with the evaluation harness's sampling standard error. Retention, the share of dense accuracy kept, in parentheses; for Avg.\ it is the mean over tasks of the per-task ratio. Per task and pattern, the best compressed method is in bold and the second best underlined. \textbf{On LLaMA-3.1-8B \oursfull{} has the highest eight-task
average at 4:8, and at 2:4 MaskLLM's released mask leads it by
0.23\% points.}}
\label{tab:pertask-llama31}
\centering
\footnotesize
\setlength{\tabcolsep}{4.5pt}
\begin{tabular}{llcccc}
\toprule
& Method & \taskname{ARC-C} & \taskname{ARC-E} & \taskname{HellaSwag} & \taskname{MMLU} \\
\midrule
 & Dense & 52.05\,{\scriptsize$\pm$1.46} & 82.24\,{\scriptsize$\pm$0.78} & 60.71\,{\scriptsize$\pm$0.49} & 63.97\,{\scriptsize$\pm$0.38} \\
\midrule
 & Wanda & 28.07\,{\scriptsize$\pm$1.31} {\tiny(54\%)} & 61.53\,{\scriptsize$\pm$1.00} {\tiny(75\%)} & 38.13\,{\scriptsize$\pm$0.48} {\tiny(63\%)} & 29.03\,{\scriptsize$\pm$0.38} {\tiny(45\%)} \\
 & SparseGPT & 32.00\,{\scriptsize$\pm$1.36} {\tiny(61\%)} & 65.36\,{\scriptsize$\pm$0.98} {\tiny(79\%)} & 43.91\,{\scriptsize$\pm$0.50} {\tiny(72\%)} & 34.62\,{\scriptsize$\pm$0.40} {\tiny(54\%)} \\
 & ADMM & 32.51\,{\scriptsize$\pm$1.37} {\tiny(62\%)} & 67.63\,{\scriptsize$\pm$0.96} {\tiny(82\%)} & 43.30\,{\scriptsize$\pm$0.49} {\tiny(71\%)} & 34.82\,{\scriptsize$\pm$0.40} {\tiny(54\%)} \\
 & HyperPrune & 31.83\,{\scriptsize$\pm$1.36} {\tiny(61\%)} & 64.94\,{\scriptsize$\pm$0.98} {\tiny(79\%)} & 42.45\,{\scriptsize$\pm$0.49} {\tiny(70\%)} & 29.90\,{\scriptsize$\pm$0.38} {\tiny(47\%)} \\
 & MaskPro & 29.69\,{\scriptsize$\pm$1.34} {\tiny(57\%)} & 61.83\,{\scriptsize$\pm$1.00} {\tiny(75\%)} & 41.80\,{\scriptsize$\pm$0.49} {\tiny(69\%)} & 30.27\,{\scriptsize$\pm$0.39} {\tiny(47\%)} \\
 & MaskLLM & \underline{40.02}\,{\scriptsize$\pm$1.43} {\tiny(77\%)} & \textbf{73.70}\,{\scriptsize$\pm$0.90} {\tiny(90\%)} & \textbf{54.34}\,{\scriptsize$\pm$0.50} {\tiny(90\%)} & \textbf{43.99}\,{\scriptsize$\pm$0.41} {\tiny(69\%)} \\
\oursrow \cellcolor{white} & \oursmask & 38.91\,{\scriptsize$\pm$1.42} {\tiny(75\%)} & 72.22\,{\scriptsize$\pm$0.92} {\tiny(88\%)} & 51.06\,{\scriptsize$\pm$0.50} {\tiny(84\%)} & \underline{41.57}\,{\scriptsize$\pm$0.41} {\tiny(65\%)} \\
\ourssep
\oursrow \cellcolor{white}\multirow{-8}{*}{2:4} & \oursfull & \textbf{40.70}\,{\scriptsize$\pm$1.44} {\tiny(78\%)} & \underline{73.61}\,{\scriptsize$\pm$0.90} {\tiny(90\%)} & \underline{52.27}\,{\scriptsize$\pm$0.50} {\tiny(86\%)} & 41.35\,{\scriptsize$\pm$0.40} {\tiny(65\%)} \\
\midrule
 & Wanda & 33.87\,{\scriptsize$\pm$1.38} {\tiny(65\%)} & 66.84\,{\scriptsize$\pm$0.97} {\tiny(81\%)} & 44.56\,{\scriptsize$\pm$0.50} {\tiny(73\%)} & 40.51\,{\scriptsize$\pm$0.41} {\tiny(63\%)} \\
 & SparseGPT & 36.09\,{\scriptsize$\pm$1.40} {\tiny(69\%)} & 69.40\,{\scriptsize$\pm$0.95} {\tiny(84\%)} & 48.45\,{\scriptsize$\pm$0.50} {\tiny(80\%)} & 45.11\,{\scriptsize$\pm$0.41} {\tiny(71\%)} \\
 & ADMM & 38.23\,{\scriptsize$\pm$1.42} {\tiny(73\%)} & 70.75\,{\scriptsize$\pm$0.93} {\tiny(86\%)} & 48.31\,{\scriptsize$\pm$0.50} {\tiny(80\%)} & 44.96\,{\scriptsize$\pm$0.41} {\tiny(70\%)} \\
 & HyperPrune & 36.43\,{\scriptsize$\pm$1.41} {\tiny(70\%)} & 68.86\,{\scriptsize$\pm$0.95} {\tiny(84\%)} & 47.26\,{\scriptsize$\pm$0.50} {\tiny(78\%)} & 44.14\,{\scriptsize$\pm$0.41} {\tiny(69\%)} \\
 & MaskPro & 36.69\,{\scriptsize$\pm$1.41} {\tiny(70\%)} & 67.68\,{\scriptsize$\pm$0.96} {\tiny(82\%)} & 46.36\,{\scriptsize$\pm$0.50} {\tiny(76\%)} & 41.75\,{\scriptsize$\pm$0.41} {\tiny(65\%)} \\
\oursrow \cellcolor{white} & \oursmask & \underline{41.72}\,{\scriptsize$\pm$1.44} {\tiny(80\%)} & \underline{74.24}\,{\scriptsize$\pm$0.90} {\tiny(90\%)} & \underline{53.14}\,{\scriptsize$\pm$0.50} {\tiny(88\%)} & \underline{47.80}\,{\scriptsize$\pm$0.41} {\tiny(75\%)} \\
\ourssep
\oursrow \cellcolor{white}\multirow{-7}{*}{4:8} & \oursfull & \textbf{43.17}\,{\scriptsize$\pm$1.45} {\tiny(83\%)} & \textbf{74.58}\,{\scriptsize$\pm$0.89} {\tiny(91\%)} & \textbf{53.94}\,{\scriptsize$\pm$0.50} {\tiny(89\%)} & \textbf{50.31}\,{\scriptsize$\pm$0.40} {\tiny(79\%)} \\
\bottomrule
\end{tabular}

\medskip
\begin{tabular}{llccccc}
\toprule
& Method & \taskname{OBQA} & \taskname{PIQA} & \taskname{RACE} & \taskname{WinoGrande} & \avgname{Avg.} \\
\midrule
 & Dense & 34.00\,{\scriptsize$\pm$2.12} & 79.05\,{\scriptsize$\pm$0.95} & 39.14\,{\scriptsize$\pm$1.51} & 73.56\,{\scriptsize$\pm$1.24} & 60.59 \\
\midrule
 & Wanda & 20.40\,{\scriptsize$\pm$1.80} {\tiny(60\%)} & 68.88\,{\scriptsize$\pm$1.08} {\tiny(87\%)} & 33.68\,{\scriptsize$\pm$1.46} {\tiny(86\%)} & 60.46\,{\scriptsize$\pm$1.37} {\tiny(82\%)} & 42.52 {\tiny(69\%)} \\
 & SparseGPT & 24.40\,{\scriptsize$\pm$1.92} {\tiny(72\%)} & 70.02\,{\scriptsize$\pm$1.07} {\tiny(89\%)} & 35.89\,{\scriptsize$\pm$1.48} {\tiny(92\%)} & 63.93\,{\scriptsize$\pm$1.35} {\tiny(87\%)} & 46.27 {\tiny(76\%)} \\
 & ADMM & 22.60\,{\scriptsize$\pm$1.87} {\tiny(66\%)} & 70.08\,{\scriptsize$\pm$1.07} {\tiny(89\%)} & 36.75\,{\scriptsize$\pm$1.49} {\tiny(94\%)} & 65.51\,{\scriptsize$\pm$1.34} {\tiny(89\%)} & 46.65 {\tiny(76\%)} \\
 & HyperPrune & 24.40\,{\scriptsize$\pm$1.92} {\tiny(72\%)} & 69.42\,{\scriptsize$\pm$1.07} {\tiny(88\%)} & 37.42\,{\scriptsize$\pm$1.50} {\tiny(96\%)} & 65.35\,{\scriptsize$\pm$1.34} {\tiny(89\%)} & 45.71 {\tiny(75\%)} \\
 & MaskPro & 22.20\,{\scriptsize$\pm$1.86} {\tiny(65\%)} & 69.86\,{\scriptsize$\pm$1.07} {\tiny(88\%)} & 33.40\,{\scriptsize$\pm$1.46} {\tiny(85\%)} & 62.12\,{\scriptsize$\pm$1.36} {\tiny(84\%)} & 43.90 {\tiny(71\%)} \\
 & MaskLLM & \textbf{28.20}\,{\scriptsize$\pm$2.01} {\tiny(83\%)} & \textbf{76.93}\,{\scriptsize$\pm$0.98} {\tiny(97\%)} & 38.76\,{\scriptsize$\pm$1.51} {\tiny(99\%)} & 67.88\,{\scriptsize$\pm$1.31} {\tiny(92\%)} & \textbf{52.98} {\tiny(87\%)} \\
\oursrow \cellcolor{white} & \oursmask & \underline{26.60}\,{\scriptsize$\pm$1.98} {\tiny(78\%)} & 74.76\,{\scriptsize$\pm$1.01} {\tiny(95\%)} & \underline{40.48}\,{\scriptsize$\pm$1.52} {\tiny(103\%)} & \underline{68.11}\,{\scriptsize$\pm$1.31} {\tiny(93\%)} & 51.71 {\tiny(85\%)} \\
\ourssep
\oursrow \cellcolor{white}\multirow{-8}{*}{2:4} & \oursfull & \textbf{28.20}\,{\scriptsize$\pm$2.01} {\tiny(83\%)} & \underline{75.14}\,{\scriptsize$\pm$1.01} {\tiny(95\%)} & \textbf{40.77}\,{\scriptsize$\pm$1.52} {\tiny(104\%)} & \textbf{70.01}\,{\scriptsize$\pm$1.29} {\tiny(95\%)} & \underline{52.75} {\tiny(87\%)} \\
\midrule
 & Wanda & 23.40\,{\scriptsize$\pm$1.90} {\tiny(69\%)} & 71.76\,{\scriptsize$\pm$1.05} {\tiny(91\%)} & 36.27\,{\scriptsize$\pm$1.49} {\tiny(93\%)} & 65.75\,{\scriptsize$\pm$1.33} {\tiny(89\%)} & 47.87 {\tiny(78\%)} \\
 & SparseGPT & 26.60\,{\scriptsize$\pm$1.98} {\tiny(78\%)} & 73.56\,{\scriptsize$\pm$1.03} {\tiny(93\%)} & 38.47\,{\scriptsize$\pm$1.51} {\tiny(98\%)} & 69.53\,{\scriptsize$\pm$1.29} {\tiny(95\%)} & 50.90 {\tiny(84\%)} \\
 & ADMM & 25.80\,{\scriptsize$\pm$1.96} {\tiny(76\%)} & 73.45\,{\scriptsize$\pm$1.03} {\tiny(93\%)} & 38.95\,{\scriptsize$\pm$1.51} {\tiny(100\%)} & 69.22\,{\scriptsize$\pm$1.30} {\tiny(94\%)} & 51.21 {\tiny(84\%)} \\
 & HyperPrune & 28.00\,{\scriptsize$\pm$2.01} {\tiny(82\%)} & 73.07\,{\scriptsize$\pm$1.04} {\tiny(92\%)} & 37.80\,{\scriptsize$\pm$1.50} {\tiny(97\%)} & \textbf{70.40}\,{\scriptsize$\pm$1.28} {\tiny(96\%)} & 50.74 {\tiny(83\%)} \\
 & MaskPro & 26.40\,{\scriptsize$\pm$1.97} {\tiny(78\%)} & 72.36\,{\scriptsize$\pm$1.04} {\tiny(92\%)} & 37.80\,{\scriptsize$\pm$1.50} {\tiny(97\%)} & 67.80\,{\scriptsize$\pm$1.31} {\tiny(92\%)} & 49.60 {\tiny(82\%)} \\
\oursrow \cellcolor{white} & \oursmask & \textbf{29.40}\,{\scriptsize$\pm$2.04} {\tiny(86\%)} & \underline{76.44}\,{\scriptsize$\pm$0.99} {\tiny(97\%)} & \underline{39.04}\,{\scriptsize$\pm$1.51} {\tiny(100\%)} & 68.19\,{\scriptsize$\pm$1.31} {\tiny(93\%)} & \underline{53.75} {\tiny(89\%)} \\
\ourssep
\oursrow \cellcolor{white}\multirow{-7}{*}{4:8} & \oursfull & \underline{29.20}\,{\scriptsize$\pm$2.04} {\tiny(86\%)} & \textbf{76.88}\,{\scriptsize$\pm$0.98} {\tiny(97\%)} & \textbf{39.71}\,{\scriptsize$\pm$1.51} {\tiny(101\%)} & \underline{69.85}\,{\scriptsize$\pm$1.29} {\tiny(95\%)} & \textbf{54.71} {\tiny(90\%)} \\
\bottomrule
\end{tabular}
\end{table}

\begin{table}[h]
\caption{Per-corpus perplexity and KL divergence to the dense model
of each method on Qwen2.5-0.5B at 2:4 and 4:8 ($\downarrow$).
KLD is in nats/token, a top-512 lower bound.
Coverage of the top-512 capture: 0.9657 (WikiText-2), 0.9565 (C4),
0.9646 (calibration stream). Best method per
column and pattern in \textbf{bold}, the second best
\underline{underlined}. \textbf{On Qwen2.5-0.5B \oursfull{} is best on every corpus and
metric at 4:8 and on the calibration stream at 2:4, where MaskLLM is
best on both held-out corpora.}}
\label{tab:corpus-qwen}
\centering
\small
\begin{tabular}{llccccc}
\toprule
& & \multicolumn{2}{c}{PPL ($\downarrow$)} & \multicolumn{3}{c}{KLD ($\downarrow$)} \\
\cmidrule(lr){3-4}\cmidrule(lr){5-7}
& Method & \taskname{WikiText-2} & \taskname{C4} & \taskname{WikiText-2} & \taskname{C4} & \taskname{Calib.} \\
\midrule
& Dense & 19.65 & 46.15 & -- & -- & -- \\
\midrule
 & Wanda & 158.72 & 415.32 & 1.7356 & 1.8734 & 1.6139 \\
 & SparseGPT & 51.92 & 129.58 & 0.8850 & 0.8262 & 0.7703 \\
 & ADMM & 47.31 & 114.68 & 0.8297 & 0.7619 & 0.6921 \\
 & HyperPrune & 149.94 & 317.76 & 1.8042 & 1.8113 & 1.6670 \\
 & MaskPro & 129.98 & 308.64 & 1.6331 & 1.6461 & 1.4785 \\
 & MaskLLM & \textbf{24.34} & \textbf{55.26} & \textbf{0.2940} & \textbf{0.2716} & \underline{0.2305} \\
\oursrow \cellcolor{white} & \oursmask & 30.99 & 74.53 & 0.4400 & 0.3654 & 0.2702 \\
\ourssep
\oursrow \cellcolor{white}\multirow{-8}{*}{2:4} & \oursfull & \underline{27.83} & \underline{68.06} & \underline{0.3516} & \underline{0.2836} & \textbf{0.1728} \\
\midrule
 & Wanda & 75.56 & 193.95 & 1.1462 & 1.2473 & 1.0744 \\
 & SparseGPT & 37.57 & 92.54 & 0.6060 & 0.5543 & 0.5172 \\
 & ADMM & 36.37 & 89.24 & 0.5603 & 0.5374 & 0.4914 \\
 & HyperPrune & 282.93 & 698.66 & 2.2399 & 2.1878 & 2.0174 \\
 & MaskPro & 67.38 & 161.62 & 1.1442 & 1.0493 & 0.9788 \\
\oursrow \cellcolor{white} & \oursmask & \underline{27.61} & \underline{65.82} & \underline{0.3349} & \underline{0.2747} & \underline{0.1997} \\
\ourssep
\oursrow \cellcolor{white}\multirow{-7}{*}{4:8} & \oursfull & \textbf{25.70} & \textbf{63.94} & \textbf{0.2846} & \textbf{0.2197} & \textbf{0.1321} \\
\bottomrule
\end{tabular}
\end{table}

\begin{table}[h]
\caption{Per-corpus perplexity and KL divergence to the dense model
of each method on LLaMA-2-7B at 2:4 and 4:8 ($\downarrow$).
KLD is in nats/token, a top-512 lower bound.
Coverage of the top-512 capture: 0.9908 (WikiText-2), 0.9873 (C4),
0.9906 (calibration stream). Best method per
column and pattern in \textbf{bold}, the second best
\underline{underlined}. \textbf{On LLaMA-2-7B no method is best everywhere}: \oursfull{}
has the lowest calibration-stream KL divergence at both patterns,
MaskLLM the lowest held-out perplexity at 2:4, and \oursmask{} the
lowest perplexity on both held-out corpora at 4:8.}
\label{tab:corpus-llama2}
\centering
\small
\begin{tabular}{llccccc}
\toprule
& & \multicolumn{2}{c}{PPL ($\downarrow$)} & \multicolumn{3}{c}{KLD ($\downarrow$)} \\
\cmidrule(lr){3-4}\cmidrule(lr){5-7}
& Method & \taskname{WikiText-2} & \taskname{C4} & \taskname{WikiText-2} & \taskname{C4} & \taskname{Calib.} \\
\midrule
& Dense & 9.19 & 18.73 & -- & -- & -- \\
\midrule
 & Wanda & 23.77 & 55.41 & 0.7569 & 0.7516 & 0.6996 \\
 & SparseGPT & 17.54 & 38.78 & 0.5175 & 0.4995 & 0.4358 \\
 & ADMM & 18.47 & 41.51 & 0.5425 & 0.5464 & 0.4663 \\
 & HyperPrune & 21.65 & 49.35 & 0.6528 & 0.6611 & 0.5982 \\
 & MaskPro & 18.14 & 42.49 & 0.5343 & 0.5385 & 0.4941 \\
 & MaskLLM & \textbf{13.10} & \textbf{26.42} & \underline{0.3010} & \textbf{0.2449} & 0.2468 \\
\oursrow \cellcolor{white} & \oursmask & 14.32 & 32.76 & 0.3951 & 0.3411 & \underline{0.1459} \\
\ourssep
\oursrow \cellcolor{white}\multirow{-8}{*}{2:4} & \oursfull & \underline{13.60} & \underline{31.55} & \textbf{0.2892} & \underline{0.3030} & \textbf{0.0832} \\
\midrule
 & Wanda & 15.41 & 34.55 & 0.4107 & 0.4270 & 0.3860 \\
 & SparseGPT & 14.10 & 31.13 & 0.3424 & 0.3472 & 0.2981 \\
 & ADMM & \underline{14.09} & \underline{30.71} & 0.3324 & 0.3478 & 0.2910 \\
 & HyperPrune & 15.41 & 34.18 & 0.3930 & 0.4026 & 0.3632 \\
 & MaskPro & 14.33 & 33.37 & 0.3539 & 0.3705 & 0.3298 \\
\oursrow \cellcolor{white} & \oursmask & \textbf{12.82} & \textbf{29.09} & \textbf{0.2540} & \underline{0.2637} & \underline{0.1039} \\
\ourssep
\oursrow \cellcolor{white}\multirow{-7}{*}{4:8} & \oursfull & 14.79 & 30.92 & \underline{0.3017} & \textbf{0.2395} & \textbf{0.0614} \\
\bottomrule
\end{tabular}
\end{table}

\begin{table}[h]
\caption{Per-corpus perplexity and KL divergence to the dense model
of each method on LLaMA-3.1-8B at 2:4 and 4:8 ($\downarrow$).
KLD is in nats/token, a top-512 lower bound.
Coverage of the top-512 capture: 0.9884 (WikiText-2), 0.9809 (C4),
0.9850 (calibration stream). Best method per
column and pattern in \textbf{bold}, the second best
\underline{underlined}. \textbf{On LLaMA-3.1-8B \oursfull{} is best on every corpus and
metric at 4:8 and on the calibration stream at 2:4, where MaskLLM is
best on both held-out corpora.}}
\label{tab:corpus-llama31}
\centering
\small
\begin{tabular}{llccccc}
\toprule
& & \multicolumn{2}{c}{PPL ($\downarrow$)} & \multicolumn{3}{c}{KLD ($\downarrow$)} \\
\cmidrule(lr){3-4}\cmidrule(lr){5-7}
& Method & \taskname{WikiText-2} & \taskname{C4} & \taskname{WikiText-2} & \taskname{C4} & \taskname{Calib.} \\
\midrule
& Dense & 8.07 & 17.51 & -- & -- & -- \\
\midrule
 & Wanda & 36.01 & 96.94 & 1.3060 & 1.3230 & 1.2058 \\
 & SparseGPT & 19.73 & 47.70 & 0.8251 & 0.7837 & 0.6778 \\
 & ADMM & 19.94 & 48.57 & 0.7968 & 0.8042 & 0.6852 \\
 & HyperPrune & 22.27 & 53.96 & 0.9056 & 0.8950 & 0.8211 \\
 & MaskPro & 24.41 & 61.13 & 0.9795 & 0.9342 & 0.8927 \\
 & MaskLLM & \textbf{12.07} & \textbf{24.04} & \textbf{0.3710} & \textbf{0.3115} & 0.3552 \\
\oursrow \cellcolor{white} & \oursmask & 14.15 & 33.71 & 0.5220 & 0.5120 & \underline{0.2328} \\
\ourssep
\oursrow \cellcolor{white}\multirow{-8}{*}{2:4} & \oursfull & \underline{13.66} & \underline{31.77} & \underline{0.4638} & \underline{0.4574} & \textbf{0.1303} \\
\midrule
 & Wanda & 19.89 & 48.90 & 0.7836 & 0.7871 & 0.7196 \\
 & SparseGPT & 14.61 & 35.20 & 0.5710 & 0.5433 & 0.4704 \\
 & ADMM & 15.08 & 35.47 & 0.5502 & 0.5474 & 0.4615 \\
 & HyperPrune & 16.39 & 38.57 & 0.6358 & 0.6289 & 0.5624 \\
 & MaskPro & 16.75 & 40.84 & 0.6612 & 0.6360 & 0.5933 \\
\oursrow \cellcolor{white} & \oursmask & \underline{12.53} & \underline{30.30} & \underline{0.4091} & \underline{0.4225} & \underline{0.1755} \\
\ourssep
\oursrow \cellcolor{white}\multirow{-7}{*}{4:8} & \oursfull & \textbf{12.16} & \textbf{28.93} & \textbf{0.3705} & \textbf{0.3805} & \textbf{0.0999} \\
\bottomrule
\end{tabular}
\end{table}

Our harness reproduces PATCH's published numbers on every
configuration the two evaluations share
(Table~\ref{tab:patch-agreement}), and the MaskLLM rows isolate the
part of the gap that the evaluation stacks alone account for. These rows score the released masks themselves,
PATCH's own mask for Qwen2.5-0.5B, the mask behind its published
number, and the MaskLLM authors' C4-trained masks for the two LLaMA
models, applied to the official dense weights. \textbf{On these
identical masks the two evaluations agree within 0.21\% points}; the
Wanda and SparseGPT rows score masks we computed ourselves on our
calibration corpus, so their larger spread also contains checkpoint
differences.

\begin{table}[h]
\caption{Eight-task zero-shot averages (\%) at 2:4 from our unified
evaluation and as published by PATCH. Harness validation against
PATCH's Tables 11, 12, and 14, on every configuration the two evaluations
share; $\Delta$ is ours minus PATCH. \textbf{Our harness reproduces PATCH's published 2:4 numbers:
the dense references agree within 0.3\% points and every compressed
method within 0.9\% points.} Retention, the share of dense accuracy kept, in parentheses, as the ratio of each eight-task average to the dense average of the same evaluation, which uses the averages PATCH reports in its Tables 1 and 2; Table~\ref{tab:main} instead averages per-task ratios.}
\label{tab:patch-agreement}
\centering
\small
\begin{tabular}{llccc}
\toprule
Model & Method & Ours & PATCH & $\Delta$ \\
\midrule
\multirow{4}{*}{Qwen2.5-0.5B}
 & Dense & 46.06 & 46.00 & $+0.06$ \\
 & Wanda & 32.90 {\scriptsize(71\%)} & 32.97 {\scriptsize(72\%)} & $-0.07$ \\
 & SparseGPT & 34.09 {\scriptsize(74\%)} & 34.81 {\scriptsize(76\%)} & $-0.72$ \\
 & MaskLLM & 39.13 {\scriptsize(85\%)} & 39.33 {\scriptsize(86\%)} & $-0.21$ \\
\midrule
\multirow{4}{*}{LLaMA-2-7B}
 & Dense & 54.58 & 54.61 & $-0.03$ \\
 & Wanda & 43.48 {\scriptsize(80\%)} & 44.30 {\scriptsize(81\%)} & $-0.82$ \\
 & SparseGPT & 45.14 {\scriptsize(83\%)} & 45.09 {\scriptsize(83\%)} & $+0.05$ \\
 & MaskLLM & 48.71 {\scriptsize(89\%)} & 48.62 {\scriptsize(89\%)} & $+0.08$ \\
\midrule
\multirow{4}{*}{LLaMA-3.1-8B}
 & Dense & 60.59 & 60.31 & $+0.28$ \\
 & Wanda & 42.52 {\scriptsize(70\%)} & 41.77 {\scriptsize(69\%)} & $+0.75$ \\
 & SparseGPT & 46.27 {\scriptsize(76\%)} & 45.53 {\scriptsize(75\%)} & $+0.74$ \\
 & MaskLLM & 52.98 {\scriptsize(87\%)} & 52.80 {\scriptsize(88\%)} & $+0.18$ \\
\bottomrule
\end{tabular}
\end{table}

Table~\ref{tab:pertask-prior} expands the prior-mask ablation of
Section~\ref{sec:abl-prior} with per-task zero-shot accuracies for the
eight-task suite; the best prior changes from task to task.

\begin{table}[h]
\caption{Per-task zero-shot accuracy of \oursmask{} under four prior
masks on Qwen2.5-0.5B at 2:4 and 4:8. Entries are accuracy
(\%, $\uparrow$) for the prior-mask ablation. Retention, the share of dense accuracy kept, in parentheses, relative to the dense Qwen2.5-0.5B accuracies of Table~\ref{tab:pertask-qwen}; for Avg.\ it is the mean over tasks of the per-task ratio. Per task and pattern, the best compressed method is in bold and the second best underlined. \textbf{The prior barely matters: on Qwen2.5-0.5B the four
priors' eight-task averages lie within 0.24\% points of each other at
2:4 and 0.81\% points at 4:8.}}
\label{tab:pertask-prior}
\centering
\small
\setlength{\tabcolsep}{5pt}
\begin{tabular}{llcccc}
\toprule
& Prior & \taskname{ARC-C} & \taskname{ARC-E} & \taskname{HellaSwag} & \taskname{MMLU} \\
\midrule
\multirow{4}{*}{2:4}
 & SparseGPT & \underline{23.38} {\scriptsize(80\%)} & \underline{53.79} {\scriptsize(83\%)} & \textbf{33.91} {\scriptsize(84\%)} & 22.87 {\scriptsize(48\%)} \\
 & Magnitude & 22.10 {\scriptsize(75\%)} & 53.66 {\scriptsize(83\%)} & 33.69 {\scriptsize(83\%)} & \textbf{22.92} {\scriptsize(49\%)} \\
 & Wanda     & 22.18 {\scriptsize(76\%)} & \textbf{54.38} {\scriptsize(84\%)} & 33.77 {\scriptsize(83\%)} & \textbf{22.92} {\scriptsize(49\%)} \\
 & ADMM      & \textbf{23.98} {\scriptsize(82\%)} & 53.37 {\scriptsize(83\%)} & \underline{33.83} {\scriptsize(83\%)} & \underline{22.91} {\scriptsize(49\%)} \\
\midrule
\multirow{4}{*}{4:8}
 & SparseGPT & \textbf{25.43} {\scriptsize(87\%)} & \underline{57.95} {\scriptsize(90\%)} & \underline{34.91} {\scriptsize(86\%)} & 22.94 {\scriptsize(49\%)} \\
 & Magnitude & \underline{25.26} {\scriptsize(86\%)} & \textbf{58.92} {\scriptsize(91\%)} & 34.87 {\scriptsize(86\%)} & \textbf{23.83} {\scriptsize(50\%)} \\
 & Wanda     & \underline{25.26} {\scriptsize(86\%)} & 55.77 {\scriptsize(86\%)} & \textbf{35.02} {\scriptsize(86\%)} & 22.92 {\scriptsize(49\%)} \\
 & ADMM      & \underline{25.26} {\scriptsize(86\%)} & 56.44 {\scriptsize(87\%)} & 34.83 {\scriptsize(86\%)} & \underline{22.96} {\scriptsize(49\%)} \\
\bottomrule
\end{tabular}

\medskip
\begin{tabular}{llccccc}
\toprule
& Prior & \taskname{OBQA} & \taskname{PIQA} & \taskname{RACE} & \taskname{WinoGrande} & \avgname{Avg.} \\
\midrule
\multirow{4}{*}{2:4}
 & SparseGPT & 18.20 {\scriptsize(75\%)} & \underline{64.31} {\scriptsize(91\%)} & 31.48 {\scriptsize(89\%)} & 54.46 {\scriptsize(96\%)} & 37.80 {\scriptsize(81\%)} \\
 & Magnitude & \textbf{19.60} {\scriptsize(80\%)} & 64.04 {\scriptsize(91\%)} & \textbf{32.82} {\scriptsize(93\%)} & \underline{54.78} {\scriptsize(97\%)} & 37.95 {\scriptsize(81\%)} \\
 & Wanda     & \underline{19.40} {\scriptsize(80\%)} & \textbf{64.36} {\scriptsize(92\%)} & \underline{31.96} {\scriptsize(91\%)} & \textbf{55.33} {\scriptsize(97\%)} & \textbf{38.04} {\scriptsize(81\%)} \\
 & ADMM      & 18.40 {\scriptsize(75\%)} & 63.82 {\scriptsize(91\%)} & \textbf{32.82} {\scriptsize(93\%)} & 54.62 {\scriptsize(96\%)} & \underline{37.97} {\scriptsize(81\%)} \\
\midrule
\multirow{4}{*}{4:8}
 & SparseGPT & \underline{20.60} {\scriptsize(84\%)} & \underline{65.40} {\scriptsize(93\%)} & 33.11 {\scriptsize(94\%)} & 54.14 {\scriptsize(95\%)} & \underline{39.31} {\scriptsize(85\%)} \\
 & Magnitude & 19.80 {\scriptsize(81\%)} & \textbf{65.72} {\scriptsize(93\%)} & \underline{33.88} {\scriptsize(96\%)} & \textbf{54.54} {\scriptsize(96\%)} & \textbf{39.60} {\scriptsize(85\%)} \\
 & Wanda     & 20.40 {\scriptsize(84\%)} & 64.96 {\scriptsize(92\%)} & 32.34 {\scriptsize(92\%)} & 53.67 {\scriptsize(95\%)} & 38.79 {\scriptsize(84\%)} \\
 & ADMM      & \textbf{21.40} {\scriptsize(88\%)} & 64.74 {\scriptsize(92\%)} & \textbf{34.16} {\scriptsize(97\%)} & \underline{54.22} {\scriptsize(96\%)} & 39.25 {\scriptsize(85\%)} \\
\bottomrule
\end{tabular}
\end{table}

Table~\ref{tab:retention-nonreasoning} condenses the per-task
tables into the average relative accuracy retention, the mean over the
eight tasks of the compressed-to-dense accuracy ratio, the
measure under which the reasoning-model results
(Appendix~\ref{app:reasoning-details}) are reported. Under it
\textbf{\oursfull{} retains the most dense accuracy in every model and
pattern}, tied with MaskLLM on LLaMA-3.1-8B at 2:4.
\begin{table}[h]
\caption{Average relative accuracy retention of every method on the non-reasoning
models at 2:4 and 4:8. Retention is the mean over the eight tasks of the compressed-to-dense
accuracy ratio ($\uparrow$), from the per-task values of
Tables~\ref{tab:pertask-qwen} to~\ref{tab:pertask-llama31}. MaskLLM
masks exist only at 2:4. \textbf{\oursfull{} retains the most dense accuracy in every
model and pattern, tied with MaskLLM on LLaMA-3.1-8B at 2:4.}}
\label{tab:retention-nonreasoning}
\centering
\small
\setlength{\tabcolsep}{4pt}
\begin{tabular}{llccc}
\toprule
& Method & Qwen2.5-0.5B & LLaMA-2-7B & LLaMA-3.1-8B \\
\midrule
 & Wanda & 68.9\% & 77.7\% & 69.0\% \\
 & SparseGPT & 72.1\% & 80.8\% & 75.8\% \\
 & ADMM & 75.1\% & 82.5\% & 76.1\% \\
 & HyperPrune & 67.9\% & 80.2\% & 75.1\% \\
 & MaskPro & 68.4\% & 81.2\% & 71.5\% \\
 & MaskLLM & 84.1\% & 87.8\% & 87.0\% \\
\oursrow \cellcolor{white} & \oursmask & 80.6\% & 88.3\% & 85.1\% \\
\ourssep
\oursrow \cellcolor{white}\multirow{-8}{*}{2:4} & \oursfull & 84.2\% & 89.9\% & 87.0\% \\
\midrule
 & Wanda & 74.0\% & 85.2\% & 78.1\% \\
 & SparseGPT & 76.7\% & 87.4\% & 83.5\% \\
 & ADMM & 79.3\% & 89.0\% & 84.0\% \\
 & HyperPrune & 64.9\% & 87.8\% & 83.5\% \\
 & MaskPro & 74.1\% & 86.5\% & 81.5\% \\
\oursrow \cellcolor{white} & \oursmask & 83.9\% & 90.6\% & 88.5\% \\
\ourssep
\oursrow \cellcolor{white}\multirow{-7}{*}{4:8} & \oursfull & 85.6\% & 93.0\% & 90.1\% \\
\bottomrule
\end{tabular}
\end{table}

The weight stage alone recovers almost all of \oursfull's accuracy
on these models. Table~\ref{tab:weight-nonreasoning} adds
\oursweight{}, the weight stage run on the SparseGPT mask with no mask
learning, to the SparseGPT and \ours{} rows of Table~\ref{tab:main}:
in every one of the six cells it is within 0.6\% points of \oursfull{}
(from $-0.6$ on Qwen2.5-0.5B at 2:4 to $+0.2$ on LLaMA-3.1-8B at 4:8)
and above \oursmask{} by 0.4\% to 1.2\% points, and each cell is a single compression
run; on Qwen3-0.6B, where the two stages separate more, the
same ablation is in Appendix~\ref{app:reasoning-details}.
These models do not resolve what the mask stage adds over the weight
stage alone: \oursfull{} minus \oursweight{} is $+0.6$, $+0.4$, and
$+0.1$\% points at 2:4 and $-0.1$, $+0.3$, and $-0.2$\% points at 4:8,
within noise at both patterns (the standard error of a difference
between two rows is about 0.6\% points).
\begin{table}[h]
\caption{Stage ablation on the non-reasoning models: eight-task
zero-shot average accuracy (\%, $\uparrow$; \textbf{retention in parentheses},
the mean over tasks of the compressed-to-dense accuracy ratio) of the
weight stage alone (\oursweight{}: the SparseGPT mask with the weight
stage of Section~\ref{sec:method-weight}, no mask learning) next to the
SparseGPT, \oursmask{}, and \oursfull{} rows of Table~\ref{tab:main}.
Every row calibrates on the same 4{,}096 sequences. Best compressed
method per column in \textbf{bold}, the second best \underline{underlined}.
\textbf{\oursweight{} is within 0.6\% points of \oursfull{} and above
\oursmask{} in every cell.}}
\label{tab:weight-nonreasoning}
\centering
\small
\setlength{\tabcolsep}{4pt}
\begin{tabular}{llccc}
\toprule
& Method & Qwen2.5-0.5B & LLaMA-2-7B & LLaMA-3.1-8B \\
\midrule
 & SparseGPT & 34.1 {\scriptsize(72\%)} & 45.1 {\scriptsize(81\%)} & 46.3 {\scriptsize(76\%)} \\
\oursrow \cellcolor{white} & \oursmask & 37.5 {\scriptsize(81\%)} & 48.8 {\scriptsize(88\%)} & 51.7 {\scriptsize(85\%)} \\
\ourssep
\oursrow \cellcolor{white} & \oursweight & \underline{38.3} {\scriptsize(83\%)} & \underline{49.2} {\scriptsize(89\%)} & \underline{52.7} {\scriptsize(86\%)} \\
\ourssep
\oursrow \cellcolor{white}\multirow{-4}{*}{2:4} & \oursfull & \textbf{39.0} {\scriptsize(84\%)} & \textbf{49.6} {\scriptsize(90\%)} & \textbf{52.8} {\scriptsize(87\%)} \\
\midrule
 & SparseGPT & 36.0 {\scriptsize(77\%)} & 48.3 {\scriptsize(87\%)} & 50.9 {\scriptsize(84\%)} \\
\oursrow \cellcolor{white} & \oursmask & 39.0 {\scriptsize(84\%)} & 50.0 {\scriptsize(91\%)} & 53.7 {\scriptsize(89\%)} \\
\ourssep
\oursrow \cellcolor{white} & \oursweight & \textbf{39.7} {\scriptsize(86\%)} & \underline{50.7} {\scriptsize(92\%)} & \textbf{54.9} {\scriptsize(91\%)} \\
\ourssep
\oursrow \cellcolor{white}\multirow{-4}{*}{4:8} & \oursfull & \underline{39.6} {\scriptsize(86\%)} & \textbf{51.1} {\scriptsize(93\%)} & \underline{54.7} {\scriptsize(90\%)} \\
\bottomrule
\end{tabular}
\end{table}

The weight stage's gain over SparseGPT depends on its two
activation streams. Table~\ref{tab:stream-ablation} reruns \oursweight{}
at 2:4 with a single stream, the compressed model's activations feeding
both the dense target and the compressed block, as in block-wise
reconstruction under a fixed mask \citep{shin2024rethinking} without
their global propagation, which pairs the two streams as \ours{} does. On
Qwen2.5-0.5B the single stream gives up 0.6\% points, and on LLaMA-3.1-8B
it gives up 5.1\% points, landing 1.3\% points above SparseGPT; the largest
single loss is MMLU, which falls from 44.9 to 32.5.
With one stream the target is the dense
block applied to inputs that already carry upstream error, so it cannot
pull the compressed trajectory back toward the dense one
(Section~\ref{sec:method-block}).
Each cell is a single compression run.
\begin{table}[h]
\caption{Activation streams of the weight stage at 2:4:
eight-task zero-shot average accuracy (\%, $\uparrow$; retention in
parentheses) of \oursweight{} (the SparseGPT \citep{frantar2023sparsegpt} mask with the weight stage,
no mask learning) trained with one stream, the compressed model's
activations as the input to both the dense block that produces the target, $f_i(\widehat{\bm{X}}_i;\bm{W}_i)$,
and the compressed block, as in
\citet{shin2024rethinking} without global propagation, or with the two streams of Section~\ref{sec:method-block}, dense-stream
targets $\bm{X}_{i+1}$ against compressed-stream inputs $\widehat{\bm{X}}_i$, the pairing their global
propagation also uses. Every other
setting is identical. SparseGPT and \oursfull{} rows from
Table~\ref{tab:main}.}
\label{tab:stream-ablation}
\centering
\small
\begin{tabular}{lcc}
\toprule
Method & Qwen2.5-0.5B & LLaMA-3.1-8B \\
\midrule
SparseGPT & 34.1 {\scriptsize(72\%)} & 46.3 {\scriptsize(76\%)} \\
\oursweight{}, one stream & 37.7 {\scriptsize(81\%)} & 47.6 {\scriptsize(78\%)} \\
\oursweight{}, two streams & 38.3 {\scriptsize(83\%)} & 52.7 {\scriptsize(86\%)} \\
\oursfull{} & 39.0 {\scriptsize(84\%)} & 52.8 {\scriptsize(87\%)} \\
\bottomrule
\end{tabular}
\end{table}

\section{\texorpdfstring{Reasoning-Evaluation Details}{Reasoning-Evaluation Details}}
\label{app:reasoning-details}

Generation results depend on protocol choices that log-likelihood
scoring does not have, such as how long a model may think and what
happens when it runs out, so this appendix states them in full before
it extends the results of Section~\ref{sec:results-reasoning}.
Appendix~\ref{app:reasoning-protocol} describes how we evaluate: the
forced-termination mechanism, sampling, grading, and the per-task
thinking budgets. Appendix~\ref{app:reasoning-results} gives the
retention summary and per-task results behind the main text, the
ablation of the two \ours{} stages, and the fidelity measures.
Appendix~\ref{app:reasoning-failures} asks where the compressed models
lose accuracy: mostly by answering wrongly, with budget exhaustion
separating the methods on the Qwen3 models and, on the smallest model,
a format failure.
Appendix~\ref{app:gptoss-weight-stage} closes with the weight-stage
recipe for GPT-OSS-20B and the single-block probes behind it.

\subsection{\texorpdfstring{Evaluation Protocol}{Evaluation Protocol}}
\label{app:reasoning-protocol}

Every generative run serves the checkpoint through \texttt{vLLM} and evaluates
each task zero-shot through the chat template, in both modes except
AIME, which runs in thinking mode only. In thinking mode the model
first generates its thinking and answer up to the task's budget. A
generation that reaches the budget with its thinking still open is
\textbf{force-terminated}: we append the wrap-up sentence ``I have to
give the solution based on the thinking directly now.'' and the chat
format's end-of-thinking marker (\texttt{</think>} for Qwen3, the end of
the analysis channel and the final-channel header for GPT-OSS), and the
model gets 2{,}048 more tokens, sampled at the same settings, to write
its final answer. A generation that stops on its own without closing
its thinking is scored as blank, and in no-thinking mode an answer that
reaches the budget is truncated and graded as is. In no-thinking
mode, thinking is disabled through the chat template where the format
offers a switch (Qwen3) and through a prompt prefill where it does not
(GPT-OSS's harmony format). Every thinking-mode run is checked to
actually think from its logged thinking-token counts; no-thinking mode
is enforced by the prompt itself. Forced answers are scored exactly like
self-terminated ones; alongside accuracy we log, per run, the forced
and terminated percentages, token counts, and the same headline metric
with every forced repeat scored zero.

Sampling follows each family's
reference settings: temperature $0.6$ and top-$p$ $0.95$ (with the
model card's top-$k$ of 20) for Qwen3, and temperature $1.0$, top-$p$
$1.0$ at medium reasoning effort for GPT-OSS. MATH500 is sampled 4
times per problem, AIME 2025 8 times, and GPQA-Main 5 times (all 448
questions, options shuffled); MMLU-Pro
uses 200 questions per category across its 14 categories, BBH 100 per subtask across 27 subtasks, Global-MMLU-Lite
100 per language, MGSM all 11 languages, and TriviaQA 1{,}000
questions. MMLU-Pro,
BBH, and TriviaQA use the first questions of each category, subtask, or
the \texttt{rc.nocontext} validation split, and Global-MMLU-Lite covers
its 23 languages. Checkpoints are served with \texttt{vLLM v0.29.0} (Qwen3) and \texttt{v0.31.0}
(GPT-OSS), and repeated samples of a question differ because no
per-request seed is set, so a rerun does not reproduce a score bit
for bit.

GPQA-Main, MMLU-Pro, and Global-MMLU-Lite use lenient grading: the
letter marked by \texttt{Answer:}, \texttt{answer is}, or
\texttt{\textbackslash boxed\{\}} when present, and otherwise a letter
written in another format in the answer, the text of a single quoted
option, or a single-letter conclusion in the thinking. MATH500 and AIME
grade the last boxed answer after LaTeX normalization with a symbolic
equivalence fallback, MGSM by numeric equality, BBH by normalized exact
match of the final answer line, IFEval by prompt-level strict accuracy,
and TriviaQA by alias containment in the first answer line.

The thinking budgets are anchored on the dense model, so \textbf{a
compressed model gets no more room to think than its dense source
needed}. Each budget (Table~\ref{tab:thinking-budgets}) is the longest
self-terminating dense generation times $1.15$, rounded up to a
multiple of 1{,}024 and capped at the served context minus the answer
allowance and a prompt reserve. The rule produced the Qwen3-4B and
GPT-OSS-20B budgets; the Qwen3-0.6B budgets are not measured on its
dense model but keep a larger model's per-task proportions within the
smaller context.

Two budgets go beyond this default: MMLU-Pro at 0.6B is
set by the rule on its own dense model (22{,}528 tokens), and
AIME on GPT-OSS-20B is served at a 131{,}072-token context so that the
cap does not bind (94{,}208 tokens, which no dense generation
reaches). Several budgets sit at the
cap (AIME at 4B; BBH, GPQA-Main, and MATH500 at 20B). Dense generations
are cut on at most about 1\% of repeats, except on AIME at 0.6B and 4B (5\% and
6\%) and MATH500 at 0.6B (2\%), and the compressed model inherits the
same ceiling.
A compressed model that thinks longer than its
dense source can spend its budget before it answers.
Because the budget is set by generations that end, a
dense generation that never ends, such as a thinking trace caught in a
repetition loop, reaches any budget, and on AIME the Qwen3 budgets are
set by the context window rather than by the longest dense solution.
Dense models are therefore force-terminated on about 1\% of repeats on
the Qwen3 models (5\% to 6\% on AIME) and almost never on GPT-OSS-20B.

On Qwen3-4B, \textbf{raising a budget moves forced stops, not
scores}. A
budget-sensitivity rerun with larger AIME and MMLU-Pro budgets moved
dense AIME accuracy only from 62.5\% to 64.6\%, because the traces the
old budget had cut were mostly going to be wrong.

\begin{table}[h]
\caption{Per-task thinking budgets for Qwen3-0.6B, Qwen3-4B, and
GPT-OSS-20B, in tokens before forced termination.
Each budget is \textbf{the longest self-terminating dense generation on that
task times $1.15$}, rounded up to a multiple of 1{,}024 and
capped at the served context (32{,}768 tokens at 0.6B, 40{,}960 at 4B
and 20B) minus the 2{,}048-token answer allowance and a 4{,}096-token
prompt reserve. The 0.6B budgets other than MMLU-Pro are not measured on
its dense model: they keep a larger model's per-task proportions within
the smaller context. $^{\dagger}$Served at a
131{,}072-token context, so the cap does not bind; no dense generation reaches it.}
\label{tab:thinking-budgets}
\centering
\small
\setlength{\tabcolsep}{4pt}
\begin{tabular}{lccc}
\toprule
Task & Qwen3-0.6B & Qwen3-4B & GPT-OSS-20B \\
\midrule
MATH500 & 24{,}576 & 28{,}672 & 34{,}816 \\
AIME 2025 & 26{,}624 & 34{,}816 & 94{,}208$^{\dagger}$ \\
GPQA-Main & 26{,}624 & 23{,}552 & 34{,}816 \\
MMLU-Pro & 22{,}528 & 20{,}480 & 19{,}456 \\
MGSM & 16{,}384 & 19{,}456 & 15{,}360 \\
BBH & 8{,}192 & 10{,}240 & 34{,}816 \\
IFEval & 20{,}480 & 14{,}336 & 19{,}456 \\
TriviaQA & 8{,}192 & 5{,}120 & 12{,}288 \\
Global-MMLU-Lite & 8{,}192 & 9{,}216 & 8{,}192 \\
\bottomrule
\end{tabular}
\end{table}

\subsection{\texorpdfstring{Retention, Stage Ablation, and Fidelity}{Retention, Stage Ablation, and Fidelity}}
\label{app:reasoning-results}

Table~\ref{tab:reasoning-summary} reports the average relative
accuracy retention, the mean over tasks of the compressed-to-dense
accuracy ratio, and six tables expand it per task and mode, one per model and pattern, with the dense model, the one-shot baselines, and the \ours{} variants (the non-reasoning counterpart is
Table~\ref{tab:retention-nonreasoning}, Appendix~\ref{app:pertask}).
Tables~\ref{tab:reason-qwen06b} and~\ref{tab:reason-qwen06b-24}
cover Qwen3-0.6B, Tables~\ref{tab:reason-qwen4b}
and~\ref{tab:reason-qwen4b-24} Qwen3-4B, and
Tables~\ref{tab:reason-gptoss} and~\ref{tab:reason-gptoss-24}
GPT-OSS-20B, each pair at 4:8 and then 2:4.
AIME appears in thinking mode only, since dense no-thinking AIME is
near floor. The dense Qwen3-0.6B MATH500 reference is scored on one
sample per problem, while the compressed models are scored on four; it
is marked in its tables.

Wanda appears on the log-likelihood suite only, because \textbf{its
compressed models often fail to terminate their reasoning}. On
Qwen3-0.6B at 4:8, 79\% of its thinking-mode MATH500 repeats hit the
budget, so a suite took two to three times as long as for ADMM or
SparseGPT. A rerun restricted to no-thinking mode did not finish
either: the Qwen3-0.6B checkpoints still failed to terminate, and on
Qwen3-4B the projected MATH500 run time was long enough at both
patterns that we stopped it. On GPT-OSS-20B we ran Wanda for
perplexity, KL divergence, and the log-likelihood suite only.

On Qwen3-0.6B at 2:4, \textbf{the weight stage lifts every
one-shot mask far above its one-shot accuracy}, and \oursfull{} retains
the most. Table~\ref{tab:reason-qwen06b-weight24} runs the weight stage,
with no mask learning, on the masks of the two stronger one-shot methods, SparseGPT and ADMM, and places
the results beside the 2:4 \ours{} columns of
Table~\ref{tab:reason-qwen06b-24}. Mean thinking retention is 68\% on the
SparseGPT mask and 69\% on the ADMM mask,
against 72\% for \oursfull{} and 56\% for \oursmask{}, while the one-shot
masks on their own retain 41\% (SparseGPT) and 48\% (ADMM). The same
ablation on the non-reasoning models is in Appendix~\ref{app:pertask}.
On Qwen3-0.6B at 4:8, \textbf{the weight stage on either one-shot
mask retains as much thinking-mode accuracy as \oursfull{}}, and the
mask stage alone retains less.
Table~\ref{tab:reason-qwen06b-weight} runs the weight stage, with no
mask learning, on the masks of the two stronger one-shot methods, SparseGPT and ADMM, and places the
results beside the 4:8 \ours{} columns of
Table~\ref{tab:reason-qwen06b}: \oursmask{} is the mask stage alone
and \oursfull{} combines both stages. Mean thinking retention is 77\%
on the SparseGPT mask and 79\% on the ADMM mask, against 78\% for \oursfull{} and 66\% for \oursmask{}, while the
one-shot masks on their own retain 54\% (SparseGPT) and 59\% (ADMM).
The weight stage thus accounts for most of the recovery at this
pattern: it lifts the SparseGPT mask from 54\% to 77\% and the ADMM
mask from 59\% to 79\%, the two weight-stage variants and
\oursfull{} all fall within 77\% to 79\%, and the per-task winners
split, \oursfull{} on MATH500, MMLU-Pro, and TriviaQA and the ADMM
mask on AIME, MGSM, and IFEval. The \oursweight{} column of
Table~\ref{tab:reason-qwen06b} is the SparseGPT-mask run in all three
suites; the same ablation on the non-reasoning
models is in Appendix~\ref{app:pertask}, where \oursweight{} and
\oursfull{} are within noise of each other at both patterns. The fidelity tables that follow rank
the same checkpoints by KL divergence.

Table~\ref{tab:reason-corpus-kld} splits the held-out KL
divergence of Table~\ref{tab:reasoning-ppl} by corpus and adds the
in-distribution KL divergence on each model's own calibration corpus,
which, as for the non-reasoning models, stays out of the headline
average because it favors the methods calibrated on it.

\begin{table}[h]
\caption{Average relative accuracy retention of every method on the
three reasoning models at 2:4 and 4:8, in thinking mode, no-thinking mode,
and the log-likelihood suite. Retention is the mean over tasks of the compressed-to-dense accuracy ratio
($\uparrow$). Columns are the nine-task
generative suite in thinking and no-thinking mode, and the paper's
eight-task log-likelihood suite.
$^{\ast}$Wanda's generative results are excluded because its reasoning
often fails to terminate within the budgets (on GPT-OSS-20B it was
run on the log-likelihood suite only). Per-task results in
Tables~\ref{tab:reason-qwen06b} to~\ref{tab:reason-gptoss-24}. \textbf{\oursfull{} retains more
thinking-mode accuracy than every one-shot method on every model at
both patterns}, and retention rises with scale.}
\label{tab:reasoning-summary}
\centering
\footnotesize
\setlength{\tabcolsep}{3pt}
\begin{tabular}{llccccccccc}
\toprule
& & \multicolumn{3}{c}{Qwen3-0.6B} & \multicolumn{3}{c}{Qwen3-4B} & \multicolumn{3}{c}{GPT-OSS-20B} \\
\cmidrule(lr){3-5}\cmidrule(lr){6-8}\cmidrule(lr){9-11}
& Method & Think & No-think & Log-lik. & Think & No-think & Log-lik. & Think & No-think & Log-lik. \\
\midrule
 & Wanda & $^{\ast}$-- & $^{\ast}$-- & 80\% & $^{\ast}$-- & $^{\ast}$-- & 84\% & $^{\ast}$-- & $^{\ast}$-- & 87\% \\
 & SparseGPT & 41\% & 58\% & 83\% & 66\% & 69\% & 84\% & 80\% & 79\% & 92\% \\
 & ADMM & 48\% & 63\% & 84\% & 72\% & 74\% & 88\% & 80\% & 80\% & 89\% \\
\oursrow \cellcolor{white} & \oursmask & 56\% & 59\% & 85\% & 75\% & 77\% & 89\% & 87\% & 87\% & 94\% \\
\ourssep
\oursrow \cellcolor{white}\multirow{-5}{*}{2:4} & \oursfull & 72\% & 67\% & 80\% & 81\% & 80\% & 91\% & 91\% & 90\% & 96\% \\
\midrule
 & Wanda & $^{\ast}$-- & $^{\ast}$-- & 85\% & $^{\ast}$-- & $^{\ast}$-- & 87\% & $^{\ast}$-- & $^{\ast}$-- & 93\% \\
 & SparseGPT & 54\% & 67\% & 88\% & 77\% & 78\% & 89\% & 88\% & 86\% & 94\% \\
 & ADMM & 59\% & 73\% & 89\% & 81\% & 80\% & 91\% & 88\% & 86\% & 92\% \\
\oursrow \cellcolor{white} & \oursmask & 66\% & 72\% & 89\% & 81\% & 81\% & 93\% & 91\% & 91\% & 96\% \\
\ourssep
\oursrow \cellcolor{white}\multirow{-5}{*}{4:8} & \oursfull & 78\% & 79\% & 89\% & 85\% & 84\% & 93\% & 92\% & 92\% & 96\% \\
\bottomrule
\end{tabular}
\end{table}

\begin{table}[t]
\caption{Perplexity and held-out KL divergence on the reasoning models, with
thinking-mode accuracy and generation length from Table~\ref{tab:reasoning-main} for
reference. Columns are thinking-mode accuracy
(mean over the nine-task generative suite, \%, $\uparrow$; \textbf{thinking-mode
retention, \% of dense, in parentheses}, as in Table~\ref{tab:reasoning-summary}), held-out
perplexity (mean of WikiText-2 and C4, $\downarrow$), and KL divergence
to the dense model averaged over the same two held-out corpora
(nats/token, top-512, $\downarrow$), as in Table~\ref{tab:main}, and the
mean number of tokens generated per answer in thinking mode, averaged over the nine tasks
(Len).
$^{\ast}$Wanda's generative results are excluded because its reasoning
often fails to terminate within the budgets (on GPT-OSS-20B Wanda was
run for perplexity, KL divergence, and the log-likelihood suite only). GPT-OSS-20B is a chat-format model whose raw-text
perplexity is high even when dense and does not track its reasoning
quality; Wanda's falls below dense. Per-task, per-corpus, and
in-distribution results in Appendix~\ref{app:reasoning-details}. Best compressed method
per column and pattern in \textbf{bold}, the second best \underline{underlined}. \textbf{Held-out fidelity does not rank the reasoning models: the
one-shot methods often reach lower perplexity and KL divergence than
\ours{} at lower thinking-mode accuracy.}}
\label{tab:reasoning-ppl}
\centering
\scriptsize
\setlength{\tabcolsep}{2pt}
\begin{tabular}{llcccccccccccc}
\toprule
& & \multicolumn{4}{c}{Qwen3-0.6B} & \multicolumn{4}{c}{Qwen3-4B} & \multicolumn{4}{c}{GPT-OSS-20B} \\
\cmidrule(lr){3-6}\cmidrule(lr){7-10}\cmidrule(lr){11-14}
& Method & Acc & PPL & KLD & Len & Acc & PPL & KLD & Len & Acc & PPL & KLD & Len \\
\midrule
 & Dense & 41.9 & 54.3 & -- & 3{,}629 & 71.8 & 34.8 & -- & 4{,}110 & 76.8 & 736.1 & -- & 2{,}588 \\
\midrule
 & Wanda & $^{\ast}$-- & 204.8 & 1.197 & -- & $^{\ast}$-- & 83.3 & 0.861 & -- & $^{\ast}$-- & \textbf{375.8} & 0.873 & -- \\
 & SparseGPT & 17.4 {\scriptsize(41\%)} & 148.7 & 0.952 & 8{,}070 & 49.7 {\scriptsize(66\%)} & 76.3 & 0.787 & 7{,}973 & 62.7 {\scriptsize(80\%)} & \underline{1211.5} & \underline{0.354} & 3{,}829 \\
 & ADMM & 21.0 {\scriptsize(48\%)} & \textbf{123.0} & \textbf{0.805} & 6{,}904 & 54.2 {\scriptsize(72\%)} & \textbf{62.5} & \underline{0.697} & 6{,}407 & 62.8 {\scriptsize(80\%)} & 1583.7 & \textbf{0.343} & 3{,}350 \\
\oursrow \cellcolor{white} & \oursmask & \underline{25.1} {\scriptsize(56\%)} & \underline{144.5} & \underline{0.920} & 5{,}620 & \underline{56.3} {\scriptsize(75\%)} & 89.4 & 0.780 & 5{,}508 & \underline{68.1} {\scriptsize(87\%)} & 3063.3 & 0.576 & 3{,}268 \\
\ourssep
\oursrow \cellcolor{white}\multirow{-5}{*}{2:4} & \oursfull & \textbf{31.9} {\scriptsize(72\%)} & 249.8 & 2.350 & 4{,}327 & \textbf{60.4} {\scriptsize(81\%)} & \underline{67.8} & \textbf{0.620} & 4{,}857 & \textbf{70.4} {\scriptsize(91\%)} & 2846.4 & 0.553 & 3{,}276 \\
\midrule
 & Wanda & $^{\ast}$-- & 126.2 & 0.770 & -- & $^{\ast}$-- & 65.3 & 0.588 & -- & $^{\ast}$-- & \textbf{447.4} & 0.520 & -- \\
 & SparseGPT & 23.7 {\scriptsize(54\%)} & 114.5 & 0.647 & 7{,}106 & 57.2 {\scriptsize(77\%)} & \underline{61.0} & 0.559 & 5{,}866 & 68.1 {\scriptsize(88\%)} & \underline{1303.1} & \underline{0.287} & 3{,}138 \\
 & ADMM & 26.5 {\scriptsize(59\%)} & \textbf{100.1} & \textbf{0.579} & 5{,}659 & \underline{60.0} {\scriptsize(81\%)} & \textbf{53.2} & \textbf{0.507} & 5{,}355 & 68.1 {\scriptsize(88\%)} & 1843.2 & \textbf{0.283} & 3{,}196 \\
\oursrow \cellcolor{white} & \oursmask & \underline{29.0} {\scriptsize(66\%)} & \underline{110.0} & \underline{0.633} & 4{,}861 & \underline{60.0} {\scriptsize(81\%)} & 72.2 & 0.599 & 5{,}030 & \underline{70.4} {\scriptsize(91\%)} & 3078.9 & 0.495 & 2{,}993 \\
\ourssep
\oursrow \cellcolor{white}\multirow{-5}{*}{4:8} & \oursfull & \textbf{34.5} {\scriptsize(78\%)} & 136.9 & 1.251 & 4{,}217 & \textbf{62.4} {\scriptsize(85\%)} & 61.2 & \underline{0.519} & 4{,}748 & \textbf{71.4} {\scriptsize(92\%)} & 2958.8 & 0.509 & 2{,}920 \\
\bottomrule
\end{tabular}
\end{table}

\begin{table}[h]
\caption{Per-corpus KL divergence to the dense model of every method
on the three reasoning models at 2:4 and 4:8. Values are in
nats/token, top-512, $\downarrow$. Corpora are WikiText-2 and C4 (held
out, averaged in Table~\ref{tab:reasoning-ppl}) and each model's own
calibration corpus (in distribution, excluded from that average as for
the non-reasoning models, since it favors the methods calibrated on
it). \textbf{On the
calibration corpus, both \ours{} variants have lower KL divergence than
every one-shot method on every model and pattern.}}
\label{tab:reason-corpus-kld}
\centering
\footnotesize
\setlength{\tabcolsep}{3pt}
\begin{tabular}{llccccccccc}
\toprule
& & \multicolumn{3}{c}{Qwen3-0.6B} & \multicolumn{3}{c}{Qwen3-4B} & \multicolumn{3}{c}{GPT-OSS-20B} \\
\cmidrule(lr){3-5}\cmidrule(lr){6-8}\cmidrule(lr){9-11}
& Method & WikiText-2 & C4 & Calib. & WikiText-2 & C4 & Calib. & WikiText-2 & C4 & Calib. \\
\midrule
 & Wanda & 1.219 & 1.175 & 0.934 & 0.923 & 0.798 & 0.712 & 0.661 & 1.085 & 0.414 \\
 & SparseGPT & 1.037 & 0.868 & 0.572 & 0.850 & 0.724 & 0.510 & 0.399 & 0.310 & 0.227 \\
 & ADMM & 0.863 & 0.746 & 0.451 & 0.758 & 0.636 & 0.398 & 0.386 & 0.300 & 0.203 \\
\oursrow \cellcolor{white} & \oursmask & 1.006 & 0.835 & 0.278 & 0.875 & 0.685 & 0.232 & 0.457 & 0.695 & 0.099 \\
\ourssep
\oursrow \cellcolor{white}\multirow{-5}{*}{2:4} & \oursfull & 2.371 & 2.329 & 0.144 & 0.690 & 0.550 & 0.112 & 0.431 & 0.675 & 0.076 \\
\midrule
 & Wanda & 0.787 & 0.754 & 0.639 & 0.638 & 0.539 & 0.517 & 0.422 & 0.618 & 0.271 \\
 & SparseGPT & 0.689 & 0.605 & 0.409 & 0.616 & 0.502 & 0.353 & 0.320 & 0.255 & 0.160 \\
 & ADMM & 0.604 & 0.554 & 0.331 & 0.559 & 0.455 & 0.281 & 0.318 & 0.249 & 0.144 \\
\oursrow \cellcolor{white} & \oursmask & 0.716 & 0.551 & 0.201 & 0.668 & 0.530 & 0.162 & 0.467 & 0.523 & 0.072 \\
\ourssep
\oursrow \cellcolor{white}\multirow{-5}{*}{4:8} & \oursfull & 1.279 & 1.224 & 0.110 & 0.593 & 0.444 & 0.085 & 0.455 & 0.563 & 0.060 \\
\bottomrule
\end{tabular}
\end{table}

\begin{table}[h]
\caption{Per-task accuracy of every method on Qwen3-0.6B at 4:8,
in thinking mode, no-thinking mode, and the log-likelihood suite.
Accuracy is in \%; mean retention is the mean over tasks of the
compressed-to-dense accuracy ratio, as in Table~\ref{tab:reasoning-summary}.
Retention, the share of dense accuracy kept, is in parentheses.
Wanda is omitted because its reasoning often fails to terminate within
the budgets; its log-likelihood retention is in
Table~\ref{tab:reasoning-summary}. \oursweight{} runs the weight stage on the one-shot SparseGPT
mask with no mask learning (the stage ablation of
Appendix~\ref{app:reasoning-details}); its column is evaluated in all three suites with the same protocol as the
other columns. The weight stage on the ADMM
mask is in Table~\ref{tab:reason-qwen06b-weight}.
$\dagger$: the dense MATH500
reference uses one sample per problem, the compressed models four. AIME is evaluated in thinking mode only.
Per task and pattern, the best compressed method is in bold and the second best underlined.
The 2:4 results are in Table~\ref{tab:reason-qwen06b-24}.
\textbf{In thinking mode, \oursfull{} retains the most of any 4:8 method.}}
\label{tab:reason-qwen06b}
\centering
\small
\setlength{\tabcolsep}{3pt}
\begin{tabular}{lccc>{\columncolor{shade}}c>{\columncolor{shade}}c>{\columncolor{shade}}c}
\toprule
& & \multicolumn{5}{c}{4:8} \\
\cmidrule(lr){3-7}
Task & Dense & SparseGPT & ADMM & \oursweight & \oursmask & \oursfull \\
\midrule
\multicolumn{7}{l}{\textit{Thinking mode}} \\
 MATH500 ($\times$4) & 71.0$^\dagger$ & 27.9 {\scriptsize(39\%)} & 35.9 {\scriptsize(51\%)} & \underline{58.5} {\scriptsize(82\%)} & 49.8 {\scriptsize(70\%)} & \textbf{61.4} {\scriptsize(86\%)} \\
 AIME 2025 ($\times$8) & 17.9 & 0.0 {\scriptsize(0\%)} & 1.3 {\scriptsize(7\%)} & \underline{8.8} {\scriptsize(49\%)} & 5.0 {\scriptsize(28\%)} & \textbf{9.2} {\scriptsize(51\%)} \\
 GPQA-Main ($\times$5) & 26.7 & 24.7 {\scriptsize(93\%)} & 24.2 {\scriptsize(91\%)} & \textbf{26.4} {\scriptsize(99\%)} & \underline{25.4} {\scriptsize(95\%)} & 25.3 {\scriptsize(95\%)} \\
 MMLU-Pro & 36.4 & 19.3 {\scriptsize(53\%)} & 20.5 {\scriptsize(56\%)} & \underline{26.8} {\scriptsize(74\%)} & 24.5 {\scriptsize(67\%)} & \textbf{28.3} {\scriptsize(78\%)} \\
 MGSM & 49.8 & 21.5 {\scriptsize(43\%)} & 25.9 {\scriptsize(52\%)} & \underline{39.4} {\scriptsize(79\%)} & 33.5 {\scriptsize(67\%)} & \textbf{39.6} {\scriptsize(80\%)} \\
 BBH & 51.6 & 34.1 {\scriptsize(66\%)} & 38.6 {\scriptsize(75\%)} & \textbf{46.9} {\scriptsize(91\%)} & 22.9 {\scriptsize(44\%)} & \underline{45.5} {\scriptsize(88\%)} \\
 IFEval & 62.1 & 48.4 {\scriptsize(78\%)} & 54.5 {\scriptsize(88\%)} & 54.3 {\scriptsize(88\%)} & \textbf{56.6} {\scriptsize(91\%)} & \underline{56.4} {\scriptsize(91\%)} \\
 TriviaQA & 19.4 & 7.5 {\scriptsize(39\%)} & 6.9 {\scriptsize(36\%)} & \underline{8.8} {\scriptsize(45\%)} & \underline{8.8} {\scriptsize(45\%)} & \textbf{9.8} {\scriptsize(51\%)} \\
 Global-MMLU-Lite & 42.0 & 30.3 {\scriptsize(72\%)} & 30.5 {\scriptsize(73\%)} & \textbf{37.3} {\scriptsize(89\%)} & 34.5 {\scriptsize(82\%)} & \underline{35.0} {\scriptsize(83\%)} \\
 Mean retention & 100\% & 54\% & 59\% & 77\% & 66\% & 78\% \\
\midrule
\multicolumn{7}{l}{\textit{No-thinking mode}} \\
 MATH500 ($\times$4) & 48.0$^\dagger$ & 17.9 {\scriptsize(37\%)} & 21.8 {\scriptsize(45\%)} & \textbf{37.0} {\scriptsize(77\%)} & 31.6 {\scriptsize(66\%)} & \underline{36.9} {\scriptsize(77\%)} \\
 GPQA-Main ($\times$5) & 29.3 & \underline{25.7} {\scriptsize(88\%)} & 25.4 {\scriptsize(87\%)} & \textbf{26.4} {\scriptsize(90\%)} & 23.5 {\scriptsize(80\%)} & 24.6 {\scriptsize(84\%)} \\
 MMLU-Pro & 22.7 & 17.9 {\scriptsize(79\%)} & \underline{20.5} {\scriptsize(90\%)} & \textbf{21.2} {\scriptsize(93\%)} & 17.2 {\scriptsize(76\%)} & 17.2 {\scriptsize(76\%)} \\
 MGSM & 34.0 & 12.6 {\scriptsize(37\%)} & 16.3 {\scriptsize(48\%)} & \textbf{26.1} {\scriptsize(77\%)} & 21.5 {\scriptsize(63\%)} & \underline{25.4} {\scriptsize(75\%)} \\
 BBH & 34.8 & 27.4 {\scriptsize(79\%)} & 29.1 {\scriptsize(84\%)} & \textbf{31.9} {\scriptsize(92\%)} & 22.0 {\scriptsize(63\%)} & \underline{29.5} {\scriptsize(85\%)} \\
 IFEval & 56.7 & 43.1 {\scriptsize(76\%)} & 47.5 {\scriptsize(84\%)} & \underline{53.8} {\scriptsize(95\%)} & \textbf{54.7} {\scriptsize(96\%)} & 53.4 {\scriptsize(94\%)} \\
 TriviaQA & 16.2 & 7.2 {\scriptsize(44\%)} & 9.0 {\scriptsize(56\%)} & \textbf{10.7} {\scriptsize(66\%)} & \underline{9.4} {\scriptsize(58\%)} & \textbf{10.7} {\scriptsize(66\%)} \\
 Global-MMLU-Lite & 34.7 & \underline{32.9} {\scriptsize(95\%)} & 31.1 {\scriptsize(90\%)} & \textbf{34.0} {\scriptsize(98\%)} & 25.1 {\scriptsize(72\%)} & 26.4 {\scriptsize(76\%)} \\
 Mean retention & 100\% & 67\% & 73\% & 86\% & 72\% & 79\% \\
\midrule
\multicolumn{7}{l}{\textit{Log-likelihood suite}} \\
 MMLU & 40.3 & 32.9 {\scriptsize(82\%)} & 36.2 {\scriptsize(90\%)} & 36.3 {\scriptsize(90\%)} & \underline{36.7} {\scriptsize(91\%)} & \textbf{38.6} {\scriptsize(96\%)} \\
 HellaSwag & 37.6 & \underline{33.1} {\scriptsize(88\%)} & 32.9 {\scriptsize(88\%)} & \textbf{33.9} {\scriptsize(90\%)} & 32.7 {\scriptsize(87\%)} & 32.6 {\scriptsize(87\%)} \\
 RACE & 33.8 & \textbf{32.9} {\scriptsize(97\%)} & 32.2 {\scriptsize(95\%)} & \underline{32.4} {\scriptsize(96\%)} & 31.4 {\scriptsize(93\%)} & 31.8 {\scriptsize(94\%)} \\
 PIQA & 67.4 & \underline{63.1} {\scriptsize(94\%)} & 62.5 {\scriptsize(93\%)} & 61.8 {\scriptsize(92\%)} & \textbf{63.6} {\scriptsize(94\%)} & 63.0 {\scriptsize(93\%)} \\
 WinoGrande & 56.2 & 53.0 {\scriptsize(94\%)} & 52.6 {\scriptsize(94\%)} & \textbf{54.5} {\scriptsize(97\%)} & 53.0 {\scriptsize(94\%)} & \underline{54.0} {\scriptsize(96\%)} \\
 ARC-Easy & 61.0 & 50.6 {\scriptsize(83\%)} & \textbf{53.2} {\scriptsize(87\%)} & 51.1 {\scriptsize(84\%)} & 49.3 {\scriptsize(81\%)} & \underline{52.1} {\scriptsize(85\%)} \\
 ARC-Challenge & 31.7 & 24.4 {\scriptsize(77\%)} & 26.2 {\scriptsize(83\%)} & 25.4 {\scriptsize(80\%)} & \underline{26.6} {\scriptsize(84\%)} & \textbf{26.8} {\scriptsize(85\%)} \\
 OpenBookQA & 20.8 & \underline{18.4} {\scriptsize(88\%)} & 17.0 {\scriptsize(82\%)} & \textbf{18.6} {\scriptsize(89\%)} & 17.8 {\scriptsize(86\%)} & 15.6 {\scriptsize(75\%)} \\
 Eight-task average & 43.6 & 38.5 & \underline{39.1} & \textbf{39.3} & 38.9 & \textbf{39.3} \\
 Mean retention & 100\% & 88\% & 89\% & 90\% & 89\% & 89\% \\
\bottomrule
\end{tabular}
\end{table}

\begin{table}[h]
\caption{Per-task accuracy of every method on Qwen3-0.6B at 2:4,
in thinking mode, no-thinking mode, and the log-likelihood suite.
Accuracy, retention in parentheses, and mean retention are as in
Table~\ref{tab:reason-qwen06b}, and Wanda is omitted for the same reason.
$\dagger$: the dense MATH500
reference uses one sample per problem, the compressed models four. AIME is evaluated in thinking mode only.
$\ddagger$: \oursmask{}'s thinking-mode BBH loss is mostly the model copying the
answer template ``Answer: \textless{}your answer\textgreater{}'' instead of an answer (69\% of
replies, against 18\% for \oursfull{}).
Per task and pattern, the best compressed method is in bold and the second best underlined.
\textbf{In thinking mode, \oursfull{} retains the most of any 2:4 method.}}
\label{tab:reason-qwen06b-24}
\centering
\small
\setlength{\tabcolsep}{3pt}
\begin{tabular}{lccc>{\columncolor{shade}}c>{\columncolor{shade}}c}
\toprule
& & \multicolumn{4}{c}{2:4} \\
\cmidrule(lr){3-6}
Task & Dense & SparseGPT & ADMM & \oursmask & \oursfull \\
\midrule
\multicolumn{6}{l}{\textit{Thinking mode}} \\
 MATH500 ($\times$4) & 71.0$^\dagger$ & 13.5 {\scriptsize(19\%)} & 22.2 {\scriptsize(31\%)} & \underline{41.4} {\scriptsize(58\%)} & \textbf{55.7} {\scriptsize(78\%)} \\
 AIME 2025 ($\times$8) & 17.9 & 0.4 {\scriptsize(2\%)} & 0.0 {\scriptsize(0\%)} & \underline{1.7} {\scriptsize(9\%)} & \textbf{7.5} {\scriptsize(42\%)} \\
 GPQA-Main ($\times$5) & 26.7 & 22.5 {\scriptsize(84\%)} & \underline{24.4} {\scriptsize(91\%)} & 23.6 {\scriptsize(88\%)} & \textbf{24.8} {\scriptsize(93\%)} \\
 MMLU-Pro & 36.4 & 16.0 {\scriptsize(44\%)} & 17.8 {\scriptsize(49\%)} & \underline{21.4} {\scriptsize(59\%)} & \textbf{26.5} {\scriptsize(73\%)} \\
 MGSM & 49.8 & 11.7 {\scriptsize(24\%)} & 19.3 {\scriptsize(39\%)} & \underline{28.7} {\scriptsize(58\%)} & \textbf{37.1} {\scriptsize(74\%)} \\
 BBH$^\ddagger$ & 51.6 & 20.8 {\scriptsize(40\%)} & \underline{23.8} {\scriptsize(46\%)} & 13.4 {\scriptsize(26\%)} & \textbf{36.3} {\scriptsize(70\%)} \\
 IFEval & 62.1 & 40.7 {\scriptsize(65\%)} & 48.4 {\scriptsize(78\%)} & \underline{55.5} {\scriptsize(89\%)} & \textbf{57.5} {\scriptsize(93\%)} \\
 TriviaQA & 19.4 & \underline{6.9} {\scriptsize(36\%)} & 5.6 {\scriptsize(29\%)} & \textbf{8.4} {\scriptsize(43\%)} & \textbf{8.4} {\scriptsize(43\%)} \\
 Global-MMLU-Lite & 42.0 & 24.5 {\scriptsize(58\%)} & 27.1 {\scriptsize(65\%)} & \underline{31.7} {\scriptsize(75\%)} & \textbf{33.7} {\scriptsize(80\%)} \\
 Mean retention & 100\% & 41\% & 48\% & 56\% & 72\% \\
\midrule
\multicolumn{6}{l}{\textit{No-thinking mode}} \\
 MATH500 ($\times$4) & 48.0$^\dagger$ & 11.1 {\scriptsize(23\%)} & 15.4 {\scriptsize(32\%)} & \underline{25.3} {\scriptsize(53\%)} & \textbf{32.9} {\scriptsize(69\%)} \\
 GPQA-Main ($\times$5) & 29.3 & \textbf{24.2} {\scriptsize(83\%)} & \underline{24.0} {\scriptsize(82\%)} & 18.2 {\scriptsize(62\%)} & 16.0 {\scriptsize(55\%)} \\
 MMLU-Pro & 22.7 & \underline{17.0} {\scriptsize(75\%)} & \textbf{17.6} {\scriptsize(78\%)} & 15.1 {\scriptsize(67\%)} & 13.1 {\scriptsize(58\%)} \\
 MGSM & 34.0 & 8.0 {\scriptsize(24\%)} & 13.0 {\scriptsize(38\%)} & \underline{17.8} {\scriptsize(52\%)} & \textbf{23.6} {\scriptsize(69\%)} \\
 BBH & 34.8 & 16.9 {\scriptsize(48\%)} & \underline{22.4} {\scriptsize(64\%)} & 14.5 {\scriptsize(42\%)} & \textbf{26.6} {\scriptsize(76\%)} \\
 IFEval & 56.7 & 42.3 {\scriptsize(75\%)} & 45.5 {\scriptsize(80\%)} & \underline{50.8} {\scriptsize(90\%)} & \textbf{54.3} {\scriptsize(96\%)} \\
 TriviaQA & 16.2 & 7.4 {\scriptsize(46\%)} & 7.1 {\scriptsize(44\%)} & \underline{8.8} {\scriptsize(54\%)} & \textbf{9.6} {\scriptsize(59\%)} \\
 Global-MMLU-Lite & 34.7 & \underline{30.7} {\scriptsize(89\%)} & \textbf{30.9} {\scriptsize(89\%)} & 17.7 {\scriptsize(51\%)} & 17.7 {\scriptsize(51\%)} \\
 Mean retention & 100\% & 58\% & 63\% & 59\% & 67\% \\
\midrule
\multicolumn{6}{l}{\textit{Log-likelihood suite}} \\
 MMLU & 40.3 & \underline{33.4} {\scriptsize(83\%)} & 33.1 {\scriptsize(82\%)} & \textbf{34.2} {\scriptsize(85\%)} & 23.4 {\scriptsize(58\%)} \\
 HellaSwag & 37.6 & 31.4 {\scriptsize(84\%)} & \textbf{32.1} {\scriptsize(85\%)} & 31.7 {\scriptsize(84\%)} & \underline{31.9} {\scriptsize(85\%)} \\
 RACE & 33.8 & \underline{30.8} {\scriptsize(91\%)} & \textbf{31.2} {\scriptsize(92\%)} & 28.9 {\scriptsize(86\%)} & 30.4 {\scriptsize(90\%)} \\
 PIQA & 67.4 & 59.1 {\scriptsize(88\%)} & \underline{61.0} {\scriptsize(91\%)} & \textbf{61.9} {\scriptsize(92\%)} & 59.9 {\scriptsize(89\%)} \\
 WinoGrande & 56.2 & \textbf{55.2} {\scriptsize(98\%)} & 52.5 {\scriptsize(93\%)} & \underline{53.3} {\scriptsize(95\%)} & 50.4 {\scriptsize(90\%)} \\
 ARC-Easy & 61.0 & 44.3 {\scriptsize(73\%)} & \textbf{47.9} {\scriptsize(79\%)} & \underline{47.3} {\scriptsize(78\%)} & 45.5 {\scriptsize(75\%)} \\
 ARC-Challenge & 31.7 & 22.4 {\scriptsize(71\%)} & \underline{24.5} {\scriptsize(77\%)} & \textbf{26.0} {\scriptsize(82\%)} & \underline{24.5} {\scriptsize(77\%)} \\
 OpenBookQA & 20.8 & 15.2 {\scriptsize(73\%)} & \underline{15.8} {\scriptsize(76\%)} & \textbf{16.6} {\scriptsize(80\%)} & \textbf{16.6} {\scriptsize(80\%)} \\
 Eight-task average & 43.6 & 36.5 & \underline{37.3} & \textbf{37.5} & 35.3 \\
 Mean retention & 100\% & 83\% & 84\% & 85\% & 80\% \\
\bottomrule
\end{tabular}
\end{table}

\begin{table}[h]
\caption{Stage ablation on Qwen3-0.6B at 4:8 in thinking mode:
the weight stage run on each one-shot mask with no mask learning
(\oursweight{} on the masks of the two stronger one-shot methods, SparseGPT and ADMM), beside
\oursmask{} and \oursfull{}. Accuracy is in \%, retention is in
parentheses, and mean retention is as in
Table~\ref{tab:reason-qwen06b}, which also gives the one-shot masks'
own accuracy. The best compressed method per task is in bold and the
second best underlined.
$\dagger$: the dense MATH500 reference uses one sample per problem,
the compressed models four.
\textbf{The weight stage on either one-shot mask retains 77\% to 79\%,
level with \oursfull{}, while \oursmask{} alone retains 66\%.}}
\label{tab:reason-qwen06b-weight}
\centering
\small
\setlength{\tabcolsep}{3pt}
\begin{tabular}{lc>{\columncolor{shade}}c>{\columncolor{shade}}c>{\columncolor{shade}}c>{\columncolor{shade}}c}
\toprule
& & \multicolumn{2}{c}{\oursweight{} on the mask of} & & \\
\cmidrule(lr){3-4}
Task & Dense & SparseGPT & ADMM & \oursmask & \oursfull \\
\midrule
 MATH500 ($\times$4) & 71.0$^\dagger$ & 58.5 {\scriptsize(82\%)} & \underline{60.2} {\scriptsize(85\%)} & 49.8 {\scriptsize(70\%)} & \textbf{61.4} {\scriptsize(86\%)} \\
 AIME 2025 ($\times$8) & 17.9 & 8.8 {\scriptsize(49\%)} & \textbf{10.4} {\scriptsize(58\%)} & 5.0 {\scriptsize(28\%)} & \underline{9.2} {\scriptsize(51\%)} \\
 GPQA-Main ($\times$5) & 26.7 & \underline{26.4} {\scriptsize(99\%)} & \textbf{26.5} {\scriptsize(99\%)} & 25.4 {\scriptsize(95\%)} & 25.3 {\scriptsize(95\%)} \\
 MMLU-Pro & 36.4 & 26.8 {\scriptsize(74\%)} & \underline{27.8} {\scriptsize(76\%)} & 24.5 {\scriptsize(67\%)} & \textbf{28.3} {\scriptsize(78\%)} \\
 MGSM & 49.8 & 39.4 {\scriptsize(79\%)} & \textbf{40.0} {\scriptsize(80\%)} & 33.5 {\scriptsize(67\%)} & \underline{39.6} {\scriptsize(80\%)} \\
 BBH & 51.6 & \textbf{46.9} {\scriptsize(91\%)} & \underline{46.8} {\scriptsize(91\%)} & 22.9 {\scriptsize(44\%)} & 45.5 {\scriptsize(88\%)} \\
 IFEval & 62.1 & 54.3 {\scriptsize(88\%)} & \textbf{56.9} {\scriptsize(92\%)} & \underline{56.6} {\scriptsize(91\%)} & 56.4 {\scriptsize(91\%)} \\
 TriviaQA & 19.4 & 8.8 {\scriptsize(45\%)} & \underline{9.1} {\scriptsize(47\%)} & 8.8 {\scriptsize(45\%)} & \textbf{9.8} {\scriptsize(51\%)} \\
 Global-MMLU-Lite & 42.0 & \textbf{37.3} {\scriptsize(89\%)} & \underline{36.3} {\scriptsize(86\%)} & 34.5 {\scriptsize(82\%)} & 35.0 {\scriptsize(83\%)} \\
 Mean retention & 100\% & 77\% & 79\% & 66\% & 78\% \\
\bottomrule
\end{tabular}
\end{table}

\begin{table}[h]
\caption{Stage ablation on Qwen3-0.6B at 2:4 in thinking mode:
the weight stage run on each one-shot mask with no mask learning
(\oursweight{} on the masks of the two stronger one-shot methods, SparseGPT and ADMM), beside
\oursmask{} and \oursfull{}. Accuracy is in \%, retention is in
parentheses, and mean retention is as in
Table~\ref{tab:reason-qwen06b-24}, which also gives the one-shot masks'
own accuracy. The best compressed method per task is in bold and the
second best underlined. $\dagger$: the dense MATH500 reference uses
one sample per problem, the compressed models four. $\ddagger$: most of the BBH loss of
the SparseGPT and ADMM rows and of \oursmask{} is the model copying the
answer template ``Answer: \textless{}your answer\textgreater{}'' instead of an answer (65\%,
46\%, and 69\% of replies, against 18\% for \oursfull{}); on the replies
with an answer, the two weight-stage rows and \oursfull{} score 41\% to
47\%.
\textbf{The weight stage lifts every one-shot mask far above its
one-shot accuracy, and \oursfull{} retains the most.}}
\label{tab:reason-qwen06b-weight24}
\centering
\small
\setlength{\tabcolsep}{3pt}
\begin{tabular}{lccccc}
\toprule
& & \multicolumn{2}{c}{\oursweight{} on the mask of} & & \\
\cmidrule(lr){3-4}
Task & Dense & SparseGPT & ADMM & \oursmask & \oursfull \\
\midrule
 MATH500 ($\times$4) & 71.0$^\dagger$ & 54.8 {\scriptsize(77\%)} & \underline{55.3} {\scriptsize(78\%)} & 41.4 {\scriptsize(58\%)} & \textbf{55.7} {\scriptsize(78\%)} \\
 AIME 2025 ($\times$8) & 17.9 & 6.2 {\scriptsize(35\%)} & \underline{7.1} {\scriptsize(40\%)} & 1.7 {\scriptsize(9\%)} & \textbf{7.5} {\scriptsize(42\%)} \\
 GPQA-Main ($\times$5) & 26.7 & \textbf{26.7} {\scriptsize(100\%)} & \underline{25.8} {\scriptsize(97\%)} & 23.6 {\scriptsize(88\%)} & 24.8 {\scriptsize(93\%)} \\
 MMLU-Pro & 36.4 & 25.5 {\scriptsize(70\%)} & \underline{25.6} {\scriptsize(70\%)} & 21.4 {\scriptsize(59\%)} & \textbf{26.5} {\scriptsize(73\%)} \\
 MGSM & 49.8 & \textbf{38.0} {\scriptsize(76\%)} & \underline{37.6} {\scriptsize(76\%)} & 28.7 {\scriptsize(58\%)} & 37.1 {\scriptsize(74\%)} \\
 BBH$^\ddagger$ & 51.6 & 14.3 {\scriptsize(28\%)} & \underline{25.3} {\scriptsize(49\%)} & 13.4 {\scriptsize(26\%)} & \textbf{36.3} {\scriptsize(70\%)} \\
 IFEval & 62.1 & \underline{55.5} {\scriptsize(89\%)} & 54.0 {\scriptsize(87\%)} & \underline{55.5} {\scriptsize(89\%)} & \textbf{57.5} {\scriptsize(93\%)} \\
 TriviaQA & 19.4 & \textbf{10.3} {\scriptsize(53\%)} & \underline{9.0} {\scriptsize(46\%)} & 8.4 {\scriptsize(43\%)} & 8.4 {\scriptsize(43\%)} \\
 Global-MMLU-Lite & 42.0 & \textbf{33.7} {\scriptsize(80\%)} & \underline{32.0} {\scriptsize(76\%)} & 31.7 {\scriptsize(75\%)} & \textbf{33.7} {\scriptsize(80\%)} \\
 Mean retention & 100\% & 68\% & 69\% & 56\% & 72\% \\
\bottomrule
\end{tabular}
\end{table}

\begin{table}[h]
\caption{Per-task accuracy of every method on Qwen3-4B at 4:8,
in thinking mode, no-thinking mode, and the log-likelihood suite.
Accuracy is in \%; mean retention is the mean over tasks of the
compressed-to-dense accuracy ratio, as in Table~\ref{tab:reasoning-summary}.
Retention, the share of dense accuracy kept, is in parentheses.
Wanda is omitted because its reasoning often fails to terminate within
the budgets; its log-likelihood retention is in
Table~\ref{tab:reasoning-summary}. AIME is evaluated in thinking mode only.
Per task and pattern, the best compressed method is in bold and the second best underlined.
The 2:4 results are in Table~\ref{tab:reason-qwen4b-24}.
\textbf{\oursfull{} retains at least as much as every other 4:8 method in every mode.}}
\label{tab:reason-qwen4b}
\centering
\small
\setlength{\tabcolsep}{3pt}
\begin{tabular}{lccc>{\columncolor{shade}}c>{\columncolor{shade}}c}
\toprule
& & \multicolumn{4}{c}{4:8} \\
\cmidrule(lr){3-6}
Task & Dense & SparseGPT & ADMM & \oursmask & \oursfull \\
\midrule
\multicolumn{6}{l}{\textit{Thinking mode}} \\
 MATH500 ($\times$4) & 92.4 & 85.6 {\scriptsize(93\%)} & 86.5 {\scriptsize(94\%)} & \underline{88.4} {\scriptsize(96\%)} & \textbf{90.2} {\scriptsize(98\%)} \\
 AIME 2025 ($\times$8) & 64.6 & 35.8 {\scriptsize(55\%)} & \underline{46.7} {\scriptsize(72\%)} & 43.3 {\scriptsize(67\%)} & \textbf{47.1} {\scriptsize(73\%)} \\
 GPQA-Main ($\times$5) & 46.4 & 33.6 {\scriptsize(72\%)} & 34.9 {\scriptsize(75\%)} & \underline{35.5} {\scriptsize(77\%)} & \textbf{39.8} {\scriptsize(86\%)} \\
 MMLU-Pro & 69.4 & 52.3 {\scriptsize(75\%)} & \underline{56.5} {\scriptsize(81\%)} & 55.5 {\scriptsize(80\%)} & \textbf{58.9} {\scriptsize(85\%)} \\
 MGSM & 83.3 & 73.4 {\scriptsize(88\%)} & 76.3 {\scriptsize(92\%)} & \underline{78.0} {\scriptsize(94\%)} & \textbf{79.2} {\scriptsize(95\%)} \\
 BBH & 85.4 & 76.1 {\scriptsize(89\%)} & \underline{78.1} {\scriptsize(91\%)} & 75.7 {\scriptsize(89\%)} & \textbf{79.7} {\scriptsize(93\%)} \\
 IFEval & 84.5 & 76.7 {\scriptsize(91\%)} & 77.3 {\scriptsize(91\%)} & \textbf{80.2} {\scriptsize(95\%)} & \underline{79.9} {\scriptsize(95\%)} \\
 TriviaQA & 48.9 & 23.8 {\scriptsize(49\%)} & 23.6 {\scriptsize(48\%)} & \underline{23.9} {\scriptsize(49\%)} & \textbf{25.7} {\scriptsize(53\%)} \\
 Global-MMLU-Lite & 71.0 & 57.7 {\scriptsize(81\%)} & \underline{60.5} {\scriptsize(85\%)} & 59.4 {\scriptsize(84\%)} & \textbf{61.3} {\scriptsize(86\%)} \\
 Mean retention & 100\% & 77\% & 81\% & 81\% & 85\% \\
\midrule
\multicolumn{6}{l}{\textit{No-thinking mode}} \\
 MATH500 ($\times$4) & 81.3 & 68.3 {\scriptsize(84\%)} & 69.7 {\scriptsize(86\%)} & \underline{72.6} {\scriptsize(89\%)} & \textbf{75.4} {\scriptsize(93\%)} \\
 GPQA-Main ($\times$5) & 36.3 & 27.2 {\scriptsize(75\%)} & 28.9 {\scriptsize(80\%)} & \underline{29.4} {\scriptsize(81\%)} & \textbf{30.3} {\scriptsize(83\%)} \\
 MMLU-Pro & 58.5 & 41.8 {\scriptsize(71\%)} & 44.5 {\scriptsize(76\%)} & \underline{46.0} {\scriptsize(79\%)} & \textbf{49.7} {\scriptsize(85\%)} \\
 MGSM & 76.4 & 65.0 {\scriptsize(85\%)} & 67.1 {\scriptsize(88\%)} & \underline{67.9} {\scriptsize(89\%)} & \textbf{70.6} {\scriptsize(92\%)} \\
 BBH & 74.5 & 64.4 {\scriptsize(86\%)} & 63.3 {\scriptsize(85\%)} & \underline{64.6} {\scriptsize(87\%)} & \textbf{64.8} {\scriptsize(87\%)} \\
 IFEval & 80.4 & 73.4 {\scriptsize(91\%)} & 75.8 {\scriptsize(94\%)} & \textbf{77.6} {\scriptsize(97\%)} & \underline{77.3} {\scriptsize(96\%)} \\
 TriviaQA & 39.3 & 18.4 {\scriptsize(47\%)} & \underline{20.4} {\scriptsize(52\%)} & 18.2 {\scriptsize(46\%)} & \textbf{21.3} {\scriptsize(54\%)} \\
 Global-MMLU-Lite & 58.5 & 47.0 {\scriptsize(80\%)} & \underline{47.5} {\scriptsize(81\%)} & 47.4 {\scriptsize(81\%)} & \textbf{47.8} {\scriptsize(82\%)} \\
 Mean retention & 100\% & 78\% & 80\% & 81\% & 84\% \\
\midrule
\multicolumn{6}{l}{\textit{Log-likelihood suite}} \\
 MMLU & 68.3 & 59.9 {\scriptsize(88\%)} & 60.0 {\scriptsize(88\%)} & \underline{61.7} {\scriptsize(90\%)} & \textbf{62.2} {\scriptsize(91\%)} \\
 HellaSwag & 52.2 & 43.2 {\scriptsize(83\%)} & 43.9 {\scriptsize(84\%)} & \underline{45.2} {\scriptsize(87\%)} & \textbf{45.9} {\scriptsize(88\%)} \\
 RACE & 41.5 & \underline{38.9} {\scriptsize(94\%)} & \textbf{39.1} {\scriptsize(94\%)} & 38.5 {\scriptsize(93\%)} & \underline{38.9} {\scriptsize(94\%)} \\
 PIQA & 75.0 & 69.9 {\scriptsize(93\%)} & \underline{70.8} {\scriptsize(94\%)} & \underline{70.8} {\scriptsize(94\%)} & \textbf{71.3} {\scriptsize(95\%)} \\
 WinoGrande & 66.0 & 63.0 {\scriptsize(95\%)} & \underline{63.2} {\scriptsize(96\%)} & \textbf{63.5} {\scriptsize(96\%)} & 61.9 {\scriptsize(94\%)} \\
 ARC-Easy & 80.6 & 72.8 {\scriptsize(90\%)} & \underline{76.0} {\scriptsize(94\%)} & \underline{76.0} {\scriptsize(94\%)} & \textbf{77.0} {\scriptsize(96\%)} \\
 ARC-Challenge & 50.9 & 42.8 {\scriptsize(84\%)} & \textbf{45.9} {\scriptsize(90\%)} & \underline{45.6} {\scriptsize(90\%)} & 45.1 {\scriptsize(89\%)} \\
 OpenBookQA & 29.8 & 26.0 {\scriptsize(87\%)} & 27.0 {\scriptsize(91\%)} & \underline{28.8} {\scriptsize(97\%)} & \textbf{29.8} {\scriptsize(100\%)} \\
 Eight-task average & 58.0 & 52.1 & 53.3 & \underline{53.8} & \textbf{54.0} \\
 Mean retention & 100\% & 89\% & 91\% & 93\% & 93\% \\
\bottomrule
\end{tabular}
\end{table}

\begin{table}[h]
\caption{Per-task accuracy of every method on Qwen3-4B at 2:4,
in thinking mode, no-thinking mode, and the log-likelihood suite.
Accuracy, retention in parentheses, and mean retention are as in
Table~\ref{tab:reason-qwen4b}, and Wanda is omitted for the same reason.
AIME is evaluated in thinking mode only.
Per task and pattern, the best compressed method is in bold and the second best underlined.
\textbf{\oursfull{} retains at least as much as every other 2:4 method in every mode.}}
\label{tab:reason-qwen4b-24}
\centering
\small
\setlength{\tabcolsep}{3pt}
\begin{tabular}{lccc>{\columncolor{shade}}c>{\columncolor{shade}}c}
\toprule
& & \multicolumn{4}{c}{2:4} \\
\cmidrule(lr){3-6}
Task & Dense & SparseGPT & ADMM & \oursmask & \oursfull \\
\midrule
\multicolumn{6}{l}{\textit{Thinking mode}} \\
 MATH500 ($\times$4) & 92.4 & 77.7 {\scriptsize(84\%)} & 82.3 {\scriptsize(89\%)} & \underline{85.5} {\scriptsize(93\%)} & \textbf{89.6} {\scriptsize(97\%)} \\
 AIME 2025 ($\times$8) & 64.6 & 18.3 {\scriptsize(28\%)} & 32.1 {\scriptsize(50\%)} & \underline{34.6} {\scriptsize(54\%)} & \textbf{46.3} {\scriptsize(72\%)} \\
 GPQA-Main ($\times$5) & 46.4 & 26.1 {\scriptsize(56\%)} & 30.0 {\scriptsize(65\%)} & \underline{32.2} {\scriptsize(69\%)} & \textbf{34.7} {\scriptsize(75\%)} \\
 MMLU-Pro & 69.4 & 46.3 {\scriptsize(67\%)} & 49.9 {\scriptsize(72\%)} & \underline{51.3} {\scriptsize(74\%)} & \textbf{56.4} {\scriptsize(81\%)} \\
 MGSM & 83.3 & 67.3 {\scriptsize(81\%)} & 70.7 {\scriptsize(85\%)} & \underline{75.5} {\scriptsize(91\%)} & \textbf{77.2} {\scriptsize(93\%)} \\
 BBH & 85.4 & 72.1 {\scriptsize(84\%)} & \underline{73.9} {\scriptsize(87\%)} & 73.6 {\scriptsize(86\%)} & \textbf{78.9} {\scriptsize(92\%)} \\
 IFEval & 84.5 & 70.1 {\scriptsize(83\%)} & 75.2 {\scriptsize(89\%)} & \underline{77.6} {\scriptsize(92\%)} & \textbf{79.1} {\scriptsize(94\%)} \\
 TriviaQA & 48.9 & 18.0 {\scriptsize(37\%)} & 18.8 {\scriptsize(38\%)} & \underline{19.9} {\scriptsize(41\%)} & \textbf{22.6} {\scriptsize(46\%)} \\
 Global-MMLU-Lite & 71.0 & 51.6 {\scriptsize(73\%)} & 54.8 {\scriptsize(77\%)} & \underline{56.6} {\scriptsize(80\%)} & \textbf{58.5} {\scriptsize(82\%)} \\
 Mean retention & 100\% & 66\% & 72\% & 75\% & 81\% \\
\midrule
\multicolumn{6}{l}{\textit{No-thinking mode}} \\
 MATH500 ($\times$4) & 81.3 & 59.8 {\scriptsize(74\%)} & 63.7 {\scriptsize(78\%)} & \underline{67.8} {\scriptsize(83\%)} & \textbf{74.0} {\scriptsize(91\%)} \\
 GPQA-Main ($\times$5) & 36.3 & 24.4 {\scriptsize(67\%)} & \underline{27.3} {\scriptsize(75\%)} & \underline{27.3} {\scriptsize(75\%)} & \textbf{27.6} {\scriptsize(76\%)} \\
 MMLU-Pro & 58.5 & 37.5 {\scriptsize(64\%)} & 40.0 {\scriptsize(68\%)} & \underline{42.8} {\scriptsize(73\%)} & \textbf{46.3} {\scriptsize(79\%)} \\
 MGSM & 76.4 & 55.3 {\scriptsize(72\%)} & 60.3 {\scriptsize(79\%)} & \underline{64.0} {\scriptsize(84\%)} & \textbf{66.8} {\scriptsize(87\%)} \\
 BBH & 74.5 & 58.3 {\scriptsize(78\%)} & \underline{61.4} {\scriptsize(82\%)} & 60.5 {\scriptsize(81\%)} & \textbf{63.9} {\scriptsize(86\%)} \\
 IFEval & 80.4 & 68.9 {\scriptsize(86\%)} & 71.7 {\scriptsize(89\%)} & \textbf{78.0} {\scriptsize(97\%)} & \underline{76.7} {\scriptsize(95\%)} \\
 TriviaQA & 39.3 & 14.8 {\scriptsize(38\%)} & \underline{16.6} {\scriptsize(42\%)} & 15.7 {\scriptsize(40\%)} & \textbf{18.1} {\scriptsize(46\%)} \\
 Global-MMLU-Lite & 58.5 & 42.2 {\scriptsize(72\%)} & \underline{47.2} {\scriptsize(81\%)} & 46.6 {\scriptsize(80\%)} & \textbf{47.7} {\scriptsize(82\%)} \\
 Mean retention & 100\% & 69\% & 74\% & 77\% & 80\% \\
\midrule
\multicolumn{6}{l}{\textit{Log-likelihood suite}} \\
 MMLU & 68.3 & 55.7 {\scriptsize(82\%)} & 56.4 {\scriptsize(83\%)} & \underline{58.7} {\scriptsize(86\%)} & \textbf{61.1} {\scriptsize(89\%)} \\
 HellaSwag & 52.2 & 40.8 {\scriptsize(78\%)} & 41.7 {\scriptsize(80\%)} & \underline{42.9} {\scriptsize(82\%)} & \textbf{44.0} {\scriptsize(84\%)} \\
 RACE & 41.5 & 38.0 {\scriptsize(91\%)} & \underline{38.9} {\scriptsize(94\%)} & \underline{38.9} {\scriptsize(94\%)} & \textbf{40.0} {\scriptsize(96\%)} \\
 PIQA & 75.0 & 68.3 {\scriptsize(91\%)} & \underline{69.5} {\scriptsize(93\%)} & 69.0 {\scriptsize(92\%)} & \textbf{70.0} {\scriptsize(93\%)} \\
 WinoGrande & 66.0 & \underline{62.7} {\scriptsize(95\%)} & 61.1 {\scriptsize(93\%)} & \textbf{62.8} {\scriptsize(95\%)} & 62.0 {\scriptsize(94\%)} \\
 ARC-Easy & 80.6 & 69.3 {\scriptsize(86\%)} & 72.2 {\scriptsize(90\%)} & \underline{72.6} {\scriptsize(90\%)} & \textbf{74.7} {\scriptsize(93\%)} \\
 ARC-Challenge & 50.9 & 38.2 {\scriptsize(75\%)} & \underline{43.1} {\scriptsize(85\%)} & 41.6 {\scriptsize(82\%)} & \textbf{45.4} {\scriptsize(89\%)} \\
 OpenBookQA & 29.8 & 22.8 {\scriptsize(77\%)} & 25.6 {\scriptsize(86\%)} & \textbf{27.2} {\scriptsize(91\%)} & \underline{27.0} {\scriptsize(91\%)} \\
 Eight-task average & 58.0 & 49.5 & 51.1 & \underline{51.7} & \textbf{53.0} \\
 Mean retention & 100\% & 84\% & 88\% & 89\% & 91\% \\
\bottomrule
\end{tabular}
\end{table}

\begin{table}[h]
\caption{Per-task accuracy of every method on GPT-OSS-20B at 4:8,
in thinking mode, no-thinking mode, and the log-likelihood suite.
Accuracy is in \%; mean retention is the mean over tasks of the
compressed-to-dense accuracy ratio, as in Table~\ref{tab:reasoning-summary}.
Retention, the share of dense accuracy kept, is in parentheses.
Wanda's generative suite was not run on this model; its log-likelihood retention is in Table~\ref{tab:reasoning-summary}. Every method calibrates on the same 4{,}096 windows (Section~\ref{sec:setup}). AIME is evaluated in thinking mode only.
Per task and pattern, the best compressed method is in bold and the second best underlined.
The 2:4 results are in Table~\ref{tab:reason-gptoss-24}.
\textbf{Both \ours{} variants retain more than either one-shot method in both generative modes at 4:8}.}
\label{tab:reason-gptoss}
\centering
\small
\setlength{\tabcolsep}{3pt}
\begin{tabular}{lccc>{\columncolor{shade}}c>{\columncolor{shade}}c}
\toprule
& & \multicolumn{4}{c}{4:8} \\
\cmidrule(lr){3-6}
Task & Dense & SparseGPT & ADMM & \oursmask & \oursfull \\
\midrule
\multicolumn{6}{l}{\textit{Thinking mode}} \\
 MATH500 ($\times$4) & 89.7 & 86.9 {\scriptsize(97\%)} & 86.2 {\scriptsize(96\%)} & \textbf{88.7} {\scriptsize(99\%)} & \underline{88.0} {\scriptsize(98\%)} \\
 AIME 2025 ($\times$8) & 73.8 & 58.3 {\scriptsize(79\%)} & 57.1 {\scriptsize(77\%)} & \underline{62.5} {\scriptsize(85\%)} & \textbf{67.5} {\scriptsize(91\%)} \\
 GPQA-Main ($\times$5) & 61.9 & 53.4 {\scriptsize(86\%)} & 52.7 {\scriptsize(85\%)} & \textbf{55.6} {\scriptsize(90\%)} & \underline{55.3} {\scriptsize(89\%)} \\
 MMLU-Pro & 73.0 & 63.1 {\scriptsize(86\%)} & \underline{63.2} {\scriptsize(87\%)} & \textbf{67.6} {\scriptsize(93\%)} & \textbf{67.6} {\scriptsize(93\%)} \\
 MGSM & 89.8 & 85.6 {\scriptsize(95\%)} & 85.5 {\scriptsize(95\%)} & \underline{88.5} {\scriptsize(99\%)} & \textbf{88.7} {\scriptsize(99\%)} \\
 BBH & 85.7 & 81.0 {\scriptsize(95\%)} & 81.3 {\scriptsize(95\%)} & \underline{82.1} {\scriptsize(96\%)} & \textbf{83.8} {\scriptsize(98\%)} \\
 IFEval & 79.5 & 79.7 {\scriptsize(100\%)} & \textbf{80.4} {\scriptsize(101\%)} & \underline{79.9} {\scriptsize(100\%)} & 79.5 {\scriptsize(100\%)} \\
 TriviaQA & 61.8 & 36.9 {\scriptsize(60\%)} & 37.8 {\scriptsize(61\%)} & \underline{39.8} {\scriptsize(64\%)} & \textbf{40.2} {\scriptsize(65\%)} \\
 Global-MMLU-Lite & 75.8 & 67.7 {\scriptsize(89\%)} & 68.3 {\scriptsize(90\%)} & \underline{69.3} {\scriptsize(91\%)} & \textbf{71.8} {\scriptsize(95\%)} \\
 Mean retention & 100\% & 88\% & 88\% & 91\% & 92\% \\
\midrule
\multicolumn{6}{l}{\textit{No-thinking mode}} \\
 MATH500 ($\times$4) & 69.5 & 65.3 {\scriptsize(94\%)} & 67.1 {\scriptsize(97\%)} & \underline{73.3} {\scriptsize(105\%)} & \textbf{74.0} {\scriptsize(106\%)} \\
 GPQA-Main ($\times$5) & 47.8 & 39.2 {\scriptsize(82\%)} & 38.9 {\scriptsize(81\%)} & \underline{41.7} {\scriptsize(87\%)} & \textbf{42.7} {\scriptsize(89\%)} \\
 MMLU-Pro & 59.0 & 51.5 {\scriptsize(87\%)} & 53.3 {\scriptsize(90\%)} & \underline{55.6} {\scriptsize(94\%)} & \textbf{56.4} {\scriptsize(96\%)} \\
 MGSM & 77.5 & 70.1 {\scriptsize(90\%)} & 70.4 {\scriptsize(91\%)} & \underline{76.5} {\scriptsize(99\%)} & \textbf{78.0} {\scriptsize(101\%)} \\
 BBH & 67.0 & \underline{64.0} {\scriptsize(96\%)} & 62.3 {\scriptsize(93\%)} & 63.9 {\scriptsize(95\%)} & \textbf{65.4} {\scriptsize(98\%)} \\
 IFEval & 67.3 & \textbf{65.6} {\scriptsize(98\%)} & 63.6 {\scriptsize(95\%)} & 64.1 {\scriptsize(95\%)} & \underline{64.7} {\scriptsize(96\%)} \\
 TriviaQA & 44.6 & 24.3 {\scriptsize(54\%)} & 24.8 {\scriptsize(56\%)} & \underline{26.6} {\scriptsize(60\%)} & \textbf{27.2} {\scriptsize(61\%)} \\
 Global-MMLU-Lite & 64.0 & 55.0 {\scriptsize(86\%)} & 56.0 {\scriptsize(87\%)} & \textbf{59.5} {\scriptsize(93\%)} & \underline{59.0} {\scriptsize(92\%)} \\
 Mean retention & 100\% & 86\% & 86\% & 91\% & 92\% \\
\midrule
\multicolumn{6}{l}{\textit{Log-likelihood suite}} \\
 MMLU & 67.0 & 59.7 {\scriptsize(89\%)} & 57.4 {\scriptsize(86\%)} & \underline{61.3} {\scriptsize(92\%)} & \textbf{62.8} {\scriptsize(94\%)} \\
 HellaSwag & 47.0 & \underline{42.6} {\scriptsize(91\%)} & 42.2 {\scriptsize(90\%)} & \textbf{42.7} {\scriptsize(91\%)} & \underline{42.6} {\scriptsize(91\%)} \\
 RACE & 39.2 & 36.7 {\scriptsize(93\%)} & \textbf{38.0} {\scriptsize(97\%)} & 37.2 {\scriptsize(95\%)} & \underline{37.9} {\scriptsize(97\%)} \\
 PIQA & 72.6 & \textbf{72.2} {\scriptsize(99\%)} & \underline{71.5} {\scriptsize(98\%)} & 71.3 {\scriptsize(98\%)} & 71.0 {\scriptsize(98\%)} \\
 WinoGrande & 64.0 & \underline{63.5} {\scriptsize(99\%)} & 61.1 {\scriptsize(95\%)} & \textbf{63.6} {\scriptsize(99\%)} & 62.6 {\scriptsize(98\%)} \\
 ARC-Easy & 65.0 & 60.8 {\scriptsize(94\%)} & 60.8 {\scriptsize(93\%)} & \textbf{62.5} {\scriptsize(96\%)} & \underline{62.4} {\scriptsize(96\%)} \\
 ARC-Challenge & 41.1 & 39.2 {\scriptsize(95\%)} & 38.8 {\scriptsize(94\%)} & \underline{40.9} {\scriptsize(99\%)} & \textbf{41.0} {\scriptsize(100\%)} \\
 OpenBookQA & 25.0 & 23.0 {\scriptsize(92\%)} & 21.4 {\scriptsize(86\%)} & \underline{23.6} {\scriptsize(94\%)} & \textbf{24.4} {\scriptsize(98\%)} \\
 Eight-task average & 52.6 & 49.7 & 48.9 & \underline{50.4} & \textbf{50.6} \\
 Mean retention & 100\% & 94\% & 92\% & 96\% & 96\% \\
\bottomrule
\end{tabular}
\end{table}

\begin{table}[h]
\caption{Per-task accuracy of every method on GPT-OSS-20B at 2:4,
in thinking mode, no-thinking mode, and the log-likelihood suite.
Accuracy, retention in parentheses, and mean retention are as in
Table~\ref{tab:reason-gptoss}, and Wanda is omitted for the same reason.
Every method calibrates on the same 4{,}096 windows (Section~\ref{sec:setup}). AIME is evaluated in thinking mode only.
Per task and pattern, the best compressed method is in bold and the second best underlined.
\textbf{Both \ours{} variants retain more than either one-shot method in both generative modes at 2:4}.}
\label{tab:reason-gptoss-24}
\centering
\small
\setlength{\tabcolsep}{3pt}
\begin{tabular}{lccc>{\columncolor{shade}}c>{\columncolor{shade}}c}
\toprule
& & \multicolumn{4}{c}{2:4} \\
\cmidrule(lr){3-6}
Task & Dense & SparseGPT & ADMM & \oursmask & \oursfull \\
\midrule
\multicolumn{6}{l}{\textit{Thinking mode}} \\
 MATH500 ($\times$4) & 89.7 & 83.3 {\scriptsize(93\%)} & 82.8 {\scriptsize(92\%)} & \underline{87.1} {\scriptsize(97\%)} & \textbf{87.8} {\scriptsize(98\%)} \\
 AIME 2025 ($\times$8) & 73.8 & 45.8 {\scriptsize(62\%)} & 43.3 {\scriptsize(59\%)} & \underline{60.0} {\scriptsize(81\%)} & \textbf{67.1} {\scriptsize(91\%)} \\
 GPQA-Main ($\times$5) & 61.9 & 46.5 {\scriptsize(75\%)} & 45.5 {\scriptsize(73\%)} & \underline{52.7} {\scriptsize(85\%)} & \textbf{56.5} {\scriptsize(91\%)} \\
 MMLU-Pro & 73.0 & 59.3 {\scriptsize(81\%)} & 59.6 {\scriptsize(82\%)} & \underline{64.8} {\scriptsize(89\%)} & \textbf{66.8} {\scriptsize(92\%)} \\
 MGSM & 89.8 & 82.3 {\scriptsize(92\%)} & 82.5 {\scriptsize(92\%)} & \underline{86.7} {\scriptsize(97\%)} & \textbf{88.1} {\scriptsize(98\%)} \\
 BBH & 85.7 & 79.3 {\scriptsize(93\%)} & 78.9 {\scriptsize(92\%)} & \underline{81.2} {\scriptsize(95\%)} & \textbf{83.4} {\scriptsize(97\%)} \\
 IFEval & 79.5 & 76.7 {\scriptsize(96\%)} & 77.4 {\scriptsize(97\%)} & \textbf{80.4} {\scriptsize(101\%)} & \underline{79.5} {\scriptsize(100\%)} \\
 TriviaQA & 61.8 & 28.3 {\scriptsize(46\%)} & 31.7 {\scriptsize(51\%)} & \underline{34.1} {\scriptsize(55\%)} & \textbf{36.4} {\scriptsize(59\%)} \\
 Global-MMLU-Lite & 75.8 & 62.6 {\scriptsize(83\%)} & 63.3 {\scriptsize(84\%)} & \underline{66.0} {\scriptsize(87\%)} & \textbf{68.3} {\scriptsize(90\%)} \\
 Mean retention & 100\% & 80\% & 80\% & 87\% & 91\% \\
\midrule
\multicolumn{6}{l}{\textit{No-thinking mode}} \\
 MATH500 ($\times$4) & 69.5 & 61.5 {\scriptsize(88\%)} & 63.4 {\scriptsize(91\%)} & \underline{72.6} {\scriptsize(104\%)} & \textbf{73.0} {\scriptsize(105\%)} \\
 GPQA-Main ($\times$5) & 47.8 & 35.7 {\scriptsize(75\%)} & 34.1 {\scriptsize(71\%)} & \underline{38.6} {\scriptsize(81\%)} & \textbf{42.0} {\scriptsize(88\%)} \\
 MMLU-Pro & 59.0 & 46.4 {\scriptsize(79\%)} & 47.3 {\scriptsize(80\%)} & \underline{52.4} {\scriptsize(89\%)} & \textbf{55.2} {\scriptsize(94\%)} \\
 MGSM & 77.5 & 61.2 {\scriptsize(79\%)} & 65.7 {\scriptsize(85\%)} & \underline{74.6} {\scriptsize(96\%)} & \textbf{76.7} {\scriptsize(99\%)} \\
 BBH & 67.0 & 60.4 {\scriptsize(90\%)} & \textbf{63.4} {\scriptsize(95\%)} & 59.7 {\scriptsize(89\%)} & \underline{62.4} {\scriptsize(93\%)} \\
 IFEval & 67.3 & \textbf{65.8} {\scriptsize(98\%)} & 63.2 {\scriptsize(94\%)} & \underline{63.8} {\scriptsize(95\%)} & 62.8 {\scriptsize(93\%)} \\
 TriviaQA & 44.6 & 20.0 {\scriptsize(45\%)} & 18.8 {\scriptsize(42\%)} & \textbf{25.1} {\scriptsize(56\%)} & \underline{24.1} {\scriptsize(54\%)} \\
 Global-MMLU-Lite & 64.0 & 48.5 {\scriptsize(76\%)} & 51.6 {\scriptsize(81\%)} & \underline{55.4} {\scriptsize(87\%)} & \textbf{58.0} {\scriptsize(91\%)} \\
 Mean retention & 100\% & 79\% & 80\% & 87\% & 90\% \\
\midrule
\multicolumn{6}{l}{\textit{Log-likelihood suite}} \\
 MMLU & 67.0 & 57.5 {\scriptsize(86\%)} & 52.7 {\scriptsize(79\%)} & \underline{58.8} {\scriptsize(88\%)} & \textbf{60.7} {\scriptsize(91\%)} \\
 HellaSwag & 47.0 & \underline{41.1} {\scriptsize(87\%)} & 40.8 {\scriptsize(87\%)} & 40.9 {\scriptsize(87\%)} & \textbf{42.0} {\scriptsize(89\%)} \\
 RACE & 39.2 & 36.3 {\scriptsize(93\%)} & \underline{36.5} {\scriptsize(93\%)} & \textbf{37.4} {\scriptsize(95\%)} & \textbf{37.4} {\scriptsize(95\%)} \\
 PIQA & 72.6 & \underline{70.7} {\scriptsize(97\%)} & 69.9 {\scriptsize(96\%)} & 69.6 {\scriptsize(96\%)} & \textbf{71.2} {\scriptsize(98\%)} \\
 WinoGrande & 64.0 & 60.9 {\scriptsize(95\%)} & 60.9 {\scriptsize(95\%)} & \underline{61.9} {\scriptsize(97\%)} & \textbf{62.0} {\scriptsize(97\%)} \\
 ARC-Easy & 65.0 & 59.6 {\scriptsize(92\%)} & 59.3 {\scriptsize(91\%)} & \underline{60.2} {\scriptsize(93\%)} & \textbf{61.1} {\scriptsize(94\%)} \\
 ARC-Challenge & 41.1 & 38.7 {\scriptsize(94\%)} & 37.5 {\scriptsize(91\%)} & \underline{38.9} {\scriptsize(95\%)} & \textbf{40.5} {\scriptsize(99\%)} \\
 OpenBookQA & 25.0 & 22.2 {\scriptsize(89\%)} & 19.8 {\scriptsize(79\%)} & \underline{25.0} {\scriptsize(100\%)} & \textbf{25.4} {\scriptsize(102\%)} \\
 Eight-task average & 52.6 & 48.4 & 47.2 & \underline{49.1} & \textbf{50.0} \\
 Mean retention & 100\% & 92\% & 89\% & 94\% & 96\% \\
\bottomrule
\end{tabular}
\end{table}

\textbf{Fidelity on non-reasoning text does not rank the reasoning
models, while fidelity on their own reasoning does.} On non-reasoning
text the one-shot methods often look better than \ours{}
(Table~\ref{tab:reasoning-ppl}). On GPT-OSS-20B at 4:8, ADMM and
SparseGPT reach well under two thirds of \oursmask's held-out KL divergence and a
lower perplexity yet trail it in thinking-mode accuracy; on Qwen3-0.6B
ADMM has lower held-out perplexity and KL divergence than \oursmask{}
at lower accuracy, and \oursfull{} pairs the highest accuracy with the
highest held-out KL divergence. Measured instead on each model's own
self-generated corpus, which every method calibrates on, the KL
divergence orders the methods as thinking-mode retention does in every
complete cell of Table~\ref{tab:reasoning-summary}, up to two near ties
(\oursmask{} and ADMM on Qwen3-4B at 4:8, 0.15\% points apart, and
SparseGPT and ADMM on GPT-OSS-20B at 4:8, less than 0.01\% points apart). On
GPT-OSS-20B at 4:8, for instance, \oursmask{} has half the
in-distribution KL divergence of ADMM and SparseGPT, and \oursfull{}
less still
(Table~\ref{tab:reason-corpus-kld}). Perplexity and KL divergence on
non-reasoning text, which order the non-reasoning results of
Section~\ref{sec:results-nonreasoning}, are therefore no substitute for
evaluating reasoning, while the in-distribution measure tracks it.

\subsection{\texorpdfstring{Where the Compressed Models Lose Accuracy}{Where the Compressed Models Lose Accuracy}}
\label{app:reasoning-failures}

\textbf{Where the compressed models lose, they lose by answering
wrongly, not by failing to generate.} On GPT-OSS-20B, forced loops (a
budget-cut thinking trace that repeats itself),
harmony-format leaks, and missing final channels are all zero in
the 16{,}571 scored generations of \oursmask{} at 4:8, and it has one
answer loop (a long final answer that repeats itself), on MMLU-Pro; across all eight
compressed checkpoints there are no forced loops, and the other three
failures number 15 of 132{,}568 generations. Forced stops are rare on every task (at most
3.3\% of a task's repeats, ADMM on AIME at 2:4),
and for \oursmask{} at 4:8 wrong answers are 92\% or more of the
lost repeats on every task but BBH, AIME included (47 of 47); across the
eight checkpoints they are at least 88\% on every task but BBH, where
77\% to 87\% are wrong and most of the rest are answer lines the grader
cannot parse.
On Qwen3-4B, wrong answers are 72\% or more of the lost repeats
of \oursmask{} at 4:8 on every task, AIME included (45 of 57), and over
95\% on GPQA, MMLU-Pro, Global-MMLU-Lite, MGSM, and TriviaQA; forced
loops are rare (at most 3.3\% of repeats, on AIME), and the one
format failure is a single BBH subtask where the compressed model
copies the prompt's answer placeholder.

Hand-labeled samples trace the wrong answers to wrong problem setups
and lost knowledge rather than to broken deduction. AIME losses are
wrong problem setups verified only for arithmetic (14 of 20
GPT-OSS labels; at 4B, half the invalid final answers are values AIME cannot
have), and GPQA losses are lost facts and mechanisms or late guesses.
On TriviaQA, most thinking-mode questions that the dense model answers
and the compressed model loses name a wrong fact outright (71\% at 4B
and 74\% at 20B); most of the rest reach a correct alias in the
thinking and reason away from it, and refusals are almost absent.
\textbf{The lost answers are short, committed, and unhedged, matching
how the dense model answers questions it never knew.}
This is consistent with
the view that transformer feed-forward layers act as key-value
memories storing factual associations
\citep{geva2021kv,meng2022rome} while attention moves information
between positions: our recipe prunes exactly the MLP projections, and
what it loses is lookup, not control. The flip side is a deployment
path: since reasoning stays intact, retrieval augmentation or tool
calls could re-supply the lost facts from external sources,
a recovery we flag as future work
(Appendix~\ref{app:limitations}).

Compressed models think longer than their dense sources, and on
the Qwen3 models \textbf{the more accuracy a checkpoint loses, the
longer it thinks}; since every extra token is served, length is itself
a cost at deployment. Table~\ref{tab:reason-length} reports thinking-mode length
relative to dense and the share of repeats cut off by the budget.
Across the compressed checkpoints of each Qwen3 model, the
Spearman correlation between length ratio and thinking retention is
$-0.93$ on Qwen3-0.6B and $-0.88$ on Qwen3-4B (8 checkpoints each).
On the Qwen3 models \oursfull{} adds the least, 20\% to 25\% more tokens
against 48\% to 131\% for the one-shot methods. There, the
weight stage shortens generation at every point we measured
(Qwen3-0.6B from $1.52\times$ to $1.20\times$ at 2:4), and
moving from 4:8 to 2:4 lengthens generation for \oursmask{} and the
one-shot methods but barely for \oursfull.

\textbf{On the Qwen3 models, how often a method runs out of
budget tracks how much it retains} (Spearman $-0.95$ and $-0.83$):
\oursfull{} is force-terminated on a few percent of repeats where the
one-shot methods reach up to 32.0\% (Table~\ref{tab:reason-length}, with
retention in Table~\ref{tab:reasoning-summary}). On GPT-OSS-20B, whose budgets no dense
generation reaches, almost nothing is force-terminated (at most 0.6\%
of repeats averaged over tasks, for any method), so the budget does not
separate the methods there, even though the \ours{} variants generate
more tokens than the one-shot methods.
\begin{table}[h]
\caption{Thinking-mode generation length and budget use of every
method on the three reasoning models at 4:8 and 2:4. Length is the mean over the
nine tasks of generated tokens per answer relative to the dense model
($\times$), and Forced is the share of repeats force-terminated by the thinking
budget (\%). Dense is force-terminated on 1.2\%,
1.1\%, and 0.0\% of repeats (Qwen3-0.6B, Qwen3-4B, GPT-OSS-20B). Wanda is omitted (Appendix~\ref{app:reasoning-results}).
\textbf{On the Qwen3 models \oursfull{} generates the fewest
extra tokens and is cut off least, tied with \oursmask{} on Qwen3-4B at 4:8}; on GPT-OSS-20B the \ours{}
variants generate more than the one-shot methods, and almost no answer
of any method reaches the budget.}
\label{tab:reason-length}
\centering
\footnotesize
\setlength{\tabcolsep}{4pt}
\begin{tabular}{llcccc}
\toprule
& & \multicolumn{2}{c}{4:8} & \multicolumn{2}{c}{2:4} \\
\cmidrule(lr){3-4}\cmidrule(lr){5-6}
Model & Method & Length ($\times$) & Forced (\%) & Length ($\times$) & Forced (\%) \\
\midrule
 & SparseGPT & 2.05 & 25.4 & 2.31 & 32.0 \\
 & ADMM & 1.57 & 17.4 & 1.84 & 24.6 \\
\oursrow \cellcolor{white} & \oursmask & 1.35 & 6.3 & 1.52 & 11.8 \\
\ourssep
\oursrow \cellcolor{white}\multirow{-4}{*}{Qwen3-0.6B} & \oursfull & 1.22 & 3.4 & 1.20 & 3.8 \\
\midrule
 & SparseGPT & 1.59 & 12.1 & 2.27 & 23.8 \\
 & ADMM & 1.48 & 8.0 & 1.80 & 14.3 \\
\oursrow \cellcolor{white} & \oursmask & 1.27 & 2.8 & 1.44 & 4.6 \\
\ourssep
\oursrow \cellcolor{white}\multirow{-4}{*}{Qwen3-4B} & \oursfull & 1.22 & 2.8 & 1.25 & 2.9 \\
\midrule
 & SparseGPT & 1.08 & 0.3 & 1.14 & 0.6 \\
 & ADMM & 1.11 & 0.2 & 1.08 & 0.6 \\
\oursrow \cellcolor{white} & \oursmask & 1.18 & 0.1 & 1.28 & 0.2 \\
\ourssep
\oursrow \cellcolor{white}\multirow{-4}{*}{GPT-OSS-20B} & \oursfull & 1.20 & 0.0 & 1.32 & 0.1 \\
\bottomrule
\end{tabular}
\end{table}

Against dense, the compressed models lose mostly by answering
wrongly; \textbf{between methods, the difference on the Qwen3 models
lies mostly in budget exhaustion}. Splitting each loss into repeats the
thinking budget cut off and self-terminated repeats answered wrongly
shows that the methods differ mostly in the first. On Qwen3-0.6B at
4:8, ADMM is force-terminated 3.2 times as often as \oursmask{} on
MATH500, and giving it \oursmask's forced share would recover about
8\% points of its 13.9\% point deficit. At 4B the deficit closes
because ADMM's budget exhaustion nearly vanishes. At 2:4 on Qwen3-4B
the whole thinking-mode lead of \oursmask{} over ADMM is budget: its
forced share is lower on every task, while its self-terminated answers
tie ADMM's on MATH500, GPQA, and MMLU-Pro and trail on AIME. On
GPT-OSS-20B the budget does not separate the methods: averaged over
tasks, at least 99.4\% of every method's repeats self-terminate, so its
deficits are wrong finished answers, including the MMLU-Pro deficit of
ADMM to \oursmask{} at 4:8 (4.32\% points).
Likewise, moving SparseGPT on GPT-OSS-20B from 4:8 to 2:4 costs
3\% to 7\% points on most tasks, mostly as wrong finished answers.

\textbf{\ours's weight-update stage works the other way: it improves the
answers the model finishes.} Paired by question, \oursfull{} at 2:4 on
Qwen3-4B gains 11.67\% points over \oursmask{} on AIME (standard error
3.33\% points) and 4.10\% to 5.26\% points on MATH500, MMLU-Pro, and
BBH, and budget accounts for a quarter of the AIME gain and under a
fifth elsewhere.

One failure is specific to \ours{} and to the smallest model:
\textbf{asked to end with an answer line, the Qwen3-0.6B \oursmask{}
checkpoints often copy the prompt's placeholder instead}. On BBH at
2:4, 69\% of its thinking-mode replies are the placeholder alone,
against 1.5\% for the dense model
(Table~\ref{tab:reason-qwen06b-24}). In no-thinking mode at 2:4 the same
habit appears as an echo of the multiple-choice answer template, which
pushes the GPQA, MMLU-Pro, and Global-MMLU-Lite scores of both \ours{}
variants near or below chance; on the repeats that do name a letter,
their accuracy is at the level of ADMM at 2:4, except for \oursmask{}
on Global-MMLU-Lite. In \oursfull{} the BBH echo falls to 18\% of
replies, whereas the weight stage on the SparseGPT mask leaves it at
65\% (Table~\ref{tab:reason-qwen06b-weight24}), and at 4B the habit shrinks to about 4\% of BBH repeats, nearly all in
one subtask, at a rate similar to ADMM's. We report these cells as
scored; the thinking-mode results are the better retention estimate
for this model.

Outside this format failure, the compressed models lose by answering
wrongly rather than by breaking generation; on the Qwen3 models the
methods separate mostly by how often they exhaust the thinking budget,
and the weight stage improves the answers they finish. On GPT-OSS-20B that weight stage needs its own recipe to help
at all, which the next subsection derives.

\subsection{\texorpdfstring{Weight Stage on GPT-OSS-20B}{Weight Stage on GPT-OSS-20B}}
\label{app:gptoss-weight-stage}

Carried over unchanged from the models without mixture-of-experts (MoE) blocks, the weight stage does
not help GPT-OSS-20B, for two reasons, \texttt{bfloat16} rounding and
expert routing; \textbf{once both are removed, the size of the
calibration set limits how much it helps}. The default stage, Muon at
learning rate $5\times10^{-3}$ over every parameter of the block,
lowered the calibration block error by 0.2\% on average over a full
GPT-OSS-20B run, and its revert guard
(Section~\ref{sec:method-weight}) restored the mask-stage weights on
13 of the 24 blocks. We traced this on single blocks, training the
weight stage on a cached mask-stage block and scoring the block-output
error on calibration rows it never saw.

The first cause is numerical: \textbf{in \texttt{bfloat16}, most small
weight updates round to nothing}. The stage updated
\texttt{bfloat16} weights in place, and the median half-unit in the
last place of a block's weights is $1.5\times10^{-5}$ to
$9.2\times10^{-5}$. On 64 training rows, AdamW over all parameters at
learning rate $10^{-4}$ lowers the training error by 7.3\% in
\texttt{bfloat16} and by 23.2\% with an \texttt{fp32} master copy of
the weights, and the smaller the learning rate, the larger the share of
the update lost to rounding.

The second cause is routing: \textbf{any update that reaches the router
or its input reroutes tokens, and held-out gain falls as rerouting
rises}. An update to attention changes the router's input, and an
update to the router changes its weights, so either changes which four
experts (of 32) some tokens reach; about 3\% of held-out tokens switch
experts even when attention barely moves. With \texttt{fp32} master
weights, 4{,}096 training rows, and AdamW at $3\times10^{-4}$ on one
2:4 block, training only the experts switches no tokens and gains
$+10.4\%$, while training every parameter at the full rate switches
9.2\% of tokens and gains only $+0.3\%$. Training the experts alone is
therefore the GPT-OSS-20B recipe of Section~\ref{sec:setup}; among
experts-only settings in a grid with \texttt{bfloat16} weights and 256
training rows, AdamW at $10^{-4}$ has the largest worst-case gain over
the probe blocks at both patterns.

On a model of this size the weight stage also overfits the 1{,}024
windows used for the Qwen3 models: it fits its training rows better
than it generalizes, and \textbf{more windows close the gap}. On the
same 2:4 block, with \texttt{bfloat16} weights, the held-out gain of
the final recipe (AdamW at $10^{-4}$ on the experts alone) rises from
$+1.78\%$ with 256 training rows to $+2.52\%$ with 4{,}096, while the
training fit barely moves after 1{,}024. The larger $+10.4\%$ of the
routing probe comes from its higher learning rate and its \texttt{fp32}
master copy. Every GPT-OSS-20B run, both \ours{}
variants and the one-shot baselines, therefore calibrates on
4{,}096 windows. The learning rate of $10^{-4}$ was
chosen on \texttt{bfloat16} probes; with the \texttt{fp32} master copy
the final runs use, only the higher rate of $3\times10^{-4}$ was
probed, and it gave the larger gain above. The setting may
therefore leave part of the weight stage's benefit on GPT-OSS-20B
unused, so its \oursfull{} results are, if anything, conservative.
These probes cover one to three blocks and one
seed, and the rows they hold out are not excluded from the final
runs' calibration draw; the end-to-end effect is the \oursfull{} rows
of Tables~\ref{tab:reasoning-main}, \ref{tab:reason-gptoss}, and~\ref{tab:reason-gptoss-24}.

\section{Extended Limitations}
\label{app:limitations}

\ours's design choices carry corresponding limits, summarized in
Section~\ref{sec:limitations} and elaborated here, in four
groups: the search itself, the calibration data and hyperparameters,
the scope of the evaluation, and cost and deployment. The block solves
are sequential and greedy: \textbf{each block is optimized once,
conditioned on its predecessors, and never revisited}, so no
downstream signal can improve an earlier block's mask, the price of
never holding more than one block in memory. \textbf{The enumeration underlying stage one is practical
through 4:8 but not beyond} (Section~\ref{sec:method-pathology});
patterns such as 8:16 require linear-space parameterizations that we
do not evaluate. The top-32 restricted search is validated only
at 4:8 and only on models where the full search still fits, with agreement
declining from 99.5\% on Qwen2.5-0.5B to 94.7\% on LLaMA-3.1-8B at
matched held-out block error (Section~\ref{sec:abl-topk}),
so \textbf{its fidelity at the sizes that require it is an
extrapolation}; GPT-OSS-20B at 4:8, the one evaluated model
that uses it, has no full-search reference.

The calibration data and the tuned hyperparameters both assume
that new inputs and new models resemble those \ours{} was calibrated
and tuned on. All masks and weight updates are
calibrated on a fixed data distribution, and \textbf{behavior under
distribution shift is not guaranteed}; in
mixture-of-experts models this concentrates on rarely routed experts,
which receive proportionally little calibration signal
(Appendix~\ref{sec:method-moe}); the block objective weights experts by
their routed token mass, which matches average-case usage but may
underserve capabilities concentrated in rare experts. Tuning
once on the first block assumes blocks are homogeneous enough for first-block
hyperparameters to transfer; Appendix~\ref{app:hyperparams} supports
this on the evaluated families under Lion, and
Section~\ref{sec:abl-mask-opt} shows that the assumption does not hold
under other mask optimizers, so \textbf{heterogeneous architectures or a
different optimizer may need re-tuning}. \textbf{The
weight stage did not transfer to GPT-OSS-20B unchanged}: there it trains
only the expert projections, under AdamW on \texttt{fp32} master
weights, and calibrates on four times as many windows as on the Qwen3
models, a recipe found
with single-block probes (Appendix~\ref{app:gptoss-weight-stage}).
The GPT-OSS-20B runs also drop sequential error compensation
in both stages: the mask stage and the weight stage each train a block
against the uncompressed block applied to the same compressed input, the
layer-wise target, rather than against the dense stream
(Appendix~\ref{app:setup-config}). On GPT-OSS-20B neither stage
therefore absorbs upstream compression error, and the two-stream
objective of \eqref{eq:blockloss} is exercised on the other five
models only.

The scope of the evaluation bounds what the results show.
\textbf{Each compressed checkpoint comes from a single compression
run}, so the reported standard errors and repeated samples measure
evaluation noise but not the variation across calibration draws or
seeds.
On the reasoning models only the MLP projections are pruned, the
experts on GPT-OSS-20B, with attention left dense
(Section~\ref{sec:setup}), so \textbf{these results do not show how pruning
attention affects reasoning}. \textbf{What this pruning removes first is
parametric factual recall}: TriviaQA is among the weakest tasks on every
reasoning model, lost as confident wrong answers rather than refusals
(Section~\ref{sec:results-reasoning}). Retrieval augmentation or tool
calls could re-supply the lost facts, which we have not
measured. Our largest evaluated models are at the
20B scale: nothing in the cost model grows
super-linearly with depth, but \textbf{we have not verified quality beyond the
scales} of Section~\ref{sec:experiments}. The learned-mask
baselines at 4:8 are our extensions: the MaskPro release implements its
policy-gradient step for $N{=}2$ only and the HyperPrune release
hard-codes the six-pattern 2:4 space, so their 4:8 rows run on our
general-$N{:}M$ generalizations of the released code, which we
verified against the released arithmetic at 2:4 and, for MaskPro,
against brute-force enumeration
(Appendices~\ref{app:maskpro-repro} and~\ref{app:hyperprune-repro}).

The reasoning evaluation carries two further caveats. Part of
the thinking-mode gap between methods on the Qwen3 models is budget
use rather than reasoning ability: every model answers under one
per-task thinking budget anchored on the dense model
(Section~\ref{sec:results-reasoning}), and the one-shot methods hit
it on up to 32.0\% of repeats against at most 3.8\% for \oursfull,
so \textbf{a larger budget would narrow the gap on the tasks whose
solutions run longest}, although the Qwen3-4B rerun of
Appendix~\ref{app:reasoning-protocol} shows that the recovered
repeats are mostly wrong. The self-generated calibration sets buy
reasoning fidelity at some cost in general-text fidelity: on
Qwen3-0.6B at 2:4, \oursfull{} has the highest thinking-mode retention
of any method yet a held-out KL divergence of 2.371 on WikiText-2 and
2.329 on C4 against 0.863 and 0.746 for ADMM
(Table~\ref{tab:reason-corpus-kld}), and its MMLU accuracy falls to
23.4\% (58\% of dense) where SparseGPT keeps 33.4\%
(Table~\ref{tab:reason-qwen06b-24}); \textbf{a deployment that needs
the compressed model's general text as much as its reasoning should
weigh that trade}.

Compression wall-clock, while
requiring only single-block memory, remains a day at the 7B
scale and about two days (46 to 50 hours) at the 20B scale
(Section~\ref{sec:timing}) rather than the minutes of one-shot
solvers. Finally, quality at a pattern
and speedup from a pattern are separate facts: a 4:8 checkpoint
needs no more weight memory than NVIDIA's 2:4 format, and within a
pattern every method ships the same storage format, so the 2:4
checkpoints of this paper inherit the published 2:4 speedups. However,
\textbf{no commercial GPU accelerates general 4:8 today}, so the 4:8 quality
reported here is what a 4:8 kernel would serve, not a measured speedup
(Appendix~\ref{app:deployment}).

\end{document}